%% file: main.tex
\documentclass[11pt]{article}
\usepackage{laif-digest}

\newcommand{\laifmail}{\href{mailto:laif.autoresearch@gmail.com}{\nolinkurl{laif.autoresearch@gmail.com}}}
\input{gen/stats}
\newcommand{\laifname}{\textbf{L}ow h\textbf{A}ng\textbf{I}ng \textbf{F}ruits}

\hypersetup{pdftitle={LAIF: Autoresearch for the Rest of Us},pdfauthor={Sebastian Senge}}
\title{\includegraphics[width=4cm]{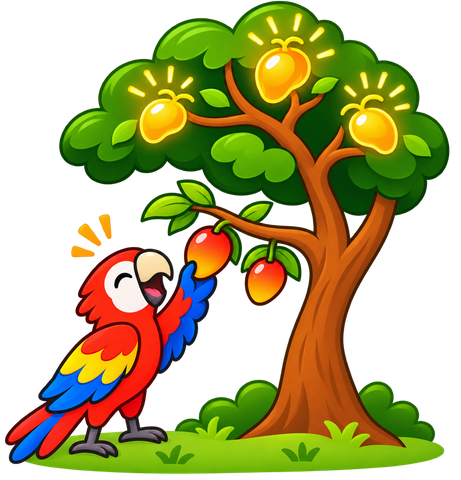}\\[1em]
  LAIF: Autoresearch for the Rest of Us\\[0.3em]
  \Large A framework for open computational problems,\\with its results of October and November 2026}
\author{Sebastian Senge\\Independent Researcher}
\date{1 December 2026\\[0.4em]\small Licensed under CC BY 4.0}

\begin{document}
\maketitle

\begin{abstract}
We present LAIF (\laifname), autoresearch for the rest of us: a framework for autoresearch on open
computational problems that individuals can run without fleet-scale infrastructure, unpublished frontier
models or unlimited token budgets. LAIF does not aim at the great open problems of mathematics and science,
such as the Riemann hypothesis, for which a machine-checked proof has recently been released~\cite{rhproof}.
It aims at the ordinary results that most research consists of: the low-hanging fruits on which more
spectacular work can build. Language-model agents select open questions stated
in recent papers on algorithms, complexity and related fields, design algorithms and prove bounds, check the
outcome with scripts, independent AI reviewers and, where possible, machine-checked proofs in Lean~4, and publish each result in a
public repository with a verification status and an importance score. The framework combines agents,
scientific skills, an agentic workflow engine with verifiers outside the agents' control, a compute
scheduler and a rate-limited literature gateway. As an example of what such tooling can produce, we report
the \laifN{} results it published in October and November 2026 in \laifFields{} fields, among them quantum
algorithms and query complexity, distributed graph algorithms, quantum machine learning, quantum circuit
compilation, spiking neural networks, traffic routing, mathematical biology and self-supervised learning.
Each result comes with a short summary for non-specialists, the previous state of the problem with
references, the new result, its verification status and its score. The results have not been checked by
experts in the respective fields or peer reviewed, and may contain errors.
\end{abstract}

\newpage
\tableofcontents
\newpage

\part{The framework}

This part introduces autoresearch and the LAIF project, describes the architecture of the framework, and
defines the verification status and the importance score that every result carries.

\section{Introduction}

This section places LAIF in the context of autoresearch, explains which problems it is meant for, states
our contribution, and outlines the paper.

\paragraph{Autoresearch.}
Language models can now write proofs, search the literature, run experiments and produce formal proofs that a
proof assistant accepts. Autoresearch uses these abilities in a loop: an AI system chooses a research question,
attempts it, checks its own answer and writes it up, with a person setting the direction and the rules rather
than doing the research steps. The output of such a loop is cheap to produce and easy to get wrong, so the
loop is only as useful as its checks and its honesty about what has been checked.

\paragraph{The LAIF project.}
LAIF stands for \emph{\laifname}. AI systems that run at fleet scale, with large compute, many
agents and large token budgets, now contribute to some of the hardest open problems. LAIF asks a different
question: what can an individual achieve with autoresearch, with one workstation, publicly available
models and an ordinary token budget? Its targets are the low-hanging fruits of the research literature that are within reach under these
constraints: a gap between an upper and a lower bound stated in a recent paper, a faster or simpler
algorithm, a conjecture checked only for small cases, a constant left open, or a published claim that can be
tested against a classical baseline. The project works in theoretical computer science and neighbouring
fields. Its results are algorithms as well as bounds and proofs: new and improved algorithms with their
analysis, lower bounds, counterexamples and exact solutions of published benchmarks. Everything is published
in one repository~\cite{laif}, one folder per topic, with a results table and a searchable results explorer.
Each folder holds the statements and proofs, the Lean files and the scripts that check the numbers.

\paragraph{Contribution.}
Our contribution is the LAIF framework: its architecture of agents, scientific skills, workflow engine,
scheduler and literature gateway (Section~\ref{sec:method}); the rules for choosing problems; the layered
verification with scripts, Lean proofs and independent AI checks; and the status and score scales
(Section~\ref{sec:scoring}). In addition, Part~\ref{part:results} reports the results the framework produced
in October and November 2026, its first two months, as an example of what such tooling can do. The first
results became public at the end of October.

\paragraph{Outline.}
Section~\ref{sec:related} reviews related work. Section~\ref{sec:method} describes the architecture of the
framework and the life of a result, and Section~\ref{sec:scoring} defines the verification status and the
importance score. Part~\ref{part:results} gives an overview of the results, discusses what they show and
where the approach has its limits, and then lists every result.

\section{Related work}\label{sec:related}

LAIF builds on three lines of work: AI systems that do research on their own, AI systems that search for
mathematical objects and algorithms, and formal proof assistants.

\paragraph{Automated research systems.}
Systems that run the whole research loop, from the idea to the written paper, have been built for machine
learning research~\cite{aiscientist}, and multi-agent systems have been proposed that generate and rank
scientific hypotheses~\cite{coscientist}. These systems aim at new research directions and evaluate their
output mainly by automated or human review of the papers they write. LAIF has a narrower target: open
questions that other researchers have already stated, with a known previous result to compare against, and
checks by scripts and proof assistants rather than by review of the text alone.

\paragraph{AI-driven discovery in mathematics and algorithms.}
Program search with language models found new constructions in extremal combinatorics and better heuristics
for packing problems~\cite{funsearch}, and evolutionary coding agents improved algorithms and bounds on a
range of mathematical and computational problems~\cite{alphaevolve}. Neural systems combined with symbolic
engines solve olympiad geometry problems~\cite{alphageometry}. These systems run on large compute and
specialized infrastructure, and each is built around a single search method. LAIF uses general-purpose
agents with ordinary tools and targets problems in many fields at once, at the price of a smaller search
effort per problem.

\paragraph{Formal verification.}
The Lean~4 proof assistant~\cite{lean4} and its mathematical library Mathlib~\cite{mathlib} make it possible
to check proofs mechanically. LAIF uses them as one of the verifiers of its workflow, together with an audit
against vacuous statements, and states for every result which part is checked in Lean.

\input{framework}

\part{Results of running LAIF}\label{part:results}

This part shows what LAIF produced in its first two months, as an example of what autoresearch with modest
resources can achieve. It gives an overview, discusses what the results show, and explains how to read an
entry; then it lists the results, newest month first and grouped by field.

\section{Overview}\label{sec:overview}

Between the end of October and the end of November 2026, LAIF published \laifN{} results in \laifFields{}
fields. Their mean score is \laifMean{}, \laifFourPlus{} of them score 4 or more, and \laifLean{} have at
least a part that is machine-checked in Lean. Table~\ref{tab:scores} shows the distribution of the scores
and Table~\ref{tab:fields} the results per field.

\begin{table}[ht]
\centering\small
\laifScoreTable
\caption{Number of results per score, rounded down to an integer.}\label{tab:scores}
\end{table}

\begin{table}[ht]
\centering\small
\laifFieldTable
\caption{Results per field, with the mean score and the number of results that have a part in Lean.}\label{tab:fields}
\end{table}

\section{Discussion}\label{sec:discussion}

This section discusses what the results of the first two months show about the framework, how the checks
were made robust, where they fall short, how the choice of problems shapes what the framework can find,
and what autoresearch of this kind means for research itself.

\paragraph{What the framework produced.}
Most results are new bounds, faster algorithms or answers to open questions stated in a single recent paper,
in the score range from 2 to 3. A smaller group improves the best known result in an active area or answers
a question that several papers have left open. Many results come from comparing a published claim with a
strong classical baseline, for example exact solutions of benchmark instances that were presented as hard,
or classical algorithms that match a reported quantum advantage on the instances of the paper. Such results
are easy to verify and useful to the authors of the original work, but they say nothing about the
asymptotic behaviour of the methods they compare with.

\paragraph{What the checks caught.}
The layered checks changed results before and after publication. Adversary agents found gaps in written
proofs that led to narrower statements; formalization in Lean exposed statements that were weaker or
stronger than the text claimed; and checks of prior work found closely related results that had to be
credited. Corrections were published in the same folder as the result. The status of a result therefore
matters more than its score: a Claim has passed the referee and adversary checks and the scripts, but not a
proof assistant.

\paragraph{Diversity of the reviewers.}
A reviewer built on the same model as the author of a proof tends to share its blind spots. The review
phases therefore used different agent harnesses (for example Claude Code and the Codex command-line
interface), different models (for example Claude Opus, Claude Fable and ChatGPT) and models of different
vendors (Anthropic and OpenAI). A result that one model accepts and another rejects is reopened. Diversity
of this kind does not replace a proof assistant, but it lowers the chance that an error passes every check
for the same reason.

\paragraph{Choice of problems.}
Ranking candidates by expected score favours problems with a clear previous result and a short path to an
answer. This makes the results comparable and verifiable, but it also biases the framework towards narrow
questions, and the scores are an assessment by the framework itself rather than by the community of the
field.

\paragraph{Limits of the checks.}
The checks reduce errors but do not exclude them. The results have not been checked by experts in the
respective fields or peer reviewed, and the importance scores are our own assessment. AI checks can share
blind spots with the AI that wrote the proofs, and numerical checks cover finite cases only. The results may
contain errors, and some may turn out to be known already. Lean proofs are the most reliable part, but only
for the statements they actually cover, which each folder names.

\paragraph{Autoresearch and the work of research.}
Much of research is not the solution of famous problems but the steady work around them: a bound improved
by a constant, a conjecture of one paper settled, a claim tested against a better baseline, a lemma made
precise. This work is valuable because others build on it, and it is also the work that is most often left
undone, since it rarely pays off for a researcher's career. Autoresearch changes its cost. When an
individual can produce such results at scale, the scarce resource is no longer the attempt but the
verification, and the question of what a result is worth moves from ``who found it'' to ``how well is it
checked''. This is why LAIF puts the status of a result next to its score, and why it treats machine-checked
statements as the core of its output. It also raises questions that the framework cannot answer alone. A
flood of cheap results can bury the literature it is meant to serve, as the limits that preprint servers
have recently introduced show. Credit and responsibility have to stay with a person, who chooses the
problems and the rules and answers for the errors. And the value of a result to a field is decided by the
people who use it, not by the system that produced it. We see LAIF as a contribution to the commons of
research: open questions that would otherwise stay open, answered in public, with everything needed to
check the answer.

\section{Summary}\label{sec:conclusion}

LAIF shows that autoresearch on stated open problems is within reach of individuals: with publicly available
models, one workstation and modest budgets, a framework of agents, scientific skills, verifiers outside the
agents' control and a careful literature gateway produced \laifN{} published results in \laifFields{} fields in
its first two months, \laifLean{} of them with a part checked in Lean. The framework makes each result
traceable to its statement, proof, code and status, so that readers can check it and point out errors.

\section{Contact and collaboration}\label{sec:contact}

This report is an invitation to discuss and to collaborate. The agents check the literature before a result
is published, but a search by an AI system can miss related work: a result in another field or under another
name, a thesis, a paper behind a paywall, or a preprint that appeared while the work was under way. Some of
our results may therefore be known already, or close to known results, and we are grateful for every
pointer. We would equally like to hear about errors in proofs or code, about questions, and about
proposals for joint work, for example by researchers who want to take a result further, check it in their
field, or use the framework on their own open problems.

Open an issue in the repository, \url{https://github.com/ssenge/LAIF/issues}, with the name of the folder in
the title, or contact us via~\laifmail. Corrections are published in the folder of the result, and prior
work that we missed is credited there.

\section{How to read an entry}\label{sec:reading}

Each entry starts with a short summary, written for readers with a background in mathematics or computer
science but not in the particular field, and continues with these fields.

\begin{description}[leftmargin=7.6em,style=sameline,itemsep=2pt]
  \item[Problem] The question, as stated in the results table of the repository.
  \item[Previous state] The best previous result, with references. A bound marked ``implied by [n]'' follows
    from a theorem of [n] but is not stated there.
  \item[Our result] The new result.
  \item[Status] How the result is checked (Section~\ref{sec:scoring}), and what the check covers.
  \item[Score] The importance of the result on the scale of Table~\ref{tab:score}.
  \item[Posted] The date on which the result was first made public, and its folder in the repository.
\end{description}

\input{gen/results}

\section*{Use of AI}
\addcontentsline{toc}{section}{Use of AI}
The research steps behind these results were carried out by AI systems, mainly models of the frontier labs
Anthropic and OpenAI, for example Claude Opus 5.5, Claude Fable 5.2 and ChatGPT-6.1, under the direction of
the author. The summaries in this report were also written with AI models. The author chose the research
areas and the rules of the project and takes responsibility for the content.

\input{gen/refs}
\end{document}

%% file: gen/stats.tex
\newcommand{\laifN}{264}
\newcommand{\laifFields}{44}
\newcommand{\laifMean}{2.28}
\newcommand{\laifLean}{148}
\newcommand{\laifFourPlus}{7}
\newcommand{\laifFieldTable}{\begin{tabular}{@{}lrrr@{}}\toprule Field & Results & Mean score & With a Lean part\\\midrule
Quantum machine learning & 68 & 2.37 & 30\\
Quantum query complexity & 45 & 2.42 & 33\\
Exact exponential algorithms, quantum & 16 & 2.34 & 12\\
Quantum algorithms, Hamiltonian simulation & 11 & 2.36 & 4\\
Quantum optimization & 11 & 1.91 & 4\\
Quantum algorithms, search & 9 & 2.06 & 4\\
Self-supervised learning, theory & 9 & 2.33 & 6\\
Spiking neural networks & 8 & 2.06 & 5\\
Probability, information theory & 7 & 2.29 & 1\\
Quantum algorithms, algebraic problems & 6 & 2.00 & 5\\
Approximation algorithms, local & 6 & 2.33 & 1\\
Graph algorithms, quantum & 5 & 2.70 & 5\\
Quantum algorithms, amplitude estimation & 5 & 1.60 & 1\\
Mathematical biology & 5 & 2.20 & 5\\
Distributed algorithms, CONGEST & 4 & 3.62 & 4\\
Quantum circuits, unitary synthesis & 4 & 2.25 & 0\\
Boolean function analysis, quantum query complexity & 4 & 2.00 & 2\\
Algorithmic game theory, routing & 4 & 2.38 & 4\\
Quantum sampling, Markov chain Monte Carlo & 3 & 1.50 & 0\\
Parameterized algorithms, quantum & 2 & 2.25 & 2\\
Network design, complexity & 2 & 1.75 & 2\\
Quantum cryptanalysis, superposition queries & 2 & 2.50 & 1\\
Quantum fine-grained complexity & 2 & 2.25 & 1\\
Distributed algorithms, Quantum CONGEST & 2 & 3.00 & 2\\
Distributed algorithms, LOCAL & 2 & 2.25 & 2\\
Quantum sampling, Boltzmann & 2 & 1.50 & 1\\
Quantum optimization, warm-started QAOA & 2 & 1.25 & 1\\
Traffic routing, distributed & 2 & 1.75 & 2\\
Lattice algorithms, quantum & 1 & 2.50 & 0\\
Exact algorithms, quantum & 1 & 1.50 & 1\\
Quantum algorithms, classical dynamics & 1 & 3.00 & 1\\
Classical algorithms, classical dynamics & 1 & 2.50 & 1\\
Quantum query complexity, sublinear graph algorithms & 1 & 3.00 & 0\\
Quantum circuits, compilation & 1 & 3.00 & 1\\
Fine-grained complexity & 1 & 1.00 & 1\\
Quantum error correction, code distance & 1 & 1.00 & 1\\
Generalized probabilistic theories, classical simulation & 1 & 2.50 & 0\\
Traffic flow, dynamical systems & 1 & 3.00 & 1\\
Traffic routing, dynamic equilibria & 1 & 3.00 & 0\\
Self-supervised learning, world models & 1 & 2.00 & 0\\
Machine learning, neural network compression & 1 & 2.00 & 0\\
Algebraic number theory & 1 & 1.00 & 0\\
Quantum algorithms, sample-based linear systems & 1 & 3.50 & 0\\
Computational complexity, P vs NP & 1 & 0.50 & 1\\
\bottomrule\end{tabular}}
\newcommand{\laifScoreTable}{\begin{tabular}{@{}lrrrrr@{}}\toprule Score & 0 & 1 & 2 & 3 & 4\\\midrule Results & 1 & 62 & 123 & 71 & 7\\\bottomrule\end{tabular}}

%% file: framework.tex
\section{The LAIF framework}\label{sec:method}

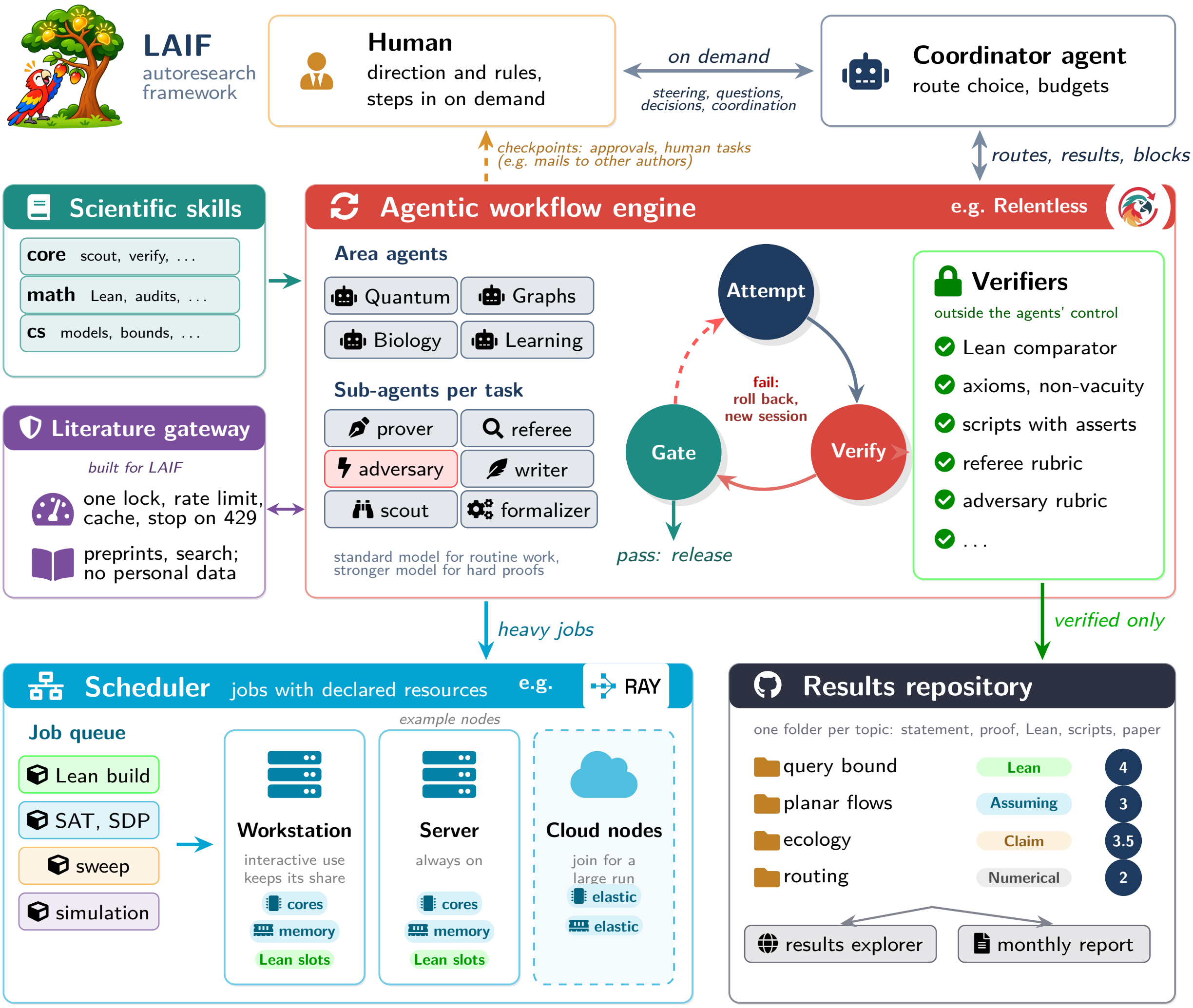
\begin{figure}[ht]
\centering
\input{arch}
\caption{The LAIF architecture. Agents work inside workflows; verifiers outside the agents' control decide
whether a step is done; heavy computations go to the scheduler; only verified results and papers reach the
repository, from which the results table, the explorer and this report are generated. The nodes of the
scheduler are examples.}\label{fig:arch}
\end{figure}

LAIF combines five kinds of component: \emph{agents} that do the research steps, \emph{scientific skills} that
tell them how, a \emph{workflow engine} that drives each research route and decides when a step is done, a
\emph{scheduler} that runs the heavy computations, and a \emph{results repository} that holds everything that
is published. A person sets the direction and the rules. By default the research runs in an automatic mode,
and the person steps in only when they want to: to steer, to answer a question, to take one of the few
decisions reserved for a human, or to coordinate with other people. Figure~\ref{fig:arch} shows how the
parts fit together. The design does not depend on particular hardware: the same architecture runs on one
workstation or on a pool of machines that join and leave. This section describes the components, follows a
result through its life, and closes with the principles behind the design.

\subsection{Components}

Each component has one task, and each can be replaced by another implementation of the same task. The
examples named below are the ones LAIF uses or is designed for.

\paragraph{Agents.}
The research steps are carried out by language-model agents with tools: a shell, a Python environment, the
Lean~4 proof assistant with Mathlib, and controlled access to the literature. Each research area has its own
agent with its own memory, candidate list and notes, so that knowledge about a field accumulates. A
coordinating agent acts for the human within fixed rules: it chooses between the routes an area agent
proposes, keeps the compute and token budgets, and passes on what the human wants to see or decide. Area
agents start short-lived sub-agents for single tasks: a \emph{scout} that looks for candidate problems, a
\emph{prover} for hard steps, a \emph{formalizer} for Lean, a \emph{referee} that reads a proof without being
told the intended conclusion and acts as an independent reviewer, an \emph{adversary} whose only goal is to
break the newest theorem, and a \emph{writer} for papers and summaries. Models are used in a ladder: a standard model for routine work and a
stronger reasoning model for the hardest proof steps and attacks.

\paragraph{Scientific skills.}
How research is done is written down once, as skills: packaged procedures with scripts that an agent loads
when a task needs them, instead of carrying all instructions all the time. A core set is independent of the
field: setting up an area, scouting candidates with acceptance rules and an expected-score ranking, checking
prior work politely, verifying claims in layers, scoring a result, publishing, writing a paper, and keeping a
shared resource budget. A mathematics set adds Lean formalization, the audit for vacuous theorems, the
treatment of classical theorems as stated hypotheses and numerical tests of conjectures. A computer science
set adds field conventions such as bound tables with the exact model, query complexity and distributed
models. Project-specific values (repository, identity, budgets, score scale, public-text rules) live in one
configuration file.

\paragraph{Verifiers.}
A verifier decides whether a step is done; the agent that did the step does not. LAIF uses two kinds. The
\emph{mechanical} verifiers are programs: the Lean build of a clean copy with its axiom audit, which accepts only
the standard axioms and no \texttt{sorry}; the non-vacuity lemmas, which show that the hypotheses of each main
theorem can hold and that its conclusion can fail; scripts that assert every constant, counterexample and
table entry; and checks of the public text for wording that must not appear. The \emph{review} verifiers are
independent AI reviewers, each a fresh agent session that has not seen the work being produced. A
\emph{referee} receives the statement, the proof and the code, but not the intended conclusion, and grades the
result against a written rubric: does the claim match the statement, are the assumptions stated, does the
comparison with previous work hold, are the test instances in the class of the theorem. An \emph{adversary}
has a single task, to break the newest theorem, for example by deriving a contradiction from its hypotheses,
by finding an input on which the conclusion holds trivially, or by a counterexample to a step.

A proof assistant checks proofs, not whether a proof establishes the claim that is published. LAIF closes
this gap with a \emph{challenge file}: before any proof work, the main statements of a result are written in a
short Lean file that depends only on Mathlib, with \texttt{sorry} in place of the proofs, and the
hypotheses taken from classical theorems appear in it as explicit propositions. The file is frozen and
committed, and the claim in the repository quotes it. The proofs are written separately and may use any
definitions and lemmas. The comparator of Lean (\texttt{lake comparator}) then checks that every named
theorem of the solution proves exactly the statement of the challenge, that it uses no axiom outside the
permitted list, and that the kernel accepts it. A solution that proves a weaker statement, adds a
hypothesis or changes a definition is rejected, although it compiles. Reviewers can therefore read the
short challenge file instead of the whole formalization, and the non-vacuity lemmas are stated against it.
All verifiers
are fixed before the attempt they judge, and the working agent can neither run nor change them. A result is
published only when its verifiers are met, and a finding of a reviewer leads to a correction or a narrower
claim, never to a silent change.

\begin{figure}[ht]
\centering
\includegraphics[width=\textwidth]{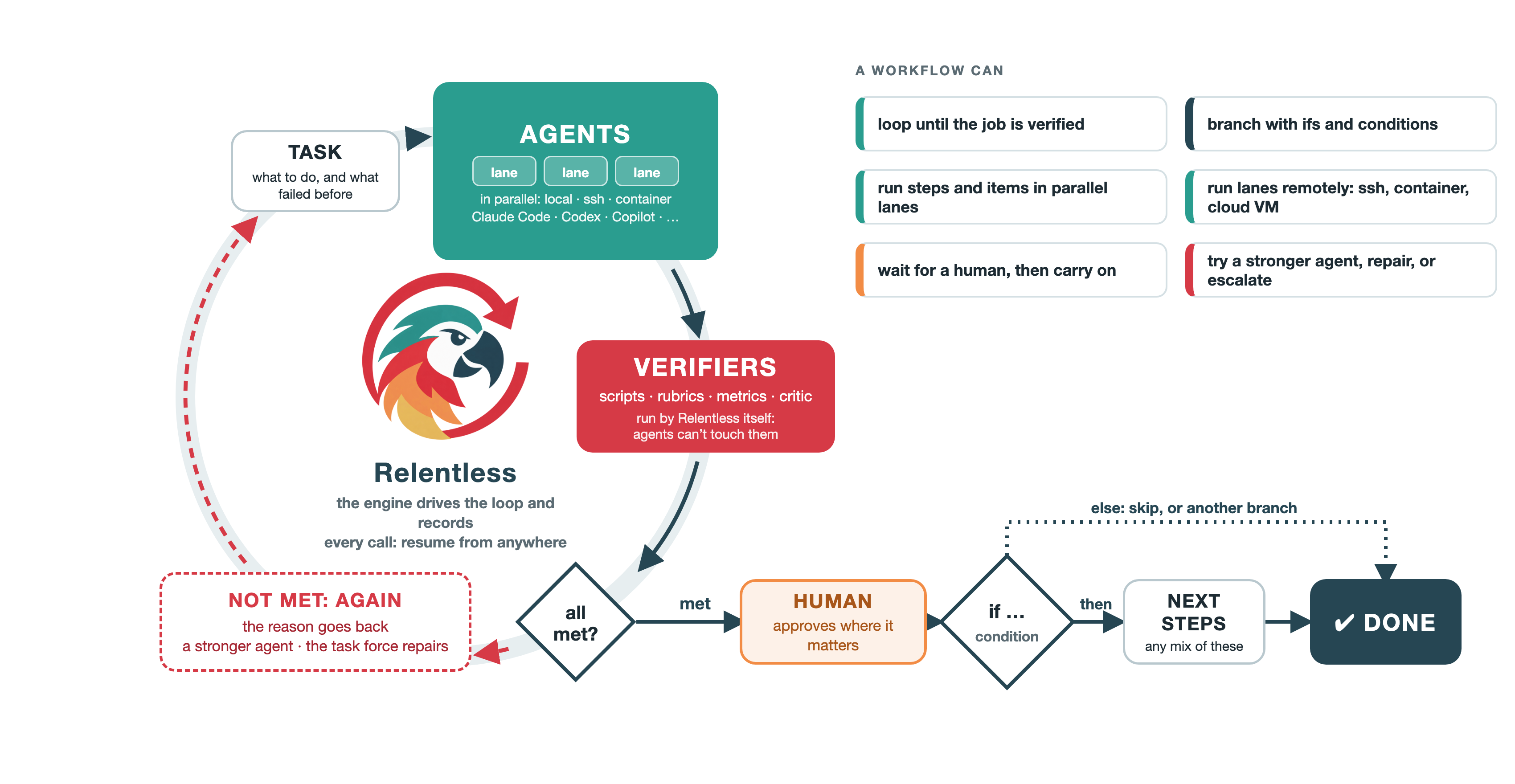}
\caption{The workflow engine Relentless~\cite{relentless}: agents work on a task, verifiers that the agents
cannot touch decide whether it is done, a task that does not meet them goes around again with the reason,
and a human approves only where it matters. A workflow can loop, branch, run steps in parallel and remotely,
wait for a human, and escalate to a stronger agent. Figure from the Relentless repository.}\label{fig:relentless}
\end{figure}

\paragraph{Workflow engine.}
A research route is long: a literature check, several proof attempts, scripts, formalization, reviews and a
release. LAIF runs it in an agentic workflow engine, Relentless~\cite{relentless}
(\url{https://github.com/ssenge/relentless}), an open-source engine written in Rust under the MIT licence. In
Relentless, the work of an agent is wrapped in a workflow whose verifiers the agent cannot fool. Every attempt
starts a fresh agent session on its own git branch, so long work does not degrade as a context fills up.
After the attempt, the engine itself runs the verifiers of the step; together with the paths the agent may
not change, they form the contract of the step, which the engine enforces at a \emph{gate}. Work that meets the
contract is merged; work that does not is rolled back, and the reason goes back to the next attempt.
Verifiers are scripts, rubrics graded by a reviewing agent, metrics, or conditions combining them, and they
are committed to the repository, so a change a worker makes to one is undone. A workflow is a simple
\emph{loop} that repeats one job until it is done, a \emph{process} with phases, steps and human checkpoints,
or a \emph{graph} with arbitrary control flow. Steps can run in parallel, each in its own worktree, locally,
over ssh or in containers. Models are used in a ladder, a cheaper agent first and a stronger one when it
fails. Human checkpoints sit only where a human must decide or act, for example before a paper is submitted
or a message to other authors is sent. Every call is recorded, so a crash, a stop or a rate limit costs
nothing to resume. Figure~\ref{fig:relentless} shows the engine and what a workflow can do.

\paragraph{Scheduler.}
Lean builds, parameter sweeps, SAT and semidefinite solvers and simulations compete for processors and
memory. A cluster scheduler such as Ray~\cite{ray} takes them as jobs with declared resources (cores, memory
and custom resources such as a limited number of concurrent Lean builds) and places them on the nodes that
are available, from a workstation to cloud machines that join for a large run. Agents submit jobs instead of
counting cores among themselves, and interactive work on a shared machine keeps its share.

\paragraph{Literature gateway.}
Many agents that search the literature at once soon run into the rate limits of preprint servers and search
engines, and a block hits every agent on the same network. LAIF therefore has its own gateway, built for the
project: all access goes through it, with a shared lock, a request rate below the provider's limits, a cache,
and a stop for every agent at the first rate-limit answer until the block has expired. No personal data is
sent, and downloaded documents are treated as untrusted data.

\paragraph{Results repository.}
The repository~\cite{laif}, a public repository on GitHub, is the single place for results: one folder per topic with the statement, the
written proof, the Lean files, the scripts, the references and, once approved, the paper; and one table that
lists every result with its problem, previous bound, new bound, status, score and date. The results explorer
and this report are generated from that table. Corrections are published at once, in the same folder.

\subsection{The life of a result}

A result passes through five stages, from the choice of the problem to its publication. Each stage has its
own skill and its own verifiers.

\begin{enumerate}[itemsep=2pt]
  \item \textbf{Selection.} A problem qualifies only if it was stated independently of us, usually as an open
    question or conjecture in a recent paper, and has a real previous bound, algorithm or baseline. Defining a
    new problem and solving it does not count. Candidates are ranked by expected score, the score of a
    solution times an honest chance of reaching it, after a short test of the main idea.
  \item \textbf{Attempt.} The agent designs the algorithm or writes the proof in the topic folder and backs
    every constant, counterexample and numerical claim with a script that asserts it.
  \item \textbf{Formalization.} Where Mathlib supports it, the core of the result is proved in Lean~4 with only
    the standard axioms (\texttt{propext}, \texttt{Classical.choice}, \texttt{Quot.sound}), checked from a
    clean copy, and the comparator checks it against the frozen challenge file. Each main theorem comes with a lemma showing that its hypotheses can be met and that its
    conclusion can fail, so that the theorem is not vacuous. Classical, widely accepted theorems may enter as
    stated hypotheses, named in the folder.
  \item \textbf{Review.} Independent AI reviewers check the result: a referee that grades it against a rubric
    without knowing the intended conclusion, and an adversary that tries to break it. Corrections go into the
    mathematics, and the claim is narrowed when a step does not hold.
  \item \textbf{Publication.} The result is published with its status and its score
    (Section~\ref{sec:scoring}).
\end{enumerate}

\subsection{Principles}

Three principles shape the framework. The agent never grades its own work: done means that verifiers outside
its control are met. The status of a result says exactly what is checked and how. And the public record holds
the mathematics only: statements, proofs, algorithms, code, scope and limits.

\section{Verification status and importance score}\label{sec:scoring}

Every published result carries two labels: a status that says how it was checked, and an importance score
that says how much it would matter if it is correct. Both are assigned as part of the automatic research
loop, and the human can override them.

\paragraph{Status.}
\emph{Lean}: machine-checked with the standard axioms only. \emph{Assuming}: Lean, with a named classical
theorem taken as a hypothesis. \emph{Claim}: a written proof that is not fully formalized, usually with
scripts that check its constants and cases. \emph{Numerical}: supported by computation only. Many results
combine these, for example a Claim whose core lemmas are in Lean; the status then names each part.

\paragraph{Score.}
The area agent proposes a score on the scale of Table~\ref{tab:score}, measured against the real previous
best result (a bound, an algorithm, a method or a baseline) and assessed as if the result were correct. The
coordinating agent checks the proposal against the scale and against earlier scores, and may lower or raise
it. Scores come in steps of one half. The score says nothing about how well a result is checked; that is the
task of the status.

\begin{table}[ht]
\centering\small
\begin{tabular}{@{}cl@{}}
\toprule
Score & Meaning\\
\midrule
0 & Routine: a reproduction, a supporting lemma or a correction\\
1 & A corollary of known results, a certified known optimum, or a classical baseline matching a claim\\
2 & A tight result on a restricted class, or a narrow open question of one paper answered\\
3 & A new bound or a faster algorithm for a stated open problem in a niche\\
4 & A clear improvement over the best known bound or algorithm in an active area\\
5 & A recognized open problem of a subfield settled\\
6 & A well-known problem settled that was open for ten years or more\\
7 & A central problem of a field settled after decades, for example almost-linear-time maximum flow\\
8 & A landmark of a field, for example polynomial-time quantum factoring\\
9 & A century-old conjecture settled\\
10 & A Millennium Prize Problem solved\\
\bottomrule
\end{tabular}
\caption{The importance score.}\label{tab:score}
\end{table}

%% file: arch.tex
\begin{tikzpicture}[x=1cm, y=1cm, font=\sffamily\small,
  card/.style={rounded corners=4pt, fill=white, draw=#1!55, line width=0.7pt, drop shadow={opacity=0.18, shadow xshift=0.6pt, shadow yshift=-0.8pt}},
  chip/.style={rounded corners=2.5pt, fill=#1!12, draw=#1!70, line width=0.5pt, inner sep=2.5pt, font=\sffamily\scriptsize, minimum height=5mm},
  pill/.style={rounded corners=4pt, fill=#1!15, text=#1!60!black, inner sep=1.6pt, font=\sffamily\tiny\bfseries},
  flow/.style={-{Stealth[length=2.6mm, width=2.2mm]}, line width=1.3pt, draw=#1},
  flow2/.style={{Stealth[length=2.6mm, width=2.2mm]}-{Stealth[length=2.6mm, width=2.2mm]}, line width=1.3pt, draw=#1},
  tag/.style={font=\sffamily\scriptsize\itshape, text=#1!70!black, fill=white, inner sep=1.5pt, rounded corners=2pt},
  loopnode/.style={circle, fill=#1, text=white, minimum size=13mm, font=\sffamily\scriptsize\bfseries, align=center, inner sep=0pt, drop shadow={opacity=0.2}}]

\node at (0.85,-0.85) {\includegraphics[height=17mm]{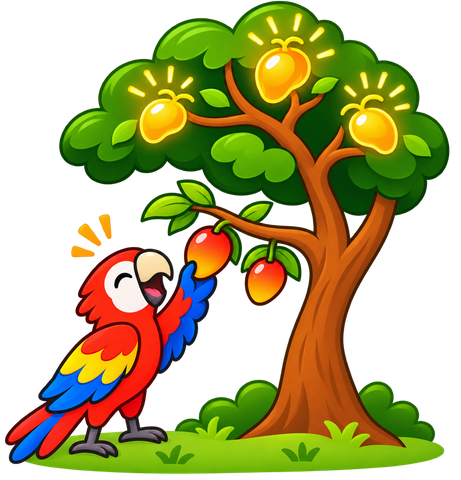}};
\node[font=\sffamily\bfseries\large, text=navy, anchor=west] at (1.75,-0.55) {LAIF};
\node[font=\sffamily\scriptsize, text=navy!70, anchor=west, align=left] at (1.75,-1.05) {autoresearch\\[-2pt]framework};

\path[card=mango] (3.6,-0.15) rectangle (8.3,-1.65);
\node[text=mango!85!black] at (4.25,-0.9) {\Large\faIcon{user-tie}};
\node[anchor=west, align=left] at (4.8,-0.9) {\textbf{Human}\\[-1pt]\scriptsize direction and rules,\\[-2pt]\scriptsize steps in on demand};

\path[card=navy] (11.1,-0.15) rectangle (15.9,-1.65);
\node[text=navy] at (11.7,-0.9) {\Large\faIcon{robot}};
\node[anchor=west, align=left] at (12.2,-0.9) {\textbf{Coordinator agent}\\[-1pt]\scriptsize route choice, budgets};
\draw[flow2=navy!60] (8.4,-0.9) -- node[tag=navy, above=1pt] {on demand} node[font=\sffamily\tiny\itshape, text=navy!70!black, below=2pt, align=center] {steering, questions,\\[-2pt]decisions, coordination} (11.0,-0.9);

\path[card=teal] (0,-2.45) rectangle (3.55,-5.05);
\fill[teal, rounded corners=4pt] (0,-2.45) rectangle (3.55,-3.05);
\node[text=white, font=\sffamily\bfseries\small] at (1.78,-2.75) {\faIcon{book}\ \ Scientific skills};
\foreach \i/\t/\s in {0/core/{scout, verify, \dots}, 1/math/{Lean, audits, \dots}, 2/cs/{models, bounds, \dots}} {
  \node[chip=teal, anchor=west, text width=28mm, align=left] at (0.22,-3.42-0.52*\i) {\textbf{\t}\ \ \tiny\s};
}

\path[card=plum] (0,-5.45) rectangle (3.55,-8.05);
\fill[plum, rounded corners=4pt] (0,-5.45) rectangle (3.55,-6.05);
\node[text=white, font=\sffamily\bfseries] at (1.78,-5.75) {\footnotesize\faIcon{shield-alt}\ Literature gateway};
\node[font=\sffamily\tiny\itshape, text=plum!70!black] at (1.78,-6.28) {built for LAIF};
\node[text=plum, anchor=west] at (0.25,-6.85) {\Large\faIcon{tachometer-alt}};
\node[anchor=west, align=left, font=\sffamily\scriptsize] at (0.95,-6.85) {one lock, rate limit,\\[-2pt]cache, stop on 429};
\node[text=plum, anchor=west] at (0.25,-7.6) {\Large\faIcon{book-open}};
\node[anchor=west, align=left, font=\sffamily\scriptsize] at (0.95,-7.6) {preprints, search;\\[-2pt]no personal data};

\path[card=coral] (4.1,-2.45) rectangle (15.9,-8.05);
\fill[coral, rounded corners=4pt] (4.1,-2.45) rectangle (15.9,-3.05);
\node[anchor=west, text=white, font=\sffamily\bfseries] at (4.3,-2.75) {\faIcon{sync-alt}\ \ Agentic workflow engine};
\node[circle, fill=white, inner sep=0.3pt] at (15.4,-2.75) {\includegraphics[height=6mm]{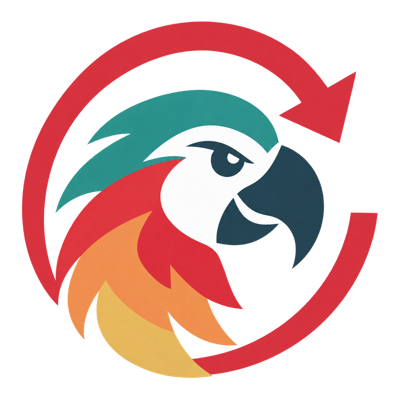}};
\node[font=\sffamily\scriptsize\bfseries, text=white, anchor=east] at (14.85,-2.75) {e.g.\ Relentless};

\node[font=\sffamily\scriptsize\bfseries, text=navy, anchor=west] at (4.35,-3.4) {Area agents};
\foreach \i/\t in {0/Quantum, 1/Graphs, 2/Biology, 3/Learning} {
  \pgfmathsetmacro{\xx}{4.35+1.85*mod(\i,2)}
  \pgfmathsetmacro{\yy}{-3.95-0.6*floor(\i/2)}
  \node[chip=navy, anchor=west, minimum width=18mm] at (\xx,\yy) {\faIcon{robot}\ \t};
}
\node[font=\sffamily\scriptsize\bfseries, text=navy, anchor=west] at (4.35,-5.25) {Sub-agents per task};
\node[chip=navy, anchor=west, minimum width=18mm] at (4.35,-5.75) {\faIcon{pen-nib}\ prover};
\node[chip=navy, anchor=west, minimum width=18mm] at (6.2,-5.75) {\faIcon{search}\ referee};
\node[chip=red, anchor=west, minimum width=18mm] at (4.35,-6.3) {\faIcon{bolt}\ adversary};
\node[chip=navy, anchor=west, minimum width=18mm] at (6.2,-6.3) {\faIcon{feather-alt}\ writer};
\node[chip=navy, anchor=west, minimum width=18mm] at (4.35,-6.85) {\faIcon{binoculars}\ scout};
\node[chip=navy, anchor=west, minimum width=18mm] at (6.2,-6.85) {\faIcon{cogs}\ formalizer};
\node[font=\sffamily\tiny, text=navy!70, anchor=west, align=left] at (4.35,-7.6) {standard model for routine work,\\[-2pt]stronger model for hard proofs};

\coordinate (C) at (10.35,-5.35);
\node[loopnode=navy] (att) at ($(C)+(90:1.45)$) {Attempt};
\node[loopnode=coral] (veri) at ($(C)+(-30:1.45)$) {Verify};
\node[loopnode=teal] (gate) at ($(C)+(210:1.45)$) {Gate};
\draw[flow=navy!70] (att) to[bend left=28] (veri);
\draw[flow=coral!80] (veri) to[bend left=28] (gate);
\draw[flow=red!65, dashed] (gate) to[bend left=28] (att);
\node[font=\sffamily\scriptsize\bfseries, text=coral!70!black, align=center] at (C) {\tiny\textcolor{red!75!black}{fail:}\\[-3pt]\tiny roll back,\\[-3pt]\tiny new session};
\draw[flow=teal] (gate.south) -- ++(0,-0.55) node[tag=teal, below=0pt] {pass: release};

\path[card=green] (12.35,-3.35) rectangle (15.75,-7.8);
\node[text=green!50!black, anchor=west] at (12.5,-3.75) {\large\faIcon{lock}};
\node[anchor=west, align=left, font=\sffamily\small\bfseries] at (13.0,-3.75) {Verifiers};
\node[anchor=west, font=\sffamily\tiny, text=green!35!black] at (12.5,-4.2) {outside the agents' control};
\foreach \i/\t in {0/{Lean comparator}, 1/{axioms, non-vacuity}, 2/{scripts with asserts}, 3/{referee rubric}, 4/{adversary rubric}, 5/{\dots}} {
  \node[anchor=west, font=\sffamily\scriptsize] at (12.5,-4.65-0.52*\i) {\textcolor{green!55!black}{\faIcon{check-circle}}\ \t};
}
\draw[flow=coral!80] (veri.east) -- (12.3,-5.35 |- veri.east);

\draw[flow=teal] (3.6,-3.75) -- (4.05,-3.75);
\draw[{Stealth[length=1.7mm, width=1.7mm]}-{Stealth[length=1.7mm, width=1.7mm]}, line width=1.1pt, draw=plum] (3.57,-6.85) -- (4.09,-6.85);

\draw[flow2=navy!60] (13.25,-1.7) -- node[tag=navy, right=2pt] {routes, results, blocks} (13.25,-2.4);
\draw[flow=mango!90!black, dashed] (6.55,-2.4) -- node[tag=mango, right=2pt, align=left, font=\sffamily\tiny\itshape] {checkpoints: approvals, human tasks\\[-2pt](e.g.\ mails to other authors)} (6.55,-1.7);

\path[card=rayblue] (0,-8.95) rectangle (9.35,-13.55);
\fill[rayblue, rounded corners=4pt] (0,-8.95) rectangle (9.35,-9.55);
\node[anchor=west, text=white, font=\sffamily\bfseries] at (0.2,-9.25) {\faIcon{network-wired}\ \ Scheduler\ \ \mdseries\scriptsize jobs with declared resources};
\node[font=\sffamily\tiny\itshape, text=gray] at (6.05,-9.71) {example nodes};
\node[fill=white, rounded corners=2pt, inner sep=1pt] at (8.45,-9.25) {\includegraphics[height=5.5mm]{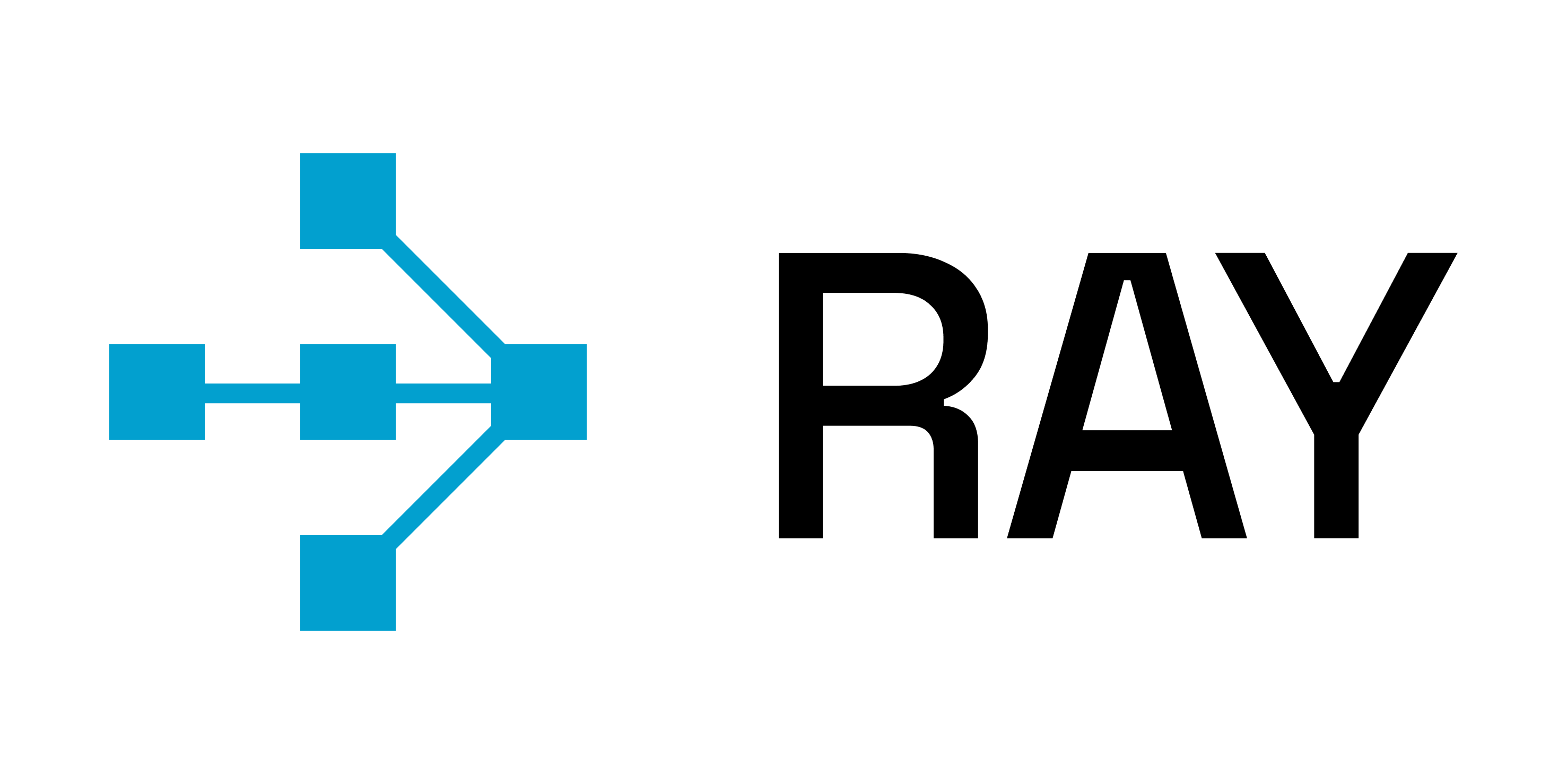}};
\node[font=\sffamily\scriptsize\bfseries, text=white, anchor=east] at (7.6,-9.25) {e.g.};

\node[font=\sffamily\scriptsize\bfseries, text=rayblue!60!black, anchor=west] at (0.2,-9.9) {Job queue};
\foreach \i/\t/\c in {0/Lean build/green, 1/{SAT, SDP}/rayblue, 2/sweep/mango, 3/simulation/plum} {
  \node[chip=\c, anchor=west, minimum width=19mm] at (0.2,-10.45-0.62*\i) {\faIcon{cube}\ \t};
}
\draw[flow=rayblue] (2.35,-11.4) -- (2.85,-11.4);

\foreach \i/\t/\s/\cpu/\mem/\lean in {0/Workstation/{interactive use keeps its share}/cores/memory/Lean slots, 1/Server/{always on}/cores/memory/Lean slots} {
  \pgfmathsetmacro{\x}{3.0+2.1*\i}
  \path[card=rayblue] (\x,-9.85) rectangle (\x+1.9,-13.3);
  \node[text=rayblue!80!black] at (\x+0.95,-10.45) {\huge\faIcon{server}};
  \node[font=\sffamily\scriptsize\bfseries] at (\x+0.95,-11.2) {\t};
  \node[font=\sffamily\tiny, text=gray, align=center, text width=17mm, anchor=north] at (\x+0.95,-11.4) {\s};
  \node[pill=rayblue] at (\x+0.95,-12.2) {\faIcon{microchip}\ \cpu};
  \node[pill=rayblue] at (\x+0.95,-12.58) {\faIcon{memory}\ \mem};
  \node[pill=green] at (\x+0.95,-12.96) {\lean};
}
\path[rounded corners=4pt, draw=rayblue!70, dashed, line width=0.7pt, fill=rayblue!4] (7.2,-9.85) rectangle (9.1,-13.3);
\node[text=rayblue!70] at (8.15,-10.45) {\huge\faIcon{cloud}};
\node[font=\sffamily\scriptsize\bfseries] at (8.15,-11.2) {Cloud nodes};
\node[font=\sffamily\tiny, text=gray, align=center, text width=17mm, anchor=north] at (8.15,-11.4) {join for a large run};
\node[pill=rayblue] at (8.15,-12.1) {\faIcon{microchip}\ elastic};
\node[pill=rayblue] at (8.15,-12.5) {\faIcon{memory}\ elastic};

\path[card=dark] (9.85,-8.95) rectangle (15.9,-13.55);
\fill[dark, rounded corners=4pt] (9.85,-8.95) rectangle (15.9,-9.55);
\node[anchor=west, text=white, font=\sffamily\bfseries] at (10.05,-9.25) {\faIcon{github}\ \ Results repository};
\node[font=\sffamily\tiny, text=dark!70, anchor=west] at (10.05,-9.85) {one folder per topic: statement, proof, Lean, scripts, paper};
\foreach \i/\t/\st/\c/\sc in {0/{query bound}/Lean/green/4, 1/{planar flows}/Assuming/rayblue/3, 2/{ecology}/Claim/mango/3.5, 3/{routing}/Numerical/gray/2} {
  \pgfmathsetmacro{\yy}{-10.35-0.5*\i}
  \node[text=mango!80!black, anchor=west] at (10.05,\yy) {\faIcon{folder}};
  \node[anchor=west, font=\sffamily\scriptsize] at (10.45,\yy) {\t};
  \node[pill=\c, minimum width=13mm] at (13.85,\yy) {\st};
  \node[circle, fill=navy, text=white, font=\sffamily\tiny\bfseries, inner sep=1pt, minimum size=5mm] at (15.2,\yy) {\sc};
}
\node[chip=dark, anchor=west, minimum width=26mm] (expl) at (10.05,-12.75) {\faIcon{globe}\ results explorer};
\node[chip=dark, anchor=west, minimum width=26mm] (rep) at (12.95,-12.75) {\faIcon{file-alt}\ monthly report};
\draw[-{Stealth}, dark!60, line width=0.8pt] (12.6,-12.25) -- (11.35,-12.48);
\draw[-{Stealth}, dark!60, line width=0.8pt] (12.6,-12.25) -- (14.25,-12.48);

\draw[flow=rayblue] (6.55,-8.1) -- node[tag=rayblue, right=2pt] {heavy jobs} (6.55,-8.9);
\draw[flow=green!55!black] (14.1,-7.85) -- node[tag=green, right=2pt] {verified only} (14.1,-8.9);
\end{tikzpicture}

%% file: gen/results.tex
\section{Results posted in November 2026}

This section lists the 259 results that were first posted in November 2026, in 42 fields. Within each field the entries follow the date of posting.

\subsection{Algebraic number theory}

This subsection holds the one result in this field posted in November 2026.

  \subsubsection{Class number one for the real cyclotomic field of conductor 512}
  \InputIfFileExists{summaries/weber-class-number-512.tex}{}{\noindent\fbox{\small Summary missing: \texttt{\detokenize{summaries/weber-class-number-512.tex}}}\par}
  \begin{description}[leftmargin=7.6em,style=sameline,font=\normalfont\bfseries,itemsep=2pt]
    \item[Problem] Class number of the real cyclotomic field Q(ζ\textsubscript{512} + ζ\textsubscript{512}\textsuperscript{−1}) of degree 128 (Weber's class number problem, seventh layer) and of Q(ζ\textsubscript{512})
    \item[Previous state] Class number 1 under the generalized Riemann hypothesis \cite{r439}
    \item[Our result] Class number 1, and the explicit class number of Q(ζ\textsubscript{512}), with no form of the Riemann hypothesis: the hypothesis used in \cite{r439} concerns the zeta function of a totally real field, covered by \cite{r438}; hence the unit group of Z[x]/(x\textsuperscript{256}+1) is generated by x and the cyclotomic units. Implied by \cite{r438} and \cite{r439}
    \item[Status] Claim, relative to the three published theorems assumed in \cite{r438}
    \item[Score] 1\,/\,10: A corollary of known results, a certified known optimum, or a classical baseline that matches or beats a published claim
    \item[Posted] 30 November 2026, \href{https://github.com/ssenge/LAIF/tree/main/laif/weber-class-number-512/}{\nolinkurl{laif/weber-class-number-512}}~\cite{laif}
  \end{description}

\subsection{Algorithmic game theory, routing}

This subsection holds the 4 results in this field posted in November 2026.

  \subsubsection{Price of anarchy 7/5 for FIFO packet routing on two layers}
  \InputIfFileExists{summaries/fifo-packet-routing-two-layers.tex}{}{\noindent\fbox{\small Summary missing: \texttt{\detokenize{summaries/fifo-packet-routing-two-layers.tex}}}\par}
  \begin{description}[leftmargin=7.6em,style=sameline,font=\normalfont\bfseries,itemsep=2pt]
    \item[Problem] Price of anarchy of FIFO packet routing games on linear multigraphs with two layers, uniformly fastest route equilibria, makespan
    \item[Previous state] At most 2 on every linear multigraph \cite{r181}
    \item[Our result] Exactly 7/5: 3C ≤ 4·OPT + 1 for every instance and every equilibrium, attained by an instance with 11 packets
    \item[Status] Lean
    \item[Score] 2.5\,/\,10: A tight result on a restricted class, or a narrow open question of one paper answered
    \item[Posted] 21 November 2026, \href{https://github.com/ssenge/LAIF/tree/main/laif/fifo-packet-routing-two-layers/}{\nolinkurl{laif/fifo-packet-routing-two-layers}}~\cite{laif}
  \end{description}

  \subsubsection{A better lower bound for network design with three players}
  \InputIfFileExists{summaries/shapley-network-design-three-players.tex}{}{\noindent\fbox{\small Summary missing: \texttt{\detokenize{summaries/shapley-network-design-three-players.tex}}}\par}
  \begin{description}[leftmargin=7.6em,style=sameline,font=\normalfont\bfseries,itemsep=2pt]
    \item[Problem] Price of stability of undirected network design games with equal cost sharing, 3 players, between 1769/1126 ≈ 1.5710 \cite{r185} and 286/175 ≈ 1.6343 \cite{r186}
    \item[Previous state] 1769/1126 ≈ 1.5710 ≤ PoS(3) ≤ 286/175 ≈ 1.6343 \cite{r185,r186}
    \item[Our result] PoS(3) ≥ 1451/922 ≈ 1.5738, by reweighting the topology of \cite{r185}; certified by an instance with integer costs and a unique pure equilibrium of ratio 7253141/4610000 ≈ 1.5733, exact enumeration
    \item[Status] Integer instance: Lean. Limit 1451/922: Claim, computer-assisted (exact enumeration in rational arithmetic)
    \item[Score] 2\,/\,10: A tight result on a restricted class, or a narrow open question of one paper answered
    \item[Posted] 21 November 2026, \href{https://github.com/ssenge/LAIF/tree/main/laif/shapley-network-design-three-players/}{\nolinkurl{laif/shapley-network-design-three-players}}~\cite{laif}
  \end{description}

  \subsubsection{Sequential price of stability 4/3 for multicast on a ring}
  \InputIfFileExists{summaries/ring-multicast-sequential-pos.tex}{}{\noindent\fbox{\small Summary missing: \texttt{\detokenize{summaries/ring-multicast-sequential-pos.tex}}}\par}
  \begin{description}[leftmargin=7.6em,style=sameline,font=\normalfont\bfseries,itemsep=2pt]
    \item[Problem] Myopic sequential price of stability of the multicast network design game on a ring (players arrive one by one and each picks a cheapest path given the players so far, equal cost sharing) \cite{r274}
    \item[Previous state] 26/19 ≈ 1.3684 upper bound \cite{r274}, conjectured 4/3 \cite{r274}
    \item[Our result] Exactly 4/3, tight with the lower bound of \cite{r274}: one of two fixed arrival orders always ends within 4/3 of the optimum, for every tie choice; exact rational certificates
    \item[Status] Lean for the upper bound; the lower bound is from \cite{r274}
    \item[Score] 3\,/\,10: A new bound or a faster algorithm for a stated open problem in a niche
    \item[Posted] 22 November 2026, \href{https://github.com/ssenge/LAIF/tree/main/laif/ring-multicast-sequential-pos/}{\nolinkurl{laif/ring-multicast-sequential-pos}}~\cite{laif}
  \end{description}

  \subsubsection{A lower bound for paving matroid congestion games}
  \InputIfFileExists{summaries/paving-matroid-congestion-poa.tex}{}{\noindent\fbox{\small Summary missing: \texttt{\detokenize{summaries/paving-matroid-congestion-poa.tex}}}\par}
  \begin{description}[leftmargin=7.6em,style=sameline,font=\normalfont\bfseries,itemsep=2pt]
    \item[Problem] Price of anarchy of symmetric paving matroid congestion games with affine delays (every player picks a basis of the same paving matroid, pure equilibria: no player lowers its cost by switching alone) \cite{r255}
    \item[Previous state] 13/9 ≈ 1.4444 ≤ PoA ≤ 17/7 ≈ 2.4286 \cite{r255}
    \item[Our result] PoA ≥ 16/11 ≈ 1.4545, by a rank-2 paving matroid with 5 resources and 3 players; exact certificate (Lean). For rank 2 and 3 players, exactly 16/11 (Claim, exact rational certificates for all cases)
    \item[Status] Lean for the lower bound; Claim for the exact value at rank 2 and 3 players, with its reduction steps in Lean
    \item[Score] 2\,/\,10: A tight result on a restricted class, or a narrow open question of one paper answered
    \item[Posted] 22 November 2026, \href{https://github.com/ssenge/LAIF/tree/main/laif/paving-matroid-congestion-poa/}{\nolinkurl{laif/paving-matroid-congestion-poa}}~\cite{laif}
  \end{description}

\subsection{Approximation algorithms, local}

This subsection holds the 6 results in this field posted in November 2026.

  \subsubsection{Classical local algorithms above QAOA for Max-k-Cut at large girth}
  \InputIfFileExists{summaries/max-k-cut-local-algorithms.tex}{}{\noindent\fbox{\small Summary missing: \texttt{\detokenize{summaries/max-k-cut-local-algorithms.tex}}}\par}
  \begin{description}[leftmargin=7.6em,style=sameline,font=\normalfont\bfseries,itemsep=2pt]
    \item[Problem] Max-Cut, Max-3-Cut and Max-4-Cut on d-regular graphs of large girth, expected cut fraction of a local algorithm at fixed girth, d ∈ \{4, 6, 8, 10, 20, 30, 40\}
    \item[Previous state] Best of QAOA up to depth 10 (14 for Max-Cut) and the classical Local Vector algorithm at each girth \cite{r30}, e.g. 0.961 for k = 3, d = 4, girth 14
    \item[Our result] A classical algorithm, the Local Vector algorithm plus one round of local recolouring, is higher at every girth computed for d = 6, 8 (up to girth 22 for k = 3 and 18 for k = 4), for d = 4 at girth 14 and 16 (k = 3) and 12 and 14 (k = 4), and for k = 3, d = 20 at girth 22; e.g. 0.9677 against 0.961 for k = 3, d = 4, girth 14. With two rounds also at girth 18 for k = 3, d = 4. For Max-Cut it is higher at every girth from 12 (16 for d = 4) to 30 for d = 4, 6, 8, 10, 40, and at girth 12 to 26 for d = 20 and 12 to 24 for d = 30; e.g. 0.8341 against 0.832 for d = 4, girth 30. For k = 3, a k-colour version of the VIRAL dynamics trained on the tree is above QAOA at every girth from 6 to 22 for d = 4, 6 to 16 for d = 6 and 6 to 14 for d = 8, and above every value of \cite{r30} from girth 10, e.g. 0.9848 against 0.980 at girth 22
    \item[Status] Numerical, sampled lower bounds at confidence 1 − 10\um{^{-4}}
    \item[Score] 2.5\,/\,10: A tight result on a restricted class, or a narrow open question of one paper answered
    \item[Posted] 6 November 2026, \href{https://github.com/ssenge/LAIF/tree/main/laif/max-k-cut-local-algorithms/}{\nolinkurl{laif/max-k-cut-local-algorithms}}~\cite{laif}
  \end{description}

  \subsubsection{A classical local algorithm for the binary paint shop problem}
  \InputIfFileExists{summaries/binary-paint-shop.tex}{}{\noindent\fbox{\small Summary missing: \texttt{\detokenize{summaries/binary-paint-shop.tex}}}\par}
  \begin{description}[leftmargin=7.6em,style=sameline,font=\normalfont\bfseries,itemsep=2pt]
    \item[Problem] Binary paint shop (automotive painting), uniformly random sequences, expected colour changes per car model as n → ∞
    \item[Previous state] 0.334 by QAOA at depth 17 \cite{r31}
    \item[Our result] ≤ 0.3120 by a classical local algorithm in O(n) time (Monte Carlo, confidence 1 − 10\um{^{-4}}); the best certified value before was 0.334, QAOA at depth 17 \cite{r31}
    \item[Status] Numerical; Monte Carlo, confidence 1 − 10\um{^{-4}}
    \item[Score] 2\,/\,10: A tight result on a restricted class, or a narrow open question of one paper answered
    \item[Posted] 6 November 2026, \href{https://github.com/ssenge/LAIF/tree/main/laif/binary-paint-shop/}{\nolinkurl{laif/binary-paint-shop}}~\cite{laif}
  \end{description}

  \subsubsection{Max-Cut on 4-regular graphs of large girth by a local algorithm}
  \InputIfFileExists{summaries/binary-paint-shop-2.tex}{}{\noindent\fbox{\small Summary missing: \texttt{\detokenize{summaries/binary-paint-shop-2.tex}}}\par}
  \begin{description}[leftmargin=7.6em,style=sameline,font=\normalfont\bfseries,itemsep=2pt]
    \item[Problem] Max-Cut on 4-regular graphs of large girth, local algorithms
    \item[Previous state] proved value above 5/6 \cite{r32}
    \item[Our result] expected cut fraction ≥ 0.8440 (Monte Carlo, confidence 1 − 10\um{^{-4}}), against a proved value above 5/6 \cite{r32}
    \item[Status] Numerical; Monte Carlo, confidence 1 − 10\um{^{-4}}
    \item[Score] 1.5\,/\,10: A corollary of known results, a certified known optimum, or a classical baseline that matches or beats a published claim
    \item[Posted] 6 November 2026, \href{https://github.com/ssenge/LAIF/tree/main/laif/binary-paint-shop/}{\nolinkurl{laif/binary-paint-shop}}~\cite{laif}
  \end{description}

  \subsubsection{Infinite-degree limit of local Max-k-Cut beyond QAOA}
  \InputIfFileExists{summaries/max-k-cut-local-algorithms-2.tex}{}{\noindent\fbox{\small Summary missing: \texttt{\detokenize{summaries/max-k-cut-local-algorithms-2.tex}}}\par}
  \begin{description}[leftmargin=7.6em,style=sameline,font=\normalfont\bfseries,itemsep=2pt]
    \item[Problem] Max-Cut, Max-3-Cut and Max-4-Cut on d-regular graphs of large girth in the limit of infinite degree: coefficient C of 1/√d in the cut fraction of a local algorithm of radius p (girth 2p + 2)
    \item[Previous state] QAOA, above the classical Local Vector algorithm from depth 9 (k = 2, 3) or 8 (k = 4) up to the largest depths computed, 20, 19 and 15 \cite{r30}; largest values 0.688, 0.814 and 0.814
    \item[Our result] The k-colour VIRAL dynamics, in the limit, is above QAOA at every depth of \cite{r30}, by at least 0.010, 0.016 and 0.023; e.g. 0.8313 for k = 3 at depth 12 against 0.768 at depth 12 and 0.814 at depth 19
    \item[Status] Numerical, single-site description of the limit (not proved here), mean of repeated sampled solves
    \item[Score] 3\,/\,10: A new bound or a faster algorithm for a stated open problem in a niche
    \item[Posted] 10 November 2026, \href{https://github.com/ssenge/LAIF/tree/main/laif/max-k-cut-local-algorithms/}{\nolinkurl{laif/max-k-cut-local-algorithms}}~\cite{laif}
  \end{description}

  \subsubsection{Classical message passing above QAOA for Max-q-XORSAT}
  \InputIfFileExists{summaries/max-xorsat-local-algorithms.tex}{}{\noindent\fbox{\small Summary missing: \texttt{\detokenize{summaries/max-xorsat-local-algorithms.tex}}}\par}
  \begin{description}[leftmargin=7.6em,style=sameline,font=\normalfont\bfseries,itemsep=2pt]
    \item[Problem] Max-q-XORSAT for q = 3, 4, 5 and 6 on (D + 1)-regular hypergraphs of large girth in the limit of infinite degree: coefficient ν of √(q/(2D)) in the satisfied fraction of a local algorithm of radius p
    \item[Previous state] QAOA at depth p, optimized for p ≤ 14 \cite{r96}; at p = 14 0.6422 (q = 3), 0.6128 (q = 4) and 0.5846 (q = 5)
    \item[Our result] A classical local message-passing algorithm is above QAOA at every depth p from 1 to 14, for q = 3 by at least 0.013 and for q = 4 by at least 0.0025 (exact, p = 1) and 0.012 for p ≥ 2; e.g. 0.6937 and 0.6361 at p = 14; for q = 5 above QAOA at every p from 2 to 14, by at least 0.0048, and for q = 6 at every p from 8 to 12
    \item[Status] Numerical, single-site description of the limit for p ≥ 2 (not proved here), mean of repeated sampled solves; exact at p = 1; sign independence in Lean
    \item[Score] 3\,/\,10: A new bound or a faster algorithm for a stated open problem in a niche
    \item[Posted] 11 November 2026, \href{https://github.com/ssenge/LAIF/tree/main/laif/max-xorsat-local-algorithms/}{\nolinkurl{laif/max-xorsat-local-algorithms}}~\cite{laif}
  \end{description}

  \subsubsection{One-round classical rules above QAOA for LocalMaxCut}
  \InputIfFileExists{summaries/local-max-cut-local-algorithms.tex}{}{\noindent\fbox{\small Summary missing: \texttt{\detokenize{summaries/local-max-cut-local-algorithms.tex}}}\par}
  \begin{description}[leftmargin=7.6em,style=sameline,font=\normalfont\bfseries,itemsep=2pt]
    \item[Problem] LocalMaxCut (at least half of the neighbours on the other side) on d-regular graphs of large girth, d = 3 to 101, one-round local algorithms
    \item[Previous state] QAOA at depth 1, 0.819292 at d = 3 \cite{r114}
    \item[Our result] a classical rule of radius 1 satisfies more vertices than QAOA at depth 1 at every d: 0.82137 against 0.819292 \cite{r114} at d = 3, 0.92011 against 0.89135 at d = 4, 0.87675 against 0.82895 at d = 8, 0.7478 against 0.6356 at d = 101, limit 0.74687 for d → ∞ (QAOA values for d ≥ 4 computed exactly on the tree); at d = 3 a two-round rule of output radius 3 gives 0.94414 against 0.895826 for QAOA at depth 2
    \item[Status] Numerical, exact tree contraction; QAOA values for d ≥ 4 computed exactly on the tree
    \item[Score] 2\,/\,10: A tight result on a restricted class, or a narrow open question of one paper answered
    \item[Posted] 12 November 2026, \href{https://github.com/ssenge/LAIF/tree/main/laif/local-max-cut-local-algorithms/}{\nolinkurl{laif/local-max-cut-local-algorithms}}~\cite{laif}
  \end{description}

\subsection{Boolean function analysis, quantum query complexity}

This subsection holds the 4 results in this field posted in November 2026.

  \subsubsection{Tight quantum query bound for sampling Fourier coefficients on K characters}
  \InputIfFileExists{summaries/frequency-sampling-quantum-lower-bound.tex}{}{\noindent\fbox{\small Summary missing: \texttt{\detokenize{summaries/frequency-sampling-quantum-lower-bound.tex}}}\par}
  \begin{description}[leftmargin=7.6em,style=sameline,font=\normalfont\bfseries,itemsep=2pt]
    \item[Problem] Sampling the frequency coefficients of a Boolean function on a set S of K characters (with an extra outcome), M = 2\textsuperscript{m}; \cite{r79} gives O(√(M/K)) quantum queries and asks whether Ω(√(M/K)) holds for every S
    \item[Previous state] O(√(M/K)) upper, lower bound asked \cite{r79}
    \item[Our result] Ω(√(M/K)) quantum queries for every S and every error up to 1/5, so Θ(√(M/K)); a hidden counting instance sits on one fixed character of S, a random relabelling keeps the other coefficients typical, and one run of the sampler outputs that character mostly when the count is large
    \item[Status] Claim, checked by script
    \item[Score] 2.5\,/\,10: A tight result on a restricted class, or a narrow open question of one paper answered
    \item[Posted] 10 November 2026, \href{https://github.com/ssenge/LAIF/tree/main/laif/frequency-sampling-quantum-lower-bound/}{\nolinkurl{laif/frequency-sampling-quantum-lower-bound}}~\cite{laif}
  \end{description}

  \subsubsection{A smaller row constant for bounded low-degree Boolean functions}
  \InputIfFileExists{summaries/fractional-row-constant.tex}{}{\noindent\fbox{\small Summary missing: \texttt{\detokenize{summaries/fractional-row-constant.tex}}}\par}
  \begin{description}[leftmargin=7.6em,style=sameline,font=\normalfont\bfseries,itemsep=2pt]
    \item[Problem] Row constant c∗ of bounded functions: the least c such that every f : \{−1, 1\}\um{^{n}} → [−1, 1] of degree d has a row (fractional certificate) of cost c d\um{^{2}} at every point, asked in \cite{r87}; equivalently the constant in fbs(f) ≤ C deg(f)\um{^{2}}
    \item[Previous state] 2 ≤ c∗ ≤ π\um{^{2}}/2 ≈ 4.935 \cite{r87,r88}, from fbs(f) ≤ (π\um{^{2}}/4) deg(f)\um{^{2}} \cite{r88}
    \item[Our result] c∗ ≤ 3.4454, so fbs(f) ≤ 1.7227 deg(f)\um{^{2}}; the constant of the influence bound of [87, Theorem 1.1] becomes about 1.30 · 10\um{^{-3}}. The composition only needs a polynomial bounded at the integers, not on an interval
    \item[Status] Claim, computer-assisted (certificate in 50-digit decimal arithmetic)
    \item[Score] 3\,/\,10: A new bound or a faster algorithm for a stated open problem in a niche
    \item[Posted] 11 November 2026, \href{https://github.com/ssenge/LAIF/tree/main/laif/fractional-row-constant/}{\nolinkurl{laif/fractional-row-constant}}~\cite{laif}
  \end{description}

  \subsubsection{Tolerant Fourier dimensionality testing with a square-root saving}
  \InputIfFileExists{summaries/tolerant-fourier-dimensionality-testing.tex}{}{\noindent\fbox{\small Summary missing: \texttt{\detokenize{summaries/tolerant-fourier-dimensionality-testing.tex}}}\par}
  \begin{description}[leftmargin=7.6em,style=sameline,font=\normalfont\bfseries,itemsep=2pt]
    \item[Problem] Tolerant testing of Fourier dimension at most k for f : F\um{_{2}}\um{^{n}} → \{−1, 1\} (accept at distance ≤ αε, reject at distance ≥ ε, 0 ≤ α < 1/2, x = 1 − 2α), quantum queries
    \item[Previous state] O(k/(ε x\um{^{2}}) · log(1/(ε x))) \cite{r249}; O(k/√ε) for standard testing (α = 0) \cite{r249}
    \item[Our result] O(k(1 + αk)/(x\um{^{2}}√ε) · log(e(1 + αk)/x) + k log(k + 1)/√ε): the √ε saving holds for α ≤ 1/k, and the bound beats the previous one when 1 + αk ≲ 1/√ε up to logarithmic factors. Amplified samples outside the current span while its outside mass is at least of order (1 + αk)ε, then counting on the conditioned distribution, with amplitude amplification \cite{r250}. A bound of order k/√ε for constant α is open
    \item[Status] Claim; Lean for the tester arithmetic; tester logic checked by classical simulation (n = 5, k ≤ 2)
    \item[Score] 1.5\,/\,10: A corollary of known results, a certified known optimum, or a classical baseline that matches or beats a published claim
    \item[Posted] 22 November 2026, \href{https://github.com/ssenge/LAIF/tree/main/laif/tolerant-fourier-dimensionality-testing/}{\nolinkurl{laif/tolerant-fourier-dimensionality-testing}}~\cite{laif}
  \end{description}

  \subsubsection{Lower bound for linear estimators of cyclic Forrelation}
  \InputIfFileExists{summaries/cyclic-forrelation-linear-estimators.tex}{}{\noindent\fbox{\small Summary missing: \texttt{\detokenize{summaries/cyclic-forrelation-linear-estimators.tex}}}\par}
  \begin{description}[leftmargin=7.6em,style=sameline,font=\normalfont\bfseries,itemsep=2pt]
    \item[Problem] Nonadaptive classical estimation of cyclic Forrelation T\textsubscript{k} (normalized trace of D\textsubscript{f\um{_{1}}}H ⋯ D\textsubscript{f\textsubscript{k}}H, N = 2\um{^{n}}) to additive error ε by linear unbiased estimators, odd k ≥ 5
    \item[Previous state] O(N\textsuperscript{1−2/k}) by the product sampler [322, Corollary 12]; its full-overlap variance term blocks N\textsuperscript{1−2/(k−1)} [322, Remark 14]; conjectured exponent 1 − 1/⌊k/2⌋ for all algorithms [322, Conjecture 1]
    \item[Our result] every estimator linear in the products of one answer per function, unbiased and with mean squared error ε\um{^{2}}, makes at least k · N\textsuperscript{1−2/k} · (ε\um{^{2}} + N\textsuperscript{−2})\textsuperscript{−1/k} queries, so Θ(N\textsuperscript{1−2/k}) in this class for constant ε and the conjectured exponent needs a nonlinear estimator; a character at one position collapses T\textsubscript{k} to T\textsubscript{k−2}, so T\textsubscript{k} = Σ\textsubscript{w} \um{\hat{f}}\textsubscript{j}(w) T\textsubscript{k−2}(…, f\textsubscript{j−2}χ\textsubscript{w}, f\textsubscript{j−1}(· + w) f\textsubscript{j+1}, …)
    \item[Status] Claim; the second-moment inequality, its constants and the arithmetic of the bound in Lean; collapse identity checked by script
    \item[Score] 1\,/\,10: A corollary of known results, a certified known optimum, or a classical baseline that matches or beats a published claim
    \item[Posted] 25 November 2026, \href{https://github.com/ssenge/LAIF/tree/main/laif/cyclic-forrelation-linear-estimators/}{\nolinkurl{laif/cyclic-forrelation-linear-estimators}}~\cite{laif}
  \end{description}

\subsection{Classical algorithms, classical dynamics}

This subsection holds the one result in this field posted in November 2026.

  \subsubsection{Classical random walks for strongly damped oscillator networks}
  \InputIfFileExists{summaries/damped-oscillator-networks-2.tex}{}{\noindent\fbox{\small Summary missing: \texttt{\detokenize{summaries/damped-oscillator-networks-2.tex}}}\par}
  \begin{description}[leftmargin=7.6em,style=sameline,font=\normalfont\bfseries,itemsep=2pt]
    \item[Problem] Spring extensions and velocities of uniformly damped sparse oscillator networks
    \item[Previous state] Diffusion phenomenon with unspecified constants; classical methods on local graphs when every mode decays fast
    \item[Our result] Classical random walk with additive error 7.5√(2E\um{_{0}})/(γt) plus sampling error; exact walk when γ\um{^{2}} exceeds every K\textsubscript{j}j/m\textsubscript{j}
    \item[Status] Claim; series identities and walk matrix in Lean; simulation
    \item[Score] 2.5\,/\,10: A tight result on a restricted class, or a narrow open question of one paper answered
    \item[Posted] 6 November 2026, \href{https://github.com/ssenge/LAIF/tree/main/laif/damped-oscillator-networks/}{\nolinkurl{laif/damped-oscillator-networks}}~\cite{laif}
  \end{description}

\subsection{Computational complexity, P vs NP}

This subsection holds the one result in this field posted in November 2026.

  \subsubsection{Small monotone circuits for tables in an open P vs NP effort}
  \InputIfFileExists{summaries/pequalnp-units.tex}{}{\noindent\fbox{\small Summary missing: \texttt{\detokenize{summaries/pequalnp-units.tex}}}\par}
  \begin{description}[leftmargin=7.6em,style=sameline,font=\normalfont\bfseries,itemsep=2pt]
    \item[Problem] Units of the open P vs NP effort \cite{r397}: monotone circuits for 5 × 5 and 6 × 6 tables, right on the inputs with one active row and one active column
    \item[Previous state] units L-meta-67508, L-meta-68526, L-meta-65764, L-meta-68656 and L-meta-80934 ask for at most 21, 19, 17, 23 and 18 AND/OR gates of fan-in two, each reading earlier wires, for the tables 9081301279, 10160997573, 20395235, 23600191358 and 53548946731 \cite{r397}
    \item[Our result] 18, 18, 16, 21 and 18 gates; the proofs are merged into the effort's proofs repository \cite{r397}
    \item[Status] Lean
    \item[Score] 0.5\,/\,10: Routine: a reproduction, a supporting lemma or a correction
    \item[Posted] 29 November 2026, \href{https://github.com/ssenge/LAIF/tree/main/laif/pequalnp-units/}{\nolinkurl{laif/pequalnp-units}}~\cite{laif}
  \end{description}

\subsection{Distributed algorithms, CONGEST}

This subsection holds the 2 results in this field posted in November 2026.

  \subsubsection{Exact maximum matching in bipartite planar networks in \texorpdfstring{$\tilde O(D^2)$}{O(D^2)} rounds}
  \InputIfFileExists{summaries/exact-planar-bipartite-matching.tex}{}{\noindent\fbox{\small Summary missing: \texttt{\detokenize{summaries/exact-planar-bipartite-matching.tex}}}\par}
  \begin{description}[leftmargin=7.6em,style=sameline,font=\normalfont\bfseries,itemsep=2pt]
    \item[Problem] Maximum matching on bipartite planar networks
    \item[Previous state] Õ(D\um{^{3}}) from the separator scheme
    \item[Our result] Õ(D\um{^{2}})
    \item[Status] Claim, with simulation; combinatorial core in Lean; paper in the folder
    \item[Score] 3\,/\,10: A new bound or a faster algorithm for a stated open problem in a niche
    \item[Posted] 2 November 2026, \href{https://github.com/ssenge/LAIF/tree/main/laif/exact-planar-bipartite-matching/}{\nolinkurl{laif/exact-planar-bipartite-matching}}~\cite{laif}
  \end{description}

  \subsubsection{Exact maximum matching in general planar networks in \texorpdfstring{$\tilde O(D^2)$}{O(D^2)} rounds}
  \InputIfFileExists{summaries/exact-planar-bipartite-matching-2.tex}{}{\noindent\fbox{\small Summary missing: \texttt{\detokenize{summaries/exact-planar-bipartite-matching-2.tex}}}\par}
  \begin{description}[leftmargin=7.6em,style=sameline,font=\normalfont\bfseries,itemsep=2pt]
    \item[Problem] Maximum matching on general planar networks
    \item[Previous state] Õ(s*) for a maximum matching of size s* \cite{r2}
    \item[Our result] Õ(D\um{^{2}}), randomized
    \item[Status] Claim, with simulation; the matrix steps in Lean
    \item[Score] 3.5\,/\,10: A new bound or a faster algorithm for a stated open problem in a niche
    \item[Posted] 2 November 2026, \href{https://github.com/ssenge/LAIF/tree/main/laif/exact-planar-bipartite-matching/}{\nolinkurl{laif/exact-planar-bipartite-matching}}~\cite{laif}
  \end{description}

\subsection{Distributed algorithms, Quantum CONGEST}

This subsection holds the 2 results in this field posted in November 2026.

  \subsubsection{Exact girth in the Quantum CONGEST model}
  \InputIfFileExists{summaries/exact-girth-quantum-congest.tex}{}{\noindent\fbox{\small Summary missing: \texttt{\detokenize{summaries/exact-girth-quantum-congest.tex}}}\par}
  \begin{description}[leftmargin=7.6em,style=sameline,font=\normalfont\bfseries,itemsep=2pt]
    \item[Problem] Exact girth g, n nodes, diameter D
    \item[Previous state] Õ(g + (gn)\textsuperscript{1/2 − 1/Θ(g)}) \cite{r29}, of order √(gn) for g ≥ log n; classical O(n)
    \item[Our result] Õ(√n + D) with every node learning g; Õ(k + √n) for finding g when g ≤ k
    \item[Status] Claim; counting steps in Lean
    \item[Score] 3\,/\,10: A new bound or a faster algorithm for a stated open problem in a niche
    \item[Posted] 5 November 2026, \href{https://github.com/ssenge/LAIF/tree/main/laif/exact-girth-quantum-congest/}{\nolinkurl{laif/exact-girth-quantum-congest}}~\cite{laif}
  \end{description}

  \subsubsection{Exact weighted diameter of planar networks in Quantum CONGEST}
  \InputIfFileExists{summaries/weighted-planar-diameter-quantum-congest.tex}{}{\noindent\fbox{\small Summary missing: \texttt{\detokenize{summaries/weighted-planar-diameter-quantum-congest.tex}}}\par}
  \begin{description}[leftmargin=7.6em,style=sameline,font=\normalfont\bfseries,itemsep=2pt]
    \item[Problem] Exact weighted diameter and radius of planar networks, n nodes, hop-diameter D
    \item[Previous state] Õ(n), as classically; classical Ω(n / log n) for the diameter, D = 3 \cite{r33}
    \item[Our result] Õ(D\um{^{2}} + √n · D), and Ω(√n / log n) for every D from 3 (diameter) or 5 (radius) up to n/2, so \um{\tilde{Θ}}(√n) for D = polylog(n); classical Ω(n / log n) for the radius
    \item[Status] Claim; path weights of the lower-bound networks in Lean; paper in the folder
    \item[Score] 3\,/\,10: A new bound or a faster algorithm for a stated open problem in a niche
    \item[Posted] 6 November 2026, \href{https://github.com/ssenge/LAIF/tree/main/laif/weighted-planar-diameter-quantum-congest/}{\nolinkurl{laif/weighted-planar-diameter-quantum-congest}}~\cite{laif}
  \end{description}

\subsection{Exact algorithms, quantum}

This subsection holds the one result in this field posted in November 2026.

  \subsubsection{Exact quantum branch-and-bound for risk-aware disjoint routing}
  \InputIfFileExists{summaries/risk-aware-disjoint-routing-2.tex}{}{\noindent\fbox{\small Summary missing: \texttt{\detokenize{summaries/risk-aware-disjoint-routing-2.tex}}}\par}
  \begin{description}[leftmargin=7.6em,style=sameline,font=\normalfont\bfseries,itemsep=2pt]
    \item[Problem] Risk-aware routing of a working and a backup path under correlated link failures \cite{r152}, exact solution
    \item[Previous state] Classical branch-and-bound exploring the T nodes of its search tree below the optimum; QUBO with QAOA as a heuristic in \cite{r152}
    \item[Our result] Exact quantum branch-and-bound, Õ(√T · n\textsuperscript{3/2} · log c\textsubscript{m}ax) calls: a quadratic speedup over the classical branch-and-bound it accelerates, bounded error, polynomial space, no quantum random access memory
    \item[Status] Lean, assuming the quantum branch-and-bound guarantee \cite{r154}; worst case, not a separation from every classical algorithm
    \item[Score] 1.5\,/\,10: A corollary of known results, a certified known optimum, or a classical baseline that matches or beats a published claim
    \item[Posted] 16 November 2026, \href{https://github.com/ssenge/LAIF/tree/main/laif/risk-aware-disjoint-routing/}{\nolinkurl{laif/risk-aware-disjoint-routing}}~\cite{laif}
  \end{description}

\subsection{Exact exponential algorithms, quantum}

This subsection holds the 16 results in this field posted in November 2026.

  \subsubsection{A faster quantum algorithm for Equal Subset Sum}
  \InputIfFileExists{summaries/quantum-equal-subset-sum.tex}{}{\noindent\fbox{\small Summary missing: \texttt{\detokenize{summaries/quantum-equal-subset-sum.tex}}}\par}
  \begin{description}[leftmargin=7.6em,style=sameline,font=\normalfont\bfseries,itemsep=2pt]
    \item[Problem] Equal Subset Sum on n integers, worst case
    \item[Previous state] 3\textsuperscript{2n/7} ≤ 2\textsuperscript{0.4529n}, implied by \cite{r9001}; 2\textsuperscript{0.5044n} by \cite{r383}
    \item[Our result] 2\textsuperscript{0.4384n}, with quantum random access to quantum memory
    \item[Status] Claim; lemmas and cost composition in Lean, with the quantum primitives as hypotheses; exponent by interval arithmetic
    \item[Score] 3.5\,/\,10: A new bound or a faster algorithm for a stated open problem in a niche
    \item[Posted] 5 November 2026, \href{https://github.com/ssenge/LAIF/tree/main/laif/quantum-equal-subset-sum/}{\nolinkurl{laif/quantum-equal-subset-sum}}~\cite{laif}
  \end{description}

  \subsubsection{Quantum algorithms for Subset Balancing with small coefficients}
  \InputIfFileExists{summaries/quantum-subset-balancing.tex}{}{\noindent\fbox{\small Summary missing: \texttt{\detokenize{summaries/quantum-subset-balancing.tex}}}\par}
  \begin{description}[leftmargin=7.6em,style=sameline,font=\normalfont\bfseries,itemsep=2pt]
    \item[Problem] Subset Balancing on n integers with coefficients in \{−d, …, d\}, worst case, d = 2 and d = 3
    \item[Previous state] 5\textsuperscript{2n/7} ≤ 2\textsuperscript{0.6634n} and 7\textsuperscript{2n/7} ≤ 2\textsuperscript{0.8021n}, implied by \cite{r9001}
    \item[Our result] 2\textsuperscript{0.6125n} and 2\textsuperscript{0.7215n}, with quantum random access to quantum memory
    \item[Status] Claim; lemmas, concavity and cost composition in Lean, with the quantum primitives as hypotheses; exponent by interval arithmetic
    \item[Score] 3\,/\,10: A new bound or a faster algorithm for a stated open problem in a niche
    \item[Posted] 5 November 2026, \href{https://github.com/ssenge/LAIF/tree/main/laif/quantum-subset-balancing/}{\nolinkurl{laif/quantum-subset-balancing}}~\cite{laif}
  \end{description}

  \subsubsection{Quantum Maximum Independent Set in time $1.0953^n$ and polynomial space}
  \InputIfFileExists{summaries/quantum-vertex-cover-2.tex}{}{\noindent\fbox{\small Summary missing: \texttt{\detokenize{summaries/quantum-vertex-cover-2.tex}}}\par}
  \begin{description}[leftmargin=7.6em,style=sameline,font=\normalfont\bfseries,itemsep=2pt]
    \item[Problem] Maximum Independent Set on n vertices
    \item[Previous state] 1.19951\textsuperscript{n} classically; 2\textsuperscript{n/5} = 1.1488\textsuperscript{n} quantum; about 1.1337\textsuperscript{n} by backtracking on a plain tree
    \item[Our result] 1.0953\textsuperscript{n}, bounded error, polynomial space
    \item[Status] As above
    \item[Score] 3\,/\,10: A new bound or a faster algorithm for a stated open problem in a niche
    \item[Posted] 5 November 2026, \href{https://github.com/ssenge/LAIF/tree/main/laif/quantum-vertex-cover/}{\nolinkurl{laif/quantum-vertex-cover}}~\cite{laif}
  \end{description}

  \subsubsection{Quantum speedup of algebraic sieves for Hamiltonicity and k-path}
  \InputIfFileExists{summaries/quantum-algebraic-sieves.tex}{}{\noindent\fbox{\small Summary missing: \texttt{\detokenize{summaries/quantum-algebraic-sieves.tex}}}\par}
  \begin{description}[leftmargin=7.6em,style=sameline,font=\normalfont\bfseries,itemsep=2pt]
    \item[Problem] Undirected Hamiltonicity, k-path, p-packing of q-sets; TSP with integer weights of total w
    \item[Previous state] 1.6569\textsuperscript{n}, 1.6569\textsuperscript{k}, 3.3432\textsuperscript{p} for q = 3 \cite{r18,r19}; w 1.6569\textsuperscript{n}, and 1.728\textsuperscript{n} for any weights with QRAM \cite{r20,r147}; a possible counting gap in \cite{r20} is discussed in \cite{r148}, which gives 1.866\textsuperscript{n}
    \item[Our result] 1.6330\textsuperscript{n}, 1.6330\textsuperscript{k}, 2.804\textsuperscript{p}; w 1.6330\textsuperscript{n}, with polynomially many qubits and no QRAM. TSP with arbitrary weights unchanged
    \item[Status] Claim; exponents in Lean
    \item[Score] 3.5\,/\,10: A new bound or a faster algorithm for a stated open problem in a niche
    \item[Posted] 5 November 2026, \href{https://github.com/ssenge/LAIF/tree/main/laif/quantum-algebraic-sieves/}{\nolinkurl{laif/quantum-algebraic-sieves}}~\cite{laif}
  \end{description}

  \subsubsection{Faster polynomial-space quantum algorithms for domination problems}
  \InputIfFileExists{summaries/quantum-dominating-set.tex}{}{\noindent\fbox{\small Summary missing: \texttt{\detokenize{summaries/quantum-dominating-set.tex}}}\par}
  \begin{description}[leftmargin=7.6em,style=sameline,font=\normalfont\bfseries,itemsep=2pt]
    \item[Problem] Domination problems on n vertices, quantum, polynomial space, no quantum random access memory
    \item[Previous state] Dominating Set O(2\textsuperscript{n/2}) quantum \cite{r191}, classically O*(1.4864\textsuperscript{n}) \cite{r192}; Independent Dominating Set O(1.2010\textsuperscript{n}) quantum, implied by \cite{r193} on the enumeration of maximal independent sets; Edge Dominating Set O*(1.3160\textsuperscript{n}) classically \cite{r194}
    \item[Our result] Dominating Set O(1.2235\textsuperscript{n}) (quantum O(2\textsuperscript{n/2}) stated before), Independent Dominating Set O(1.1583\textsuperscript{n}), Edge Dominating Set and Minimum Maximal Matching O(1.1501\textsuperscript{n}): square roots of the classical branching algorithms by a quantum walk on their search trees
    \item[Status] Claim; decision trees checked by script against brute force; arithmetic of the bases in Lean
    \item[Score] 2\,/\,10: A tight result on a restricted class, or a narrow open question of one paper answered
    \item[Posted] 7 November 2026, \href{https://github.com/ssenge/LAIF/tree/main/laif/quantum-dominating-set/}{\nolinkurl{laif/quantum-dominating-set}}~\cite{laif}
  \end{description}

  \subsubsection{Quantum monotone local search in polynomial space}
  \InputIfFileExists{summaries/quantum-monotone-local-search.tex}{}{\noindent\fbox{\small Summary missing: \texttt{\detokenize{summaries/quantum-monotone-local-search.tex}}}\par}
  \begin{description}[leftmargin=7.6em,style=sameline,font=\normalfont\bfseries,itemsep=2pt]
    \item[Problem] Quantum monotone local search, polynomial space, no quantum random access memory
    \item[Previous state] 2\textsuperscript{n/2} ≈ 1.4142\textsuperscript{n} by quantum search over subsets; Feedback Vertex Set O(1.3748\textsuperscript{n}) quantum, implied by \cite{r193} on the branching of \cite{r195}; classical monotone local search \cite{r196}
    \item[Our result] If the extension problem has a backtracking tree with c\textsuperscript{k} nodes, the subset problem is solved in quantum time (2 − 1/c)\textsuperscript{n/2}: Feedback Vertex Set O(1.3081\textsuperscript{n}), Subset and Group Feedback Vertex Set O(1.3229\textsuperscript{n}), Cluster Vertex Deletion O(1.2033\textsuperscript{n}), 3-Hitting Set O(1.2289\textsuperscript{n}) (weighted O(1.2405\textsuperscript{n})), Proper Interval Vertex Deletion O(1.3541\textsuperscript{n}), Multicut on Trees O(1.1647\textsuperscript{n}), Min-Ones d-SAT (2 − 1/d)\textsuperscript{n/2}
    \item[Status] Claim; averaging lemma of amplitude amplification and the bases in Lean
    \item[Score] 2.5\,/\,10: A tight result on a restricted class, or a narrow open question of one paper answered
    \item[Posted] 7 November 2026, \href{https://github.com/ssenge/LAIF/tree/main/laif/quantum-monotone-local-search/}{\nolinkurl{laif/quantum-monotone-local-search}}~\cite{laif}
  \end{description}

  \subsubsection{Quantum exponential-time approximation by monotone local search}
  \InputIfFileExists{summaries/quantum-approximate-monotone-local-search.tex}{}{\noindent\fbox{\small Summary missing: \texttt{\detokenize{summaries/quantum-approximate-monotone-local-search.tex}}}\par}
  \begin{description}[leftmargin=7.6em,style=sameline,font=\normalfont\bfseries,itemsep=2pt]
    \item[Problem] Quantum approximate monotone local search, polynomial space, no quantum random access memory
    \item[Previous state] classical approximate monotone local search \cite{r198,r208}; no quantum algorithm for exponential-time approximation stated before, to our knowledge
    \item[Our result] Exponential-time β-approximations in the square root of the classical time of approximate monotone local search, with randomized branching, polynomial-time approximations and exact backtracking trees as extensions: for β = 1.1, Vertex Cover O(1.0555\textsuperscript{n}), 3-Hitting Set O(1.1607\textsuperscript{n}), Feedback Vertex Set O(1.2161\textsuperscript{n}), Cluster Vertex Deletion O(1.1318\textsuperscript{n}), Multicut on Trees O(1.1034\textsuperscript{n}), below the quantum exact bounds; weighted versions with one extension per run, such as Weighted Vertex Cover O(1.0788\textsuperscript{n})
    \item[Status] Claim; averaging lemma in Lean; bounds by script
    \item[Score] 2\,/\,10: A tight result on a restricted class, or a narrow open question of one paper answered
    \item[Posted] 7 November 2026, \href{https://github.com/ssenge/LAIF/tree/main/laif/quantum-approximate-monotone-local-search/}{\nolinkurl{laif/quantum-approximate-monotone-local-search}}~\cite{laif}
  \end{description}

  \subsubsection{Quantum graph colouring in polynomial space}
  \InputIfFileExists{summaries/quantum-graph-colouring.tex}{}{\noindent\fbox{\small Summary missing: \texttt{\detokenize{summaries/quantum-graph-colouring.tex}}}\par}
  \begin{description}[leftmargin=7.6em,style=sameline,font=\normalfont\bfseries,itemsep=2pt]
    \item[Problem] k-Colouring on n vertices, k ∈ \{4, 5, 7, 8, 9, 10, 11\} and 13 ≤ k ≤ 18
    \item[Previous state] 1.3231\textsuperscript{n} for k = 4 up to 1.9366\textsuperscript{n} for k = 18, by Shimizu and Mori
    \item[Our result] 1.3032\textsuperscript{n} for k = 4 up to 1.9233\textsuperscript{n} for k = 18; bounded error, polynomial space, no quantum random access memory
    \item[Status] Claim; rows k ≤ 5 in Lean; rows 6 to 18 by an upper-bound computation; uses the 4-colouring branching of ESA 2024 (1.3100\textsuperscript{n} alone) and terminal algorithms of arXiv:2611.03115; paper in the folder
    \item[Score] 3\,/\,10: A new bound or a faster algorithm for a stated open problem in a niche
    \item[Posted] 9 November 2026, \href{https://github.com/ssenge/LAIF/tree/main/laif/quantum-graph-colouring/}{\nolinkurl{laif/quantum-graph-colouring}}~\cite{laif}
  \end{description}

  \subsubsection{Quantum algorithms for Exact Satisfiability in polynomial space}
  \InputIfFileExists{summaries/quantum-exact-satisfiability.tex}{}{\noindent\fbox{\small Summary missing: \texttt{\detokenize{summaries/quantum-exact-satisfiability.tex}}}\par}
  \begin{description}[leftmargin=7.6em,style=sameline,font=\normalfont\bfseries,itemsep=2pt]
    \item[Problem] Exact Satisfiability (XSAT, X3SAT), quantum, polynomial space, no quantum random access memory
    \item[Previous state] O(2\textsuperscript{(n − M′)/2}) quantum for M′ independent clauses \cite{r199}; classically 1.1674\textsuperscript{n} for XSAT \cite{r200} and 1.1003\textsuperscript{n} for X3SAT \cite{r201}
    \item[Our result] O(1.0805\textsuperscript{n}) for XSAT by a quantum walk on a DPLL algorithm with base 1.1674 (unrefereed preprint), O(1.0490\textsuperscript{n}) for X3SAT on a branch-and-reduce algorithm with base 1.1003, and O(1.0764\textsuperscript{m}) for X3SAT with m clauses on a branching algorithm with base 1.1586; the quantum bound stated before is 2\textsuperscript{(n − M′)/2} for M′ independent clauses
    \item[Status] Claim; branching numbers checked by script; the X3SAT-in-m certificate in Lean
    \item[Score] 1.5\,/\,10: A corollary of known results, a certified known optimum, or a classical baseline that matches or beats a published claim
    \item[Posted] 10 November 2026, \href{https://github.com/ssenge/LAIF/tree/main/laif/quantum-exact-satisfiability/}{\nolinkurl{laif/quantum-exact-satisfiability}}~\cite{laif}
  \end{description}

  \subsubsection{Quantum SAT and MaxSAT bounds in clauses and formula length}
  \InputIfFileExists{summaries/quantum-satisfiability-by-clauses.tex}{}{\noindent\fbox{\small Summary missing: \texttt{\detokenize{summaries/quantum-satisfiability-by-clauses.tex}}}\par}
  \begin{description}[leftmargin=7.6em,style=sameline,font=\normalfont\bfseries,itemsep=2pt]
    \item[Problem] SAT and MaxSAT in terms of the number of clauses m and the formula length L, and SAT with three occurrences per variable, quantum, polynomial space, no quantum random access memory
    \item[Previous state] no quantum bound in m or L stated, to our knowledge; classically SAT 1.2226\textsuperscript{m} \cite{r202}, 1.0638\textsuperscript{L} \cite{r203}, MaxSAT 1.2886\textsuperscript{m} \cite{r204}
    \item[Our result] SAT 1.1058\textsuperscript{m} · poly(L) and O(1.0315\textsuperscript{L}), SAT with at most three occurrences per variable O(1.0583\textsuperscript{n}) on the 1.1199\textsuperscript{n} algorithm, MaxSAT with an optimal assignment 1.1352\textsuperscript{m} · poly(L), by a quantum walk on the 1.2226\textsuperscript{m}, 1.0638\textsuperscript{L} and 1.2886\textsuperscript{m} branching algorithms, the last 3-SAT step of the 1.0638\textsuperscript{L} algorithm done by a branching 3-SAT algorithm; amortized node count, counting lemma and self-reduction in Lean; no quantum bound in m or L stated before to our knowledge
    \item[Status] Claim; amortized node count, counting lemma and self-reduction in Lean
    \item[Score] 1.5\,/\,10: A corollary of known results, a certified known optimum, or a classical baseline that matches or beats a published claim
    \item[Posted] 10 November 2026, \href{https://github.com/ssenge/LAIF/tree/main/laif/quantum-satisfiability-by-clauses/}{\nolinkurl{laif/quantum-satisfiability-by-clauses}}~\cite{laif}
  \end{description}

  \subsubsection{Quantum Max-Cut and Max 2-CSP in terms of the number of constraints}
  \InputIfFileExists{summaries/quantum-max-2-csp.tex}{}{\noindent\fbox{\small Summary missing: \texttt{\detokenize{summaries/quantum-max-2-csp.tex}}}\par}
  \begin{description}[leftmargin=7.6em,style=sameline,font=\normalfont\bfseries,itemsep=2pt]
    \item[Problem] Max-Cut, Max Bisection and Max 2-CSP with m constraints; cubic graphs on n vertices
    \item[Previous state] 2\textsuperscript{(9/50+o(1))m} = 1.1329\textsuperscript{m} classically (1.1064\textsuperscript{m} with exponential space); 1.0681\textsuperscript{m} and 1.0906\textsuperscript{n} quantum by backtracking on a plain tree
    \item[Our result] 1.0644\textsuperscript{m} and 1.0718\textsuperscript{n}, bounded error, polynomial space
    \item[Status] Claim; time recursion and constants in Lean
    \item[Score] 3\,/\,10: A new bound or a faster algorithm for a stated open problem in a niche
    \item[Posted] 12 November 2026, \href{https://github.com/ssenge/LAIF/tree/main/laif/quantum-max-2-csp/}{\nolinkurl{laif/quantum-max-2-csp}}~\cite{laif}
  \end{description}

  \subsubsection{Quantum parameterized algorithms for 3-Hitting Set and d-Hitting Set}
  \InputIfFileExists{summaries/quantum-hitting-set.tex}{}{\noindent\fbox{\small Summary missing: \texttt{\detokenize{summaries/quantum-hitting-set.tex}}}\par}
  \begin{description}[leftmargin=7.6em,style=sameline,font=\normalfont\bfseries,itemsep=2pt]
    \item[Problem] 3-Hitting Set and d-Hitting Set for d = 4, 5, 6, parameter k, quantum, polynomial space, no quantum random access memory
    \item[Previous state] 3-Hitting Set 2.0409\textsuperscript{k} classically \cite{r197}; 1.4725\textsuperscript{k} quantum, implied by \cite{r193} on a plain search tree; d = 4, 5, 6: 1.7799\textsuperscript{k}, 2.0416\textsuperscript{k} and 2.2734\textsuperscript{k} quantum, implied the same way
    \item[Our result] O(1.4287\textsuperscript{k}) for 3-Hitting Set, against 2.0409\textsuperscript{k} classically and 1.4725\textsuperscript{k} by a quantum walk on a plain search tree; O(1.7439\textsuperscript{k}), O(2.0102\textsuperscript{k}) and O(2.2452\textsuperscript{k}) for d = 4, 5, 6 by iterative compression; from the value-call theorem of quantum-vertex-cover on the 2025 branching algorithm
    \item[Status] Claim; time recursion of the value-call theorem in Lean; constants and split step checked by script
    \item[Score] 2\,/\,10: A tight result on a restricted class, or a narrow open question of one paper answered
    \item[Posted] 12 November 2026, \href{https://github.com/ssenge/LAIF/tree/main/laif/quantum-hitting-set/}{\nolinkurl{laif/quantum-hitting-set}}~\cite{laif}
  \end{description}

  \subsubsection{Quantum Steiner tree in polynomial space}
  \InputIfFileExists{summaries/quantum-steiner-tree.tex}{}{\noindent\fbox{\small Summary missing: \texttt{\detokenize{summaries/quantum-steiner-tree.tex}}}\par}
  \begin{description}[leftmargin=7.6em,style=sameline,font=\normalfont\bfseries,itemsep=2pt]
    \item[Problem] Minimum Steiner Tree, k terminals, general weights, quantum, bounded error, polynomial space, no quantum random access memory
    \item[Previous state] 4\textsuperscript{(1+ε)k} · n\textsuperscript{O(f(ε))} · log W classically in polynomial space \cite{r279}, and 2\textsuperscript{k} · n\textsuperscript{O(1)} · W \cite{r281}, faster for W ≤ poly(n); O*(2\textsuperscript{k}) stated in Theorem 3 of \cite{r277}; 1.812\textsuperscript{k} with quantum random access memory \cite{r278}
    \item[Our result] O(2\textsuperscript{(1+δ)k} · n\textsuperscript{f(δ)} · (log W)\um{^{2}}) for every δ > 0, by running each level of the constant-depth polynomial-space algorithm of [279, Section 4.2] as a nested quantum minimum search; the index superposition of the proof of Theorem 3 of \cite{r277} has k! choices of terminal splits alone (more than 2\textsuperscript{2k} from k = 16 on), against the count √(∏\textsubscript{l} C(k/2\textsuperscript{l−1}, k/2\textsuperscript{l})) ≤ 2\textsuperscript{k} used there, which hints at a possible counting gap in that proof
    \item[Status] Claim; assuming the recurrence of [279, Lemma 4.5] (proved there from the separation lemma of \cite{r280}); exponent checked by script; counting of the index states in Lean
    \item[Score] 1.5\,/\,10: A corollary of known results, a certified known optimum, or a classical baseline that matches or beats a published claim
    \item[Posted] 22 November 2026, \href{https://github.com/ssenge/LAIF/tree/main/laif/quantum-steiner-tree/}{\nolinkurl{laif/quantum-steiner-tree}}~\cite{laif}
  \end{description}

  \subsubsection{Quantum algorithms for Bandwidth and Distortion in polynomial space}
  \InputIfFileExists{summaries/quantum-bandwidth.tex}{}{\noindent\fbox{\small Summary missing: \texttt{\detokenize{summaries/quantum-bandwidth.tex}}}\par}
  \begin{description}[leftmargin=7.6em,style=sameline,font=\normalfont\bfseries,itemsep=2pt]
    \item[Problem] Bandwidth and Distortion (embedding into the line), n vertices, quantum, bounded error, polynomial space, no quantum random access memory
    \item[Previous state] Bandwidth: O(9.363\textsuperscript{n}) classically in polynomial space \cite{r282}; O*(4.383\textsuperscript{n}) classically with exponential space \cite{r283}; O*(2.945\textsuperscript{n}) quantum with quantum random access memory \cite{r20}. Distortion: O(9.363\textsuperscript{n}) classically in polynomial space and O(4.383\textsuperscript{n}) with exponential space \cite{r282}
    \item[Our result] O(3.1623\textsuperscript{n}) for both, by nested quantum search over the bucket-assignment method of \cite{r284} (Bandwidth) and the state graph of \cite{r282} (Distortion) with a halving recursion of constant depth and classical leaves
    \item[Status] Claim; assuming the bucket-assignment method of \cite{r284} as restated in \cite{r20}, and the state graph and count of \cite{r282} for Distortion; reductions checked against brute force and exponent checked exactly by script
    \item[Score] 2\,/\,10: A tight result on a restricted class, or a narrow open question of one paper answered
    \item[Posted] 22 November 2026, \href{https://github.com/ssenge/LAIF/tree/main/laif/quantum-bandwidth/}{\nolinkurl{laif/quantum-bandwidth}}~\cite{laif}
  \end{description}

  \subsubsection{Quantum graph edit distance for separable graphs in polynomial space}
  \InputIfFileExists{summaries/quantum-graph-edit-distance.tex}{}{\noindent\fbox{\small Summary missing: \texttt{\detokenize{summaries/quantum-graph-edit-distance.tex}}}\par}
  \begin{description}[leftmargin=7.6em,style=sameline,font=\normalfont\bfseries,itemsep=2pt]
    \item[Problem] Graph Edit Distance of G and H on n vertices, G with sublinear balanced separators in every induced subgraph (planar, K\textsubscript{h}-minor-free, bounded treewidth), H arbitrary; Quadratic Assignment with a separable flow network; quantum, bounded error, polynomial space, no quantum random access memory
    \item[Previous state] (4 + ε)\textsuperscript{n} classically in polynomial space \cite{r304}; quantum search over all n! node maps; in exponential space 2\textsuperscript{n + o(n)} classically for planar, K\textsubscript{h}-minor-free and bounded treewidth G, by a dynamic program over a path decomposition
    \item[Our result] (2 + ε)\textsuperscript{n} for every ε > 0 in polynomial space, by nested quantum minimum finding on the separator recursion of \cite{r304}
    \item[Status] Claim; the recursion of \cite{r304} assumed; decomposition and dynamic program checked against brute force and exponents checked by script
    \item[Score] 1.5\,/\,10: A corollary of known results, a certified known optimum, or a classical baseline that matches or beats a published claim
    \item[Posted] 24 November 2026, \href{https://github.com/ssenge/LAIF/tree/main/laif/quantum-graph-edit-distance/}{\nolinkurl{laif/quantum-graph-edit-distance}}~\cite{laif}
  \end{description}

  \subsubsection{Quantum approximate counting of independent sets in polynomial space}
  \InputIfFileExists{summaries/quantum-approximate-counting-independent-sets.tex}{}{\noindent\fbox{\small Summary missing: \texttt{\detokenize{summaries/quantum-approximate-counting-independent-sets.tex}}}\par}
  \begin{description}[leftmargin=7.6em,style=sameline,font=\normalfont\bfseries,itemsep=2pt]
    \item[Problem] (1 ± ε)-approximation of the number of independent sets of an n-vertex graph, quantum, bounded error, polynomial space, no quantum random access memory
    \item[Previous state] 1.1869\textsuperscript{n} classically \cite{r305}; 1.1205\textsuperscript{n} quantum, implied by quantum counting over the leaves of a high-degree branching with the deterministic approximation scheme for maximum degree 5 at the leaves
    \item[Our result] 1.0895\textsuperscript{n}, by an exact identity that reduces the decomposition of \cite{r305} to one tree size and one bucketed count of low-degree residuals
    \item[Status] Claim; quantum tree size estimation, quantum counting and the approximation scheme for maximum degree 5 assumed; identity, ticket bounds and exponents checked by script
    \item[Score] 2\,/\,10: A tight result on a restricted class, or a narrow open question of one paper answered
    \item[Posted] 24 November 2026, \href{https://github.com/ssenge/LAIF/tree/main/laif/quantum-approximate-counting-independent-sets/}{\nolinkurl{laif/quantum-approximate-counting-independent-sets}}~\cite{laif}
  \end{description}

\subsection{Generalized probabilistic theories, classical simulation}

This subsection holds the one result in this field posted in November 2026.

  \subsubsection{Signaling dimension of the cross-polytope in dimensions 6 and 7}
  \InputIfFileExists{summaries/cross-polytope-signaling-dimension.tex}{}{\noindent\fbox{\small Summary missing: \texttt{\detokenize{summaries/cross-polytope-signaling-dimension.tex}}}\par}
  \begin{description}[leftmargin=7.6em,style=sameline,font=\normalfont\bfseries,itemsep=2pt]
    \item[Problem] Signaling dimension of the d-dimensional cross-polytope (the least number of classical symbols that, with shared randomness, simulates every input-output correlation of this state space), general d posed in \cite{r95}
    \item[Previous state] 2, 2, 3, 3, 3 for d = 1 to 5 \cite{r95}; ⌈log\um{_{2}}(d + 2)⌉ ≤ value ≤ min(⌊(d + 3)/2⌋, max\{4, ⌈log\um{_{2}} d⌉\} + 2) \cite{r94}, so 3 or 4 for d = 6 and 4 or 5 for d = 7
    \item[Our result] 3 for d = 6 and 4 for d = 7, so the lower bound of \cite{r94} is exact for every d ≤ 7. Every primitive measurement (55 orbits for d = 6, 2168 for d = 7) passes the simulation criterion of \cite{r94} with an exact rational certificate
    \item[Status] Claim, computer-assisted (exact rational arithmetic)
    \item[Score] 2.5\,/\,10: A tight result on a restricted class, or a narrow open question of one paper answered
    \item[Posted] 11 November 2026, \href{https://github.com/ssenge/LAIF/tree/main/laif/cross-polytope-signaling-dimension/}{\nolinkurl{laif/cross-polytope-signaling-dimension}}~\cite{laif}
  \end{description}

\subsection{Graph algorithms, quantum}

This subsection holds the 5 results in this field posted in November 2026.

  \subsubsection{Quantum all-pairs shortest paths with small integer weights}
  \InputIfFileExists{summaries/quantum-apsp-small-weights.tex}{}{\noindent\fbox{\small Summary missing: \texttt{\detokenize{summaries/quantum-apsp-small-weights.tex}}}\par}
  \begin{description}[leftmargin=7.6em,style=sameline,font=\normalfont\bfseries,itemsep=2pt]
    \item[Problem] All-pairs shortest paths in directed graphs with n vertices and integer weights in \{−M, …, M\}, M constant, classical memory readable in superposition
    \item[Previous state] n\textsuperscript{2.4571}, implied by \cite{r353}; classically n\textsuperscript{2.5275} \cite{r354,r355}
    \item[Our result] n\textsuperscript{2.41346}, by the bridging sets of \cite{r354} with the cheaper of rectangular multiplication and quantum minimum finding per scale, the balance of \cite{r359}; at most n\textsuperscript{19/8} if ω ≤ 9/4 and ω(1, 1/2, 1) = 2 \cite{r356,r357,r358}
    \item[Status] Claim; exponent arithmetic in Lean
    \item[Score] 2\,/\,10: A tight result on a restricted class, or a narrow open question of one paper answered
    \item[Posted] 25 November 2026, \href{https://github.com/ssenge/LAIF/tree/main/laif/quantum-apsp-small-weights/}{\nolinkurl{laif/quantum-apsp-small-weights}}~\cite{laif}
  \end{description}

  \subsubsection{Quantum (max, min)-product and all-pairs bottleneck paths}
  \InputIfFileExists{summaries/quantum-max-min-product.tex}{}{\noindent\fbox{\small Summary missing: \texttt{\detokenize{summaries/quantum-max-min-product.tex}}}\par}
  \begin{description}[leftmargin=7.6em,style=sameline,font=\normalfont\bfseries,itemsep=2pt]
    \item[Problem] (max, min)-product and all-pairs bottleneck paths in directed graphs with edge weights
    \item[Previous state] n\textsuperscript{2.473} \cite{r360} (n\textsuperscript{2.46932} with today's rectangular bounds); classically n\textsuperscript{2.6856}
    \item[Our result] n\textsuperscript{2.45706}, by the quantum enumeration of \cite{r360} carried to the monochromatic equality triangles to which \cite{r361} reduces these products; n\textsuperscript{29/12} if ω ≤ 9/4 \cite{r356}
    \item[Status] Claim; exponent arithmetic in Lean
    \item[Score] 2.5\,/\,10: A tight result on a restricted class, or a narrow open question of one paper answered
    \item[Posted] 25 November 2026, \href{https://github.com/ssenge/LAIF/tree/main/laif/quantum-max-min-product/}{\nolinkurl{laif/quantum-max-min-product}}~\cite{laif}
  \end{description}

  \subsubsection{Quantum minimum k-cut by amplified recursive contraction}
  \InputIfFileExists{summaries/quantum-minimum-k-cut.tex}{}{\noindent\fbox{\small Summary missing: \texttt{\detokenize{summaries/quantum-minimum-k-cut.tex}}}\par}
  \begin{description}[leftmargin=7.6em,style=sameline,font=\normalfont\bfseries,itemsep=2pt]
    \item[Problem] Minimum k-cut for fixed k ≥ 4, n vertices, integer weights, weight matrix by oracle, no quantum random access memory
    \item[Previous state] k\textsuperscript{O(k\um{^{2}})} n\textsuperscript{k−1} log\um{^{2}} n \cite{r371}; k\textsuperscript{O(k\um{^{2}})} n\textsuperscript{k−2}(m + n) log\um{^{3}} n \cite{r370}; n\textsuperscript{k} (log n)\textsuperscript{O(k\um{^{2}})} \cite{r364}
    \item[Our result] n\textsuperscript{k/2} (log n)\textsuperscript{O\textsubscript{k}(1)} for k ≥ 5 and n\textsuperscript{2+o(1)} for k = 4, by fixed-point amplitude amplification \cite{r366} at every level of the recursive contraction of \cite{r364} with retuned level sizes; for k = 4 optimal up to n\textsuperscript{o(1)} for weights up to n, from \cite{r10}; for k ≥ 5 within n\textsuperscript{1/2} of optimal, unconditionally for k = 5 and for k ≥ 6 under a stated quantum max-weight clique hypothesis
    \item[Status] Claim; level costs and padding identity in Lean
    \item[Score] 3\,/\,10: A new bound or a faster algorithm for a stated open problem in a niche
    \item[Posted] 26 November 2026, \href{https://github.com/ssenge/LAIF/tree/main/laif/quantum-minimum-k-cut/}{\nolinkurl{laif/quantum-minimum-k-cut}}~\cite{laif}
  \end{description}

  \subsubsection{Quantum time for exact s-t minimum cut on dense graphs}
  \InputIfFileExists{summaries/quantum-st-minimum-cut-time.tex}{}{\noindent\fbox{\small Summary missing: \texttt{\detokenize{summaries/quantum-st-minimum-cut-time.tex}}}\par}
  \begin{description}[leftmargin=7.6em,style=sameline,font=\normalfont\bfseries,itemsep=2pt]
    \item[Problem] Exact s-t minimum cut, n vertices, m edges, integer weights in [1, W], W polynomial in n, time
    \item[Previous state] m\textsuperscript{1+o(1)} classically, n\textsuperscript{2+o(1)} on dense graphs; quantum Õ(n\textsuperscript{11/6}) \cite{r11} and Õ(n\textsuperscript{3/2}) \cite{r173} queries on simple graphs, with time left open in \cite{r11}
    \item[Our result] Quantum time Õ(√m n\textsuperscript{5/6} W\textsuperscript{1/3}) + (n\textsuperscript{5/3} W\textsuperscript{2/3})\textsuperscript{1+o(1)}, so Õ(n\textsuperscript{11/6}) on dense simple graphs (on simple graphs n\textsuperscript{7/4+o(1)} also follows from \href{https://github.com/ssenge/LAIF/tree/main/laif/quantum-gomory-hu-time/}{quantum-gomory-hu-time}), by replacing the strong partition of \cite{r11} with the connectivity classes of a Gomory-Hu tree \cite{r378}; a maximum s-t flow in time Õ(n + √(mn(f + 1))) + (n(f + 1))\textsuperscript{1+o(1)} with f = λ\textsubscript{s}t, below n\um{^{2}} on dense simple graphs for f ≤ n\textsuperscript{1−δ}; classical memory readable in superposition
    \item[Status] Claim; boundary bound of the classes in Lean
    \item[Score] 3\,/\,10: A new bound or a faster algorithm for a stated open problem in a niche
    \item[Posted] 26 November 2026, \href{https://github.com/ssenge/LAIF/tree/main/laif/quantum-st-minimum-cut-time/}{\nolinkurl{laif/quantum-st-minimum-cut-time}}~\cite{laif}
  \end{description}

  \subsubsection{Quantum time for Gomory-Hu trees of simple graphs}
  \InputIfFileExists{summaries/quantum-gomory-hu-time.tex}{}{\noindent\fbox{\small Summary missing: \texttt{\detokenize{summaries/quantum-gomory-hu-time.tex}}}\par}
  \begin{description}[leftmargin=7.6em,style=sameline,font=\normalfont\bfseries,itemsep=2pt]
    \item[Problem] Gomory-Hu tree (all-pairs minimum cut) of a simple graph, n vertices, m edges, minimum degree δ, maximum degree Δ, adjacency array, time
    \item[Previous state] m\textsuperscript{1+o(1)} classically \cite{r378}, n\textsuperscript{2+o(1)} on dense graphs; quantum Õ(n\textsuperscript{7/4}) queries with unbounded offline computation (\href{https://github.com/ssenge/LAIF/tree/main/laif/quantum-gomory-hu/}{quantum-gomory-hu})
    \item[Our result] Quantum time min(m√Δ/δ, √(mn)Δ\textsuperscript{1/4}) · n\textsuperscript{o(1)}, so n\textsuperscript{7/4+o(1)} on every graph (below m when m ≥ n\textsuperscript{7/4+δ}) and n\textsuperscript{3/2+o(1)} on dense near-regular graphs, by a deterministic weighted expander decomposition with vertex demands \cite{r380} and an almost-linear Gomory-Hu tree \cite{r378} for the offline steps; classical memory readable in superposition
    \item[Status] Claim; merge step to the terminal tree in Lean
    \item[Score] 3\,/\,10: A new bound or a faster algorithm for a stated open problem in a niche
    \item[Posted] 26 November 2026, \href{https://github.com/ssenge/LAIF/tree/main/laif/quantum-gomory-hu-time/}{\nolinkurl{laif/quantum-gomory-hu-time}}~\cite{laif}
  \end{description}

\subsection{Lattice algorithms, quantum}

This subsection holds the one result in this field posted in November 2026.

  \subsubsection{Quantum k-tuple lattice sieving with nested search}
  \InputIfFileExists{summaries/quantum-tuple-sieving.tex}{}{\noindent\fbox{\small Summary missing: \texttt{\detokenize{summaries/quantum-tuple-sieving.tex}}}\par}
  \begin{description}[leftmargin=7.6em,style=sameline,font=\normalfont\bfseries,itemsep=2pt]
    \item[Problem] Heuristic quantum k-tuple sieving for the Shortest Vector Problem in dimension d, time 2\textsuperscript{td} at memory 2\textsuperscript{md}, classical memory readable in superposition
    \item[Previous state] 4-tuple at the minimal memory m = 0.1724: t = 0.3178 \cite{r350}; for m in [0.1395, 0.1887): t = 0.2989 \cite{r350}; t = 0.2846 at m = 0.1887 \cite{r349}; further 3- and 4-sieve trade-offs above these \cite{r351}
    \item[Our result] 4-tuple at m = 0.1724: t = 0.3045; for m in [0.1625, 0.1875] with k = 4, 5, 6: t from 0.2982 down to 0.2873, by nested search with one product code per level
    \item[Status] Claim; heuristic, cost formula evaluated and optimized by script
    \item[Score] 2.5\,/\,10: A tight result on a restricted class, or a narrow open question of one paper answered
    \item[Posted] 25 November 2026, \href{https://github.com/ssenge/LAIF/tree/main/laif/quantum-tuple-sieving/}{\nolinkurl{laif/quantum-tuple-sieving}}~\cite{laif}
  \end{description}

\subsection{Machine learning, neural network compression}

This subsection holds the one result in this field posted in November 2026.

  \subsubsection{Mixed lattice and GPTQ codes for 2-bit quantization of language models}
  \InputIfFileExists{summaries/e8-row-mix-quantization.tex}{}{\noindent\fbox{\small Summary missing: \texttt{\detokenize{summaries/e8-row-mix-quantization.tex}}}\par}
  \begin{description}[leftmargin=7.6em,style=sameline,font=\normalfont\bfseries,itemsep=2pt]
    \item[Problem] Post-training 2-bit quantization of the decoder weights of Qwen2.5-0.5B \cite{r224} without fine-tuning, WikiText-2 perplexity with 2048-token windows (16-bit weights: 13.07)
    \item[Previous state] GPTQ \cite{r221}: 34.12 at 2.25 and 27.04 at 2.50 bits per weight; AutoRound \cite{r223}: 29.71 at 2.25 and 24.94 at 2.50; both run here with the same protocol and bit count
    \item[Our result] each output row takes the E8P lattice code of \cite{r222} or a 2- to 4-bit GPTQ code, chosen under one Fisher-weighted rate-distortion slope: 20.31 at 2.17 and 18.16 at 2.36 bits per weight, all bits of the decoder layers counted; on Qwen2.5-1.5B 11.93 at 2.46 bits per weight against 16.41 for GPTQ and 15.45 for AutoRound at 2.50 (16-bit weights: 9.26); numerical
    \item[Status] Numerical; asserts on per-row optimality and the exact bit count
    \item[Score] 2\,/\,10: A tight result on a restricted class, or a narrow open question of one paper answered
    \item[Posted] 21 November 2026, \href{https://github.com/ssenge/LAIF/tree/main/laif/e8-row-mix-quantization/}{\nolinkurl{laif/e8-row-mix-quantization}}~\cite{laif}
  \end{description}

\subsection{Mathematical biology}

This subsection holds the 5 results in this field posted in November 2026.

  \subsubsection{Unique optimal threshold for harvesting in a random environment}
  \InputIfFileExists{summaries/bounded-harvesting-threshold.tex}{}{\noindent\fbox{\small Summary missing: \texttt{\detokenize{summaries/bounded-harvesting-threshold.tex}}}\par}
  \begin{description}[leftmargin=7.6em,style=sameline,font=\normalfont\bfseries,itemsep=2pt]
    \item[Problem] Optimal threshold for harvesting a population in a random environment (stochastic logistic model, dX = X(μ − κX − h)dt + σX dB) at a harvesting rate capped at M, for the largest long-run yield
    \item[Previous state] an optimal strategy harvests at rate M above some threshold [336, Theorem 2.1]; uniqueness of the threshold conjectured in [336, Conjecture 4.1]; for population-dependent quotas a unique optimal threshold is proved in \cite{r337} for diffusions with a natural boundary at ∞ (the logistic model has an entrance boundary), with existence under μ − M > σ\um{^{2}}/2
    \item[Our result] the long-run yield has exactly one critical point for all μ > σ\um{^{2}}/2, κ > 0, M > 0, so the optimal threshold is unique, also for μ − M ≤ σ\um{^{2}}/2; the yield in closed form with incomplete gamma functions, and bisection on an explicit sign function for the optimal threshold, which depends only on 2μ/σ\um{^{2}} and 2M/σ\um{^{2}} up to the factor σ\um{^{2}}/(2κ)
    \item[Status] Lean, for all parameters: exactly one critical point, the yield increasing before it and decreasing after it, and the critical point maximizes the yield over all thresholds. Optimality among all strategies: from [336, Theorem 2.1]. Algorithm: Claim, checked by script
    \item[Score] 2\,/\,10: A tight result on a restricted class, or a narrow open question of one paper answered
    \item[Posted] 25 November 2026, \href{https://github.com/ssenge/LAIF/tree/main/laif/bounded-harvesting-threshold/}{\nolinkurl{laif/bounded-harvesting-threshold}}~\cite{laif}
  \end{description}

  \subsubsection{Optimal cull rule for hunting seasons with a quota cap}
  \InputIfFileExists{summaries/seasonal-escapement.tex}{}{\noindent\fbox{\small Summary missing: \texttt{\detokenize{summaries/seasonal-escapement.tex}}}\par}
  \begin{description}[leftmargin=7.6em,style=sameline,font=\normalfont\bfseries,itemsep=2pt]
    \item[Problem] Optimal cull rule for annual hunting seasons with a quota cap Q, population Y\textsubscript{t+1} = F(S\textsubscript{t}, ξ\textsubscript{t+1}) after an escapement S\textsubscript{t}, for the largest discounted or long-run average yield
    \item[Previous state] without a cap, constant escapement maximizes the discounted revenue \cite{r339}; for the long-run average yield in discrete time, optimality of threshold rules in general is stated as not shown in [338, Section 3.3]
    \item[Our result] with a cap, the threshold rule min(Q, (y − w)\um{^{+}}) is optimal for every horizon and discount factor, for concave nondecreasing recruitment and for hump-shaped recruitment such as Ricker when populations stay below the hump plus Q (without a cap, for overcompensating recruitment in general); the same form for the long-run average; a table of the target w* and the yield for Beverton–Holt and Ricker recruitment
    \item[Status] Lean: the Bellman step (threshold rule optimal, concavity and monotonicity carried over). Claim: induction over horizons and the long-run average limit. Numerical: optimum over all policies is the threshold rule in 240 cases
    \item[Score] 1.5\,/\,10: A corollary of known results, a certified known optimum, or a classical baseline that matches or beats a published claim
    \item[Posted] 25 November 2026, \href{https://github.com/ssenge/LAIF/tree/main/laif/seasonal-escapement/}{\nolinkurl{laif/seasonal-escapement}}~\cite{laif}
  \end{description}

  \subsubsection{Which cull of a deer life stage helps tree regeneration}
  \InputIfFileExists{summaries/stage-cascade.tex}{}{\noindent\fbox{\small Summary missing: \texttt{\detokenize{summaries/stage-cascade.tex}}}\par}
  \begin{description}[leftmargin=7.6em,style=sameline,font=\normalfont\bfseries,itemsep=2pt]
    \item[Problem] Sign of the effect of a cull on one life stage of a stage-structured herbivore on the browsed tree saplings, with reproduction regulated by depletable resources
    \item[Previous state] qualitative: higher mortality can raise the biomass of one stage when stages are limited by different resources \cite{r341,r342}
    \item[Our result] a small cull on a cut stage j lowers the saplings if and only if U\textasciicircum{}β\textsubscript{j} − Σ w\_ℓ U\textsuperscript{α\_ℓ}\textsubscript{j} > 1/E (upstream browsing share minus weighted upstream depletion share, against the inverse regulation strength); culling newborns never lowers them; the same holds in webs of several herbivore species as the unstructured press response plus two stage terms; the sign can also reverse under year-to-year forage noise at a stable equilibrium
    \item[Status] Lean: the algebraic core and the sign step from stability. Claim: the reduction to the linearized equations. Numerical: the criterion matches the computed sign for 2 to 5 stages, one or two regulators and two species; the noise reversal in one annual model
    \item[Score] 2\,/\,10: A tight result on a restricted class, or a narrow open question of one paper answered
    \item[Posted] 25 November 2026, \href{https://github.com/ssenge/LAIF/tree/main/laif/stage-cascade/}{\nolinkurl{laif/stage-cascade}}~\cite{laif}
  \end{description}

  \subsubsection{Tipping points of forest regeneration under deer browsing}
  \InputIfFileExists{summaries/browsing-trap.tex}{}{\noindent\fbox{\small Summary missing: \texttt{\detokenize{summaries/browsing-trap.tex}}}\par}
  \begin{description}[leftmargin=7.6em,style=sameline,font=\normalfont\bfseries,itemsep=2pt]
    \item[Problem] Browser densities at which a tree species with k height classes stops regenerating (collapse) and regenerates again (recovery), with browsers satiating on saplings
    \item[Previous state] Allee effects from consumer satiation \cite{r343}; browse trap described in \cite{r344}
    \item[Our result] explicit equilibrium curve D(C); recovery density D\textsubscript{r} = ((e f g\textsuperscript{k}/m\textsubscript{C})\textsuperscript{1/k} − g − m)/(μ a), independent of the satiation; collapse density D\textsubscript{c} = max D(C), growing with the satiation; with several tree species, a straight invasion line per species, an explicit invasion criterion, four regimes (exclusion either way, mutual invasion, alternative compositions) and explicit switch densities; on any sapling stage graph with several browser groups, the invasion number as a Laplace transform of the browse exposure of escaping saplings, the composition shift of a cull, and an exact necessary condition for stable coexistence from the full Jacobian, and an exact criterion for which cull class of a stage-structured herbivore shifts the composition towards which tree species
    \item[Status] Lean: the branch equations, the recovery density, the invasion lines and the coexistence determinant with its sign condition. Claim: the fold, the bistability and the stage-graph theorem (stability of the positive branch: numerical). Numerical: ODE runs confirm both states, the invasion criterion and the switch densities; variable browsing at the same mean can reverse the winner
    \item[Score] 2\,/\,10: A tight result on a restricted class, or a narrow open question of one paper answered
    \item[Posted] 25 November 2026, \href{https://github.com/ssenge/LAIF/tree/main/laif/browsing-trap/}{\nolinkurl{laif/browsing-trap}}~\cite{laif}
  \end{description}

  \subsubsection{Growth rates of seasonal patch populations with migration}
  \InputIfFileExists{summaries/dispersal-induced-growth.tex}{}{\noindent\fbox{\small Summary missing: \texttt{\detokenize{summaries/dispersal-induced-growth.tex}}}\par}
  \begin{description}[leftmargin=7.6em,style=sameline,font=\normalfont\bfseries,itemsep=2pt]
    \item[Problem] Growth rate of a population in seasonal habitat patches with migration (dispersal-induced growth: all patches sinks, growth through migration), x' = (R\textsubscript{k} + m L\textsubscript{k})x in season k, for reducible migration graphs
    \item[Previous state] conjectured in \cite{r424}: Λ(m, T) ≤ (a + b)/2 for a three-patch system (its upper limit stated as open in \cite{r426}), and explicit long-period and fast-migration limits for two others; limits under extra hypotheses on the flows \cite{r424}; the shape of the critical curve ω\textsubscript{c}(m) raised in \cite{r425}
    \item[Our result] Λ(m, T) ≤ max-plus cycle mean of the season reachability matrices for all m, T, which proves the bound (a + b)/2; the long-period limit equals a max-plus cycle mean of class eigenvalues for any migration graph, giving max((a + b − m)/2, b) and max(a − m, b) in the two systems (the conjectured (a + b − m)/2 holds exactly for m ≤ a − b); the fast-migration limit for one-way migration, equal to b as conjectured; the critical dispersal rate for a long period, m\textsubscript{c} = e\textsuperscript{−(κ* + o(1))T} with κ* the largest growth per migration step over closed itineraries; near a threshold rate m*, the critical period T\textsubscript{c} ≈ C/|m − m*| with explicit C (open in \cite{r424}); for slow Markov-switching seasons, the limit as a max-plus Lyapunov exponent, which reduces to the averaged eigenvalue formula under the stability hypothesis of \cite{r424} (open there); for general ergodic environments including diffusions, the averaged eigenvalue formula when the dominant class can be reached from every patch, and its failure for one-way migration; the growth region in the (m, ω) plane need not be convex
    \item[Status] Lean: the itinerary count behind the bound (a + b)/2. Claim (written proofs): the rest. Numerical: random seasonal systems with 2 to 4 patches; the non-convex region certified with interval arithmetic
    \item[Score] 3.5\,/\,10: A new bound or a faster algorithm for a stated open problem in a niche
    \item[Posted] 30 November 2026, \href{https://github.com/ssenge/LAIF/tree/main/laif/dispersal-induced-growth/}{\nolinkurl{laif/dispersal-induced-growth}}~\cite{laif}
  \end{description}

\subsection{Network design, complexity}

This subsection holds the 2 results in this field posted in November 2026.

  \subsubsection{NP-hardness of min-prod disjoint paths and risk-aware routing}
  \InputIfFileExists{summaries/risk-aware-disjoint-routing.tex}{}{\noindent\fbox{\small Summary missing: \texttt{\detokenize{summaries/risk-aware-disjoint-routing.tex}}}\par}
  \begin{description}[leftmargin=7.6em,style=sameline,font=\normalfont\bfseries,itemsep=2pt]
    \item[Problem] Two internally vertex-disjoint paths minimizing (|P\um{_{1}}| + C)(|P\um{_{2}}| + C) (min-prod), and risk-aware routing of a working and a backup path under correlated link failures
    \item[Previous state] Complexity open, posed in \cite{r152}
    \item[Our result] NP-hard for every rational C ≥ 0, also with two terminals; the routing problem is NP-hard with unit latencies and uniform failure probability
    \item[Status] Lean, assuming the NP-hardness of edge-disjoint min-min paths \cite{r153}
    \item[Score] 2.5\,/\,10: A tight result on a restricted class, or a narrow open question of one paper answered
    \item[Posted] 16 November 2026, \href{https://github.com/ssenge/LAIF/tree/main/laif/risk-aware-disjoint-routing/}{\nolinkurl{laif/risk-aware-disjoint-routing}}~\cite{laif}
  \end{description}

  \subsubsection{Exact algorithm and proven QUBO penalty for risk-aware routing}
  \InputIfFileExists{summaries/risk-aware-disjoint-routing-3.tex}{}{\noindent\fbox{\small Summary missing: \texttt{\detokenize{summaries/risk-aware-disjoint-routing-3.tex}}}\par}
  \begin{description}[leftmargin=7.6em,style=sameline,font=\normalfont\bfseries,itemsep=2pt]
    \item[Problem] Risk-aware routing of two disjoint paths under correlated link failures \cite{r152}
    \item[Previous state] a QUBO solved by QAOA as a heuristic, with no exact algorithm or proved penalty weight \cite{r152}
    \item[Our result] exact classical algorithm that evaluates at most N candidate first paths; a QUBO with a penalty weight proved sufficient for every weight and every symmetric failure model, a proof that no penalty local to an inner vertex of degree at least 3 replaces its slack, and detection of infeasible instances; the penalty weight carried over to the 7-qubit reduced encoding of \cite{r155} (against 24), with A > U + D for an explicit D ≤ U, and A > U when its terminal pair penalties are doubled; the penalty arguments, the reductions and the counts in Lean, with the path enumeration, the shortest path step and the decomposition of degree-2 link sets as hypotheses
    \item[Status] Lean, assuming the enumeration order of the k-shortest-path and shortest-path steps; minimizers checked by exhaustive search
    \item[Score] 1\,/\,10: A corollary of known results, a certified known optimum, or a classical baseline that matches or beats a published claim
    \item[Posted] 16 November 2026, \href{https://github.com/ssenge/LAIF/tree/main/laif/risk-aware-disjoint-routing/}{\nolinkurl{laif/risk-aware-disjoint-routing}}~\cite{laif}
  \end{description}

\subsection{Parameterized algorithms, quantum}

This subsection holds the 2 results in this field posted in November 2026.

  \subsubsection{Quantum Vertex Cover in time $1.1193^k$ and polynomial space}
  \InputIfFileExists{summaries/quantum-vertex-cover.tex}{}{\noindent\fbox{\small Summary missing: \texttt{\detokenize{summaries/quantum-vertex-cover.tex}}}\par}
  \begin{description}[leftmargin=7.6em,style=sameline,font=\normalfont\bfseries,itemsep=2pt]
    \item[Problem] Vertex Cover, parameter k
    \item[Previous state] 1.25281\textsuperscript{k} randomized and 1.25284\textsuperscript{k} deterministic classically; 1.175\textsuperscript{k} quantum in a 2021 thesis; about 1.1287\textsuperscript{k} by backtracking on 1.2738\textsuperscript{k}
    \item[Our result] 1.1193\textsuperscript{k} (1.1194\textsuperscript{k} from the deterministic analysis alone), bounded error, polynomial space
    \item[Status] Claim; counting, cost recursion and level scan in Lean, with the quantum primitives as hypotheses; the time bound in Lean for families with K = n\textsuperscript{C} from n ≥ 4; the conditions on the classical algorithms argued from their analyses
    \item[Score] 3.5\,/\,10: A new bound or a faster algorithm for a stated open problem in a niche
    \item[Posted] 5 November 2026, \href{https://github.com/ssenge/LAIF/tree/main/laif/quantum-vertex-cover/}{\nolinkurl{laif/quantum-vertex-cover}}~\cite{laif}
  \end{description}

  \subsubsection{Quantum search-tree speedups for parameterized graph problems}
  \InputIfFileExists{summaries/quantum-fpt-branching.tex}{}{\noindent\fbox{\small Summary missing: \texttt{\detokenize{summaries/quantum-fpt-branching.tex}}}\par}
  \begin{description}[leftmargin=7.6em,style=sameline,font=\normalfont\bfseries,itemsep=2pt]
    \item[Problem] Odd Cycle Transversal, Above Guarantee Vertex Cover, Almost 2-SAT, KVD (deletion to a graph whose vertex cover number equals its matching number), Cluster Editing, Cluster Vertex Deletion, Edge Dominating Set, d-Path Vertex Cover for d = 3 to 7, Mixed Dominating Set, Feedback Vertex Set in Tournaments, Edge and Node Multiway Cut; parameter k (Mixed Dominating Set and Feedback Vertex Set in Tournaments also n), quantum, bounded error, polynomial space, no quantum random access memory, time up to poly(n) factors
    \item[Previous state] 2.3146\textsuperscript{k} classically \cite{r264}; 1.6181\textsuperscript{k} quantum (implied by the walk of \cite{r193} on the 2.6181\textasciicircum{}μ tree of \cite{r264}); KVD and Vertex Cover parameterized by a KVD set or an odd cycle transversal: 1.5214\textsuperscript{k} classically \cite{r264}, 1.2721\textsuperscript{k} quantum (implied the same way); Cluster Vertex Deletion 1.3821\textsuperscript{k}, Edge Dominating Set 1.5215\textsuperscript{k}, 3- and 4-Path Vertex Cover 1.3089\textsuperscript{k} and 1.6184\textsuperscript{k} quantum, implied by \cite{r193} on earlier plain search trees named in the folder; Cluster Editing 1.6181\textsuperscript{k} classically, see the folder; Mixed Dominating Set 3.510\textsuperscript{k} and 1.912\textsuperscript{n} classically in polynomial space \cite{r286}; Feedback Vertex Set in Tournaments 1.6181\textsuperscript{k} classically \cite{r296}, 1.3820\textsuperscript{n} classically (implied by \cite{r196} with \cite{r296}), 1.4143\textsuperscript{k} quantum (implied by the iterative compression of \cite{r297} with quantum search) and 1.2248\textsuperscript{n} quantum (implied by \cite{r196} in the quantum form of the quantum monotone local search row, with that search as the extension); Edge Multiway Cut 1.8393\textsuperscript{k} classically \cite{r314}, 1.4143\textsuperscript{k} quantum (implied by \cite{r193} on an earlier (1, 1) tree), Node Multiway Cut 2\textsuperscript{k} classically \cite{r315}
    \item[Our result] O(1.5214\textsuperscript{k}) for Odd Cycle Transversal, Above Guarantee Vertex Cover and Almost 2-SAT; O(1.2335\textsuperscript{k}) for KVD and Vertex Cover parameterized by a KVD set or an odd cycle transversal; walk of \cite{r193} on the 2.3146\textasciicircum{}μ tree of Vertex Cover above LP \cite{r264} through the reductions of \cite{r264}, \cite{r265}; O(1.3458\textsuperscript{k}) for Cluster Vertex Deletion, O(1.4951\textsuperscript{k}) for Edge Dominating Set, O(1.3071\textsuperscript{k}) to O(1.9899\textsuperscript{k}) for d-Path Vertex Cover, d = 3 to 7, by the walk of \cite{r193} on the best known search trees; O(1.2721\textsuperscript{k}) for Cluster Editing, on the golden-ratio search tree with a split step on disconnected instances; O(1.8734\textsuperscript{k}) and O(1.3825\textsuperscript{n}) for Mixed Dominating Set, by the walk of \cite{r193} on the search trees of \cite{r286}; O(1.2721\textsuperscript{k}) and O(1.1756\textsuperscript{n}) for Feedback Vertex Set in Tournaments, by the walk of \cite{r193} on the search tree of \cite{r296} with nested quantum minimum finding at its leaves, and quantum monotone local search for n; O(1.3563\textsuperscript{k}) for Edge Multiway Cut (O(1.1646\textsuperscript{k}) with three terminals) and O(1.4143\textsuperscript{k}) for Node Multiway Cut (2\textsuperscript{k − LP} above the relaxation, O(1.1893\textsuperscript{k}) with three terminals), by the walk of \cite{r193} on the search trees of \cite{r314} and \cite{r315}
    \item[Status] Claim; search trees and reductions of the sources assumed, with a repair of the leaf completion in the proof of Lemma 8 of \cite{r286}; excess bounds, the matching bound on the relaxation and the bases in Lean; bases of the search-tree rows checked by script; for Feedback Vertex Set in Tournaments the lemmas of \cite{r296} and the analysis of \cite{r196} assumed and the exponents checked by script
    \item[Score] 1\,/\,10: A corollary of known results, a certified known optimum, or a classical baseline that matches or beats a published claim
    \item[Posted] 22 November 2026, \href{https://github.com/ssenge/LAIF/tree/main/laif/quantum-fpt-branching/}{\nolinkurl{laif/quantum-fpt-branching}}~\cite{laif}
  \end{description}

\subsection{Probability, information theory}

This subsection holds the 7 results in this field posted in November 2026.

  \subsubsection{Maximum entropy projections of the cube in most dimensions}
  \InputIfFileExists{summaries/cube-projection-entropy.tex}{}{\noindent\fbox{\small Summary missing: \texttt{\detokenize{summaries/cube-projection-entropy.tex}}}\par}
  \begin{description}[leftmargin=7.6em,style=sameline,font=\normalfont\bfseries,itemsep=2pt]
    \item[Problem] Directions of largest differential entropy for one-dimensional projections of the uniform distribution on the cube [−1, 1]\um{^{n}}, conjectured in [92, Question 9] and asked in [91, Question 3] and [93, Section 6] to be those with equal coordinate magnitudes
    \item[Previous state] Proved for every n ≥ 150 \cite{r90}
    \item[Our result] Proved for n = 2, n = 3 and every 7 ≤ n ≤ 149, so with \cite{r90} for n = 2, n = 3 and every n ≥ 7; as far as we know n = 4 to 6 remain open. The reduction of \cite{r90} to a third-derivative sign condition works from n = 5; for 7 ≤ n ≤ 149 the condition is checked piece by piece on the exact integer polynomials of the density of a sum of uniforms; n = 3 by a cross-entropy bound that is convex in the coefficients, checked on spherical triangles in interval arithmetic, with a local expansion near equal weights; n = 2 by direct computation
    \item[Status] Claim, computer-assisted (exact integer and interval arithmetic)
    \item[Score] 3\,/\,10: A new bound or a faster algorithm for a stated open problem in a niche
    \item[Posted] 11 November 2026, \href{https://github.com/ssenge/LAIF/tree/main/laif/cube-projection-entropy/}{\nolinkurl{laif/cube-projection-entropy}}~\cite{laif}
  \end{description}

  \subsubsection{Three random bases lose information, four keep a positive fraction}
  \InputIfFileExists{summaries/random-basis-measurements.tex}{}{\noindent\fbox{\small Summary missing: \texttt{\detokenize{summaries/random-basis-measurements.tex}}}\par}
  \begin{description}[leftmargin=7.6em,style=sameline,font=\normalfont\bfseries,itemsep=2pt]
    \item[Problem] Retained information of measurements that mix K random orthonormal bases of a d-level system (worst pure state and direction); \cite{r86} proves a d-free fraction for K ≥ 5, positivity almost surely when K(d − 1) > 4d, and asks whether three or four bases suffice
    \item[Previous state] d-free fraction for K ≥ 5 \cite{r86}
    \item[Our result] Three do not: for d = 3 and every d ≥ 5, every choice of three bases loses all information at some state, since the probability map would immerse the complex projective space in too few dimensions; in d = 4 random triples do so with positive probability (exact computer-assisted proof). Four random bases keep a positive fraction almost surely in every dimension d ≥ 2
    \item[Status] Claim; d = 4 by exact computer-assisted proof
    \item[Score] 2.5\,/\,10: A tight result on a restricted class, or a narrow open question of one paper answered
    \item[Posted] 11 November 2026, \href{https://github.com/ssenge/LAIF/tree/main/laif/random-basis-measurements/}{\nolinkurl{laif/random-basis-measurements}}~\cite{laif}
  \end{description}

  \subsubsection{Tight cost of simulating adaptive messages without adaptivity}
  \InputIfFileExists{summaries/adaptive-simulation-cost.tex}{}{\noindent\fbox{\small Summary missing: \texttt{\detokenize{summaries/adaptive-simulation-cost.tex}}}\par}
  \begin{description}[leftmargin=7.6em,style=sameline,font=\normalfont\bfseries,itemsep=2pt]
    \item[Problem] Non-adaptive simulation of adaptive entanglement-assisted messages (d values) within total-variation error ε; \cite{r89} proves M\_ε ≤ 1 + ln(1/ε)/ln(d/(d − 1)) for every protocol and asks whether this scaling is tight
    \item[Previous state] M\_ε ≤ 1 + ln(1/ε)/ln(d/(d − 1)), tightness asked \cite{r89}
    \item[Our result] Tight up to a constant factor: Θ(d log(1/ε)) in the worst case for every d ≥ 3, with Bob having no input. The exclusion task of \cite{r89} works with three uniformly random bases in dimension 80M instead of M\um{^{2}} + 1, which makes the classical error e\textsuperscript{−O(M)}; a label on Alice's input supplies the factor d
    \item[Status] Claim, checked by script
    \item[Score] 3\,/\,10: A new bound or a faster algorithm for a stated open problem in a niche
    \item[Posted] 11 November 2026, \href{https://github.com/ssenge/LAIF/tree/main/laif/adaptive-simulation-cost/}{\nolinkurl{laif/adaptive-simulation-cost}}~\cite{laif}
  \end{description}

  \subsubsection{Overlap thresholds for classifying pure states with k guesses}
  \InputIfFileExists{summaries/k-learnability-overlap-threshold.tex}{}{\noindent\fbox{\small Summary missing: \texttt{\detokenize{summaries/k-learnability-overlap-threshold.tex}}}\par}
  \begin{description}[leftmargin=7.6em,style=sameline,font=\normalfont\bfseries,itemsep=2pt]
    \item[Problem] Largest t such that any n pure states whose pairwise overlaps have modulus at most t are k-learnable (one measurement names k candidates that contain the true index with certainty; k = n − 1 is antidistinguishability); optimality of the sufficient threshold √((k − 1)/((n − 1)(n − k + 1))) open in \cite{r215}, and for k = n − 1, n ≥ 5 in \cite{r216}
    \item[Previous state] √(3/8) ≤ t*(5, 4) ≤ 3/4, and the bounds √((k − 1)/((n − 1)(n − k + 1))) ≤ t* ≤ (k − 1)/(n − 1) \cite{r215} for (n, k) = (5, 3), (6, 3), (6, 4), (6, 5)
    \item[Our result] t*(5, 4) ≤ 0.6125288, within 1.6 · 10\um{^{-4}} of √(3/8) = 0.6123724; t*(5, 3) ≤ 0.4104288, t*(6, 3) ≤ 0.3191341, t*(6, 4) ≤ 0.4611908, t*(6, 5) ≤ 0.7039122, by explicit states that are not k-learnable
    \item[Status] Lean: (5, 4) and the soundness of the witness; other rows: certificates checked in exact rational arithmetic
    \item[Score] 2\,/\,10: A tight result on a restricted class, or a narrow open question of one paper answered
    \item[Posted] 21 November 2026, \href{https://github.com/ssenge/LAIF/tree/main/laif/k-learnability-overlap-threshold/}{\nolinkurl{laif/k-learnability-overlap-threshold}}~\cite{laif}
  \end{description}

  \subsubsection{Testing similar means in the quantum sampling model}
  \InputIfFileExists{summaries/similar-means-sampling-lower-bound.tex}{}{\noindent\fbox{\small Summary missing: \texttt{\detokenize{summaries/similar-means-sampling-lower-bound.tex}}}\par}
  \begin{description}[leftmargin=7.6em,style=sameline,font=\normalfont\bfseries,itemsep=2pt]
    \item[Problem] Testing whether m distributions on \{0, …, n\} have γ-similar means or are ε-far (ℓ1), quantum sampling model with purified samples and inverse; the dependence on m is named as not fully understood in \cite{r233}
    \item[Previous state] Ω(1/ε) from the query model \cite{r233}; Ω(m\textsuperscript{1/3} + m\textsuperscript{1/4}/ε) is stated in \cite{r233}, whose proof hints at a possible gap (folder README); upper bound Õ(√m/ε) \cite{r233}
    \item[Our result] Ω(m\textsuperscript{1/2−1/(2r)}) for every fixed even r ≥ 4 when γ ≤ cos(π/r) and ε < 4γ/r\um{^{3}}, for large enough m, so for fixed ε and γ the exponent of m is 1/2 − O((ε/γ)\textsuperscript{1/3}) and tends to 1/2 as ε/γ → 0. Coin instances with filler rows and the moment-matching method of \cite{r234}, with \cite{r220}
    \item[Status] Claim; checked by script
    \item[Score] 2.5\,/\,10: A tight result on a restricted class, or a narrow open question of one paper answered
    \item[Posted] 21 November 2026, \href{https://github.com/ssenge/LAIF/tree/main/laif/similar-means-sampling-lower-bound/}{\nolinkurl{laif/similar-means-sampling-lower-bound}}~\cite{laif}
  \end{description}

  \subsubsection{Coherent states locally maximize phase-space negativity against order-1/2 entropy}
  \InputIfFileExists{summaries/phase-space-negativity-local-maximality.tex}{}{\noindent\fbox{\small Summary missing: \texttt{\detokenize{summaries/phase-space-negativity-local-maximality.tex}}}\par}
  \begin{description}[leftmargin=7.6em,style=sameline,font=\normalfont\bfseries,itemsep=2pt]
    \item[Problem] Local maximality of coherent states for the conjectured bound ‖W‖\um{_{1}} ≤ (∫√Q)\um{^{2}}/(4π) of \cite{r307}, phase-space negativity against the coherent-state (Q-function) order-1/2 entropy, open question (i) of \cite{r307}
    \item[Previous state] bound up to a factor 2, (∫√Q)\um{^{2}}/(2π), for all states \cite{r307}
    \item[Our result] strict inequality along every direction of finite number-state support near a coherent state, with second-order gap t\um{^{2}}(S/2 − 1), S = Σ 2\um{^{n}}|φ\um{_{n}}|\um{^{2}}, and t\um{^{4}}/2 along displacements; strict local maximality among pure states on every finite truncation, using the quantitative entropy bound of \cite{r308}
    \item[Status] Claim; gaps checked on a phase-space grid down to t = 0.025, local searches up to dimension 7
    \item[Score] 1.5\,/\,10: A corollary of known results, a certified known optimum, or a classical baseline that matches or beats a published claim
    \item[Posted] 25 November 2026, \href{https://github.com/ssenge/LAIF/tree/main/laif/phase-space-negativity-local-maximality/}{\nolinkurl{laif/phase-space-negativity-local-maximality}}~\cite{laif}
  \end{description}

  \subsubsection{Phase-space negativity bounds by coherent-state entropies: the order window}
  \InputIfFileExists{summaries/phase-space-negativity-order-window.tex}{}{\noindent\fbox{\small Summary missing: \texttt{\detokenize{summaries/phase-space-negativity-order-window.tex}}}\par}
  \begin{description}[leftmargin=7.6em,style=sameline,font=\normalfont\bfseries,itemsep=2pt]
    \item[Problem] Orders a for which the order-a analogue ln‖W‖\um{_{1}} ≤ Δ\textsubscript{a} of the conjectured phase-space negativity bound of \cite{r307} can hold, Δ\textsubscript{a} the excess of the order-a entropy of the coherent-state function over the vacuum, open question (iv) of \cite{r307}
    \item[Previous state] fails at explicit states for a = 1, 2, ∞; failure suggested heuristically for a > 1/2 and for a below roughly 0.17 \cite{r307}
    \item[Our result] fails for every a ∈ (0, 0.2887), already at the number state |1⟩, and for every a ∈ (1/2, ∞], at the vacuum plus a weak distant coherent state; so it can hold only for a ∈ [0.2887, 1/2]
    \item[Status] Claim; threshold evaluated with 40 digits, number states up to n = 3200, limits checked on grids
    \item[Score] 1.5\,/\,10: A corollary of known results, a certified known optimum, or a classical baseline that matches or beats a published claim
    \item[Posted] 25 November 2026, \href{https://github.com/ssenge/LAIF/tree/main/laif/phase-space-negativity-order-window/}{\nolinkurl{laif/phase-space-negativity-order-window}}~\cite{laif}
  \end{description}

\subsection{Quantum algorithms, Hamiltonian simulation}

This subsection holds the 11 results in this field posted in November 2026.

  \subsubsection{Lower block-encoding cost for the LiNiO2 cathode Hamiltonian}
  \InputIfFileExists{summaries/linio2-block-encoding-lambda.tex}{}{\noindent\fbox{\small Summary missing: \texttt{\detokenize{summaries/linio2-block-encoding-lambda.tex}}}\par}
  \begin{description}[leftmargin=7.6em,style=sameline,font=\normalfont\bfseries,itemsep=2pt]
    \item[Problem] Phase-estimation cost of the LiNiO2 cathode Hamiltonian in Bloch orbitals, k-point double-factorized block encoding of \cite{r149}, R-3m, one formula unit, Γ point, DZVP
    \item[Previous state] λ 558.3, 3.42 · 10\um{^{10}} Toffolis \cite{r149}
    \item[Our result] λ 558.3 → 407.7 and Toffolis 3.42 · 10\um{^{10}} → 2.47 · 10\um{^{10}} at matched truncation error, by an optimized gauge of the first factor and a k-point symmetry shift, with the integrals unchanged; certified floor λ ≥ 136.9 for any block encoding
    \item[Status] Numerical; certified lower bound on λ
    \item[Score] 1.5\,/\,10: A corollary of known results, a certified known optimum, or a classical baseline that matches or beats a published claim
    \item[Posted] 12 November 2026, \href{https://github.com/ssenge/LAIF/tree/main/laif/linio2-block-encoding-lambda/}{\nolinkurl{laif/linio2-block-encoding-lambda}}~\cite{laif}
  \end{description}

  \subsubsection{Converged reference energy for a beryllium dimer quantum benchmark}
  \InputIfFileExists{summaries/be2-ccpvdz-reference.tex}{}{\noindent\fbox{\small Summary missing: \texttt{\detokenize{summaries/be2-ccpvdz-reference.tex}}}\par}
  \begin{description}[leftmargin=7.6em,style=sameline,font=\normalfont\bfseries,itemsep=2pt]
    \item[Problem] Be\um{_{2}} in the cc-pVDZ basis with all electrons correlated, benchmark of variable-geometry sample-based quantum diagonalization on IBM hardware \cite{r170}, reference DMRG energy −29.2352 Ha at R = 2.564 Å
    \item[Previous state] reference DMRG energy −29.2352 Ha at R = 2.564 Å \cite{r170}
    \item[Our result] a variational DMRG upper bound on the same Hamiltonian, −29.2356085 Ha, lies 0.41 mHa below the reference value of \cite{r170}; the reported VGSQD energy −29.2356 Ha at R = 2.555 Å agrees with the converged value −29.2356098 Ha to its printed digits; numerical, DMRG converged to 10\um{^{-7}} Ha in the bond dimension, selected CI as a second variational check
    \item[Status] Numerical; DMRG converged to 10\um{^{-7}} Ha, selected CI as second variational check
    \item[Score] 1\,/\,10: A corollary of known results, a certified known optimum, or a classical baseline that matches or beats a published claim
    \item[Posted] 18 November 2026, \href{https://github.com/ssenge/LAIF/tree/main/laif/be2-ccpvdz-reference/}{\nolinkurl{laif/be2-ccpvdz-reference}}~\cite{laif}
  \end{description}

  \subsubsection{A tighter sum-of-squares gap for spectrum amplification on Fe2S2}
  \InputIfFileExists{summaries/spectrum-amplification-sos-gap.tex}{}{\noindent\fbox{\small Summary missing: \texttt{\detokenize{summaries/spectrum-amplification-sos-gap.tex}}}\par}
  \begin{description}[leftmargin=7.6em,style=sameline,font=\normalfont\bfseries,itemsep=2pt]
    \item[Problem] Lower bound E\textsubscript{S}OS of the spin-free sum-of-squares algebra for spectrum amplification of Fe\um{_{2}}S\um{_{2}} [30e, 20o], gap to the DMRG energy \cite{r272}
    \item[Previous state] E\textsubscript{g}ap = 0.976 Ha, bound −117.582 Ha over all particle numbers \cite{r272}
    \item[Our result] E\textsubscript{g}ap = 0.8403 Ha (bound −117.4458 Ha on the 30-electron sector) with electron-number terms in the certificate, 14\% lower; the bound over all particle numbers recomputed as −117.5817 Ha; with one common factorization of both certificates, Λ falls from 85.74 to 31.06 Ha and λ\textsubscript{e}ff from 12.91 to 7.18 Ha; integrals of \cite{r273}
    \item[Status] Numerical; certified sum-of-squares identity with norm-bounded residual
    \item[Score] 1.5\,/\,10: A corollary of known results, a certified known optimum, or a classical baseline that matches or beats a published claim
    \item[Posted] 22 November 2026, \href{https://github.com/ssenge/LAIF/tree/main/laif/spectrum-amplification-sos-gap/}{\nolinkurl{laif/spectrum-amplification-sos-gap}}~\cite{laif}
  \end{description}

  \subsubsection{Forward-only distinguishing for an unknown Hamiltonian with minimum evolution time}
  \InputIfFileExists{summaries/forward-only-distinguishing-min-duration.tex}{}{\noindent\fbox{\small Summary missing: \texttt{\detokenize{summaries/forward-only-distinguishing-min-duration.tex}}}\par}
  \begin{description}[leftmargin=7.6em,style=sameline,font=\normalfont\bfseries,itemsep=2pt]
    \item[Problem] Forward-only state distinguishing for an unknown generator H on ℂ\textsuperscript{d} (H|0⟩ = 0 against H|0⟩ = ε|1⟩, ‖H‖ ≤ 1) when every evolution lasts at least τ; the effect of a minimum duration is named as open in \cite{r258}
    \item[Previous state] O(1/ε) total evolution time for τ ≤ cε, implied by \cite{r258}; O(d\um{^{2}}/ε) for every τ ≤ 1, implied by \cite{r260}; lower bound Ω(1/ε) for every τ \cite{r258}
    \item[Our result] O(max\{1/ε, τ/ε\um{^{2}}\}) total evolution time for every τ ≤ 1, independent of d, with one-sided error, by steps of length τ with projections onto span\{|0⟩, |1⟩\} and swaps of |0⟩ and |1⟩
    \item[Status] Claim; Lean for the 2 × 2 cycle algebra and constants
    \item[Score] 1\,/\,10: A corollary of known results, a certified known optimum, or a classical baseline that matches or beats a published claim
    \item[Posted] 22 November 2026, \href{https://github.com/ssenge/LAIF/tree/main/laif/forward-only-distinguishing-min-duration/}{\nolinkurl{laif/forward-only-distinguishing-min-duration}}~\cite{laif}
  \end{description}

  \subsubsection{Selected configuration interaction for the stretched H12 chain}
  \InputIfFileExists{summaries/selected-ci-hydrogen-chain.tex}{}{\noindent\fbox{\small Summary missing: \texttt{\detokenize{summaries/selected-ci-hydrogen-chain.tex}}}\par}
  \begin{description}[leftmargin=7.6em,style=sameline,font=\normalfont\bfseries,itemsep=2pt]
    \item[Problem] Variational energy of the stretched linear H12 chain (STO-3G) at a fixed budget of 20,000 determinants, quantum proposals for selected configuration interaction \cite{r306}
    \item[Previous state] At R = 1.8 Å: 52.95 mHa above the exact energy with noiseless quantum proposals, 93.45 mHa with the classical-only selection of \cite{r306}; smaller gain on the trapped-ion processor \cite{r306}
    \item[Our result] 49.66 mHa with a standard iterative perturbative selection at the same budget; hints at a possible gap in the comparison of \cite{r306}
    \item[Status] Numerical, exact reference energy
    \item[Score] 1\,/\,10: A corollary of known results, a certified known optimum, or a classical baseline that matches or beats a published claim
    \item[Posted] 25 November 2026, \href{https://github.com/ssenge/LAIF/tree/main/laif/selected-ci-hydrogen-chain/}{\nolinkurl{laif/selected-ci-hydrogen-chain}}~\cite{laif}
  \end{description}

  \subsubsection{A smaller 1-norm for phase estimation of shell-model nuclei}
  \InputIfFileExists{summaries/shell-model-qpe-costs.tex}{}{\noindent\fbox{\small Summary missing: \texttt{\detokenize{summaries/shell-model-qpe-costs.tex}}}\par}
  \begin{description}[leftmargin=7.6em,style=sameline,font=\normalfont\bfseries,itemsep=2pt]
    \item[Problem] Phase estimation of the ground-state energy of \um{^{24}}Mg with the USDB shell-model interaction, error 0.01 MeV, block encoding of the whole Hamiltonian
    \item[Previous state] LCU 1-norm 1849.97 MeV, 1.07 × 10\um{^{9}} Toffoli gates at 608 logical qubits [352, Table I]
    \item[Our result] LCU 1-norm 706.72 MeV by a Majorana encoding with one QROM entry per term and symmetry shifts optimal by a linear program; about 5.74 × 10\um{^{8}} Toffoli gates, or 2.87 × 10\um{^{8}} for an error split x ≥ 0.717; 2.24 times smaller 1-norm for \um{^{32}}Mg with SDPF-MU
    \item[Status] exact numerics
    \item[Score] 2.5\,/\,10: A tight result on a restricted class, or a narrow open question of one paper answered
    \item[Posted] 25 November 2026, \href{https://github.com/ssenge/LAIF/tree/main/laif/shell-model-qpe-costs/}{\nolinkurl{laif/shell-model-qpe-costs}}~\cite{laif}
  \end{description}

  \subsubsection{Shallower circuits for geometrically local Hamiltonian simulation}
  \InputIfFileExists{summaries/local-hamiltonian-simulation-depth.tex}{}{\noindent\fbox{\small Summary missing: \texttt{\detokenize{summaries/local-hamiltonian-simulation-depth.tex}}}\par}
  \begin{description}[leftmargin=7.6em,style=sameline,font=\normalfont\bfseries,itemsep=2pt]
    \item[Problem] Circuit depth for e\textsuperscript{−iHT}, geometrically local H on a D-dimensional lattice, n qubits, error ε, m = log(nT/ε), nearest-neighbour gates
    \item[Previous state] O(Tm) depth and O(nTm) gates \cite{r387}, improving O(T m\textsuperscript{D}) \cite{r388}; lower bound Ω(min\{ℓ\textsubscript{s}ys, T + m′/log(e + m′/T)\}) with m′ = log(n/ε) \cite{r387}
    \item[Our result] Depth O\textsubscript{p}(T · m\textsuperscript{(D+1)/(p+1)} (log m)\textsuperscript{1+D/(p+1)} + m log m) and n times as many gates for every even p > D, so O(T m\textsuperscript{δ′} + m log m) for every δ′ > 0, on lattices of side Ω(m log m); blocks of side Θ(m log m) with the longest step time their control distribution allows, using the corrected product formula of \cite{r387} with many steps per block
    \item[Status] Claim; parameter arithmetic in Lean
    \item[Score] 4\,/\,10: A clear improvement over the best known bound or algorithm in an active area
    \item[Posted] 26 November 2026, \href{https://github.com/ssenge/LAIF/tree/main/laif/local-hamiltonian-simulation-depth/}{\nolinkurl{laif/local-hamiltonian-simulation-depth}}~\cite{laif}
  \end{description}

  \subsubsection{Constants in the sample complexity of wave matrix Lindbladization}
  \InputIfFileExists{summaries/wml-sample-constants.tex}{}{\noindent\fbox{\small Summary missing: \texttt{\detokenize{summaries/wml-sample-constants.tex}}}\par}
  \begin{description}[leftmargin=7.6em,style=sameline,font=\normalfont\bfseries,itemsep=2pt]
    \item[Problem] Sample complexity of wave matrix Lindbladization for one jump operator on d levels, normalized diamond distance
    \item[Previous state] copies at most (2d+3)/8 · t\um{^{2}}/ε, at least d/32 · t\um{^{2}}/ε for the worst operator [362, Theorems 3 and 10]
    \item[Our result] one-step leading constant between (2d−3)/4 and d/2 + 1; copies at most (d/2 + e\textsuperscript{1/d}) t\um{^{2}}/ε and at least (d−1)/4 · t\um{^{2}}/ε for every t, the same lower bound as n → ∞ for every regular memoryless protocol with a bounded number of fresh copies per step and comparable step sizes; every channel that uses one copy has error at least (d−1)/4 · t\um{^{2}} − O(t\um{^{3}}); every protocol, with any number of copies and joint processing, needs at least (d−1)/4 · (1 − O(dt)) · t\um{^{2}}/ε copies for t ≤ c/d, and at least (d−1)/4 · (1 − O(t)) · t\um{^{2}}/ε for every t ≤ c in the high-accuracy regime ε ≤ t\um{^{2}}/(C d log(2d/t)); for d ≥ 3, every protocol needs at least (d−2)(1 − e\textsuperscript{−t})\um{^{2}}/(32ε) copies for ε ≤ (1 − e\textsuperscript{−t})/8, hence at least 0.0124 (d−2) t\um{^{2}}/ε for t ≤ 1 and ε ≤ 0.079 t; a new one-copy step needs at most ((d+1)/4 + 1/d) t\um{^{2}}/ε + 2t copies for ε ≤ t (leading constant (d−1)/4 for d ≤ 5 numerically), so in the high-accuracy regime the optimal constant lies between (d−1)/4 and (d+1)/4 + 1/d; for rank-one jump operators and d ≥ 3 the optimal constant is exactly (d−1)/4; with K jump operators, each with its own program states, for d ≥ 3 K\um{^{2}} (d−1)/4 · t\um{^{2}}/ε copies suffice and are optimal over rank-one operators as t → 0 and ε/t → 0, and K((d+1)/4 + 1/d) t\um{^{2}}/ε suffice when the L\textsubscript{k}†L\textsubscript{k} have orthogonal supports; an operator with error above the bound of [362, Lemma 4] for d ≥ 5 hints at a possible gap in [362, Eq. (40)]
    \item[Status] Claim, exact numerics, Lean for the scalar steps of the conjugation bound, the WML upper bound and the one-copy step
    \item[Score] 4.5\,/\,10: A clear improvement over the best known bound or algorithm in an active area
    \item[Posted] 26 November 2026, \href{https://github.com/ssenge/LAIF/tree/main/laif/wml-sample-constants/}{\nolinkurl{laif/wml-sample-constants}}~\cite{laif}
  \end{description}

  \subsubsection{The leading constant of density matrix exponentiation}
  \InputIfFileExists{summaries/dme-sample-constant.tex}{}{\noindent\fbox{\small Summary missing: \texttt{\detokenize{summaries/dme-sample-constant.tex}}}\par}
  \begin{description}[leftmargin=7.6em,style=sameline,font=\normalfont\bfseries,itemsep=2pt]
    \item[Problem] Copies for sample-based Hamiltonian simulation (density matrix exponentiation) of e\textsuperscript{−itσ} on d levels, normalized diamond distance
    \item[Previous state] at most 4t\um{^{2}}/ε by density matrix exponentiation, at least 0.032 t\um{^{2}}/ε for every protocol and ε < min\{9t/(100π), 1/10\} [381, Corollary 3 and Theorem 5]
    \item[Our result] density matrix exponentiation needs at most ⌈t\um{^{2}}/ε + 3t⌉ copies for every ε; every protocol with a fixed number of copies, with any joint processing, needs at least (1 − 10t)\um{^{2}} t\um{^{2}}/ε for t ≤ 1/10 and every ε (above the previous bound for t < 0.082); as t → 0 the leading constant is exactly 1 for every d, also for controlled-e\textsuperscript{−itσ}
    \item[Status] Claim, exact numerics, Lean for the scalar steps
    \item[Score] 3\,/\,10: A new bound or a faster algorithm for a stated open problem in a niche
    \item[Posted] 26 November 2026, \href{https://github.com/ssenge/LAIF/tree/main/laif/dme-sample-constant/}{\nolinkurl{laif/dme-sample-constant}}~\cite{laif}
  \end{description}

  \subsubsection{Ancilla-free product formulae for time-dependent Hamiltonians}
  \InputIfFileExists{summaries/time-dependent-polygon-product-formula.tex}{}{\noindent\fbox{\small Summary missing: \texttt{\detokenize{summaries/time-dependent-polygon-product-formula.tex}}}\par}
  \begin{description}[leftmargin=7.6em,style=sameline,font=\normalfont\bfseries,itemsep=2pt]
    \item[Problem] Number of exponentials e\textsuperscript{−iθH\textsubscript{a}(t′)} of an ancilla-free product formula for the time-ordered evolution of an analytic time-dependent H(t) = Σ\textsubscript{a} H\textsubscript{a}(t) over time T, error ε, with ‖∂\textsubscript{t}\textsuperscript{k} H\textsubscript{a}‖ ≤ k!Λ\textsuperscript{k} and fixed m
    \item[Previous state] T·e\textsuperscript{O(√log(T/ε))} with time-ordered Suzuki decompositions (implied by \cite{r415}); O(T log\textsuperscript{4/3+o(1)}(T/ε)) for constant H \cite{r414}; polylogarithmic or optimal cost with ancilla qubits and block encodings \cite{r416,r417}
    \item[Our result] O([(1 + TΛ)ℓ\um{^{2}} + Tℓ\textsuperscript{4/3}] log\um{^{2}} ℓ) with ℓ = log((1 + T(Λ + 1))/ε), no ancilla qubits: the polygon product of \cite{r414} with Strang stages frozen at the midpoints of the auxiliary time steps
    \item[Status] Claim, order checked numerically
    \item[Score] 3\,/\,10: A new bound or a faster algorithm for a stated open problem in a niche
    \item[Posted] 30 November 2026, \href{https://github.com/ssenge/LAIF/tree/main/laif/time-dependent-polygon-product-formula/}{\nolinkurl{laif/time-dependent-polygon-product-formula}}~\cite{laif}
  \end{description}

  \subsubsection{Ancilla-free simulation of time-dependent local Hamiltonians at polylogarithmic depth}
  \InputIfFileExists{summaries/time-dependent-polygon-product-formula-2.tex}{}{\noindent\fbox{\small Summary missing: \texttt{\detokenize{summaries/time-dependent-polygon-product-formula-2.tex}}}\par}
  \begin{description}[leftmargin=7.6em,style=sameline,font=\normalfont\bfseries,itemsep=2pt]
    \item[Problem] Depth of an ancilla-free product formula for the time-ordered evolution of a time-dependent k-local Hamiltonian H(t) = Σ\textsubscript{a} H\textsubscript{a}(t) on N sites of finite dimension, each H\textsubscript{a}(t) a sum of commuting terms on disjoint supports, analytic within distance ω of [0, T] with local strength h\_*, error ε
    \item[Previous state] depth O(T polylog(NT/ε)) with O(1) ancilla qubits per qubit for geometrically local lattices \cite{r422}; T·(NT/ε)\textsuperscript{o(1)} without ancilla qubits (implied by \cite{r422} and \cite{r415})
    \item[Our result] depth O\textsubscript{m}((1 + T[ω\um{^{-1}} + k\um{^{2}}h\_*]) q\um{^{2}} log\um{^{2}} q) with q = Θ(log(N(1 + T(ω\um{^{-1}} + k\um{^{2}}h\_*))/ε)), i.e. T log\textsuperscript{2+o(1)}(NT/ε) for fixed m, k, ω, h\_*, no ancilla qubits, no geometric locality needed, exponent independent of the lattice dimension; commutator bound of \cite{r423}
    \item[Status] Claim, error scaling checked numerically on chains up to 64 sites
    \item[Score] 3\,/\,10: A new bound or a faster algorithm for a stated open problem in a niche
    \item[Posted] 30 November 2026, \href{https://github.com/ssenge/LAIF/tree/main/laif/time-dependent-polygon-product-formula/}{\nolinkurl{laif/time-dependent-polygon-product-formula}}~\cite{laif}
  \end{description}

\subsection{Quantum algorithms, algebraic problems}

This subsection holds the 6 results in this field posted in November 2026.

  \subsubsection{Quantum reconstruction of quadrics from their quadratic character}
  \InputIfFileExists{summaries/legendre-quadratic-reconstruction.tex}{}{\noindent\fbox{\small Summary missing: \texttt{\detokenize{summaries/legendre-quadratic-reconstruction.tex}}}\par}
  \begin{description}[leftmargin=7.6em,style=sameline,font=\normalfont\bfseries,itemsep=2pt]
    \item[Problem] Recover a quadratic polynomial in n ≥ 2 variables over F\textsubscript{q} (nondegenerate quadratic part and homogenization, coefficients unknown) from its quadratic character values, up to a square factor, superposition oracle
    \item[Previous state] O(n\um{^{2}}) quantum queries without an efficient algorithm; classical Õ(n\um{^{2}}√q) and quantum Õ(n\um{^{2}} q\textsuperscript{1/3}) by collision search on lines
    \item[Our result] O(n\um{^{2}} + log(1/δ)) queries and poly(n, log q, log(1/δ)) time, via an exact two-term Fourier formula in even dimension
    \item[Status] Claim; Gauss sums, Fourier formula (diagonal A) and line lemmas in Lean; simulation
    \item[Score] 3.5\,/\,10: A new bound or a faster algorithm for a stated open problem in a niche
    \item[Posted] 6 November 2026, \href{https://github.com/ssenge/LAIF/tree/main/laif/legendre-quadratic-reconstruction/}{\nolinkurl{laif/legendre-quadratic-reconstruction}}~\cite{laif}
  \end{description}

  \subsubsection{Hidden quadratics behind the Legendre symbol via dihedral hidden subgroups}
  \InputIfFileExists{summaries/legendre-quadratic-reconstruction-2.tex}{}{\noindent\fbox{\small Summary missing: \texttt{\detokenize{summaries/legendre-quadratic-reconstruction-2.tex}}}\par}
  \begin{description}[leftmargin=7.6em,style=sameline,font=\normalfont\bfseries,itemsep=2pt]
    \item[Problem] Reconstruct a monic squarefree quadratic over F\textsubscript{p} from its Legendre symbol values, superposition oracle
    \item[Previous state] O(1) quantum queries without an efficient algorithm; quantum time about p with classical queries; classical Õ(√p) and quantum Õ(p\textsuperscript{1/3}) by collision search
    \item[Our result] Time and queries 2\textsuperscript{O(√log p)}, via a reduction to the dihedral hidden subgroup problem; the constant term alone (any known h, any finite field and character) with one query in polynomial time
    \item[Status] Claim; amplitude identity, success probability per branch, hidden shift identity and injectivity union bound in Lean; simulation
    \item[Score] 3\,/\,10: A new bound or a faster algorithm for a stated open problem in a niche
    \item[Posted] 6 November 2026, \href{https://github.com/ssenge/LAIF/tree/main/laif/legendre-quadratic-reconstruction/}{\nolinkurl{laif/legendre-quadratic-reconstruction}}~\cite{laif}
  \end{description}

  \subsubsection{Multidimensional quantum factoring with one logarithmic factor less}
  \InputIfFileExists{summaries/multidimensional-factoring-log-factor.tex}{}{\noindent\fbox{\small Summary missing: \texttt{\detokenize{summaries/multidimensional-factoring-log-factor.tex}}}\par}
  \begin{description}[leftmargin=7.6em,style=sameline,font=\normalfont\bfseries,itemsep=2pt]
    \item[Problem] Factoring and discrete logarithms modulo N ≤ 2\textsuperscript{n} with the multidimensional quantum algorithm (O(√n) circuit calls)
    \item[Previous state] O(n\textsuperscript{3/2} log\um{^{3}} n) gates and O(n log\um{^{3}} n) qubits \cite{r288}, with O(n log\um{^{2}} n) qubits stated in [288, Remark 1.3]
    \item[Our result] O(n\textsuperscript{3/2} log\um{^{2}} n) gates and O(n log\um{^{2}} n) qubits, with random primes up to e\textsuperscript{21d}, d = ⌈√(log N)⌉, using the zero-free half plane Re s > 1/2 of all character L-functions, proved in Lean in \cite{r289}; the saving is noted in [288, Section 1.4]
    \item[Status] Claim, assuming the zero-free half plane Re s > 1/2 of all character L-functions, proved in Lean in \cite{r289}; inequalities checked by script
    \item[Score] 1\,/\,10: A corollary of known results, a certified known optimum, or a classical baseline that matches or beats a published claim
    \item[Posted] 23 November 2026, \href{https://github.com/ssenge/LAIF/tree/main/laif/multidimensional-factoring-log-factor/}{\nolinkurl{laif/multidimensional-factoring-log-factor}}~\cite{laif}
  \end{description}

  \subsubsection{Deterministic primality testing and splitting with small bases}
  \InputIfFileExists{summaries/deterministic-small-bases.tex}{}{\noindent\fbox{\small Summary missing: \texttt{\detokenize{summaries/deterministic-small-bases.tex}}}\par}
  \begin{description}[leftmargin=7.6em,style=sameline,font=\normalfont\bfseries,itemsep=2pt]
    \item[Problem] Deterministic primality, splitting N from a multiple of the exponent of (Z/NZ)\textasciicircum{}×, and r-th power nonresidues modulo p
    \item[Previous state] Õ(log\um{^{6}} n) deterministic primality \cite{r325}
    \item[Our result] strong probable prime test with bases a ≤ B(n) = O(log\um{^{2}} n): Õ(log\um{^{4}} n); splitting and nonresidues below B, implied by \cite{r323,r324} and \cite{r289}; Lean proof of the algebraic reduction from the bound on small non-members of proper subgroups
    \item[Status] Lean, assuming the bound of \cite{r323} as a stated hypothesis; costs: Claim
    \item[Score] 1\,/\,10: A corollary of known results, a certified known optimum, or a classical baseline that matches or beats a published claim
    \item[Posted] 25 November 2026, \href{https://github.com/ssenge/LAIF/tree/main/laif/deterministic-small-bases/}{\nolinkurl{laif/deterministic-small-bases}}~\cite{laif}
  \end{description}

  \subsubsection{A randomized classical algorithm for exponential congruences}
  \InputIfFileExists{summaries/exponential-congruences.tex}{}{\noindent\fbox{\small Summary missing: \texttt{\detokenize{summaries/exponential-congruences.tex}}}\par}
  \begin{description}[leftmargin=7.6em,style=sameline,font=\normalfont\bfseries,itemsep=2pt]
    \item[Problem] Solving a f\textsuperscript{x} + b g\textsuperscript{y} = c over F\textsubscript{q} classically (f, g of orders s ≥ t, st ≥ C q\textsuperscript{3/2} log q)
    \item[Previous state] deterministic min\{(st)\textsuperscript{1/2}, q\textsuperscript{3/4}\} (log q)\textsuperscript{O(1)} \cite{r346}; quantum q\textsuperscript{1/2} (st)\textsuperscript{−1/4} (log q)\textsuperscript{O(1)} [345, Theorem 4]; a sixth-power gap at s, t ≈ q\textsuperscript{3/4} listed in [299, Section 2.5]
    \item[Our result] a Las Vegas classical algorithm in (q/s) · q\textsuperscript{o(1)} time with subexponential discrete logarithms reduces the gap in [299, Section 2.5] to quadratic in the large-order regime (q\textsuperscript{1/4+o(1)} against q\textsuperscript{1/8}); \cite{r345} notes that probabilistic algorithms do not seem to help in general
    \item[Status] Claim; checked by script on prime fields
    \item[Score] 1\,/\,10: A corollary of known results, a certified known optimum, or a classical baseline that matches or beats a published claim
    \item[Posted] 25 November 2026, \href{https://github.com/ssenge/LAIF/tree/main/laif/exponential-congruences/}{\nolinkurl{laif/exponential-congruences}}~\cite{laif}
  \end{description}

  \subsubsection{Hidden subgroups of the unitriangular group \texorpdfstring{$U_4(\mathbb F_p)$}{U4(Fp)} in time \texorpdfstring{$\tilde O(\sqrt p)$}{O(sqrt p)}}
  \InputIfFileExists{summaries/quantum-hsp-unitriangular.tex}{}{\noindent\fbox{\small Summary missing: \texttt{\detokenize{summaries/quantum-hsp-unitriangular.tex}}}\par}
  \begin{description}[leftmargin=7.6em,style=sameline,font=\normalfont\bfseries,itemsep=2pt]
    \item[Problem] Hidden subgroup problem over the unitriangular group U\um{_{4}}(F\textsubscript{p}) (order p\um{^{6}}, nilpotency class 3), p prime, large; time
    \item[Previous state] Efficient only for bounded p \cite{r391}; Õ(p\textsuperscript{5/3}) for large p with quantum random access memory, implied by the reduction of \cite{r389} with quantum collision finding \cite{r392}
    \item[Our result] Õ(√p) time, no quantum random access memory, by amplitude amplification \cite{r250} over the direction of the hidden subgroup's image in U\um{_{4}}/K ≅ F\textsubscript{p}\um{^{2}}, with the F\textsubscript{p}\um{^{4}} ⋊ Z\textsubscript{p} algorithm of \cite{r390} for each direction after a diagonal automorphism
    \item[Status] Claim; Lemmas 2 and 3 in Lean; group-theoretic steps checked by brute force for p = 5, 7
    \item[Score] 2.5\,/\,10: A tight result on a restricted class, or a narrow open question of one paper answered
    \item[Posted] 26 November 2026, \href{https://github.com/ssenge/LAIF/tree/main/laif/quantum-hsp-unitriangular/}{\nolinkurl{laif/quantum-hsp-unitriangular}}~\cite{laif}
  \end{description}

\subsection{Quantum algorithms, amplitude estimation}

This subsection holds the 5 results in this field posted in November 2026.

  \subsubsection{Certified constants for amplitude estimation without phase estimation}
  \InputIfFileExists{summaries/amplitude-estimation-constants.tex}{}{\noindent\fbox{\small Summary missing: \texttt{\detokenize{summaries/amplitude-estimation-constants.tex}}}\par}
  \begin{description}[leftmargin=7.6em,style=sameline,font=\normalfont\bfseries,itemsep=2pt]
    \item[Problem] Worst-case applications of the Grover operator for amplitude estimation without phase estimation, |â − a| ≤ ε with probability 1 − α, ε ∈ \{10\um{^{-2}}, 10\um{^{-3}}, 10\um{^{-4}}\}, α from 0.1 to 10\um{^{-6}}
    \item[Previous state] (85.6 + 55.7 ln(1/α))/ε \cite{r64} and (50/ε) ln((2/α) log\um{_{2}}(π/(4ε))) \cite{r63}, e.g. 252/ε at α = 0.05; 77/ε to 88/ε at α = 0.05 only [63, Theorem 2]
    \item[Our result] A version with exact Clopper-Pearson intervals uses at most 14/ε to 67.4/ε over this range, 4.5 to 15 times fewer, e.g. 18.4/ε at ε = 10\um{^{-3}}, α = 0.05
    \item[Status] Numerical certificate in double precision with safety margins, with simulation
    \item[Score] 2\,/\,10: A tight result on a restricted class, or a narrow open question of one paper answered
    \item[Posted] 6 November 2026, \href{https://github.com/ssenge/LAIF/tree/main/laif/amplitude-estimation-constants/}{\nolinkurl{laif/amplitude-estimation-constants}}~\cite{laif}
  \end{description}

  \subsubsection{Break-even clock rates for quantum derivative pricing against quasi-Monte Carlo}
  \InputIfFileExists{summaries/monte-carlo-pricing-break-even.tex}{}{\noindent\fbox{\small Summary missing: \texttt{\detokenize{summaries/monte-carlo-pricing-break-even.tex}}}\par}
  \begin{description}[leftmargin=7.6em,style=sameline,font=\normalfont\bfseries,itemsep=2pt]
    \item[Problem] Monte Carlo pricing of a basket autocallable (3 underlyings, 20 dates, knock-in put) by amplitude estimation against randomized quasi-Monte Carlo at matched accuracy
    \item[Previous state] break-even logical T rate about 10 MHz against a 5 to 10 s classical run \cite{r137}
    \item[Our result] break-even logical T rate about 6 GHz at normalized error 2 · 10\um{^{-3}} and 1 GHz at 10\um{^{-4}}, against about 10 MHz stated for a 5 to 10 s classical run \cite{r137}; RQMC error exponents 0.54 to 0.64 on discontinuous payoffs
    \item[Status] Numerical
    \item[Score] 1\,/\,10: A corollary of known results, a certified known optimum, or a classical baseline that matches or beats a published claim
    \item[Posted] 12 November 2026, \href{https://github.com/ssenge/LAIF/tree/main/laif/monte-carlo-pricing-break-even/}{\nolinkurl{laif/monte-carlo-pricing-break-even}}~\cite{laif}
  \end{description}

  \subsubsection{Certified constants for quantum mean estimation with bounded variance}
  \InputIfFileExists{summaries/quantum-mean-estimation-constants.tex}{}{\noindent\fbox{\small Summary missing: \texttt{\detokenize{summaries/quantum-mean-estimation-constants.tex}}}\par}
  \begin{description}[leftmargin=7.6em,style=sameline,font=\normalfont\bfseries,itemsep=2pt]
    \item[Problem] Quantum mean estimation with variance at most σ\um{^{2}}, additive error ε, confidence 1 − δ, worst case over all distributions
    \item[Previous state] O((σ/ε) log(1/δ)) with no explicit constant \cite{r115}
    \item[Our result] certified worst-case calls to the code of y: 7374 σ/ε at σ/ε = 1000 and δ = 0.05, from 3053 σ/ε at σ/ε = 10 (table for σ/ε from 10 to 1000, δ = 0.05 and 0.01); O((σ/ε) log(1/δ)) with the constant not stated before \cite{r115}
    \item[Status] Numerical certificate in double precision with safety margins
    \item[Score] 1.5\,/\,10: A corollary of known results, a certified known optimum, or a classical baseline that matches or beats a published claim
    \item[Posted] 12 November 2026, \href{https://github.com/ssenge/LAIF/tree/main/laif/quantum-mean-estimation-constants/}{\nolinkurl{laif/quantum-mean-estimation-constants}}~\cite{laif}
  \end{description}

  \subsubsection{Closed-form credit valuation adjustment of a quantum benchmark instance}
  \InputIfFileExists{summaries/cva-closed-form-baseline.tex}{}{\noindent\fbox{\small Summary missing: \texttt{\detokenize{summaries/cva-closed-form-baseline.tex}}}\par}
  \begin{description}[leftmargin=7.6em,style=sameline,font=\normalfont\bfseries,itemsep=2pt]
    \item[Problem] Credit valuation adjustment of a European call on geometric Brownian motion, the instance of a quantum amplitude-estimation runtime estimate \cite{r171} with break-even against Monte Carlo at 0.0067\% relative error
    \item[Previous state] Monte Carlo CVA 5.599 · 10\um{^{-5}}, amplitude-estimation break-even at 0.0067\% relative error \cite{r171}
    \item[Our result] the expected exposures of the instance in \cite{r171} have a closed form, so its CVA is a sum of four Black-type terms, exact at any accuracy; 5.536 · 10\um{^{-5}} with flat rate and hazard inputs, against the Monte Carlo value 5.599 · 10\um{^{-5}} of \cite{r171}; numerical, with a Monte Carlo check
    \item[Status] Numerical; closed form with a Monte Carlo check
    \item[Score] 1\,/\,10: A corollary of known results, a certified known optimum, or a classical baseline that matches or beats a published claim
    \item[Posted] 18 November 2026, \href{https://github.com/ssenge/LAIF/tree/main/laif/cva-closed-form-baseline/}{\nolinkurl{laif/cva-closed-form-baseline}}~\cite{laif}
  \end{description}

  \subsubsection{Tight quantum counting with coin oracles, without a logarithmic factor}
  \InputIfFileExists{summaries/bernoulli-counting.tex}{}{\noindent\fbox{\small Summary missing: \texttt{\detokenize{summaries/bernoulli-counting.tex}}}\par}
  \begin{description}[leftmargin=7.6em,style=sameline,font=\normalfont\bfseries,itemsep=2pt]
    \item[Problem] Quantum counting with coin oracles: estimate the fraction ρ of coins with bias at least 1/2 + Δ to within ±ε \cite{r309}
    \item[Previous state] Õ(√ρ/(Δε) + 1/(Δ√ε)) · log(1/δ) queries, lower bound Ω(√ρ/(Δε)); removal of the logarithmic factor asked in \cite{r309}
    \item[Our result] Θ(√ρ*/(Δε) + 1/(Δ√ε)) queries at success 2/3, with ρ* = min(ρ, 1 − ρ), tight for every ρ; from log-free composition and geometric refinement
    \item[Status] Lean for the error bounds and the refinement cost; the composition and the lower bound are a Claim
    \item[Score] 2.5\,/\,10: A tight result on a restricted class, or a narrow open question of one paper answered
    \item[Posted] 25 November 2026, \href{https://github.com/ssenge/LAIF/tree/main/laif/bernoulli-counting/}{\nolinkurl{laif/bernoulli-counting}}~\cite{laif}
  \end{description}

\subsection{Quantum algorithms, classical dynamics}

This subsection holds the one result in this field posted in November 2026.

  \subsubsection{How far quantum hardness reaches in damped oscillator networks}
  \InputIfFileExists{summaries/damped-oscillator-networks.tex}{}{\noindent\fbox{\small Summary missing: \texttt{\detokenize{summaries/damped-oscillator-networks.tex}}}\par}
  \begin{description}[leftmargin=7.6em,style=sameline,font=\normalfont\bfseries,itemsep=2pt]
    \item[Problem] Hardness of simulating uniformly damped coupled oscillators
    \item[Previous state] Exponential separation without damping; BQP-hard for damping times time at most an inverse polynomial
    \item[Our result] Exact reduction by walls: hardness of kinetic energies up to γt = Θ(log n) on gapped or walled instances; kinetic energy at most 4E\um{_{0}}/(γt) in every network
    \item[Status] Claim; reduction identity and scalar mode bounds in Lean; simulation on glued trees
    \item[Score] 3\,/\,10: A new bound or a faster algorithm for a stated open problem in a niche
    \item[Posted] 6 November 2026, \href{https://github.com/ssenge/LAIF/tree/main/laif/damped-oscillator-networks/}{\nolinkurl{laif/damped-oscillator-networks}}~\cite{laif}
  \end{description}

\subsection{Quantum algorithms, sample-based linear systems}

This subsection holds the one result in this field posted in November 2026.

  \subsubsection{Copy complexity of sample-based linear systems}
  \InputIfFileExists{summaries/sample-based-linear-systems.tex}{}{\noindent\fbox{\small Summary missing: \texttt{\detokenize{summaries/sample-based-linear-systems.tex}}}\par}
  \begin{description}[leftmargin=7.6em,style=sameline,font=\normalfont\bfseries,itemsep=2pt]
    \item[Problem] Copies of an unknown density matrix σ (eigenvalues in [λ\textsubscript{m}in, λ\textsubscript{m}ax], κ = λ\textsubscript{m}ax/λ\textsubscript{m}in) needed to prepare σ\textsuperscript{−1}|b⟩ for a known |b⟩ to infidelity δ, any protocol
    \item[Previous state] density matrix exponentiation \cite{r381} as input to linear system solvers, Krylov sampling \cite{r413}; to our knowledge no lower bound stated
    \item[Our result] every protocol needs n ≥ 0.0154/(λ\textsubscript{m}in δ) copies in every dimension (κ ≥ 3, δ ≤ 0.0075), and n ≥ 0.0102·λ\textsubscript{m}ax/(λ\textsubscript{m}in\um{^{2}} δ) when the class admits a block of dimension above κ; a deterministic protocol (tomography, then weak one-copy exchange steps) needs only 6⌈0.85/(λ\textsubscript{m}in δ)⌉ copies for qubits when δ ≤ 6.98·10\um{^{-4}} λ\textsubscript{m}in\um{^{2}}, so the qubit copy complexity is Θ(1/(λ\textsubscript{m}in δ)) there, and δ ≤ 6(d − 1)/(λ\textsubscript{m}in n) in fixed dimension d for n ≥ 8000d\um{^{5}}/λ\textsubscript{m}in\um{^{3}}; for qubits with λ\textsubscript{m}in ≤ 0.1, every protocol needs n ≥ (0.107/λ\textsubscript{m}in\um{^{2}})·ln(1/(11.66δ)), and a collective protocol needs only 80/(λ\textsubscript{m}in δ) + 145 ln(1/δ)/λ\textsubscript{m}in\um{^{2}} copies, so the qubit copy complexity is Θ(1/(λ\textsubscript{m}in δ) + ln(1/δ)/λ\textsubscript{m}in\um{^{2}}) for λ\textsubscript{m}in ≤ 1/4, δ ≤ 0.0075
    \item[Status] Claim, exact simulations and exact-fraction checks
    \item[Score] 3.5\,/\,10: A new bound or a faster algorithm for a stated open problem in a niche
    \item[Posted] 30 November 2026, \href{https://github.com/ssenge/LAIF/tree/main/laif/sample-based-linear-systems/}{\nolinkurl{laif/sample-based-linear-systems}}~\cite{laif}
  \end{description}

\subsection{Quantum algorithms, search}

This subsection holds the 9 results in this field posted in November 2026.

  \subsubsection{Smaller constants for Grover search with unknown solution count}
  \InputIfFileExists{summaries/grover-search-constants.tex}{}{\noindent\fbox{\small Summary missing: \texttt{\detokenize{summaries/grover-search-constants.tex}}}\par}
  \begin{description}[leftmargin=7.6em,style=sameline,font=\normalfont\bfseries,itemsep=2pt]
    \item[Problem] Expected oracle queries of Grover search with an unknown number t of marked items among N, checks included, and of quantum minimum finding
    \item[Previous state] 9/4·√(N/t) as t/N → 0 \cite{r65} and 3.07·√(N/t) for t < N/4 \cite{r66}, proved; about 1.32·√(N/t), numerical \cite{r67}; minimum finding about 4.19·√N, implied by \cite{r66}
    \item[Our result] A schedule with a random geometric offset needs at most 1.1341·√(N/t) as t/N → 0, 1.1676·√(N/t) for every t ≤ N/4, and gives minimum finding in at most 2.1094·√N as N → ∞
    \item[Status] Numerical certificate in double precision with safety margins, for every N and t, with simulation
    \item[Score] 2.5\,/\,10: A tight result on a restricted class, or a narrow open question of one paper answered
    \item[Posted] 7 November 2026, \href{https://github.com/ssenge/LAIF/tree/main/laif/grover-search-constants/}{\nolinkurl{laif/grover-search-constants}}~\cite{laif}
  \end{description}

  \subsubsection{A quantum lower bound for estimating expectiminimax trees}
  \InputIfFileExists{summaries/expectiminimax-lower-bound.tex}{}{\noindent\fbox{\small Summary missing: \texttt{\detokenize{summaries/expectiminimax-lower-bound.tex}}}\par}
  \begin{description}[leftmargin=7.6em,style=sameline,font=\normalfont\bfseries,itemsep=2pt]
    \item[Problem] Quantum estimation of the value of an expectiminimax tree (depth D = 2m, fan-in deg, leaf values in [0, 1]) to root mean square error ε, leaf queries; upper bound O(K\textsuperscript{D} deg\textsuperscript{m/2} ε\textsuperscript{−1} D\textsuperscript{4D} log\textsuperscript{4D}(deg/ε)) \cite{r225}
    \item[Previous state] Ω(max\{deg\textsuperscript{m/2}, 1/ε\}), and Ω(deg\textsuperscript{(m − m\um{_{2}})/2}/ε) with m\um{_{2}} = ⌈log\textsubscript{d}eg(1/(4ε))⌉ for m\um{_{2}} ≤ m − 1 \cite{r225}
    \item[Our result] Ω(deg\textsuperscript{m/2}/(2\textsuperscript{a} ε)) for every m ≥ 1 and deg\textsuperscript{−m}/4 ≤ ε ≤ 1/8, a = ⌈log\textsubscript{d}eg(1/(4ε))⌉, so Ω(deg\textsuperscript{m/2}/ε) for 1/(4 deg) ≤ ε ≤ 1/8; new for a = m (in particular m = 1), where \cite{r225} gives no product bound; for a ≤ m − 1 larger than \cite{r225} when deg > 4, while for deg ≤ 4 and a ≥ 2 the bound of \cite{r225} is the larger one; for constant depth tight up to polylogarithmic factors, in general up to the D-dependent factors of both bounds. Exact-weight promise at chance nodes and the composition lemma for partial functions \cite{r226}, with \cite{r227,r228,r229}
    \item[Status] Claim; Lemma 1 and the parameter arithmetic in Lean; checked by script
    \item[Score] 2\,/\,10: A tight result on a restricted class, or a narrow open question of one paper answered
    \item[Posted] 21 November 2026, \href{https://github.com/ssenge/LAIF/tree/main/laif/expectiminimax-lower-bound/}{\nolinkurl{laif/expectiminimax-lower-bound}}~\cite{laif}
  \end{description}

  \subsubsection{Break-even clock rates for quantum branch and bound on QOBLIB}
  \InputIfFileExists{summaries/branch-and-bound-break-even.tex}{}{\noindent\fbox{\small Summary missing: \texttt{\detokenize{summaries/branch-and-bound-break-even.tex}}}\par}
  \begin{description}[leftmargin=7.6em,style=sameline,font=\normalfont\bfseries,itemsep=2pt]
    \item[Problem] Quantum branch and bound (backtracking walk on the solver tree) on 17 QOBLIB instances of market split, independent set, network design and topology design \cite{r256}
    \item[Previous state] no break-even computed on measured solver trees; quadratic speedups need at least hours of runtime to pay at about 170 µs per Toffoli \cite{r257}
    \item[Our result] break-even logical clock rates 7.1 · 10\um{^{7}} to 1.6 · 10\um{^{11}} Hz on SCIP trees against the faster of SCIP and CP-SAT on one laptop core, more than four orders of magnitude above one Toffoli factory of \cite{r257}
    \item[Status] Numerical; lower-bound cost model
    \item[Score] 1\,/\,10: A corollary of known results, a certified known optimum, or a classical baseline that matches or beats a published claim
    \item[Posted] 22 November 2026, \href{https://github.com/ssenge/LAIF/tree/main/laif/branch-and-bound-break-even/}{\nolinkurl{laif/branch-and-bound-break-even}}~\cite{laif}
  \end{description}

  \subsubsection{Cost of quantum associative retrieval against a classical baseline}
  \InputIfFileExists{summaries/quantum-associative-retrieval-cost.tex}{}{\noindent\fbox{\small Summary missing: \texttt{\detokenize{summaries/quantum-associative-retrieval-cost.tex}}}\par}
  \begin{description}[leftmargin=7.6em,style=sameline,font=\normalfont\bfseries,itemsep=2pt]
    \item[Problem] Associative retrieval of the nearest of p = n\textsuperscript{k} stored n-bit patterns, quantum algorithm of \cite{r287} with b distance-dependent rotations and amplitude amplification; stated in \cite{r287} as an exponential complexity advantage over brute force O(pn), with pattern-dependent hardware built in advance
    \item[Previous state] brute force O(pn) \cite{r287}; quantum cost O(nb)2\textasciicircum{}(b/2) with b = B log n, B/2 < k < B [287, eqs. (17), (34)]
    \item[Our result] from the formulas of \cite{r287}, success probability 1 − η forces at least n b √((1 − η)p) sequential steps, so the gain over O(pn) is at most √(p/(1 − η))/b, polynomial for p = n\textsuperscript{k}; under the same convention a static classical circuit of size O(pn) finds the nearest pattern in depth O(log n · log p); with O(np) gates per reflection the total gate count exceeds O(pn); possible gap in the stated exponential advantage
    \item[Status] Claim; cost formulas of \cite{r287} and the classical circuit checked by script
    \item[Score] 1\,/\,10: A corollary of known results, a certified known optimum, or a classical baseline that matches or beats a published claim
    \item[Posted] 22 November 2026, \href{https://github.com/ssenge/LAIF/tree/main/laif/quantum-associative-retrieval-cost/}{\nolinkurl{laif/quantum-associative-retrieval-cost}}~\cite{laif}
  \end{description}

  \subsubsection{Short-path search for independent sets against classical listing}
  \InputIfFileExists{summaries/short-path-independent-sets.tex}{}{\noindent\fbox{\small Summary missing: \texttt{\detokenize{summaries/short-path-independent-sets.tex}}}\par}
  \begin{description}[leftmargin=7.6em,style=sameline,font=\normalfont\bfseries,itemsep=2pt]
    \item[Problem] Maximum independent set on random d-regular graphs: generalized short-path search against classical listing \cite{r298,r299}
    \item[Previous state] Short-path runtime O*(T\textasciicircum{}(1/2 − c)), T the samples of Markov chain search; stated as super-quadratic over all known algorithms at high degree \cite{r299}
    \item[Our result] Listing maximal independent sets takes e\textasciicircum{}(ψ(d)n) with high probability (1.0167\textsuperscript{n} at d = 1000); c < 0.049 on every graph in the runtime theorem of \cite{r298}; listing within the square of the short-path bound, numerically for every d in [76, 449] and sampled d up to 10\um{^{7}}, and for every large d assuming the asymptotic independence ratio; on every graph, search at fugacity ≤ 1 needs at least i(G)/|X*| samples
    \item[Status] Lean (every-graph bound); Claim; numerical exponents
    \item[Score] 2\,/\,10: A tight result on a restricted class, or a narrow open question of one paper answered
    \item[Posted] 24 November 2026, \href{https://github.com/ssenge/LAIF/tree/main/laif/short-path-independent-sets/}{\nolinkurl{laif/short-path-independent-sets}}~\cite{laif}
  \end{description}

  \subsubsection{An upper bound on the short-path gain for group relaxations}
  \InputIfFileExists{summaries/short-path-group-relaxation.tex}{}{\noindent\fbox{\small Summary missing: \texttt{\detokenize{summaries/short-path-group-relaxation.tex}}}\par}
  \begin{description}[leftmargin=7.6em,style=sameline,font=\normalfont\bfseries,itemsep=2pt]
    \item[Problem] Generalized short-path algorithm for group relaxations of integer programs, expander walk \cite{r303,r298}
    \item[Previous state] Gain α over quadratic stated constant for the expander walk [303, Theorem 11]
    \item[Our result] α < (1/8)(1 − η)(δ/(1 − p\um{_{0}})) M/(Γ\textsubscript{S} L) for every group walk; for the expander walk α ≤ (1/4)(1 + o(1)) M/(Γ L) = O(1/n) when M/Γ = O(1); hints at a possible gap in the proof of Theorem 11
    \item[Status] Lean for the core of Theorem 1; the rest is a Claim; exact checks on small instances
    \item[Score] 1.5\,/\,10: A corollary of known results, a certified known optimum, or a classical baseline that matches or beats a published claim
    \item[Posted] 24 November 2026, \href{https://github.com/ssenge/LAIF/tree/main/laif/short-path-group-relaxation/}{\nolinkurl{laif/short-path-group-relaxation}}~\cite{laif}
  \end{description}

  \subsubsection{The optimal constant of zero-error quantum search}
  \InputIfFileExists{summaries/zero-error-search-constant.tex}{}{\noindent\fbox{\small Summary missing: \texttt{\detokenize{summaries/zero-error-search-constant.tex}}}\par}
  \begin{description}[leftmargin=7.6em,style=sameline,font=\normalfont\bfseries,itemsep=2pt]
    \item[Problem] Zero-error search for one of k marked items (k known) among N with at most m parallel queries per round, expected number of rounds
    \item[Previous state] at most (1/2 + 1/π)·(π/4)√(N/(mk)) as N → ∞ for m = 1 \cite{r385} and for m, k powers of two up to 1024 \cite{r384}; at least (1/2)·(π/4)√N for m = k = 1, implied by \cite{r386}
    \item[Our result] Every zero-error algorithm needs at least (π/4 + 1/2 − θ)/(2θ\textsubscript{m}) rounds for one marked item, sin θ = 1/√N, sin θ\textsubscript{m} = √(m/N), and a parity encoding of the m registers reaches (1/2 + 1/π)·(π/4)√(N/(mk)), so the optimal constant is exactly 1/2 + 1/π for every m and k; exact optima for m = k = 1 up to N = 4096
    \item[Status] Claim, exact numerics, Lean for Lemmas 3 and 4 and the potential bound
    \item[Score] 3.5\,/\,10: A new bound or a faster algorithm for a stated open problem in a niche
    \item[Posted] 26 November 2026, \href{https://github.com/ssenge/LAIF/tree/main/laif/zero-error-search-constant/}{\nolinkurl{laif/zero-error-search-constant}}~\cite{laif}
  \end{description}

  \subsubsection{Quantum algorithm for Pigeonhole Equal Subset Sum}
  \InputIfFileExists{summaries/quantum-pigeonhole-equal-sums.tex}{}{\noindent\fbox{\small Summary missing: \texttt{\detokenize{summaries/quantum-pigeonhole-equal-sums.tex}}}\par}
  \begin{description}[leftmargin=7.6em,style=sameline,font=\normalfont\bfseries,itemsep=2pt]
    \item[Problem] Pigeonhole Equal Subset Sum on n positive integers with sum below 2\textsuperscript{n} − 1 (two different subsets with equal sums), worst case, quantum time
    \item[Previous state] classical O*(2\textsuperscript{n/3}) \cite{r382}; quantum O*(2\textsuperscript{2n/5}) with quantum random access to quantum memory \cite{r383}; O*(2\textsuperscript{2n/7}) with quantum random access to quantum memory, implied by \cite{r382} and \cite{r383}
    \item[Our result] quantum O*(2\textsuperscript{3n/11}) ⊆ O(2\textsuperscript{0.2728n}) with quantum random access to quantum memory: the reduction of \cite{r382} to a smaller instance with many collisions, bins modulo a random prime with the table of \cite{r383}, variable-time amplitude amplification over more bins than frequent sums, and a collision walk inside each bin
    \item[Status] Claim; exponents and counting bounds checked by script
    \item[Score] 2\,/\,10: A tight result on a restricted class, or a narrow open question of one paper answered
    \item[Posted] 26 November 2026, \href{https://github.com/ssenge/LAIF/tree/main/laif/quantum-pigeonhole-equal-sums/}{\nolinkurl{laif/quantum-pigeonhole-equal-sums}}~\cite{laif}
  \end{description}

  \subsubsection{Finding all marked items with zero error: certified optima}
  \InputIfFileExists{summaries/zero-error-search-constant-2.tex}{}{\noindent\fbox{\small Summary missing: \texttt{\detokenize{summaries/zero-error-search-constant-2.tex}}}\par}
  \begin{description}[leftmargin=7.6em,style=sameline,font=\normalfont\bfseries,itemsep=2pt]
    \item[Problem] Zero-error search for all of k = 2 or k = 3 marked items among N, one query per round, expected number of queries
    \item[Previous state] about 0.82·(π/4)√N·H\textsubscript{k}, H\textsubscript{k} = Σ\textsubscript{r≤k} r\textsuperscript{−1/2}, verified circuits \cite{r384}; lower bounds of order √(Nk)
    \item[Our result] Optimum certified between 0.7555 and 0.7557 (N = 256) and between 0.7580 and 0.7585 (N = 1024) of (π/4)√N·H\textsubscript{2} for k = 2, and between 0.7284 and 0.7290 of (π/4)√N·H\textsubscript{3} for k = 3 (N = 256), below every strategy that finds the items one after the other
    \item[Status] Claim, exact rational certificates
    \item[Score] 3\,/\,10: A new bound or a faster algorithm for a stated open problem in a niche
    \item[Posted] 27 November 2026, \href{https://github.com/ssenge/LAIF/tree/main/laif/zero-error-search-constant/}{\nolinkurl{laif/zero-error-search-constant}}~\cite{laif}
  \end{description}

\subsection{Quantum circuits, compilation}

This subsection holds the one result in this field posted in November 2026.

  \subsubsection{A counterexample to a conjecture on minimum CNOT parity networks}
  \InputIfFileExists{summaries/graphic-parity-networks.tex}{}{\noindent\fbox{\small Summary missing: \texttt{\detokenize{summaries/graphic-parity-networks.tex}}}\par}
  \begin{description}[leftmargin=7.6em,style=sameline,font=\normalfont\bfseries,itemsep=2pt]
    \item[Problem] Is every connected graph with a CNOT parity network of the minimum size m + n − 1 (perpane) a perfect cancellation graph? Conjecture 1 of \cite{r405}
    \item[Previous state] Conjectured yes \cite{r405}; perfect cancellation graphs, among them all chordal graphs, are perpane \cite{r405}
    \item[Our result] A counterexample: K\textsubscript{3,3} plus a universal vertex (7 vertices, 15 edges) has a perfect network of 21 CNOT gates and no perfect cancellation ordering; gluing gives counterexamples with n vertices for every n ≥ 7, and K\textsubscript{3,4} plus a universal vertex (8 vertices, 26 gates) is a second biconnected one; for a, b ≥ 3, K\textsubscript{a,b} plus a universal vertex is perpane only for \{a, b\} = \{3, 3\}, \{3, 4\}, and a connected triangle-free graph is perpane only if it is a tree. For all connected graphs with at most 6 vertices the two classes coincide
    \item[Status] Lean (counterexample, parity lemma, triangle-free graphs, characterization for a, b ≥ 3); n ≤ 6 table by exhaustive search
    \item[Score] 3\,/\,10: A new bound or a faster algorithm for a stated open problem in a niche
    \item[Posted] 29 November 2026, \href{https://github.com/ssenge/LAIF/tree/main/laif/graphic-parity-networks/}{\nolinkurl{laif/graphic-parity-networks}}~\cite{laif}
  \end{description}

\subsection{Quantum circuits, unitary synthesis}

This subsection holds the 4 results in this field posted in November 2026.

  \subsubsection{A universal SO(8) circuit with 13 CZ gates via triality}
  \InputIfFileExists{summaries/so8-universal-circuit.tex}{}{\noindent\fbox{\small Summary missing: \texttt{\detokenize{summaries/so8-universal-circuit.tex}}}\par}
  \begin{description}[leftmargin=7.6em,style=sameline,font=\normalfont\bfseries,itemsep=2pt]
    \item[Problem] Universal circuit for SO(8) on three qubits with the minimal 13 CZ gates and 28 Y rotations
    \item[Previous state] Brick wall circuit of \cite{r60} with these counts, conjectured universal; three of its ten random targets were not compiled \cite{r60}
    \item[Our result] A universal circuit with the same counts and nearest neighbour CZ gates: the bricks of \cite{r60} taken in pairs. Proof by triality: in a half-spin representation the circuit is a network of rotations in coordinate planes along a reduced word of the longest permutation. The circuit of \cite{r60} gives a word on a cycle and has an exact fold point, so [60, Conjecture 3] does not hold for it; in the numerics it stays at positive loss on the three targets of \cite{r60}, which the new circuit reaches from the first start
    \item[Status] Claim; half-spin form, words and fold checked by script, the fold in exact arithmetic
    \item[Score] 3\,/\,10: A new bound or a faster algorithm for a stated open problem in a niche
    \item[Posted] 7 November 2026, \href{https://github.com/ssenge/LAIF/tree/main/laif/so8-universal-circuit/}{\nolinkurl{laif/so8-universal-circuit}}~\cite{laif}
  \end{description}

  \subsubsection{Dynamical Lie algebra of RY layers with a CX ring}
  \InputIfFileExists{summaries/cx-ring-dynamical-algebra.tex}{}{\noindent\fbox{\small Summary missing: \texttt{\detokenize{summaries/cx-ring-dynamical-algebra.tex}}}\par}
  \begin{description}[leftmargin=7.6em,style=sameline,font=\normalfont\bfseries,itemsep=2pt]
    \item[Problem] Dynamical algebra of RY layers with a fixed CX ring; \cite{r80} computes so(2\um{^{n}}) up to n = 8, expects it for every n, and expects saturation after 2 layers, or 4 when 3 divides n
    \item[Previous state] so(2\um{^{n}}) computed up to n = 8 \cite{r80}
    \item[Our result] Both hold for every n: the algebra is so(2\um{^{n}}), reached after exactly 2 layers if 3 does not divide n and exactly 4 if it does; for 3 | n the obstruction is a group of strings of Y factors along residue classes mod 3, and the depth-2 and depth-3 algebras have dimensions 2(4\textsuperscript{n−2} − 1) and 4\textsuperscript{n−1} − 1; the proof fills commutation sectors one at a time, with a counting bound for the parity of the number of Y factors
    \item[Status] Claim; algebras computed by script
    \item[Score] 2\,/\,10: A tight result on a restricted class, or a narrow open question of one paper answered
    \item[Posted] 10 November 2026, \href{https://github.com/ssenge/LAIF/tree/main/laif/cx-ring-dynamical-algebra/}{\nolinkurl{laif/cx-ring-dynamical-algebra}}~\cite{laif}
  \end{description}

  \subsubsection{The dynamical Lie algebra of the doped chain for every size}
  \InputIfFileExists{summaries/doped-chain-algebra.tex}{}{\noindent\fbox{\small Summary missing: \texttt{\detokenize{summaries/doped-chain-algebra.tex}}}\par}
  \begin{description}[leftmargin=7.6em,style=sameline,font=\normalfont\bfseries,itemsep=2pt]
    \item[Problem] Dynamical algebra of the doped chain (XX and YY on bonds, XY on next-nearest bonds); \cite{r81} verifies dim 4\textsuperscript{n−1} − 2\textsuperscript{n−1} through n = 9 and conditions its variance cap on two equal simple ideals and no diagonal strings
    \item[Previous state] dimension verified through n = 9 \cite{r81}
    \item[Our result] All three hold for every n ≥ 4. Phase gates on the odd qubits turn the doped chain into XY and YX on the square of the path, so the algebra is so(2\textsuperscript{n−1}) ⊕ so(2\textsuperscript{n−1}), one copy per parity sector, which also follows from the graph classification \cite{r82}; our contribution is this reduction, a direct proof by filling the two parity sectors, and d\textsubscript{Z} = 0; the odd-chord count d\textsubscript{Z} = 2\textsuperscript{n−1} − 1 or 2\textsuperscript{n−1} − 2 likewise holds for every n
    \item[Status] Claim; also follows from \cite{r82}
    \item[Score] 1.5\,/\,10: A corollary of known results, a certified known optimum, or a classical baseline that matches or beats a published claim
    \item[Posted] 10 November 2026, \href{https://github.com/ssenge/LAIF/tree/main/laif/doped-chain-algebra/}{\nolinkurl{laif/doped-chain-algebra}}~\cite{laif}
  \end{description}

  \subsubsection{Fewer CNOT gates for small Dicke states}
  \InputIfFileExists{summaries/dicke-state-cnot-counts.tex}{}{\noindent\fbox{\small Summary missing: \texttt{\detokenize{summaries/dicke-state-cnot-counts.tex}}}\par}
  \begin{description}[leftmargin=7.6em,style=sameline,font=\normalfont\bfseries,itemsep=2pt]
    \item[Problem] Symmetric weight-k states D(n, k): exact preparation from |0…0⟩ with single-qubit gates and all-to-all CNOT gates, counting CNOT gates \cite{r319}
    \item[Previous state] D(4, 2) with 6, D(5, 2) with 16, D(6, 2) with 22 and D(6, 3) with 25 CNOT gates \cite{r319}; about 33 for D(6, 3) in \cite{r320}; D(8, 2) with 27, and 31 on a 2 × 4 grid \cite{r330}
    \item[Our result] D(4, 2) with 5, D(5, 2) with 9, D(6, 2) with 14 and D(6, 3) with 14 CNOT gates; D(8, 2) with 25 at fidelity above 1 − 10\um{^{-77}}, also on a 2 × 4 grid
    \item[Status] exact symbolic check; D(8, 2) high-precision certificate
    \item[Score] 2.5\,/\,10: A tight result on a restricted class, or a narrow open question of one paper answered
    \item[Posted] 25 November 2026, \href{https://github.com/ssenge/LAIF/tree/main/laif/dicke-state-cnot-counts/}{\nolinkurl{laif/dicke-state-cnot-counts}}~\cite{laif}
  \end{description}

\subsection{Quantum cryptanalysis, superposition queries}

This subsection holds the 2 results in this field posted in November 2026.

  \subsubsection{Quantum superposition attack on the cascaded wide-block cipher CHCTR}
  \InputIfFileExists{summaries/hctr2-superposition-attacks.tex}{}{\noindent\fbox{\small Summary missing: \texttt{\detokenize{summaries/hctr2-superposition-attacks.tex}}}\par}
  \begin{description}[leftmargin=7.6em,style=sameline,font=\normalfont\bfseries,itemsep=2pt]
    \item[Problem] Key recovery and universal forgery for CHCTR (HCTR2 cascaded under two keys)
    \item[Previous state] 2n/3-bit multi-user security against classical attackers; no quantum attack known to us
    \item[Our result] About 2n + 2 quantum encryption queries (258 for AES), Q2 model
    \item[Status] Claim; shift identities, key recovery, collision cases and Simon sampling identity in Lean; query bound in the ideal cipher model; AES test at full size; paper in the folder
    \item[Score] 2.5\,/\,10: A tight result on a restricted class, or a narrow open question of one paper answered
    \item[Posted] 5 November 2026, \href{https://github.com/ssenge/LAIF/tree/main/laif/hctr2-superposition-attacks/}{\nolinkurl{laif/hctr2-superposition-attacks}}~\cite{laif}
  \end{description}

  \subsubsection{Quantum superposition attacks on HCTR++ and HCTR2-TwKD}
  \InputIfFileExists{summaries/hctr2-superposition-attacks-2.tex}{}{\noindent\fbox{\small Summary missing: \texttt{\detokenize{summaries/hctr2-superposition-attacks-2.tex}}}\par}
  \begin{description}[leftmargin=7.6em,style=sameline,font=\normalfont\bfseries,itemsep=2pt]
    \item[Problem] Key recovery and universal forgery for HCTR++, and for HCTR2-TwKD under one tweak
    \item[Previous state] Security beyond the birthday bound against classical attackers; no quantum attack known to us
    \item[Our result] About 4n + 4 queries (HCTR++, encryption and decryption) and n + 2 queries (HCTR2-TwKD, inside its per-tweak limit), Q2 model
    \item[Status] As above
    \item[Score] 2.5\,/\,10: A tight result on a restricted class, or a narrow open question of one paper answered
    \item[Posted] 5 November 2026, \href{https://github.com/ssenge/LAIF/tree/main/laif/hctr2-superposition-attacks/}{\nolinkurl{laif/hctr2-superposition-attacks}}~\cite{laif}
  \end{description}

\subsection{Quantum error correction, code distance}

This subsection holds the one result in this field posted in November 2026.

  \subsubsection{Counting minimum-weight logical operators of quantum LDPC codes}
  \InputIfFileExists{summaries/eth-corollaries-2.tex}{}{\noindent\fbox{\small Summary missing: \texttt{\detokenize{summaries/eth-corollaries-2.tex}}}\par}
  \begin{description}[leftmargin=7.6em,style=sameline,font=\normalfont\bfseries,itemsep=2pt]
    \item[Problem] Number of logical operators of each weight, in particular of minimum weight, of a quantum CSS code on n qubits with at most D·n checks of at most w qubits each (LDPC)
    \item[Previous state] NP-hard, also for classical codes \cite{r97,r98}; exact algorithms take time exponential in n
    \item[Our result] One Turing machine outputs the number of logical operators of weight s in time C·2\textsuperscript{εn} for every ε > 0, deterministic and exact, also for degenerate codes, on top of the formalized algorithm of \cite{r7}; the distance alone also follows from a reduction to SAT, see the folder
    \item[Status] Lean, as a theorem about Turing machines on top of the formalized algorithm of \cite{r7}
    \item[Score] 1\,/\,10: A corollary of known results, a certified known optimum, or a classical baseline that matches or beats a published claim
    \item[Posted] 11 November 2026, \href{https://github.com/ssenge/LAIF/tree/main/laif/eth-corollaries/\#results}{\nolinkurl{laif/eth-corollaries}}~\cite{laif}
  \end{description}

\subsection{Quantum fine-grained complexity}

This subsection holds the 2 results in this field posted in November 2026.

  \subsubsection{Quantum lower bounds for the discrete Fr\'echet distance}
  \InputIfFileExists{summaries/frechet-quantum-lower-bound.tex}{}{\noindent\fbox{\small Summary missing: \texttt{\detokenize{summaries/frechet-quantum-lower-bound.tex}}}\par}
  \begin{description}[leftmargin=7.6em,style=sameline,font=\normalfont\bfseries,itemsep=2pt]
    \item[Problem] Quantum time for the discrete Fréchet distance of two sequences of n points, dimension polylog n
    \item[Previous state] O(n\um{^{2}}) \cite{r396}; conditional lower bound n\textsuperscript{1−o(1)}, implied by the Orthogonal Vectors bound of \cite{r393} with the reduction of \cite{r395}
    \item[Our result] n\textsuperscript{1.5−o(1)}, via a reduction from depth-2 circuits that makes the free space equal to the truth-table matrix, and the grid lower bound of \cite{r394}; unconditionally n\textsuperscript{1.5−o(1)} queries in dimension 2n
    \item[Status] Conditional on DEPTH2-QSETH \cite{r393} and compression obliviousness of grid reachability (query bound unconditional); encodings in Lean, grid scaling checked by scripts
    \item[Score] 2.5\,/\,10: A tight result on a restricted class, or a narrow open question of one paper answered
    \item[Posted] 26 November 2026, \href{https://github.com/ssenge/LAIF/tree/main/laif/frechet-quantum-lower-bound/}{\nolinkurl{laif/frechet-quantum-lower-bound}}~\cite{laif}
  \end{description}

  \subsubsection{Unconditional quantum tradeoffs for online SetDisjointness}
  \InputIfFileExists{summaries/quantum-online-set-disjointness.tex}{}{\noindent\fbox{\small Summary missing: \texttt{\detokenize{summaries/quantum-online-set-disjointness.tex}}}\par}
  \begin{description}[leftmargin=7.6em,style=sameline,font=\normalfont\bfseries,itemsep=2pt]
    \item[Problem] Quantum online SetDisjointness, preprocessing time N\textsuperscript{p} and query time N\textsuperscript{q}
    \item[Previous state] p + 2q ≥ 1 for p ∈ [1/2, 1), conditional on the quantum 3SUM conjecture \cite{r403}
    \item[Our result] p + q ≥ 1 for p ∈ [1/2, 1] and q ≥ 1/2 for p < 1/2, unconditional via the strong direct product theorem for OR \cite{r404}; upper bound p + 3q = 2 with sorted access, tight for p ≤ 1/2; for unsorted lists as in \cite{r403}, q ≥ 2(1 − p) and q = 2/3 for p ≤ 2/3, tight
    \item[Status] Claim (query model), exponents checked by scripts
    \item[Score] 2\,/\,10: A tight result on a restricted class, or a narrow open question of one paper answered
    \item[Posted] 29 November 2026, \href{https://github.com/ssenge/LAIF/tree/main/laif/quantum-online-set-disjointness/}{\nolinkurl{laif/quantum-online-set-disjointness}}~\cite{laif}
  \end{description}

\subsection{Quantum machine learning}

This subsection holds the 68 results in this field posted in November 2026.

  \subsubsection{The logarithmic factor in quantum neural network generalization bounds is needed}
  \InputIfFileExists{summaries/qnn-generalization-lower-bounds.tex}{}{\noindent\fbox{\small Summary missing: \texttt{\detokenize{summaries/qnn-generalization-lower-bounds.tex}}}\par}
  \begin{description}[leftmargin=7.6em,style=sameline,font=\normalfont\bfseries,itemsep=2pt]
    \item[Problem] Worst-case generalization error of quantum neural networks with T trainable two-qubit gates, each used at most M times, N samples
    \item[Previous state] O(√(T log T / N)), and O(√(T log(MT) / N)) with reuse \cite{r12}
    \item[Our result] Ω(√(T log((M + 1)T) / N)) for empirical risk minimization with N ≥ m samples, where m = Θ(T log((M + 1)T)) is the size of the shattered set, so the logarithmic factor is needed; sets shattered at constant margin have size Θ(T log(MT))
    \item[Status] Claim, with simulation; shattering core in Lean, assuming the frequency expansion of the bump
    \item[Score] 3\,/\,10: A new bound or a faster algorithm for a stated open problem in a niche
    \item[Posted] 5 November 2026, \href{https://github.com/ssenge/LAIF/tree/main/laif/qnn-generalization-lower-bounds/}{\nolinkurl{laif/qnn-generalization-lower-bounds}}~\cite{laif}
  \end{description}

  \subsubsection{Optimal approximation rates of fixed-encoding quantum neural networks}
  \InputIfFileExists{summaries/qnn-approximation-rates.tex}{}{\noindent\fbox{\small Summary missing: \texttt{\detokenize{summaries/qnn-approximation-rates.tex}}}\par}
  \begin{description}[leftmargin=7.6em,style=sameline,font=\normalfont\bfseries,itemsep=2pt]
    \item[Problem] Trainable parameters a fixed-encoding quantum neural network needs to approximate the smoothness ball of order β on [0, 1]\textsuperscript{d} within ε in sup norm
    \item[Previous state] O(ε\textsuperscript{−d/β}) up to constants, outside a small set or in L\um{^{2}} \cite{r14}; for periodic C\textsuperscript{k} functions O(ε\textsuperscript{−(d+1)/k}) \cite{r15}; lower bound \um{\tilde{Ω}}(ε\textsuperscript{−d}) gates for functions of slope at most 1 (β = 1) \cite{r16}
    \item[Our result] Θ(ε\textsuperscript{−d/β}) up to a factor log(1/ε) for every β > 0, for any fixed encoding, depth and width, with at most (1/ε)\textsuperscript{O(1)} trainable gates; deep ReLU networks need only Õ(ε\textsuperscript{−d/(2β)}) for integer β
    \item[Status] Claim; scalar steps in Lean, with simulation
    \item[Score] 3\,/\,10: A new bound or a faster algorithm for a stated open problem in a niche
    \item[Posted] 5 November 2026, \href{https://github.com/ssenge/LAIF/tree/main/laif/qnn-approximation-rates/}{\nolinkurl{laif/qnn-approximation-rates}}~\cite{laif}
  \end{description}

  \subsubsection{Classical sampling of the loss of free-fermion stacked LCU models}
  \InputIfFileExists{summaries/stacked-lcu-sampling.tex}{}{\noindent\fbox{\small Summary missing: \texttt{\detokenize{summaries/stacked-lcu-sampling.tex}}}\par}
  \begin{description}[leftmargin=7.6em,style=sameline,font=\normalfont\bfseries,itemsep=2pt]
    \item[Problem] Classical cost of estimating the loss m = tr(Aρ\um{_{0}}A†O) of the free fermion stacked LCU, l layers of k free-fermion unitaries on n qubits, to additive error ε
    \item[Previous state] O(k\textsuperscript{2l} n\um{^{3}}) by expanding all k\textsuperscript{l} terms, against O(lkn\um{^{2}}) quantum gates \cite{r24}
    \item[Our result] O(l n\um{^{5}} log(1/δ)/ε\um{^{2}}) for O = Z\um{_{1}}, with no dependence on k at fixed ε, and the same for each gradient entry. On the random ensemble of \cite{r24} the sampler's variance has mean at most E[p\textsubscript{s}] + 2\textsuperscript{1−n}, close to that of postselected shots
    \item[Status] Claim; scalar steps in Lean, with simulation
    \item[Score] 2.5\,/\,10: A tight result on a restricted class, or a narrow open question of one paper answered
    \item[Posted] 5 November 2026, \href{https://github.com/ssenge/LAIF/tree/main/laif/stacked-lcu-sampling/}{\nolinkurl{laif/stacked-lcu-sampling}}~\cite{laif}
  \end{description}

  \subsubsection{Depth of fixed upload circuits for data re-uploading models}
  \InputIfFileExists{summaries/fixed-upload-depth.tex}{}{\noindent\fbox{\small Summary missing: \texttt{\detokenize{summaries/fixed-upload-depth.tex}}}\par}
  \begin{description}[leftmargin=7.6em,style=sameline,font=\normalfont\bfseries,itemsep=2pt]
    \item[Problem] Depth D of fixed upload circuits approximating a tunable upload gate e\textsuperscript{iwxσ\textsubscript{z}} on [0, 1] to error ε
    \item[Previous state] O((log 1/ε)\textasciicircum{}σ) for every σ > 1 \cite{r13}
    \item[Our result] D ≤ (2/π)|w| + (32/π) ln(1/ε) + 17, and D ≥ (2/π)|w|(1 − O(ε)) − O(1); so D = Θ(log(1/ε)) for fixed w ∉ (π/2)ℤ (for w ∈ (π/2)ℤ, D = |K| exactly), where O((log 1/ε)\textasciicircum{}σ) for every σ > 1 was known \cite{r13}
    \item[Status] Claim, checked by script
    \item[Score] 2\,/\,10: A tight result on a restricted class, or a narrow open question of one paper answered
    \item[Posted] 5 November 2026, \href{https://github.com/ssenge/LAIF/tree/main/laif/fixed-upload-depth/}{\nolinkurl{laif/fixed-upload-depth}}~\cite{laif}
  \end{description}

  \subsubsection{Width-free generalization bounds for hybrid quantum-classical models}
  \InputIfFileExists{summaries/hybrid-qnn-generalization.tex}{}{\noindent\fbox{\small Summary missing: \texttt{\detokenize{summaries/hybrid-qnn-generalization.tex}}}\par}
  \begin{description}[leftmargin=7.6em,style=sameline,font=\normalfont\bfseries,itemsep=2pt]
    \item[Problem] Generalization gap of hybrid models whose classical head of bounded slope reads one quantum expectation, T trainable gates used at most M times
    \item[Previous state] Õ((α\textsuperscript{k}/√N)(k\textsuperscript{3/2}√(mn) + √(T log T))) for heads reading k expectations \cite{r17}
    \item[Our result] Random-sign complexity O((B + √(ΛβB) + B√(T log(e + MT)))/√N) for heads with slope bound Λ and bound B, with no width or depth factor; tight for worst-case data. \cite{r17} treats heads reading several expectations, with bound Õ((α\textsuperscript{k}/√N)(k\textsuperscript{3/2}√(mn) + √(T log T)))
    \item[Status] Claim
    \item[Score] 2\,/\,10: A tight result on a restricted class, or a narrow open question of one paper answered
    \item[Posted] 5 November 2026, \href{https://github.com/ssenge/LAIF/tree/main/laif/hybrid-qnn-generalization/}{\nolinkurl{laif/hybrid-qnn-generalization}}~\cite{laif}
  \end{description}

  \subsubsection{Trading qubits for classical memory on a hypergraph translation task}
  \InputIfFileExists{summaries/hybrid-memory-tradeoff.tex}{}{\noindent\fbox{\small Summary missing: \texttt{\detokenize{summaries/hybrid-memory-tradeoff.tex}}}\par}
  \begin{description}[leftmargin=7.6em,style=sameline,font=\normalfont\bfseries,itemsep=2pt]
    \item[Problem] Qubits q against classical latent dimension c on the (ℓ, n, k)-hypergraph translation task of \cite{r23}, N = (n choose k)
    \item[Previous state] endpoints n qubits and c ≥ N − 1 \cite{r23}
    \item[Our result] A hybrid model with q qubits and c = N − (q choose k) + 2n classical coordinates samples the task exactly; models meeting the regularity assumptions of \cite{r23}, with full-rank quantum states, need c ≥ N − 4\textsuperscript{q}. The endpoints were n qubits and c ≥ N − 1 \cite{r23}
    \item[Status] Claim, checked by script
    \item[Score] 2\,/\,10: A tight result on a restricted class, or a narrow open question of one paper answered
    \item[Posted] 5 November 2026, \href{https://github.com/ssenge/LAIF/tree/main/laif/hybrid-memory-tradeoff/}{\nolinkurl{laif/hybrid-memory-tradeoff}}~\cite{laif}
  \end{description}

  \subsubsection{Copy lower bounds for quantum neural network gradients with few-copy measurements}
  \InputIfFileExists{summaries/few-copy-gradient-lower-bound.tex}{}{\noindent\fbox{\small Summary missing: \texttt{\detokenize{summaries/few-copy-gradient-lower-bound.tex}}}\par}
  \begin{description}[leftmargin=7.6em,style=sameline,font=\normalfont\bfseries,itemsep=2pt]
    \item[Problem] Copies of a mixed input state needed to estimate all M gradients of a quantum neural network \cite{r41} to ±ε, with joint measurements on c copies
    \item[Previous state] none known to us for joint measurements on c copies
    \item[Our result] Ω(min\{√M/(cε\um{^{2}}), e\textsuperscript{−3cε}/(c\um{^{3}}ε\um{^{4}})\}) on a network with M = 4\textsuperscript{n} − 1 parameters, and with 2\textsuperscript{n−k} in the second term for k qubits of memory, via the reduction of [31, Proposition 3] and the bounds for shadow tomography of all strings (tensor products of I, X, Y, Z) of \cite{r42}; tight up to a factor log M for c = 2. One function value needs O(1/ε\um{^{2}}), so gradients at polylog(M) times that cost need joint measurements on \um{\tilde{Ω}}(min\{√M, ε\textsuperscript{−2/3}\}) copies
    \item[Status] Claim, checked by script
    \item[Score] 2\,/\,10: A tight result on a restricted class, or a narrow open question of one paper answered
    \item[Posted] 6 November 2026, \href{https://github.com/ssenge/LAIF/tree/main/laif/few-copy-gradient-lower-bound/}{\nolinkurl{laif/few-copy-gradient-lower-bound}}~\cite{laif}
  \end{description}

  \subsubsection{Classical hardness of small-angle patches in a hardware-efficient ansatz}
  \InputIfFileExists{summaries/small-angle-patch-hardness.tex}{}{\noindent\fbox{\small Summary missing: \texttt{\detokenize{summaries/small-angle-patch-hardness.tex}}}\par}
  \begin{description}[leftmargin=7.6em,style=sameline,font=\normalfont\bfseries,itemsep=2pt]
    \item[Problem] Classical cost of the cost function of a hardware-efficient ansatz (Y, Z rotations, CZ ring, D parameters, observable Z\um{_{0}}) on the patch of width D\textsuperscript{−r} around its stabilizer point
    \item[Previous state] classically easy for r ≥ 1 \cite{r44,r43}
    \item[Our result] PromiseBQP-hard to evaluate to ±1/3 for every r < 1, while r ≥ 1 is classically easy \cite{r44,r43}, so r = 1 is a sharp transition in the worst case; boxes of width 0.01/D inside the patch with |∂\textsubscript{k} C| ≥ 1 for (π/4)D\textsuperscript{r} coordinates at every point, on which even the sign of C is PromiseBQP-hard. \cite{r43} proves super-polynomial cost for its power series surrogate at typical points beyond r = 1 and asks for formal proofs on gradients and complexity; see also \cite{r45,r46}
    \item[Status] Claim, checked by script
    \item[Score] 2.5\,/\,10: A tight result on a restricted class, or a narrow open question of one paper answered
    \item[Posted] 6 November 2026, \href{https://github.com/ssenge/LAIF/tree/main/laif/small-angle-patch-hardness/}{\nolinkurl{laif/small-angle-patch-hardness}}~\cite{laif}
  \end{description}

  \subsubsection{Random Fourier feature dequantization of hybrid quantum models}
  \InputIfFileExists{summaries/rff-dequantization-hybrid-encoders.tex}{}{\noindent\fbox{\small Summary missing: \texttt{\detokenize{summaries/rff-dequantization-hybrid-encoders.tex}}}\par}
  \begin{description}[leftmargin=7.6em,style=sameline,font=\normalfont\bfseries,itemsep=2pt]
    \item[Problem] Random frequency feature dequantization \cite{r47} of hybrid models whose classical encoder feeds a parametrized quantum circuit with fixed data encoding
    \item[Previous state] guarantee for the uniform input law [37, Lemma 1]
    \item[Our result] The operator norm of the kernel integral operator is at least the largest frequency probability for every input law, not only the uniform one assumed in [37, Lemma 1], and mixing in the zero frequency makes it at least 1/2 at a factor √2 in the norm; so in the guarantee of [37, Theorem 1], also used in \cite{r48}, the input law enters only through the RKHS norm of the risk minimizer, and the guarantee covers hybrids with any fixed encoder, or a finite set of encoders chosen by validation
    \item[Status] Claim, checked by script
    \item[Score] 1.5\,/\,10: A corollary of known results, a certified known optimum, or a classical baseline that matches or beats a published claim
    \item[Posted] 6 November 2026, \href{https://github.com/ssenge/LAIF/tree/main/laif/rff-dequantization-hybrid-encoders/}{\nolinkurl{laif/rff-dequantization-hybrid-encoders}}~\cite{laif}
  \end{description}

  \subsubsection{Shot cost of noise cancellation in quantum neural networks}
  \InputIfFileExists{summaries/noisy-qnn-shot-cost.tex}{}{\noindent\fbox{\small Summary missing: \texttt{\detokenize{summaries/noisy-qnn-shot-cost.tex}}}\par}
  \begin{description}[leftmargin=7.6em,style=sameline,font=\normalfont\bfseries,itemsep=2pt]
    \item[Problem] Shots needed by the affine correction of depolarising noise [49, Theorem 3.15] in the quantum neural network of \cite{r50} with m blocks, fidelity factor α, output range R, accuracy ε, for methods that see only the shot record
    \item[Previous state] upper bound of the affine correction [49, Theorem 3.15]
    \item[Our result] Θ(R\um{^{2}}/(α\um{^{2}}ε\um{^{2}})) per input with the computational-basis readout, in the worst case over an explicit pair of settings, and Ω((α + 2/D)R\um{^{2}}/(α\um{^{2}}ε\um{^{2}})) for any measurement on the copies, including joint ones (D = 2\textsuperscript{q}); under the gate-count model of \cite{r49}, α = e\textsuperscript{−Θ(m log m)}, so accuracy ε by this route takes exp(O(B\um{^{2}} log(B/ε)/ε\um{^{2}})) shots for L\um{^{1}}[\um{\hat{f}}] = B, and with N shots the guaranteed error decreases only like (ln N)\textsuperscript{−1/2}; see also \cite{r51,r52,r55,r56}
    \item[Status] Claim, checked by simulation
    \item[Score] 2\,/\,10: A tight result on a restricted class, or a narrow open question of one paper answered
    \item[Posted] 6 November 2026, \href{https://github.com/ssenge/LAIF/tree/main/laif/noisy-qnn-shot-cost/}{\nolinkurl{laif/noisy-qnn-shot-cost}}~\cite{laif}
  \end{description}

  \subsubsection{Fewer thermal states for training quantum Boltzmann machines}
  \InputIfFileExists{summaries/qbm-learning-coordinate-descent.tex}{}{\noindent\fbox{\small Summary missing: \texttt{\detokenize{summaries/qbm-learning-coordinate-descent.tex}}}\par}
  \begin{description}[leftmargin=7.6em,style=sameline,font=\normalfont\bfseries,itemsep=2pt]
    \item[Problem] Thermal states needed to train a quantum thermal machine (QBM) without hidden units, m terms of norm at most 1, so that all m model expectations are within ε of the target \cite{r57}
    \item[Previous state] O(n/ε\um{^{2}}) steps from the maximally mixed start \cite{r59}; stochastic gradient bound [57, Theorem 1]
    \item[Our result] The multiplicative weights argument for learning a state from its expectations \cite{r59}, written as greedy coordinate descent on the relative entropy with a fixed step, stops after at most 18δ\um{_{0}}/ε\um{^{2}} steps, free of m and with no strong convexity, where δ\um{_{0}} ≤ n ln 2 is the initial relative entropy gap (\cite{r59} has O(n/ε\um{^{2}}) from the maximally mixed start); so O(3\textsuperscript{k} (1 + δ\um{_{0}}/ε\um{^{2}}) log(mn/(ελ))/ε\um{^{2}}) thermal states for k-local string terms, a factor Θ(m\um{^{2}}) below the stochastic gradient bound of [57, Theorem 1] for every choice of its precisions, with the guarantee on the output
    \item[Status] Claim, checked by script
    \item[Score] 1.5\,/\,10: A corollary of known results, a certified known optimum, or a classical baseline that matches or beats a published claim
    \item[Posted] 6 November 2026, \href{https://github.com/ssenge/LAIF/tree/main/laif/qbm-learning-coordinate-descent/}{\nolinkurl{laif/qbm-learning-coordinate-descent}}~\cite{laif}
  \end{description}

  \subsubsection{The spectral capacity bound is tight for single-qubit reuploaders}
  \InputIfFileExists{summaries/reuploader-capacity-tightness.tex}{}{\noindent\fbox{\small Summary missing: \texttt{\detokenize{summaries/reuploader-capacity-tightness.tex}}}\par}
  \begin{description}[leftmargin=7.6em,style=sameline,font=\normalfont\bfseries,itemsep=2pt]
    \item[Problem] Empirical random-sign complexity of single-qubit data reuploaders with R uploads e\textsuperscript{−ixZ}, trainable SU(2) blocks and an observable of norm at most B, frequency set of size |K\textsubscript{R}| = 2R + 1
    \item[Previous state] upper bound B√(|K\textsubscript{R}|/n) [58, Proposition 1]
    \item[Our result] At least B√((R + 1)/(2n)) ≥ (1/2)B√(|K\textsubscript{R}|/n) on R + 1 equispaced points, so as a bound over all point sets the spectral bound B√(|K\textsubscript{R}|/n) of [58, Proposition 1] is tight up to a factor 2 for every R; the models realize every real trigonometric polynomial of degree R with sup norm at most B, so kernel interpolation reaches every sign pattern on the points
    \item[Status] Claim, checked by script
    \item[Score] 2\,/\,10: A tight result on a restricted class, or a narrow open question of one paper answered
    \item[Posted] 6 November 2026, \href{https://github.com/ssenge/LAIF/tree/main/laif/reuploader-capacity-tightness/}{\nolinkurl{laif/reuploader-capacity-tightness}}~\cite{laif}
  \end{description}

  \subsubsection{Spurious local minima at fold points of parametrized quantum circuits}
  \InputIfFileExists{summaries/pqc-fold-traps.tex}{}{\noindent\fbox{\small Summary missing: \texttt{\detokenize{summaries/pqc-fold-traps.tex}}}\par}
  \begin{description}[leftmargin=7.6em,style=sameline,font=\normalfont\bfseries,itemsep=2pt]
    \item[Problem] Compilation loss of a PQC of stabilizer gates and d = dim SU(D) one-qubit rotations near a fold point, where the derivative matrix has rank d − 1 and its kernel is transverse to the critical set; a two-qubit fold of this kind refutes [60, Conjecture 3], as shown in \cite{r62}
    \item[Previous state] two-qubit fold refuting [60, Conjecture 3] in \cite{r62}
    \item[Our result] At every such fold point, targets displaced by a small ε to the side the nearby parameters miss give a strict local minimum of the compilation loss within O(ε\um{^{3}}) of the fold point, at value ε\um{^{2}}/8 + O(ε\um{^{4}}); it is spurious when the fold value has a regular preimage. At the fold of \cite{r62}, checked exactly over ℚ(√2), this holds for ε = 10\um{^{-2}} to 10\um{^{-4}}, so rank saturation at d = dim G does not exclude spurious minima. The SU(8) brick wall circuit of \cite{r60} itself has a fold point, certified in interval arithmetic, so [60, Conjecture 3] does not hold for it either, and it has spurious minima of this kind
    \item[Status] Claim; fold of \cite{r62} checked exactly over ℚ(√2), SU(8) fold in interval arithmetic
    \item[Score] 1.5\,/\,10: A corollary of known results, a certified known optimum, or a classical baseline that matches or beats a published claim
    \item[Posted] 6 November 2026, \href{https://github.com/ssenge/LAIF/tree/main/laif/pqc-fold-traps/}{\nolinkurl{laif/pqc-fold-traps}}~\cite{laif}
  \end{description}

  \subsubsection{Exact noise threshold for Pauli path truncation on majority circuits}
  \InputIfFileExists{summaries/pauli-path-worst-case-threshold.tex}{}{\noindent\fbox{\small Summary missing: \texttt{\detokenize{summaries/pauli-path-worst-case-threshold.tex}}}\par}
  \begin{description}[leftmargin=7.6em,style=sameline,font=\normalfont\bfseries,itemsep=2pt]
    \item[Problem] Noise rate below which plain path truncation in the string basis (tensor products of I, X, Y, Z) fails in the worst case on the one-layer majority circuits of \cite{r61}, depolarizing noise of rate p
    \item[Previous state] failure for p < 1 − √(2/3) ≈ 0.1835 \cite{r61}
    \item[Our result] Exactly p* = 1 − √((√17 − 3)/2) ≈ 0.2506 for 3-qubit majority gates: with Ĝ(z) = 1.5z\um{^{2}} + 0.5z\um{^{4}} and Ĝ((1 − p)/ρ) = 1, the worst error at every prescribed cutoff ℓ is at least ρ\textasciicircum{}ℓ/poly(ℓ) below p* (one product observable and one idle qubit suffice) and at most ρ\textasciicircum{}ℓ above it; failure was shown for p < 1 − √(2/3) ≈ 0.1835 \cite{r61}; with k-qubit majority gates, k > 2(1 − p)\textsuperscript{−4}, the error grows exponentially for every p < 1
    \item[Status] Claim, checked by script
    \item[Score] 2.5\,/\,10: A tight result on a restricted class, or a narrow open question of one paper answered
    \item[Posted] 6 November 2026, \href{https://github.com/ssenge/LAIF/tree/main/laif/pauli-path-worst-case-threshold/}{\nolinkurl{laif/pauli-path-worst-case-threshold}}~\cite{laif}
  \end{description}

  \subsubsection{Optimizing parametrized quantum circuits with logarithmically many parameters}
  \InputIfFileExists{summaries/pqc-log-parameters.tex}{}{\noindent\fbox{\small Summary missing: \texttt{\detokenize{summaries/pqc-log-parameters.tex}}}\par}
  \begin{description}[leftmargin=7.6em,style=sameline,font=\normalfont\bfseries,itemsep=2pt]
    \item[Problem] Global optimization of a parametrized quantum circuit on N qubits with M = O(log N) independent parameters, under the other assumptions of \cite{r68}, which leaves this case open
    \item[Previous state] case M = O(log N) open \cite{r68}
    \item[Our result] Time N\textsuperscript{Θ(M)}: a grid search decides the gap version in quantum time N\textsuperscript{O(M)}, and a reduction from k-Clique to instances with M = k ≤ log\um{_{2}} N and gap 1/C(k, 2) shows that, under ETH \cite{r69}, no algorithm that uses the device only by running the circuit and measuring takes time N\textsuperscript{o(M)} on them; so for such algorithms quasi-polynomial at M = Θ(log N), not polynomial under ETH, and not NP-hard unless NP has quasi-polynomial quantum algorithms; the hard instances are classically simulable, as for M of order N \cite{r70}
    \item[Status] Claim, conditional on ETH \cite{r69}
    \item[Score] 2.5\,/\,10: A tight result on a restricted class, or a narrow open question of one paper answered
    \item[Posted] 7 November 2026, \href{https://github.com/ssenge/LAIF/tree/main/laif/pqc-log-parameters/}{\nolinkurl{laif/pqc-log-parameters}}~\cite{laif}
  \end{description}

  \subsubsection{Gradient variance of the fermionic unitary butterfly at quarter filling}
  \InputIfFileExists{summaries/butterfly-gradient-variance.tex}{}{\noindent\fbox{\small Summary missing: \texttt{\detokenize{summaries/butterfly-gradient-variance.tex}}}\par}
  \begin{description}[leftmargin=7.6em,style=sameline,font=\normalfont\bfseries,itemsep=2pt]
    \item[Problem] Gradient variance of the unitary butterfly of \cite{r71} at k particles on n = 2\textsuperscript{K} modes, readout n\textsubscript{i} n\textsubscript{j}, phase of the first Rz layer; [71, Conjecture 22] states that it stays within constant factors of the value for a uniformly random unitary, Θ(k\um{^{3}}/n\um{^{5}}), for all k ≤ γn and every γ < 1/2
    \item[Previous state] Θ(k\um{^{3}}/n\um{^{5}}) conjectured [71, Conjecture 22]
    \item[Our result] At k = n/4 and the readout n\textsubscript{0} n\textsubscript{n/2} the variance is exactly 9\textsuperscript{K}/(18n\um{^{6}}) + 4·9\textsuperscript{K}/(3n\um{^{7}}) − 1/(16n\um{^{3}}) − 3/(2n\um{^{4}}) = n\textsuperscript{2log\um{_{2}}3 − 6 + o(1)}, so the ratio tends to 0 like n\textsuperscript{−0.83} and the conjecture does not hold for γ ≥ 1/4; proof by an exact recursion for the fourth moment over the bits of the mode labels, which also evaluates every readout in O(log n) steps when 2k is a power of 2 (other tested cases converge to ratios between 0.33 and 1)
    \item[Status] Claim; exact recursion checked by script, closed-form bounds in Lean
    \item[Score] 2.5\,/\,10: A tight result on a restricted class, or a narrow open question of one paper answered
    \item[Posted] 7 November 2026, \href{https://github.com/ssenge/LAIF/tree/main/laif/butterfly-gradient-variance/}{\nolinkurl{laif/butterfly-gradient-variance}}~\cite{laif}
  \end{description}

  \subsubsection{Measurement budgets for binary quantum classifiers: tight rates}
  \InputIfFileExists{summaries/measurement-budget-rates.tex}{}{\noindent\fbox{\small Summary missing: \texttt{\detokenize{summaries/measurement-budget-rates.tex}}}\par}
  \begin{description}[leftmargin=7.6em,style=sameline,font=\normalfont\bfseries,itemsep=2pt]
    \item[Problem] Measurement budget B = nS (n training states, S shots each) for binary classifiers Tr(Mρ) with 0 ≤ M ≤ I on d-dimensional states; \cite{r72} proves a gap bound with sample term 2L√(d/n) and shot term L√(log(4n/δ)/(2S)), rate (d log B/B)\textsuperscript{1/4}, and asks whether √(d/n) is tight and whether B\textsuperscript{−1/4} can be improved
    \item[Previous state] sample term 2L√(d/n), rate (d log B/B)\textsuperscript{1/4} \cite{r72}
    \item[Our result] √(d/n) is tight: the random-sign complexity is exactly E‖Σσ\textsubscript{i}ρ\textsubscript{i}‖\um{_{1}}/(2n) ≤ √(d/n)/2 (order as in \cite{r73}), and every learner has excess risk at least 0.093√(d/n), so no gap bound uniform over M beats this order; the rescaled hinge loss of the experiments of \cite{r72} is |p − y|, linear in p, so its gap is √(d/n) + O(√(log(1/δ)/n)) + O(√(log(1/δ)/B)), best at S = 1 and n = B, with rate √(d/B), tight; rate B\textsuperscript{−1/2} also for every polynomial loss of degree r with S = r by unbiased binomial-basis estimates; for losses of bounded slope the shot term loses its log n
    \item[Status] Claim, checked by script
    \item[Score] 2\,/\,10: A tight result on a restricted class, or a narrow open question of one paper answered
    \item[Posted] 7 November 2026, \href{https://github.com/ssenge/LAIF/tree/main/laif/measurement-budget-rates/}{\nolinkurl{laif/measurement-budget-rates}}~\cite{laif}
  \end{description}

  \subsubsection{Exact tangent count of data re-uploading circuits}
  \InputIfFileExists{summaries/reuploading-tangent-count.tex}{}{\noindent\fbox{\small Summary missing: \texttt{\detokenize{summaries/reuploading-tangent-count.tex}}}\par}
  \begin{description}[leftmargin=7.6em,style=sameline,font=\normalfont\bfseries,itemsep=2pt]
    \item[Problem] Tangent count dim T of re-uploading circuits with E encoding gates on N qubits [74, Proposition 4.4]: proved exactly for the serial and the parallel circuit, and for the two-qubit ancilla circuit only dim T ≥ 6(E + 1), with equality seen numerically
    \item[Previous state] dim T ≥ 6(E + 1) and ≤ 6 + 8E for the ancilla circuit \cite{r74}
    \item[Our result] dim T ≤ 2(2\textsuperscript{N} − 1)(E + 1) for every circuit, every layout of the encodings and every choice of gates, with equality for almost every choice when all encodings act on one qubit (lower bound as in [74, Appendix B]); so the ancilla circuit has exactly 6(E + 1), improving the upper bound 6 + 8E; the bound is the dimension of unit-norm vector polynomials of degree E modulo phase
    \item[Status] Claim, checked numerically
    \item[Score] 2\,/\,10: A tight result on a restricted class, or a narrow open question of one paper answered
    \item[Posted] 7 November 2026, \href{https://github.com/ssenge/LAIF/tree/main/laif/reuploading-tangent-count/}{\nolinkurl{laif/reuploading-tangent-count}}~\cite{laif}
  \end{description}

  \subsubsection{Hardness of finding points near local minima of quantum training objectives}
  \InputIfFileExists{summaries/vqa-local-minima-distance.tex}{}{\noindent\fbox{\small Summary missing: \texttt{\detokenize{summaries/vqa-local-minima-distance.tex}}}\par}
  \begin{description}[leftmargin=7.6em,style=sameline,font=\normalfont\bfseries,itemsep=2pt]
    \item[Problem] Finding a point near a local minimiser of a training objective: \cite{r75} proves strong NP-hardness within ℓp distance π/2 for every p ≥ 1, while the diameter of [0, 2π]\textsuperscript{N} in ℓp is 2πN\textsuperscript{1/p}
    \item[Previous state] strongly NP-hard within ℓp distance π/2 \cite{r75}
    \item[Our result] For every p ≥ 1 and ε > 0, strongly NP-hard within ℓp distance strictly less than (π/2)N\textsuperscript{(1−ε)/p} for objectives of the same form on N parameters (for p = 1 nearly the diameter), by r disjoint copies of the instance of \cite{r75}: every local minimiser of the sum is a tuple of local minimisers, so yes instances have at least r coordinates at π, and the distance to the corners \{0, 2π\}\textsuperscript{N} decides up to radius (π/2)r\textsuperscript{1/p}, the best possible from this dichotomy
    \item[Status] Claim, checked by script
    \item[Score] 2\,/\,10: A tight result on a restricted class, or a narrow open question of one paper answered
    \item[Posted] 7 November 2026, \href{https://github.com/ssenge/LAIF/tree/main/laif/vqa-local-minima-distance/}{\nolinkurl{laif/vqa-local-minima-distance}}~\cite{laif}
  \end{description}

  \subsubsection{Exact amplitude ceilings for data re-uploading circuits at any depth}
  \InputIfFileExists{summaries/reuploading-amplitude-ceiling.tex}{}{\noindent\fbox{\small Summary missing: \texttt{\detokenize{summaries/reuploading-amplitude-ceiling.tex}}}\par}
  \begin{description}[leftmargin=7.6em,style=sameline,font=\normalfont\bfseries,itemsep=2pt]
    \item[Problem] Largest coefficient |c\textsubscript{mL−d}| of m qubits re-uploaded L times with any channels in between and ‖O‖ ≤ 1; \cite{r76} gives the depth-independent bound T(m, d) = Pr[Bin(m, 1/2) ≤ d], tight at d = 0, and the exact ceiling only for L = 1
    \item[Previous state] T(m, d) = Pr[Bin(m, 1/2) ≤ d], exact only for L = 1 \cite{r76}
    \item[Our result] For L ≥ 2 and d < m the exact ceiling is the value Γ(m, d) of a small concave transport program over the binomial law, the same for every L ≥ 2; for 2d < m it is 2\textsuperscript{−m} Σ\textsubscript{t} √(C(m, t) C(m, d − t)) (binomial coefficients), equal to the single-upload ceiling (so depth never raises it; 2√m/2\textsuperscript{m} at d = 1); always Γ(m, d) ≤ 1/2 and Γ(m, d) < T(m, d) for d ≥ 1, by a factor Θ(m\textsuperscript{−d/2}) at fixed d
    \item[Status] Claim, checked by script
    \item[Score] 2\,/\,10: A tight result on a restricted class, or a narrow open question of one paper answered
    \item[Posted] 7 November 2026, \href{https://github.com/ssenge/LAIF/tree/main/laif/reuploading-amplitude-ceiling/}{\nolinkurl{laif/reuploading-amplitude-ceiling}}~\cite{laif}
  \end{description}

  \subsubsection{Minimax regret of online quantum state learning with log loss}
  \InputIfFileExists{summaries/log-loss-state-learning-regret.tex}{}{\noindent\fbox{\small Summary missing: \texttt{\detokenize{summaries/log-loss-state-learning-regret.tex}}}\par}
  \begin{description}[leftmargin=7.6em,style=sameline,font=\normalfont\bfseries,itemsep=2pt]
    \item[Problem] Minimax regret of online learning of d × d quantum states with logarithmic loss; exponential weights has regret O(d\um{^{2}} log T), and \cite{r77} rules out O(d\textasciicircum{}γ log T) for γ < 2 but leaves Ω(d\um{^{2}} log T) open
    \item[Previous state] O(d\um{^{2}} log T) upper; O(d\textasciicircum{}γ log T) ruled out for γ < 2 \cite{r77}
    \item[Our result] Regret at least ((d\um{^{2}} − 1)/2) log T − c\textsubscript{d} for every learner, with c\textsubscript{d} explicit from the volume of the state set, so at least ((d\um{^{2}} − 1)/2) log(T/(2.47 d\um{^{3}})) for d ≤ 10\textsuperscript{5} and Θ(d\um{^{2}} log T) for T ≥ (2.47 d\um{^{3}})\textsuperscript{1+δ}; the opponent reports outcomes of a uniform rank-one measurement on a random state, so regret is at least the mutual information, bounded through linear inversion
    \item[Status] Claim; scalar steps in Lean, constants checked by script
    \item[Score] 3\,/\,10: A new bound or a faster algorithm for a stated open problem in a niche
    \item[Posted] 7 November 2026, \href{https://github.com/ssenge/LAIF/tree/main/laif/log-loss-state-learning-regret/}{\nolinkurl{laif/log-loss-state-learning-regret}}~\cite{laif}
  \end{description}

  \subsubsection{The exact exponential base for nonadaptive learning of the ternary family}
  \InputIfFileExists{summaries/nonadaptive-learning-base.tex}{}{\noindent\fbox{\small Summary missing: \texttt{\detokenize{summaries/nonadaptive-learning-base.tex}}}\par}
  \begin{description}[leftmargin=7.6em,style=sameline,font=\normalfont\bfseries,itemsep=2pt]
    \item[Problem] Nonadaptive learning of the ternary family (a scalar c hidden in one of 3\textsuperscript{L} strings, with a classical marker of bias u); \cite{r83} shows that adaptive local measurements reach MSE constant 1 while the nonadaptive constant lies between 1/B\textsubscript{L} (base 3/(2(1 + u))) and 2\textsuperscript{L} + 1, and notes that closing the gap would determine the exact base
    \item[Previous state] between 1/B\textsubscript{L} (base 3/(2(1 + u))) and 2\textsuperscript{L} + 1 \cite{r83}
    \item[Our result] The exact base is (3 − u)/2 per signal qubit: the nonadaptive constant lies between ((3 − u)/2)\textsuperscript{L} and 2((3 − u)/2)\textsuperscript{L} for every L, via a weighted bound on correlations of a pure state and a cat-basis measurement that covers all labels equally; for L = 1 the constant is exactly (3 + u)/(1 + u)
    \item[Status] Claim, checked by script
    \item[Score] 2.5\,/\,10: A tight result on a restricted class, or a narrow open question of one paper answered
    \item[Posted] 10 November 2026, \href{https://github.com/ssenge/LAIF/tree/main/laif/nonadaptive-learning-base/}{\nolinkurl{laif/nonadaptive-learning-base}}~\cite{laif}
  \end{description}

  \subsubsection{Optimal dimension dependence of low-regret pure-state tomography}
  \InputIfFileExists{summaries/qudit-low-regret-tomography.tex}{}{\noindent\fbox{\small Summary missing: \texttt{\detokenize{summaries/qudit-low-regret-tomography.tex}}}\par}
  \begin{description}[leftmargin=7.6em,style=sameline,font=\normalfont\bfseries,itemsep=2pt]
    \item[Problem] Regret of learning an unknown pure state in dimension d from T single copies, each measured with an adaptively chosen projector onto one vector (summed infidelity of the measured directions), dimension dependence asked in \cite{r101}
    \item[Previous state] O(d\um{^{3}} log\um{^{2}} T) \cite{r101}; Ω(d log(T/d)) for arbitrary measurements \cite{r102}
    \item[Our result] Ω(d\um{^{2}} log(T/d\um{^{2}})) for every learner in this model, and an algorithm with expected regret at most 1420 d\um{^{2}} ln T + 5000 d\um{^{2}} for T ≤ 2\textasciicircum{}(10\textsuperscript{50}); so Θ(d\um{^{2}} log T) for all T ≥ d\um{^{3}}. Any estimate from t such measurements has average infidelity Ω(d\um{^{2}}/t)
    \item[Status] Claim, inequalities of Lemmas 1 to 4 in Lean, with simulation
    \item[Score] 3.5\,/\,10: A new bound or a faster algorithm for a stated open problem in a niche
    \item[Posted] 11 November 2026, \href{https://github.com/ssenge/LAIF/tree/main/laif/qudit-low-regret-tomography/}{\nolinkurl{laif/qudit-low-regret-tomography}}~\cite{laif}
  \end{description}

  \subsubsection{The dimension factor in the regret of quantum linear bandits}
  \InputIfFileExists{summaries/quantum-linear-bandit-dimension.tex}{}{\noindent\fbox{\small Summary missing: \texttt{\detokenize{summaries/quantum-linear-bandit-dimension.tex}}}\par}
  \begin{description}[leftmargin=7.6em,style=sameline,font=\normalfont\bfseries,itemsep=2pt]
    \item[Problem] Regret of quantum linear bandits with general action sets in R\textsuperscript{m} (one query per round to the reward oracle of the chosen action or its inverse, quantum memory allowed), dimension dependence asked in \cite{r106}
    \item[Previous state] O(m\textsuperscript{3/2} log\textsuperscript{3/2} T log(mT)), implied by \cite{r107} as shown in \cite{r106}; Ω(m log(1 + T/m)) \cite{r106}
    \item[Our result] Θ(m\textsuperscript{3/2} log T) on a ball action set with known offset, for m\um{^{3}} ≲ T ≲ e\textsuperscript{cm}: a lower bound Ω(m\textsuperscript{3/2} log(T/m\textsuperscript{3/2})) and a phase algorithm with O(m\textsuperscript{3/2} log T), so the exponent 3/2 of m cannot be lowered for general action sets; the lower bound, for every T, also independently in \cite{r211}
    \item[Status] Claim, assuming the entropic uncertainty relation with quantum memory and the error bound of amplitude estimation; constants checked by script, algorithm simulated
    \item[Score] 2.5\,/\,10: A tight result on a restricted class, or a narrow open question of one paper answered
    \item[Posted] 11 November 2026, \href{https://github.com/ssenge/LAIF/tree/main/laif/quantum-linear-bandit-dimension/}{\nolinkurl{laif/quantum-linear-bandit-dimension}}~\cite{laif}
  \end{description}

  \subsubsection{The exact worst-case shadow norm for random Pauli measurements}
  \InputIfFileExists{summaries/pauli-shadow-norm.tex}{}{\noindent\fbox{\small Summary missing: \texttt{\detokenize{summaries/pauli-shadow-norm.tex}}}\par}
  \begin{description}[leftmargin=7.6em,style=sameline,font=\normalfont\bfseries,itemsep=2pt]
    \item[Problem] Shadow norm of classical shadows with random Pauli basis measurements on N qubits, d = 2\textsuperscript{N}, worst case over observables; fidelity estimation with Pauli basis measurements
    \item[Previous state] o(d\textsuperscript{0.9675}) ‖O‖\um{_{2}}\um{^{2}} for positive semidefinite O, fidelity estimation with o(d\textsuperscript{0.9675}) log(1/δ)/ε\um{^{2}} copies \cite{r108}
    \item[Our result] (1 + 1/√2)\textsuperscript{N} ‖O‖\um{_{2}}\um{^{2}} = d\textsuperscript{0.7716} ‖O‖\um{_{2}}\um{^{2}} for every observable, attained exactly by product observables; fidelity estimation with O(d\textsuperscript{0.7716} log(1/δ)/ε\um{^{2}}) copies for every target state
    \item[Status] Claim, short proof; one-qubit step in Lean, checked by script
    \item[Score] 3\,/\,10: A new bound or a faster algorithm for a stated open problem in a niche
    \item[Posted] 11 November 2026, \href{https://github.com/ssenge/LAIF/tree/main/laif/pauli-shadow-norm/}{\nolinkurl{laif/pauli-shadow-norm}}~\cite{laif}
  \end{description}

  \subsubsection{Quantum linear bandits with finite action sets: square root of log K}
  \InputIfFileExists{summaries/quantum-linear-bandit-finite-actions.tex}{}{\noindent\fbox{\small Summary missing: \texttt{\detokenize{summaries/quantum-linear-bandit-finite-actions.tex}}}\par}
  \begin{description}[leftmargin=7.6em,style=sameline,font=\normalfont\bfseries,itemsep=2pt]
    \item[Problem] Regret of quantum linear bandits with K actions in R\textsuperscript{d} (one query per round to the reward oracle of the chosen action or its inverse), combining a small dependence on K with the dimension factor d, asked in \cite{r106}
    \item[Previous state] min of O(d log T · log(KT) · log(dT) · log log(dT)) and O(d\textsuperscript{3/2} log T · log(dT)) \cite{r106}
    \item[Our result] O(d log T · log(dT) · √(min(log(KT), d))), by elimination with an unbiased phase estimate \cite{r109} of each design mean, so a union bound over the K actions costs only √(log(KT)); also independently in \cite{r211}, where the sharper rate O(d log T · √(log(KT) · log(dT))), smaller by √(log(dT)), is proved
    \item[Status] Claim, assuming the error law of the unbiased phase estimation of \cite{r109}; estimator and one phase checked by script
    \item[Score] 1.5\,/\,10: A corollary of known results, a certified known optimum, or a classical baseline that matches or beats a published claim
    \item[Posted] 11 November 2026, \href{https://github.com/ssenge/LAIF/tree/main/laif/quantum-linear-bandit-finite-actions/}{\nolinkurl{laif/quantum-linear-bandit-finite-actions}}~\cite{laif}
  \end{description}

  \subsubsection{Polylogarithmic regret for quantum bandits with knapsacks}
  \InputIfFileExists{summaries/quantum-bandits-with-knapsacks.tex}{}{\noindent\fbox{\small Summary missing: \texttt{\detokenize{summaries/quantum-bandits-with-knapsacks.tex}}}\par}
  \begin{description}[leftmargin=7.6em,style=sameline,font=\normalfont\bfseries,itemsep=2pt]
    \item[Problem] Regret of quantum bandits with knapsacks: m arms, d resources with budget B, horizon T, quantum reward and consumption oracles, a coherent query charged its expected reward and expected consumption; optimality asked in \cite{r110}
    \item[Previous state] O(√(log(dT)) · OPT\textsubscript{L}P √(m/B)) + O(m log(dT) log T) with measured consumption, and O(log T) for a unique nondegenerate LP, scaling with the inverse LP gap \cite{r110}
    \item[Our result] O((1 + OPT\textsubscript{L}P/B)(m √d log(dmT) log\um{^{2}} T + m\um{^{2}})) for every instance, by an optimistic linear program with deterministic rounding and doubling quantum mean estimation
    \item[Status] Claim, assuming the quantum mean estimators used in \cite{r110}; rounding and budget steps in Lean, checked by simulation
    \item[Score] 3\,/\,10: A new bound or a faster algorithm for a stated open problem in a niche
    \item[Posted] 11 November 2026, \href{https://github.com/ssenge/LAIF/tree/main/laif/quantum-bandits-with-knapsacks/}{\nolinkurl{laif/quantum-bandits-with-knapsacks}}~\cite{laif}
  \end{description}

  \subsubsection{Two-copy measurements give no gain in a qubit bandit instance}
  \InputIfFileExists{summaries/two-copy-bandit-measurements.tex}{}{\noindent\fbox{\small Summary missing: \texttt{\detokenize{summaries/two-copy-bandit-measurements.tex}}}\par}
  \begin{description}[leftmargin=7.6em,style=sameline,font=\normalfont\bfseries,itemsep=2pt]
    \item[Problem] Two-copy measurements in the qubit bandit of \cite{r84}: whether a fixed measurement on pairs of copies beats the per-copy exponent K\textsubscript{i}nf of the spectral measurement; \cite{r84} finds no better projective basis at its running instance and conjectures V\textsubscript{2} = K\textsubscript{i}nf
    \item[Previous state] V\textsubscript{2} = K\textsubscript{i}nf conjectured \cite{r84}
    \item[Our result] V\textsubscript{2} = K\textsubscript{i}nf at that instance over all two-copy measurements with any number of outcomes, by a dual certificate: a measure on a circle of states with two moments in closed form and an operator fixed by tangency, with its one inequality checked numerically; the same at five further instances
    \item[Status] Claim; dual certificate with one inequality checked numerically
    \item[Score] 2\,/\,10: A tight result on a restricted class, or a narrow open question of one paper answered
    \item[Posted] 11 November 2026, \href{https://github.com/ssenge/LAIF/tree/main/laif/two-copy-bandit-measurements/}{\nolinkurl{laif/two-copy-bandit-measurements}}~\cite{laif}
  \end{description}

  \subsubsection{Longer memory for noisy quantum reservoirs by compressing error patterns}
  \InputIfFileExists{summaries/noisy-reservoir-memory.tex}{}{\noindent\fbox{\small Summary missing: \texttt{\detokenize{summaries/noisy-reservoir-memory.tex}}}\par}
  \begin{description}[leftmargin=7.6em,style=sameline,font=\normalfont\bfseries,itemsep=2pt]
    \item[Problem] Memory depth of noisy reservoirs with k fresh qubits per step under depolarising noise (keep probability q); \cite{r85} proves it is exponential in k, with per-qubit growth between e\textsuperscript{α\textsubscript{q}} (a repetition-code reservoir, α\textsubscript{q} = ½ ln(1/(1 − q\um{^{2}}))) and 2\textsuperscript{β\textsubscript{q}}, and asks to close the gap and whether a quantum code can beat α\textsubscript{q}
    \item[Previous state] growth between e\textsuperscript{α\textsubscript{q}} and 2\textsuperscript{β\textsubscript{q}} \cite{r85}
    \item[Our result] A classical reversible reservoir beats α\textsubscript{q} at the same k: it keeps many more copies than fresh qubits, and uses the fresh qubits only to compress the error pattern. Its memory exponent is at least γ\textsubscript{q} = ln 2 · q\um{^{2}}/(1 − q\um{^{2}}) ≥ 1.39 α\textsubscript{q} for every q, so the ratio to the upper exponent drops to at most (1 + q\um{^{2}})/(q(1 − q)). An exact finite random walk gives larger values at finite k, for example a memory exponent growing by 5.5 to 6.9 per fresh qubit at q = 0.9 (α\textsubscript{q} = 0.83)
    \item[Status] Claim, checked by exact random walk
    \item[Score] 2.5\,/\,10: A tight result on a restricted class, or a narrow open question of one paper answered
    \item[Posted] 11 November 2026, \href{https://github.com/ssenge/LAIF/tree/main/laif/noisy-reservoir-memory/}{\nolinkurl{laif/noisy-reservoir-memory}}~\cite{laif}
  \end{description}

  \subsubsection{Identifying the purest of several quantum states with fixed confidence}
  \InputIfFileExists{summaries/purest-quantum-state-identification.tex}{}{\noindent\fbox{\small Summary missing: \texttt{\detokenize{summaries/purest-quantum-state-identification.tex}}}\par}
  \begin{description}[leftmargin=7.6em,style=sameline,font=\normalfont\bfseries,itemsep=2pt]
    \item[Problem] Purest of K unknown states of dimension d from single-copy measurements, fixed confidence δ, purity gaps Δ\textsubscript{i}; fixed confidence asked in \cite{r111}
    \item[Previous state] Fixed budget only: copies of order log K · log(K/δ) · max\textsubscript{i} i·d/(√c Δ\_(i)) for gaps at least c, or max\textsubscript{i} i·(d\um{^{2}}/Δ\_(i) + 1/Δ\_(i)\um{^{2}}) in general, to reach error δ \cite{r111}
    \item[Our result] O(Σ\textsubscript{i} (√d/Δ\textsubscript{i} + 1/Δ\textsubscript{i}\um{^{2}}) · log(K log(2/Δ\textsubscript{i})/δ)) copies with no knowledge of the gaps, by successive elimination with the purity estimator of \cite{r112}; for K = 2, Ω(√(d/Δ)) (implied by \cite{r113}) and Ω(log(1/δ)/Δ\um{^{2}})
    \item[Status] Claim, checked by simulation
    \item[Score] 2\,/\,10: A tight result on a restricted class, or a narrow open question of one paper answered
    \item[Posted] 12 November 2026, \href{https://github.com/ssenge/LAIF/tree/main/laif/purest-quantum-state-identification/}{\nolinkurl{laif/purest-quantum-state-identification}}~\cite{laif}
  \end{description}

  \subsubsection{Robust shadow tomography with few observables via random combinations}
  \InputIfFileExists{summaries/robust-shadow-tomography-few-observables.tex}{}{\noindent\fbox{\small Summary missing: \texttt{\detokenize{summaries/robust-shadow-tomography-few-observables.tex}}}\par}
  \begin{description}[leftmargin=7.6em,style=sameline,font=\normalfont\bfseries,itemsep=2pt]
    \item[Problem] Shadow tomography of M observables (‖O\textsubscript{i}‖ ≤ 1) in dimension d, non-adaptive single-copy measurements, γ-fraction of outcomes corrupted, M < d
    \item[Previous state] min\{O(γM), O(γ log(1/γ) max\textsubscript{i} ‖O\textsubscript{i}‖\textsubscript{H}S)\} \cite{r187}; lower bound \um{\tilde{Ω}}(γ√M) on a family of random observables \cite{r187}
    \item[Our result] Error O(γκ√(M log(1/γ))) with O(log(M/δ)/γ\um{^{2}}) copies by measuring random linear combinations, κ = sup\_ψ ‖(⟨ψ|O\textsubscript{i}|ψ⟩)\textsubscript{i}‖\um{_{2}}; lower bound Ω(γ√M/κ) for every family with O\textsubscript{i}\um{^{2}} = I and tr O\textsubscript{i} = 0 (implied by \cite{r187}); \um{\tilde{Θ}}(γ√M) on the family of \cite{r187} and for anticommuting observables (κ = 1)
    \item[Status] Claim; algebraic steps in Lean, checked by simulation
    \item[Score] 3\,/\,10: A new bound or a faster algorithm for a stated open problem in a niche
    \item[Posted] 12 November 2026, \href{https://github.com/ssenge/LAIF/tree/main/laif/robust-shadow-tomography-few-observables/}{\nolinkurl{laif/robust-shadow-tomography-few-observables}}~\cite{laif}
  \end{description}

  \subsubsection{Testing multipartite product states with local single-copy measurements}
  \InputIfFileExists{summaries/multipartite-product-testing-local.tex}{}{\noindent\fbox{\small Summary missing: \texttt{\detokenize{summaries/multipartite-product-testing-local.tex}}}\par}
  \begin{description}[leftmargin=7.6em,style=sameline,font=\normalfont\bfseries,itemsep=2pt]
    \item[Problem] Testing whether a pure state of n qudits of dimension d is fully product or at trace distance ε from it, single-copy local measurements; O(n√d ε\um{^{-2}}) asked in \cite{r117}
    \item[Previous state] O(n log n √d ε\um{^{-2}}), non-adaptive \cite{r117}; for qubits with non-local single-copy measurements, O(n ε\um{^{-2}}) adaptive (implied by \cite{r119})
    \item[Our result] O(d(n ε\um{^{-2}} + log d)) copies with two rounds of local measurements (local tomography, then a product check), so O(n ε\um{^{-2}}) for constant d
    \item[Status] Claim, checked by simulation
    \item[Score] 2\,/\,10: A tight result on a restricted class, or a narrow open question of one paper answered
    \item[Posted] 12 November 2026, \href{https://github.com/ssenge/LAIF/tree/main/laif/multipartite-product-testing-local/}{\nolinkurl{laif/multipartite-product-testing-local}}~\cite{laif}
  \end{description}

  \subsubsection{Ancilla-free single-copy Clifford testing needs order square root of n queries}
  \InputIfFileExists{summaries/clifford-testing-single-copy.tex}{}{\noindent\fbox{\small Summary missing: \texttt{\detokenize{summaries/clifford-testing-single-copy.tex}}}\par}
  \begin{description}[leftmargin=7.6em,style=sameline,font=\normalfont\bfseries,itemsep=2pt]
    \item[Problem] Testing whether an n-qubit unitary is Clifford or ε-far, single-copy queries without ancilla, adaptive
    \item[Previous state] Ω(n\textsuperscript{1/4}) queries \cite{r120}; upper bound Õ(n/ε\um{^{3}}) \cite{r120}
    \item[Our result] Ω(√n) queries, more precisely at least √(2n) − O(1), from uniform bounds on the inverse Gram matrix of the Clifford commutant and a sharper count in the proof of [120, Theorem 6.24]; the same order as single-copy stabilizer testing
    \item[Status] Claim; counting steps of Lemmas 1 and 2 in Lean; checked by computation for t ≤ 5
    \item[Score] 2\,/\,10: A tight result on a restricted class, or a narrow open question of one paper answered
    \item[Posted] 12 November 2026, \href{https://github.com/ssenge/LAIF/tree/main/laif/clifford-testing-single-copy/}{\nolinkurl{laif/clifford-testing-single-copy}}~\cite{laif}
  \end{description}

  \subsubsection{More T gates needed for informationally complete single-setting measurements}
  \InputIfFileExists{summaries/t-gates-informationally-complete-measurement.tex}{}{\noindent\fbox{\small Summary missing: \texttt{\detokenize{summaries/t-gates-informationally-complete-measurement.tex}}}\par}
  \begin{description}[leftmargin=7.6em,style=sameline,font=\normalfont\bfseries,itemsep=2pt]
    \item[Problem] T gates needed for an informationally complete single-setting measurement of n qubits (stabilizer ancillas, Clifford circuit with t T gates, stabilizer readout), conjectured 2n in \cite{r123}
    \item[Previous state] t ≥ 2n/log\um{_{2}}3 ≈ 1.26n necessary, t = 2n sufficient \cite{r123}
    \item[Our result] t ≥ (3 − log\um{_{2}}3)n ≈ 1.415n necessary, from a sharp count of Z-free Pauli strings in a coset of a subspace
    \item[Status] Claim, for any number of stabilizer ancillas; Lemma 2 and the final count in Lean; lemma checked exhaustively for t ≤ 4
    \item[Score] 2.5\,/\,10: A tight result on a restricted class, or a narrow open question of one paper answered
    \item[Posted] 12 November 2026, \href{https://github.com/ssenge/LAIF/tree/main/laif/t-gates-informationally-complete-measurement/}{\nolinkurl{laif/t-gates-informationally-complete-measurement}}~\cite{laif}
  \end{description}

  \subsubsection{Minimax entropy estimation near the maximally mixed state}
  \InputIfFileExists{summaries/entropy-estimation-projective-design.tex}{}{\noindent\fbox{\small Summary missing: \texttt{\detokenize{summaries/entropy-estimation-projective-design.tex}}}\par}
  \begin{description}[leftmargin=7.6em,style=sameline,font=\normalfont\bfseries,itemsep=2pt]
    \item[Problem] Entropy of a d-dimensional state near I/d (operator-norm ball of radius r ≤ 1/(4d)) from n outcomes of a fixed projective 2-design measurement, mean squared error
    \item[Previous state] minimax rate d\um{^{3}}r\um{^{2}}/n + d\um{^{4}}/n\um{^{2}} for r ≲ max\{(dn)\textsuperscript{−1/3}, (d\um{^{3}}n)\textsuperscript{−1/4}\} \cite{r125}
    \item[Our result] risk O(d\um{^{3}}r\um{^{2}}/n + d\um{^{4}}/n\um{^{2}}) on the whole ball, the minimax rate for n\textsuperscript{−1/2} ≤ r ≤ 1/(4d), for n ≳ d\um{^{3}} log d, by a power-series estimator of logarithmic degree from products of batch means of shadows \cite{r127,r128}, with a chain bound for products of centred shadows that is sharp in d (compare \cite{r126})
    \item[Status] Claim; scalar steps of the proof in Lean; checked numerically
    \item[Score] 2\,/\,10: A tight result on a restricted class, or a narrow open question of one paper answered
    \item[Posted] 12 November 2026, \href{https://github.com/ssenge/LAIF/tree/main/laif/entropy-estimation-projective-design/}{\nolinkurl{laif/entropy-estimation-projective-design}}~\cite{laif}
  \end{description}

  \subsubsection{Dimension-free variance bounds for U-statistics of classical shadows}
  \InputIfFileExists{summaries/shadow-u-statistics-rank-bounds.tex}{}{\noindent\fbox{\small Summary missing: \texttt{\detokenize{summaries/shadow-u-statistics-rank-bounds.tex}}}\par}
  \begin{description}[leftmargin=7.6em,style=sameline,font=\normalfont\bfseries,itemsep=2pt]
    \item[Problem] Order-j components ζ\textsubscript{j,k} of complete U-statistics of trace kernels from projected global Clifford shadows, projector of rank s, P ρ P ⪯ ΔP (open question in \cite{r126})
    \item[Previous state] ζ\textsubscript{j,k} ≤ 3s(d + 1)\textsuperscript{2(j−1)} Δ\textsuperscript{2(k−j)} for j ≥ 3, and for j = 2 with k ≥ 3 \cite{r126}; entropy-functional risk bound for 2L(d + 1)\um{^{2}} ≤ ηNΔ\um{^{2}} \cite{r126}
    \item[Our result] ζ\textsubscript{j,k} ≤ (3s)\textsuperscript{j} Δ\textsuperscript{2(k−j)} for every state, free of the dimension d, from a chain bound for products of centred shadows under any projective 3-design; the entropy-functional bound then holds for 6Ls ≤ ηNΔ\um{^{2}} in every dimension
    \item[Status] Claim; scalar steps in Lean; checked numerically
    \item[Score] 2.5\,/\,10: A tight result on a restricted class, or a narrow open question of one paper answered
    \item[Posted] 12 November 2026, \href{https://github.com/ssenge/LAIF/tree/main/laif/shadow-u-statistics-rank-bounds/}{\nolinkurl{laif/shadow-u-statistics-rank-bounds}}~\cite{laif}
  \end{description}

  \subsubsection{Learning Gaussian unitaries with sequential doubling queries}
  \InputIfFileExists{summaries/gaussian-unitary-learning-doubling.tex}{}{\noindent\fbox{\small Summary missing: \texttt{\detokenize{summaries/gaussian-unitary-learning-doubling.tex}}}\par}
  \begin{description}[leftmargin=7.6em,style=sameline,font=\normalfont\bfseries,itemsep=2pt]
    \item[Problem] Learning an m-mode Gaussian unitary D\textsubscript{r} U\textsubscript{S} (‖S‖ ≤ z) to error ε in the diamond norm at mean photon number \um{\bar{n}}, inputs with at most \um{\bar{n}}\textsubscript{i}n photons; matching bounds open \cite{r131}
    \item[Previous state] Θ(m\um{^{4}}z\um{^{8}}(\um{\bar{n}} + 1)\um{^{2}}(\um{\bar{n}}\textsubscript{i}n + 1)\textsuperscript{1/2}(m + log(m/δ))/(\um{\bar{n}}\textsubscript{i}n ε\um{^{4}})) parallel queries for \um{\bar{n}}\textsubscript{i}n ≥ (2m)\textsuperscript{4/3} \cite{r131}
    \item[Our result] O(m\um{^{2}}(m + log(L/δ))(\um{\bar{n}} + 1)/(ñ ε\um{^{2}})) with ñ = min\{\um{\bar{n}}\textsubscript{i}n, O(m + log(L/δ))\}, plus lower-order terms in 1/ε, for \um{\bar{n}}\textsubscript{i}n ≥ 5m/4, in a different access model with sequential, adaptive queries: chains of doubling length amplify the residual error, and only coherent probes, known Gaussian operations and heterodyne detection are used; the square root in the continuity bound of \cite{r132} is attained by phase rotations, as in [132, Lemma S4]
    \item[Status] Claim; scalar steps in Lean; checked numerically
    \item[Score] 3\,/\,10: A new bound or a faster algorithm for a stated open problem in a niche
    \item[Posted] 12 November 2026, \href{https://github.com/ssenge/LAIF/tree/main/laif/gaussian-unitary-learning-doubling/}{\nolinkurl{laif/gaussian-unitary-learning-doubling}}~\cite{laif}
  \end{description}

  \subsubsection{Learning non-unitary bosonic Gaussian channels in energy-constrained diamond norm}
  \InputIfFileExists{summaries/gaussian-channel-learning.tex}{}{\noindent\fbox{\small Summary missing: \texttt{\detokenize{summaries/gaussian-channel-learning.tex}}}\par}
  \begin{description}[leftmargin=7.6em,style=sameline,font=\normalfont\bfseries,itemsep=2pt]
    \item[Problem] Learning an m-mode bosonic Gaussian channel Φ\textsubscript{X,Y,d} (non-unitary, ‖X‖ ≤ z, ‖Y‖ ≤ y) to error ε in the energy-constrained diamond norm at mean photon number E; stated open in \cite{r131,r135}
    \item[Previous state] No query bound for non-unitary channels; O(m\um{^{4}}z\um{^{8}}(E + 1)\um{^{2}}(\um{\bar{n}}\textsubscript{i}n + 1)\textsuperscript{1/2}(m + log(m/δ))/(\um{\bar{n}}\textsubscript{i}n ε\um{^{4}})) parallel queries for Gaussian unitaries, \um{\bar{n}}\textsubscript{i}n ≥ (2m)\textsuperscript{4/3} \cite{r131}
    \item[Our result] Polynomial in m, z, y, E, 1/ε: O(poly · log(1/δ)/ε\um{^{2}}) queries for channels with noise margin ξ (Y − ξXX\um{^{T}} + iΩ − iXΩX\um{^{T}} ⪰ 0), O(poly · log(1/δ)/ε\um{^{4}}) when σ\textsubscript{m}in(Ω − XΩX\um{^{T}}) ≥ a (pure loss, quantum-limited amplifiers, every one-mode channel with det X ≠ 1), O(poly · log(1/δ)/ε\um{^{10}}) in general; from perturbation bounds d\textsubscript{E}(Φ\um{_{1}}, Φ\um{_{2}}) = O(δ/ξ\um{^{2}}) with a noise margin, O(δ\textsuperscript{1/2}) when σ\textsubscript{m}in(Ω − XΩX\um{^{T}}) ≥ a, and O(δ\textsuperscript{1/5}) in general, by teleportation simulation with finite squeezing and by dilations whose distance is linear in the distance of the X matrices
    \item[Status] Claim; scalar steps in Lean, checked numerically
    \item[Score] 3\,/\,10: A new bound or a faster algorithm for a stated open problem in a niche
    \item[Posted] 12 November 2026, \href{https://github.com/ssenge/LAIF/tree/main/laif/gaussian-channel-learning/}{\nolinkurl{laif/gaussian-channel-learning}}~\cite{laif}
  \end{description}

  \subsubsection{Fractional colourings of large-expectation Pauli sets for product states}
  \InputIfFileExists{summaries/pauli-fractional-colouring-product-states.tex}{}{\noindent\fbox{\small Summary missing: \texttt{\detokenize{summaries/pauli-fractional-colouring-product-states.tex}}}\par}
  \begin{description}[leftmargin=7.6em,style=sameline,font=\normalfont\bfseries,itemsep=2pt]
    \item[Problem] Fractional colouring of the anticommutation graph of the Pauli strings P with |tr(ρP)| ≥ ε; conjectured O(ε\um{^{-2}}) for all states \cite{r129}, refuted in general, with κ such that O(ε\textsuperscript{−κ}) holds left open \cite{r130}
    \item[Previous state] O(ε\um{^{-2}}) conjectured for all states \cite{r129}, refuted in general, κ open \cite{r130}
    \item[Our result] χ\textsubscript{f} ≤ ε\um{^{-2}} for products of single-qubit states, pure or mixed, and their Clifford images, with constant 1 attained; so the conjecture of \cite{r129} holds for these states, and the question of \cite{r130} has κ = 2 for them
    \item[Status] Claim; combinatorial core in Lean
    \item[Score] 1.5\,/\,10: A corollary of known results, a certified known optimum, or a classical baseline that matches or beats a published claim
    \item[Posted] 12 November 2026, \href{https://github.com/ssenge/LAIF/tree/main/laif/pauli-fractional-colouring-product-states/}{\nolinkurl{laif/pauli-fractional-colouring-product-states}}~\cite{laif}
  \end{description}

  \subsubsection{Shadow norm of one-body observables for photonic classical shadows}
  \InputIfFileExists{summaries/photonic-shadow-norm-one-body.tex}{}{\noindent\fbox{\small Summary missing: \texttt{\detokenize{summaries/photonic-shadow-norm-one-body.tex}}}\par}
  \begin{description}[leftmargin=7.6em,style=sameline,font=\normalfont\bfseries,itemsep=2pt]
    \item[Problem] Shadow norm of one-body observables dΓ(h) = Σ h\textsubscript{i}j a\textsubscript{i}†a\textsubscript{j} for photonic classical shadows (random passive linear optics, photon counting, n photons in m modes); ‖O\um{_{0}}‖\um{^{2}}\textsubscript{P} ≤ (m\um{^{2}} − 1)(m + 1)‖O\um{_{0}}‖\um{^{2}}\_∞ from \cite{r136}
    \item[Previous state] ‖O\um{_{0}}‖\um{^{2}}\textsubscript{P} ≤ (m\um{^{2}} − 1)(m + 1)‖O\um{_{0}}‖\um{^{2}}\_∞ \cite{r136}
    \item[Our result] n(m + 1)/(m + 2)(‖h\um{_{0}}‖\um{_{2}}\um{^{2}} + 2‖h\um{_{0}}‖\um{^{2}}) + n(n − 1)‖h\um{_{0}}‖\um{^{2}} ≤ ‖O\um{_{0}}‖\um{^{2}}\textsubscript{P} ≤ n\um{^{2}}(m + 1)/(m + 2)(‖h\um{_{0}}‖\um{_{2}}\um{^{2}} + 2‖h\um{_{0}}‖\um{^{2}}), so ‖O\um{_{0}}‖\um{^{2}}\textsubscript{P} ≤ (m + 1)‖O\um{_{0}}‖\um{^{2}}\_∞, and ≤ 4‖O\um{_{0}}‖\um{^{2}}\_∞ for hopping and occupation terms in every m
    \item[Status] Claim, checked by simulation
    \item[Score] 2.5\,/\,10: A tight result on a restricted class, or a narrow open question of one paper answered
    \item[Posted] 12 November 2026, \href{https://github.com/ssenge/LAIF/tree/main/laif/photonic-shadow-norm-one-body/}{\nolinkurl{laif/photonic-shadow-norm-one-body}}~\cite{laif}
  \end{description}

  \subsubsection{Sharper error guarantees for agnostic process tomography}
  \InputIfFileExists{summaries/agnostic-process-tomography.tex}{}{\noindent\fbox{\small Summary missing: \texttt{\detokenize{summaries/agnostic-process-tomography.tex}}}\par}
  \begin{description}[leftmargin=7.6em,style=sameline,font=\normalfont\bfseries,itemsep=2pt]
    \item[Problem] Agnostic process tomography of unitary classes: error α·opt + ε in the average distance d\textsubscript{a}vg (finite classes, circuits of G gates) and in the normalized 2-norm distance d\textsubscript{F} of channel states (from agnostic state tomography); 1-agnostic asked for in \cite{r139}
    \item[Previous state] opt\textsuperscript{1/4} + ε in d\textsubscript{a}vg, 2\textsuperscript{1/4}opt\textsuperscript{1/2} + ε in d\textsubscript{F} \cite{r139}
    \item[Our result] d\textsubscript{a}vg ≤ min\{√2·opt, opt\textsuperscript{1/4}\} + ε with O(log(|C|/δ)/ε\um{^{4}}) queries, and opt + ε for one qubit, against opt\textsuperscript{1/4} + ε \cite{r139}; d\textsubscript{F} ≤ opt + ε (1-agnostic) at the same cost, against 2\textsuperscript{1/4}opt\textsuperscript{1/2} + ε \cite{r139}; both from ‖φ − σ‖\um{_{2}}\um{^{2}} = 1 − 2⟨φ|σ|φ⟩ + tr σ\um{^{2}} ∈ [d\textsubscript{t}r\um{^{2}}, 2d\textsubscript{t}r\um{^{2}}] for pure φ
    \item[Status] Claim, checked by script
    \item[Score] 2\,/\,10: A tight result on a restricted class, or a narrow open question of one paper answered
    \item[Posted] 12 November 2026, \href{https://github.com/ssenge/LAIF/tree/main/laif/agnostic-process-tomography/}{\nolinkurl{laif/agnostic-process-tomography}}~\cite{laif}
  \end{description}

  \subsubsection{Dimension-free parameter estimation under quantum local differential privacy}
  \InputIfFileExists{summaries/private-parameter-estimation.tex}{}{\noindent\fbox{\small Summary missing: \texttt{\detokenize{summaries/private-parameter-estimation.tex}}}\par}
  \begin{description}[leftmargin=7.6em,style=sameline,font=\normalfont\bfseries,itemsep=2pt]
    \item[Problem] Scalar parameter of a state family ρ\_λ on ℂ\textsuperscript{d} estimated from copies privatized by an ε-locally private quantum channel; O(d/(αε\um{^{2}})) copies for qudits, with the dependence on d not known to be tight \cite{r146}
    \item[Previous state] O(d/(αε\um{^{2}})) copies \cite{r146}
    \item[Our result] Private quantum Fisher information between (e\textasciicircum{}ε−1)\um{^{2}}/(e\textasciicircum{}ε+1)\um{^{2}}·‖∂ρ‖\um{_{1}}\um{^{2}} and (e\textasciicircum{}ε−1)\um{^{2}}/(2(e\textasciicircum{}ε+1))·‖∂ρ‖\um{_{1}}\um{^{2}} in every dimension, attained by a two-outcome measurement with randomized response: Θ(1/(αε\um{^{2}}‖∂ρ‖\um{_{1}}\um{^{2}})) copies for ε ≤ 1 with no factor d; for pure families the two bounds differ by at most a factor 2.62 for every ε
    \item[Status] Claim, checked by script
    \item[Score] 2\,/\,10: A tight result on a restricted class, or a narrow open question of one paper answered
    \item[Posted] 12 November 2026, \href{https://github.com/ssenge/LAIF/tree/main/laif/private-parameter-estimation/}{\nolinkurl{laif/private-parameter-estimation}}~\cite{laif}
  \end{description}

  \subsubsection{Testing whether many unknown pure states are identical}
  \InputIfFileExists{summaries/quantum-state-identity-testing.tex}{}{\noindent\fbox{\small Summary missing: \texttt{\detokenize{summaries/quantum-state-identity-testing.tex}}}\par}
  \begin{description}[leftmargin=7.6em,style=sameline,font=\normalfont\bfseries,itemsep=2pt]
    \item[Problem] Deciding whether n unknown pure states are pairwise close (fidelity ≥ 1 − ε) or some pair is far (fidelity ≤ ε), copies of each state; O(log(n/δ)/(1/2 − √ε)\um{^{2}}) for ε < 1/4, with ε ∈ [1/4, 1/2) and the dependence on ε open \cite{r175}
    \item[Previous state] O(log(n/δ)/(1/2 − √ε)\um{^{2}}) for ε < 1/4 \cite{r175}
    \item[Our result] O(log(n/δ)/(1 − 2ε)\um{^{2}}) copies for every ε < 1/2 and every dimension, implied by threshold search \cite{r176}; at least log(1/(4δ(1 − δ)))/log(1/(4ε(1 − ε))) ≥ 4ε(1 − ε) log(1/(4δ(1 − δ)))/(1 − 2ε)\um{^{2}} copies, so Θ(log(1/δ)/(1 − 2ε)\um{^{2}}) for fixed n, δ ≤ 1/3 and ε ≥ 1/4 (Lean: scalar steps)
    \item[Status] Claim; scalar steps in Lean, assuming threshold search \cite{r176}
    \item[Score] 2\,/\,10: A tight result on a restricted class, or a narrow open question of one paper answered
    \item[Posted] 21 November 2026, \href{https://github.com/ssenge/LAIF/tree/main/laif/quantum-state-identity-testing/}{\nolinkurl{laif/quantum-state-identity-testing}}~\cite{laif}
  \end{description}

  \subsubsection{Fisher information guarantees of projective designs at even orders}
  \InputIfFileExists{summaries/projective-design-fisher-guarantee.tex}{}{\noindent\fbox{\small Summary missing: \texttt{\detokenize{summaries/projective-design-fisher-guarantee.tex}}}\par}
  \begin{description}[leftmargin=7.6em,style=sameline,font=\normalfont\bfseries,itemsep=2pt]
    \item[Problem] Smallest Fisher floor η\textsubscript{d}es(d, t) over all projective t-designs (the fraction of quantum Fisher information that every t-design measurement keeps for every pure state and direction), even orders open; for qubits 387/1024 ≤ η\textsubscript{d}es(2, 4) ≤ 7/18, 521/1200 ≤ η\textsubscript{d}es(2, 6) ≤ 7/16, 1409/3072 ≤ η\textsubscript{d}es(2, 8) ≤ 23/50, and 0.3525 ≤ η\textsubscript{d}es(3, 4) ≤ 0.375 \cite{r184}
    \item[Previous state] 387/1024 ≤ η(2,4) ≤ 7/18, 0.3525 ≤ η(3,4) ≤ 0.375 \cite{r184}
    \item[Our result] η\textsubscript{d}es(2, 4) = (119 + 4√6 − (11 + 5√6)√(4 − √6))/261 = 0.38256841…, attained by an explicit 4-design; 0.4359033629 ≤ η\textsubscript{d}es(2, 6) ≤ 0.4359033733, 0.4594193577 ≤ η\textsubscript{d}es(2, 8) ≤ 0.4594193687; 0.3594473 ≤ η\textsubscript{d}es(3, 4) ≤ 0.3594530, with d = 4, 5 in the folder; dual polynomial certificates and explicit designs
    \item[Status] Certificates checked in exact arithmetic, signs at t = 4 by interval arithmetic
    \item[Score] 3\,/\,10: A new bound or a faster algorithm for a stated open problem in a niche
    \item[Posted] 21 November 2026, \href{https://github.com/ssenge/LAIF/tree/main/laif/projective-design-fisher-guarantee/}{\nolinkurl{laif/projective-design-fisher-guarantee}}~\cite{laif}
  \end{description}

  \subsubsection{Faster test of dephasing noise against its depolarizing model}
  \InputIfFileExists{summaries/noise-model-dephasing-test.tex}{}{\noindent\fbox{\small Summary missing: \texttt{\detokenize{summaries/noise-model-dephasing-test.tex}}}\par}
  \begin{description}[leftmargin=7.6em,style=sameline,font=\normalfont\bfseries,itemsep=2pt]
    \item[Problem] Deciding whether a device's noise is dephasing in an unknown fixed basis or its depolarizing model M\textsubscript{p} (equal entanglement and average gate fidelities), ordinary adaptive circuits with quantum memory and one call at a time on ℂ\textsuperscript{d}; sharpening the bounds named as open in \cite{r239}
    \item[Previous state] O(d\um{^{2}}/p) calls \cite{r239}; lower bound Ω(d\textsuperscript{1/16}/p) for d = 2\textsuperscript{n} \cite{r239}
    \item[Our result] O(d/p) calls: blocks of O(1/p) consecutive calls, one random input state, and a 2-norm certification test \cite{r240} on O(d) stored outputs; parallel strategies need Ω(√d/p) calls
    \item[Status] Claim; Lean for the moment, distance and constant steps
    \item[Score] 2\,/\,10: A tight result on a restricted class, or a narrow open question of one paper answered
    \item[Posted] 21 November 2026, \href{https://github.com/ssenge/LAIF/tree/main/laif/noise-model-dephasing-test/}{\nolinkurl{laif/noise-model-dephasing-test}}~\cite{laif}
  \end{description}

  \subsubsection{Copy complexity of distributed inner product estimation for bosonic states}
  \InputIfFileExists{summaries/cv-inner-product-energy-bound.tex}{}{\noindent\fbox{\small Summary missing: \texttt{\detokenize{summaries/cv-inner-product-energy-bound.tex}}}\par}
  \begin{description}[leftmargin=7.6em,style=sameline,font=\normalfont\bfseries,itemsep=2pt]
    \item[Problem] Distributed inner product estimation for m-mode bosonic states with mean total photon number at most m(E − 1/2), local operations and classical communication; optimal copy complexity named as open in \cite{r241}
    \item[Previous state] O(max\{1/ε\um{^{2}}, (1 + 4mE/ε)\textsuperscript{m/2}/ε\}) copies \cite{r241}; lower bound Ω(1/ε\um{^{2}}) \cite{r112}, none growing with m or E
    \item[Our result] Lower bound Ω(((E − 1/2)/(100ε))\textsuperscript{m/2}/ε) for every protocol, by placing the hard instance of \cite{r112} on a photon-number shell; upper bound O(max\{1/ε\um{^{2}}, (e + 4e(E − 1/2)/ε)\textsuperscript{m/2}/ε\}) with a total photon cutoff. Exponents of 1/ε and E − 1/2 are tight for fixed m and ε ≤ 10\um{^{-4}}
    \item[Status] Claim; Lean for the counting bounds and constants
    \item[Score] 2\,/\,10: A tight result on a restricted class, or a narrow open question of one paper answered
    \item[Posted] 21 November 2026, \href{https://github.com/ssenge/LAIF/tree/main/laif/cv-inner-product-energy-bound/}{\nolinkurl{laif/cv-inner-product-energy-bound}}~\cite{laif}
  \end{description}

  \subsubsection{Optimal copy complexity of anti-symmetrizing an unknown quantum state}
  \InputIfFileExists{summaries/antisymmetrization-copy-complexity.tex}{}{\noindent\fbox{\small Summary missing: \texttt{\detokenize{summaries/antisymmetrization-copy-complexity.tex}}}\par}
  \begin{description}[leftmargin=7.6em,style=sameline,font=\normalfont\bfseries,itemsep=2pt]
    \item[Problem] Anti-symmetrization: preparing the anti-symmetric state of the support of an unknown rank-r state on ℂ\textsuperscript{d} (eigenvalues λ\textsubscript{i}, d > r) from n copies, any channel on the copies; optimal copy count named as open in \cite{r251}
    \item[Previous state] O(r/λ\textsubscript{m}in) copies \cite{r251}; lower bound Ω(1/λ\textsubscript{m}in), implicit in \cite{r251}
    \item[Our result] Θ(Σ\textsubscript{i} 1/λ\textsubscript{i} + log(1/δ)/λ\textsubscript{m}in) copies for every protocol, so no protocol uses O(1/λ\textsubscript{m}in) on flat spectra; exact optimal fidelity E[1/C(d − L\textsubscript{n}, r − L\textsubscript{n})], L\textsubscript{n} the number of rows of the label of weak symmetric-group sampling \cite{r252}, and P(L\textsubscript{n} = r) for permutation protocols
    \item[Status] Claim; Lean for the combinatorial identity and constants
    \item[Score] 3\,/\,10: A new bound or a faster algorithm for a stated open problem in a niche
    \item[Posted] 22 November 2026, \href{https://github.com/ssenge/LAIF/tree/main/laif/antisymmetrization-copy-complexity/}{\nolinkurl{laif/antisymmetrization-copy-complexity}}~\cite{laif}
  \end{description}

  \subsubsection{PAC learning on quantum states needs the inverse Gram eigenvalue}
  \InputIfFileExists{summaries/pac-quantum-states-gram.tex}{}{\noindent\fbox{\small Summary missing: \texttt{\detokenize{summaries/pac-quantum-states-gram.tex}}}\par}
  \begin{description}[leftmargin=7.6em,style=sameline,font=\normalfont\bfseries,itemsep=2pt]
    \item[Problem] Sample complexity of PAC learning functions on linearly independent pure states from one labelled copy per example, VC dimension d, smallest eigenvalue λ of the matrix of inner products \cite{r275}; which parameters characterize it is left open in \cite{r275}
    \item[Previous state] O((d + ln(1/δ))/(ελ)) [275, Theorem 2]; Ω(d/ε + ln(1/δ)/ε) plus a divergence term [275, Theorem 1]
    \item[Our result] Ω(d/(ελ)) for every d ≥ 8 and every λ ∈ [1/d, 1], and Θ((d + ln(1/δ))/(ελ)) with the δ term implied by [275, Theorem 1], on states √(1 − λ)u + √λe\textsubscript{i} with one orthogonal heavy state, so the dependence on d of [275, Theorem 2] is tight up to constants and no bound A·d/ε + g(λ, ε, δ) with a constant A holds; information bound through the entropy of the average example, as in \cite{r276}, with the overlaps cancelling the logarithm
    \item[Status] Claim; spectrum, rank-one block and the identities for Δ(f) in Lean; information per example checked exactly by script for d ≤ 10
    \item[Score] 3\,/\,10: A new bound or a faster algorithm for a stated open problem in a niche
    \item[Posted] 22 November 2026, \href{https://github.com/ssenge/LAIF/tree/main/laif/pac-quantum-states-gram/}{\nolinkurl{laif/pac-quantum-states-gram}}~\cite{laif}
  \end{description}

  \subsubsection{Universal approximation by single-layer quantum models with fixed observable}
  \InputIfFileExists{summaries/single-layer-fixed-observable-approximation.tex}{}{\noindent\fbox{\small Summary missing: \texttt{\detokenize{summaries/single-layer-fixed-observable-approximation.tex}}}\par}
  \begin{description}[leftmargin=7.6em,style=sameline,font=\normalfont\bfseries,itemsep=2pt]
    \item[Problem] Single-layer quantum models with the fixed observable Z ⊗ I and single-qubit z-rotation encoding of x ∈ [0, 2π)\textsuperscript{N}; whether this observable approximates every square-integrable function, named as open in \cite{r261}
    \item[Previous state] approximation of all of L\um{^{2}} only with target-dependent observables of unbounded norm \cite{r262}
    \item[Our result] L\um{^{2}} closure of the models is exactly \{|g| ≤ 1\} (uniform closure: continuous g with |g| ≤ 1): every g with |g| ≤ 1 is reached exactly as the arithmetic mean of its partial frequency sums, by dilation of a constant-diagonal matrix; rescaled observables c\textsubscript{k} Z ⊗ I reach all of L\um{^{2}}; trigonometric polynomials with sup |g| ≤ 1 − η are reached exactly; other amplitudes give K ∗ g for every nonnegative trigonometric kernel K of degree at most R with mean 1, so the classical kernel rates O(ω(g, 1/R)) and 15‖g″‖/R\um{^{2}} hold; for sup |g| ≤ 1 − η and Σ|k||ĝ(k)| < ∞, the best L\um{^{2}} error lies between the best errors of degree R and R + 1 − c, with c depending on g, for large R (the last three statements in one variable)
    \item[Status] Claim
    \item[Score] 2\,/\,10: A tight result on a restricted class, or a narrow open question of one paper answered
    \item[Posted] 22 November 2026, \href{https://github.com/ssenge/LAIF/tree/main/laif/single-layer-fixed-observable-approximation/}{\nolinkurl{laif/single-layer-fixed-observable-approximation}}~\cite{laif}
  \end{description}

  \subsubsection{Classical sampling for a transformer layer with block-encoding normalization}
  \InputIfFileExists{summaries/transformer-layer-classical-sampling.tex}{}{\noindent\fbox{\small Summary missing: \texttt{\detokenize{summaries/transformer-layer-classical-sampling.tex}}}\par}
  \begin{description}[leftmargin=7.6em,style=sameline,font=\normalfont\bfseries,itemsep=2pt]
    \item[Problem] One transformer layer (attention, layer normalization, feed-forward network) for token j with the block-encoding score scaling α\um{_{0}} = α\textsubscript{s}\um{^{2}}α\textsubscript{w}\um{^{2}} of \cite{r263}; stated as having at least a quadratic separation from classical sampling, which is open in the polylog-norm regime \cite{r263}
    \item[Previous state] quantum Õ(d α\textsubscript{s} α\textsubscript{w} α\textsubscript{m}\um{^{3}}/(ς ς′)) state preparation, Õ(√N d) under the norms of \cite{r263}; classical Θ(‖S‖\textsubscript{F}\um{^{2}}‖W\textsubscript{v}‖\textsubscript{F}\um{^{2}}/ε\um{^{2}}) as stated in \cite{r263}
    \item[Our result] classical uniform sampling of m = O((1 + α\textsubscript{m}\um{^{2}})\um{^{2}} ‖S‖\textsubscript{F}\um{^{2}} α\textsubscript{w}\um{^{2}}/(N ς\um{^{2}} ς′\um{^{2}} ε\um{^{2}})) tokens outputs the layer to ℓ\um{_{2}} error ε, O(1/ε\um{^{2}}) samples under the assumptions of \cite{r263}; softmax weights within e\textsuperscript{±2} of 1/N, so the partition function is easy; possible gap: the matrix-vector lemma used in \cite{r263} already carries a factor 1/N here
    \item[Status] Claim
    \item[Score] 1\,/\,10: A corollary of known results, a certified known optimum, or a classical baseline that matches or beats a published claim
    \item[Posted] 22 November 2026, \href{https://github.com/ssenge/LAIF/tree/main/laif/transformer-layer-classical-sampling/}{\nolinkurl{laif/transformer-layer-classical-sampling}}~\cite{laif}
  \end{description}

  \subsubsection{One classical attention head computes every fixed subset parity}
  \InputIfFileExists{summaries/attention-subset-parity.tex}{}{\noindent\fbox{\small Summary missing: \texttt{\detokenize{summaries/attention-subset-parity.tex}}}\par}
  \begin{description}[leftmargin=7.6em,style=sameline,font=\normalfont\bfseries,itemsep=2pt]
    \item[Problem] Parities χ\textsubscript{S} = ∏\textsubscript{j∈S} x\textsubscript{j} of |S| ≤ k tokens; stated in [266, Theorem 1] as not representable by one classical attention layer of budget mHp = o(N/log log N), which a quantum attention head realizes at depth O(log k) \cite{r266}
    \item[Previous state] lower bound of [266, Lemma 1] for the matching task MATCH\textsubscript{k} \cite{r267}
    \item[Our result] one attention head with m = 1, H = 1, p = O(log N) computes every fixed χ\textsubscript{S} in the model of \cite{r267}, and with m = 2 one fixed layer computes χ\textsubscript{S} for S given as input marks; possible gap: the separation of [266, Theorem 1] compares with a bound for a different task; the 2\textasciicircum{}Ω(k) norm claim of [266, Proposition 1] for parities differs from the poly(k) constructions for symmetric sparse functions in \cite{r268}
    \item[Status] Claim
    \item[Score] 1\,/\,10: A corollary of known results, a certified known optimum, or a classical baseline that matches or beats a published claim
    \item[Posted] 22 November 2026, \href{https://github.com/ssenge/LAIF/tree/main/laif/attention-subset-parity/}{\nolinkurl{laif/attention-subset-parity}}~\cite{laif}
  \end{description}

  \subsubsection{Quantum reservoir complexity bounds polynomial in the number of qubits}
  \InputIfFileExists{summaries/quantum-reservoir-complexity-bounds.tex}{}{\noindent\fbox{\small Summary missing: \texttt{\detokenize{summaries/quantum-reservoir-complexity-bounds.tex}}}\par}
  \begin{description}[leftmargin=7.6em,style=sameline,font=\normalfont\bfseries,itemsep=2pt]
    \item[Problem] Random-sign complexity of quantum reservoir classes on n qubits with linear or polynomial readout \cite{r269}; stated in [269, Section 4.2.1] as exponential in n for the linear readout
    \item[Previous state] exponential in n times 1/√k [269, Corollary 11]
    \item[Our result] O((C\textsubscript{m}ax + n) n √((n + ln(1/(1 − r)) + ln n + ln(1 + ΔJ + Δγ))/k)) for the partial-trace reservoir with linear readout under (AT2), polynomial in n for every class of [269, Theorem 4] with readouts bounded polynomially in n, under the contraction condition (AT2) of \cite{r269}; possible gap: the contraction constant of [269, Lemma 15] lacks a square root, and for n ≥ 2 uniform couplings give two fixed states, so (AT2) fails on every parameter box of \cite{r269}
    \item[Status] Claim
    \item[Score] 1.5\,/\,10: A corollary of known results, a certified known optimum, or a classical baseline that matches or beats a published claim
    \item[Posted] 22 November 2026, \href{https://github.com/ssenge/LAIF/tree/main/laif/quantum-reservoir-complexity-bounds/}{\nolinkurl{laif/quantum-reservoir-complexity-bounds}}~\cite{laif}
  \end{description}

  \subsubsection{The photon threshold of multi-photon quantum neural networks}
  \InputIfFileExists{summaries/photon-qnn-fixed-observable-threshold.tex}{}{\noindent\fbox{\small Summary missing: \texttt{\detokenize{summaries/photon-qnn-fixed-observable-threshold.tex}}}\par}
  \begin{description}[leftmargin=7.6em,style=sameline,font=\normalfont\bfseries,itemsep=2pt]
    \item[Problem] Approximation by multi-photon quantum neural networks (n photons, m modes, L encoding layers) with a fixed observable; [285, Lemma 6] reaches all trigonometric polynomials of degree min\{n, m − 2\}L, above which the photon number stops helping
    \item[Previous state] P\_\{min\{n, m−2\}L\} ⊆ H\textsubscript{g} and error C\textsubscript{K}‖f\textasciicircum{}(K)‖/(min\{n, m − 2\}L)\textsuperscript{K} [285, Lemma 6, Theorem 2]; necessary N ≤ min\{nL, (m − 1)L + ⌊(m − 1)/2⌋\} [285, eq. (B30)]
    \item[Our result] P\textsubscript{(m−1)L} ⊆ H\textsubscript{g} for n ≥ m − 1, so the threshold of [285, Lemma 6] improves to m − 1 and the error bound holds with min\{n, m − 1\}L; tight up to ⌊(m − 1)/2⌋ in the degree, and for m = 3 the reachable degree doubles. A degree m − 1 polynomial constant on a circle in the simplex, whose m − 1 multipliers stay independent, with the open mapping step of \cite{r285}
    \item[Status] Claim; exact check for m ≤ 6, L ≤ 3, numerical for m = 7; circle identity, multipliers and frequency split in Lean
    \item[Score] 1.5\,/\,10: A corollary of known results, a certified known optimum, or a classical baseline that matches or beats a published claim
    \item[Posted] 22 November 2026, \href{https://github.com/ssenge/LAIF/tree/main/laif/photon-qnn-fixed-observable-threshold/}{\nolinkurl{laif/photon-qnn-fixed-observable-threshold}}~\cite{laif}
  \end{description}

  \subsubsection{Learning the closest determinant state from single-copy measurements}
  \InputIfFileExists{summaries/closest-determinant-state-copies.tex}{}{\noindent\fbox{\small Summary missing: \texttt{\detokenize{summaries/closest-determinant-state-copies.tex}}}\par}
  \begin{description}[leftmargin=7.6em,style=sameline,font=\normalfont\bfseries,itemsep=2pt]
    \item[Problem] Learning the determinant state (antisymmetrized product of n orbitals in m modes) of largest fidelity with an unknown n-fermion state, to OPT − ε with probability 1 − δ
    \item[Previous state] O(m\um{^{2}}n\um{^{2}} log(m/δ)/ε\um{^{2}}) + Õ(n\um{^{6}}/ε\um{^{4}}) copies with entangled measurements [290, Theorem 2 and Appendix C]
    \item[Our result] implied by \cite{r292}: O((mk log(k/ε) + log(1/δ))/ε\um{^{2}}) copies, k = min\{n, m − n\}, with single-copy global random-circuit shadows of \cite{r292} and selection over a finite set of determinant states; with the matchgate measurements of \cite{r291} and poly(m)-time estimates, an extra factor b(m) of order √m log m; Ω(log(1/δ)/ε\um{^{2}}) for every algorithm, so the exponent of 1/ε is optimal; Ω(m/ε\um{^{2}}) for every non-adaptive single-copy algorithm, so optimal in that class up to k log(k/ε); Ω(m/(ε log(2 + εm))) for any measurement; closest pure free-fermion state with O(m\um{^{2}} log(m/ε)/ε\um{^{2}}) copies; running time exponential in mk
    \item[Status] Claim; variance bounds of \cite{r292} and \cite{r291}, b(m) checked exactly for m = 3, inequalities checked by script
    \item[Score] 2\,/\,10: A tight result on a restricted class, or a narrow open question of one paper answered
    \item[Posted] 23 November 2026, \href{https://github.com/ssenge/LAIF/tree/main/laif/closest-determinant-state-copies/}{\nolinkurl{laif/closest-determinant-state-copies}}~\cite{laif}
  \end{description}

  \subsubsection{Learning bipartite graph states in three adaptive rounds}
  \InputIfFileExists{summaries/graph-state-hidden-bipartition.tex}{}{\noindent\fbox{\small Summary missing: \texttt{\detokenize{summaries/graph-state-hidden-bipartition.tex}}}\par}
  \begin{description}[leftmargin=7.6em,style=sameline,font=\normalfont\bfseries,itemsep=2pt]
    \item[Problem] Identifying an unknown graph state of a connected bipartite d-regular graph with hidden bipartition from single-qubit Pauli measurements, almost every graph of the hard distribution of \cite{r302} (⌈ln n⌉ ≤ d, d\um{^{3}} ln n ≤ n)
    \item[Previous state] Θ(d\um{^{2}} log n) copies for nonadaptive learners, on the whole class and on the hard distribution; O(d log\um{^{2}} n/log log n) copies with D\textsubscript{n} + 1 adaptive rounds on the whole class; Ω(d log n) for adaptive learners \cite{r302}
    \item[Our result] O(d log n) copies with three adaptive rounds of X/Z settings, for all but a vanishing fraction of the graphs of the hard distribution, so Θ(d log n) there; the worst case over the class stays open
    \item[Status] Claim; Lemma 1 checked on state vectors, learner simulated up to n = 20000, failure bounds evaluated in log space
    \item[Score] 2\,/\,10: A tight result on a restricted class, or a narrow open question of one paper answered
    \item[Posted] 24 November 2026, \href{https://github.com/ssenge/LAIF/tree/main/laif/graph-state-hidden-bipartition/}{\nolinkurl{laif/graph-state-hidden-bipartition}}~\cite{laif}
  \end{description}

  \subsubsection{Exponential copy lower bounds for certification with X, Y, Z measurements}
  \InputIfFileExists{summaries/xyz-measurement-certification-lower-bound.tex}{}{\noindent\fbox{\small Summary missing: \texttt{\detokenize{summaries/xyz-measurement-certification-lower-bound.tex}}}\par}
  \begin{description}[leftmargin=7.6em,style=sameline,font=\normalfont\bfseries,itemsep=2pt]
    \item[Problem] Certification and fidelity estimation of a pure n-qubit target from copies measured qubit by qubit along X, Y or Z, d = 2\textsuperscript{n}, worst-case target
    \item[Previous state] Fidelity estimation with O(d\textsuperscript{0.7716}/ε\um{^{2}}) copies (\href{https://github.com/ssenge/LAIF/tree/main/laif/pauli-shadow-norm/}{pauli-shadow-norm}); with other single-qubit axes and adaptivity, O(n/ε) copies certify every pure state \cite{r333}; single-qubit lower bound 2\textsuperscript{Ω(n)} for algorithms with little adaptivity \cite{r333}; open question on concrete hard targets \cite{r334}
    \item[Our result] For the cat state of two orthogonal magic product states, every adaptive strategy on stored copies, in any order, needs at least ln(5/3)(3/2)\textsuperscript{n/2}/(2ε) copies to certify and ln(3/2)(3/2)\textsuperscript{n/2}/(16ε\um{^{2}}) = Ω(d\textsuperscript{0.2924}/ε\um{^{2}}) to estimate the fidelity (ε < 1/4); for the same target, ln(9/8)(3/2)\textsuperscript{n}/(41ε\um{^{2}}) = Ω(d\textsuperscript{0.5849}/ε\um{^{2}}) copies to estimate the fidelity (ε ≤ 1/6), matched for this target by 13.5(3/2)\textsuperscript{n}/ε\um{^{2}} copies with random X, Y, Z axes
    \item[Status] Claim, short proof; checked by script; scalar facts in Lean
    \item[Score] 4\,/\,10: A clear improvement over the best known bound or algorithm in an active area
    \item[Posted] 25 November 2026, \href{https://github.com/ssenge/LAIF/tree/main/laif/xyz-measurement-certification-lower-bound/}{\nolinkurl{laif/xyz-measurement-certification-lower-bound}}~\cite{laif}
  \end{description}

  \subsubsection{Encoding depth of stabilizer-only data re-uploading circuits}
  \InputIfFileExists{summaries/stabilizer-reuploading-depth.tex}{}{\noindent\fbox{\small Summary missing: \texttt{\detokenize{summaries/stabilizer-reuploading-depth.tex}}}\par}
  \begin{description}[leftmargin=7.6em,style=sameline,font=\normalfont\bfseries,itemsep=2pt]
    \item[Problem] Encoding depth of stabilizer-only one-qubit data re-uploading (phase encoding, fixed circuit) that approximates a D-call model function within ε on δ ≤ |x| ≤ 1, optimal depth stated as open in \cite{r310}
    \item[Previous state] O((D+1)\um{^{3}} δ\um{^{-4}} ε\um{^{-2}} polylog((D+1)/ε)), implied by [310, Lemma F.1]
    \item[Our result] O((D+1) δ\textasciicircum{}(−1.371) polylog((D+1)/ε)) via axis recursions (a 100-copy composite word, then a superattracting one); lower bound Ω(D + 1/δ + log(1/ε)) for every stabilizer-only circuit
    \item[Status] Claim; recursion certified by interval arithmetic, end-to-end unitary check, exhaustive enumeration up to depth 6
    \item[Score] 2.5\,/\,10: A tight result on a restricted class, or a narrow open question of one paper answered
    \item[Posted] 25 November 2026, \href{https://github.com/ssenge/LAIF/tree/main/laif/stabilizer-reuploading-depth/}{\nolinkurl{laif/stabilizer-reuploading-depth}}~\cite{laif}
  \end{description}

  \subsubsection{A linear-in-n copy lower bound for learning chain Hamiltonians from ground states}
  \InputIfFileExists{summaries/ground-state-hamiltonian-learning-lower-bound.tex}{}{\noindent\fbox{\small Summary missing: \texttt{\detokenize{summaries/ground-state-hamiltonian-learning-lower-bound.tex}}}\par}
  \begin{description}[leftmargin=7.6em,style=sameline,font=\normalfont\bfseries,itemsep=2pt]
    \item[Problem] Learning a chain Hamiltonian H = Σ w\textsubscript{x} h\textsubscript{x} from copies of its unique gapped ground state, to ℓ∞ error ε on the normalized weights
    \item[Previous state] Õ(e\textsuperscript{O(β)} log(n)/ε\um{^{2}}) copies from Gibbs states at fixed β \cite{r348}; from ground states, recovery only up to a slowly varying factor noted in \cite{r347}
    \item[Our result] Ω(nΔ\um{^{2}}/(κε\um{^{2}})) copies for every measurement on all copies, for chains with gap Δ and exponential clustering (κ a constant of the clustering bound, growing with the correlation length); Ω(n/ε\um{^{2}}) for transverse-field chains with fields in \cite{r2,r3} and couplings in [1/2, 1]
    \item[Status] Claim; checked by exact diagonalization and free fermions
    \item[Score] 2.5\,/\,10: A tight result on a restricted class, or a narrow open question of one paper answered
    \item[Posted] 25 November 2026, \href{https://github.com/ssenge/LAIF/tree/main/laif/ground-state-hamiltonian-learning-lower-bound/}{\nolinkurl{laif/ground-state-hamiltonian-learning-lower-bound}}~\cite{laif}
  \end{description}

  \subsubsection{Safe quantum linear bandits with regret logarithmic in the horizon}
  \InputIfFileExists{summaries/safe-quantum-linear-bandit-horizon.tex}{}{\noindent\fbox{\small Summary missing: \texttt{\detokenize{summaries/safe-quantum-linear-bandit-horizon.tex}}}\par}
  \begin{description}[leftmargin=7.6em,style=sameline,font=\normalfont\bfseries,itemsep=2pt]
    \item[Problem] Safe quantum linear bandit (classical actions, coherent feedback, m unknown linear constraints, round-wise mean safety), compact convex action set; sharpening log\textasciicircum{}(3/2) T to log T stated as open in \cite{r312}
    \item[Previous state] Õ(√(m+1) d\textasciicircum{}(3/2) log\textasciicircum{}(3/2) T (1 + Δ/Γ)) [312, Thm B.17]
    \item[Our result] Õ(√(m+1) d\textasciicircum{}(3/2) log T (1 + Δ/Γ) + √(m+1) Δ/Γ) by safe phased elimination with fresh design estimates per phase; explicitly O((m+1) d\textasciicircum{}(3/2) log T log((m+1)dT/Γ)(1 + Δ/Γ)) in expectation, the unconstrained rate for fixed m, Γ; lower bound Ω(d\textasciicircum{}(3/2) log(1+T/d\textasciicircum{}(3/2))) \cite{r312}
    \item[Status] Claim; simulation with asserts (d = 2, T ≤ 10\um{^{7}})
    \item[Score] 2\,/\,10: A tight result on a restricted class, or a narrow open question of one paper answered
    \item[Posted] 25 November 2026, \href{https://github.com/ssenge/LAIF/tree/main/laif/safe-quantum-linear-bandit-horizon/}{\nolinkurl{laif/safe-quantum-linear-bandit-horizon}}~\cite{laif}
  \end{description}

  \subsubsection{Non-adaptive equivalence testing in fidelity needs $d^{3/2}/\varepsilon^2$ copies}
  \InputIfFileExists{summaries/nonadaptive-equivalence-testing-fidelity.tex}{}{\noindent\fbox{\small Summary missing: \texttt{\detokenize{summaries/nonadaptive-equivalence-testing-fidelity.tex}}}\par}
  \begin{description}[leftmargin=7.6em,style=sameline,font=\normalfont\bfseries,itemsep=2pt]
    \item[Problem] Testing whether two unknown d-dimensional states are equal or have fidelity at most 1 − ε, and whether a state ρ\textsubscript{A}C equals ρ\textsubscript{A} ⊗ ρ\textsubscript{C} or has fidelity at most 1 − ε to it, measuring copies one at a time with measurements fixed in advance
    \item[Previous state] Õ(d\textsuperscript{3/2}/ε\um{^{2}}) by the trace-distance tester \cite{r368,r369}; \um{\tilde{Ω}}(1/ε\um{^{2}}) already for qubits, and \um{\tilde{Ω}}(d\textsuperscript{3/2}/ε\um{^{2}}) conjectured \cite{r367}; Õ((d\textsubscript{A} d\textsubscript{C})\textsuperscript{3/2}/ε\um{^{2}}) for independence, optimal in trace distance
    \item[Our result] Ω(d\textsuperscript{3/2}/ε\um{^{2}}) copies for ε ≤ 1/3400 and d ≥ 120 + 8 ln(1/ε), even when the copies of ρ are measured adaptively, matching the trace-distance tester up to logarithmic factors: no non-adaptive advantage of the fidelity over the trace distance; likewise Ω((d\textsubscript{A} d\textsubscript{C})\textsuperscript{3/2}/ε\um{^{2}}) copies of ρ\textsubscript{A}C for independence and mutual-information testing, for d\textsubscript{C} ≥ 2 and d\textsubscript{A} ≥ max\{112, 2 + 8 ln(21 d\textsubscript{A} d\textsubscript{C}/ε)\}
    \item[Status] Claim, short proof; scalar steps in Lean, checked by script
    \item[Score] 3.5\,/\,10: A new bound or a faster algorithm for a stated open problem in a niche
    \item[Posted] 26 November 2026, \href{https://github.com/ssenge/LAIF/tree/main/laif/nonadaptive-equivalence-testing-fidelity/}{\nolinkurl{laif/nonadaptive-equivalence-testing-fidelity}}~\cite{laif}
  \end{description}

  \subsubsection{Adaptive lower bounds for certifying the completely depolarizing channel}
  \InputIfFileExists{summaries/adaptive-depolarizing-channel-certification.tex}{}{\noindent\fbox{\small Summary missing: \texttt{\detokenize{summaries/adaptive-depolarizing-channel-certification.tex}}}\par}
  \begin{description}[leftmargin=7.6em,style=sameline,font=\normalfont\bfseries,itemsep=2pt]
    \item[Problem] Certifying that an unknown channel from d\textsubscript{i}n to d\textsubscript{o}ut dimensions is the completely depolarizing channel, against ε-far in diamond norm, with one channel use per step and adaptively chosen inputs and measurements
    \item[Previous state] O(d\textsubscript{i}n\um{^{2}} d\textsubscript{o}ut\textsuperscript{3/2}/ε\um{^{2}}) \cite{r379}; lower bounds Ω(d\textsubscript{i}n\um{^{2}} d\textsubscript{o}ut/ε\um{^{2}}) adaptive \cite{r379} and Ω(d\textsubscript{i}n\um{^{2}} d\textsubscript{o}ut\textsuperscript{3/2}/(log\um{^{2}} · ε\um{^{2}})) non-adaptive \cite{r379}
    \item[Our result] Ω(d\textsubscript{i}n\um{^{2}} d\textsubscript{o}ut\textsuperscript{3/2}/ε\um{^{2}}) without ancilla, tight, and Ω(d\textsubscript{i}n\um{^{2}} d\textsubscript{o}ut\textsuperscript{3/2}/(ε\um{^{2}} log d\textsubscript{o}ut)) with ancilla, for ε ≤ 1/100 and d\textsubscript{o}ut ≥ 10 (below d\textsubscript{o}ut = 10\um{^{4}} via [379, Thm 4.6]); extends the state bound of \cite{r369} with input-dependent weights; also adaptive mixedness testing with t-copy measurements Ω(d\textsuperscript{3/2}/(t\textsuperscript{1/4}ε\um{^{2}})) for t ≤ d\um{^{2}}/C, ε ≤ c t\textsuperscript{−3/2}d\textsuperscript{−3/4}, the order of the non-adaptive bound of 2604.07460
    \item[Status] Claim, written proof; scalar steps in Lean, identities checked by script
    \item[Score] 3.5\,/\,10: A new bound or a faster algorithm for a stated open problem in a niche
    \item[Posted] 26 November 2026, \href{https://github.com/ssenge/LAIF/tree/main/laif/adaptive-depolarizing-channel-certification/}{\nolinkurl{laif/adaptive-depolarizing-channel-certification}}~\cite{laif}
  \end{description}

  \subsubsection{Agnostic learning from mixture-of-superpositions quantum examples}
  \InputIfFileExists{summaries/mixture-of-superpositions-agnostic-learning.tex}{}{\noindent\fbox{\small Summary missing: \texttt{\detokenize{summaries/mixture-of-superpositions-agnostic-learning.tex}}}\par}
  \begin{description}[leftmargin=7.6em,style=sameline,font=\normalfont\bfseries,itemsep=2pt]
    \item[Problem] Distribution-independent agnostic learning of a class of VC dimension d from mixture-of-superpositions quantum examples \cite{r398}; whether the log d factor of the lower bound can be removed is asked in \cite{r398} and \cite{r399}
    \item[Previous state] Ω(d/(ε\um{^{2}} log d) + log(1/δ)/ε\um{^{2}}) \cite{r398}; O((d + log(1/δ))/ε\um{^{2}}) by measuring in the computational basis
    \item[Our result] Θ((d + log(1/δ))/ε\um{^{2}}): each example is a fixed channel applied to a pure superposition example, so the entropy bound of \cite{r276} applies; for labels in [k] the bounds known for quantum examples, in terms of the Natarajan dimension, hold for MOS examples too
    \item[Status] Claim; decomposition checked by script
    \item[Score] 2\,/\,10: A tight result on a restricted class, or a narrow open question of one paper answered
    \item[Posted] 29 November 2026, \href{https://github.com/ssenge/LAIF/tree/main/laif/mixture-of-superpositions-agnostic-learning/}{\nolinkurl{laif/mixture-of-superpositions-agnostic-learning}}~\cite{laif}
  \end{description}

  \subsubsection{Quantum multiclass PAC learning with unbounded label sets}
  \InputIfFileExists{summaries/quantum-multiclass-ds-dimension.tex}{}{\noindent\fbox{\small Summary missing: \texttt{\detokenize{summaries/quantum-multiclass-ds-dimension.tex}}}\par}
  \begin{description}[leftmargin=7.6em,style=sameline,font=\normalfont\bfseries,itemsep=2pt]
    \item[Problem] Realizable PAC learning from quantum examples with a label set of any size, DS dimension m; whether quantum and classical sample complexities agree for unbounded labels is asked in \cite{r399}
    \item[Previous state] Ω((N + log(1/δ))/ε) in terms of the Natarajan dimension N, for finite label sets \cite{r401}; N = 1 is possible with m infinite \cite{r400}
    \item[Our result] Ω((m + log(1/δ))/ε), the classical lower bound; learnable from quantum examples exactly when m is finite
    \item[Status] Claim; class inequality checked by script
    \item[Score] 2\,/\,10: A tight result on a restricted class, or a narrow open question of one paper answered
    \item[Posted] 29 November 2026, \href{https://github.com/ssenge/LAIF/tree/main/laif/quantum-multiclass-ds-dimension/}{\nolinkurl{laif/quantum-multiclass-ds-dimension}}~\cite{laif}
  \end{description}

  \subsubsection{Optimal query complexity of learning symmetric quantum channels}
  \InputIfFileExists{summaries/permutation-covariant-channel-diamond-lower-bound.tex}{}{\noindent\fbox{\small Summary missing: \texttt{\detokenize{summaries/permutation-covariant-channel-diamond-lower-bound.tex}}}\par}
  \begin{description}[leftmargin=7.6em,style=sameline,font=\normalfont\bfseries,itemsep=2pt]
    \item[Problem] Learning a permutation-covariant channel on k qudits (local dimension d, fixed) to diamond distance δ from n queries, adaptive and with ancilla; the same for channels covariant under any compact group G; the optimal δ-dependence is asked in \cite{r410}
    \item[Previous state] O\textsubscript{d}(k\textsuperscript{d\um{^{4}}−1}/δ\um{^{2}}) \cite{r410}; Ω\textsubscript{d}(k\textsuperscript{d\um{^{4}}−1}/δ\textsuperscript{1/4}) \cite{r410} and Ω\textsubscript{d}(k\textsuperscript{d\um{^{4}}−d\um{^{2}}}/δ\um{^{2}}), implied by the Choi trace distance bound of \cite{r410}
    \item[Our result] Ω\textsubscript{d}(k\textsuperscript{d\um{^{4}}−1}/δ\um{^{2}}) for δ ≤ 1/1000 and k ≥ k\um{_{0}}(d), so Θ\textsubscript{d}(k\textsuperscript{d\um{^{4}}−1}/δ\um{^{2}}): a symmetric version of the discrimination bound of \cite{r411} with a well-separated covariant family whose span has dimension of the order of the parameter count, separated via a log-Sobolev inequality on products of unitary groups \cite{r412}; for any compact G, Ω\_κ(D\textsubscript{G}/δ\um{^{2}}) under the condition D''\textsubscript{G} ≥ κD\textsubscript{G} of the lower bound of \cite{r410}, against the upper bound O((D\textsubscript{G} + K\textsubscript{G} log 4L)/δ\um{^{2}}) and the lower bound Ω\_κ(D\textsubscript{G}/δ\textsuperscript{κ/2}) of \cite{r410}, so Θ\_κ(D\textsubscript{G}/δ\um{^{2}}) whenever K\textsubscript{G} log 4L = O(D\textsubscript{G}); absolute constants, not optimized
    \item[Status] Claim; scalar steps in Lean, construction checked by script
    \item[Score] 4\,/\,10: A clear improvement over the best known bound or algorithm in an active area
    \item[Posted] 30 November 2026, \href{https://github.com/ssenge/LAIF/tree/main/laif/permutation-covariant-channel-diamond-lower-bound/}{\nolinkurl{laif/permutation-covariant-channel-diamond-lower-bound}}~\cite{laif}
  \end{description}

  \subsubsection{Optimal copy count for tomography in Bures chi-squared divergence}
  \InputIfFileExists{summaries/pure-state-chi-squared-tomography-lower-bound.tex}{}{\noindent\fbox{\small Summary missing: \texttt{\detokenize{summaries/pure-state-chi-squared-tomography-lower-bound.tex}}}\par}
  \begin{description}[leftmargin=7.6em,style=sameline,font=\normalfont\bfseries,itemsep=2pt]
    \item[Problem] Learning an unknown state of rank at most r on C\textsuperscript{d} from n copies to Bures χ\um{^{2}}-divergence ε, with any measurement on the copies and success probability 2/3; the right lower bound is asked in \cite{r431}
    \item[Previous state] Õ(√r d\textsuperscript{1.5}/ε) \cite{r431} (Õ(d\textsuperscript{1.5}/ε) for pure states, also with single-copy measurements); \um{\tilde{Ω}}(rd/ε), implied by infidelity tomography \cite{r431}
    \item[Our result] n > √r (d−r)\textsuperscript{1.5}/(285ε) − rd for 1 ≤ r < d, so \um{\tilde{Θ}}(√r d\textsuperscript{1.5}/ε) for every rank with collective measurements; for pure states n > (d−1)\textsuperscript{1.5}/(11ε) − d, so \um{\tilde{Θ}}(d\textsuperscript{1.5}/ε) also with single-copy measurements
    \item[Status] Claim; deterministic steps (pure and rank r) in Lean, steps checked by script
    \item[Score] 3.5\,/\,10: A new bound or a faster algorithm for a stated open problem in a niche
    \item[Posted] 30 November 2026, \href{https://github.com/ssenge/LAIF/tree/main/laif/pure-state-chi-squared-tomography-lower-bound/}{\nolinkurl{laif/pure-state-chi-squared-tomography-lower-bound}}~\cite{laif}
  \end{description}

  \subsubsection{The log factor in quantum relative-entropy tomography is necessary}
  \InputIfFileExists{summaries/relative-entropy-tomography-log-factor.tex}{}{\noindent\fbox{\small Summary missing: \texttt{\detokenize{summaries/relative-entropy-tomography-log-factor.tex}}}\par}
  \begin{description}[leftmargin=7.6em,style=sameline,font=\normalfont\bfseries,itemsep=2pt]
    \item[Problem] Learning an unknown state of rank at most r on C\textsuperscript{d} from n copies to quantum relative entropy ε, with any measurement on the copies and success probability 2/3; whether the log factor of the upper bound is needed is asked in \cite{r432} and \cite{r431}
    \item[Previous state] O(rd/ε) · log(d/ε) \cite{r432,r431}; Ω(rd/ε), implied by \cite{r433}; for pure states the exact expected loss under a random state is known \cite{r434}
    \item[Our result] 2n + rd ≥ (r(d−r)/(8ε)) log((d−r)/(1024rε)) for d ≥ 11 r log(er), ε ≤ 1/(64e\um{^{2}}r), so Θ((rd/ε) log(d/ε)); for pure states n + d ≥ ((d−1)/(4.2ε)) log((d−1)/(72ε))
    \item[Status] Claim; pure-state chain in Lean, steps checked by script
    \item[Score] 3.5\,/\,10: A new bound or a faster algorithm for a stated open problem in a niche
    \item[Posted] 30 November 2026, \href{https://github.com/ssenge/LAIF/tree/main/laif/relative-entropy-tomography-log-factor/}{\nolinkurl{laif/relative-entropy-tomography-log-factor}}~\cite{laif}
  \end{description}

  \subsubsection{Pure-state tomography in R\'enyi divergences needs more than $1/\varepsilon$ copies}
  \InputIfFileExists{summaries/pure-state-tomography-renyi-divergences.tex}{}{\noindent\fbox{\small Summary missing: \texttt{\detokenize{summaries/pure-state-tomography-renyi-divergences.tex}}}\par}
  \begin{description}[leftmargin=7.6em,style=sameline,font=\normalfont\bfseries,itemsep=2pt]
    \item[Problem] Learning an unknown pure state on C\textsuperscript{d} from n copies to loss ε in a sandwiched Rényi divergence of order α > 1, the max-relative entropy, a Petz Rényi divergence of order α in (1, 2], or the standard or Petz χ\um{^{2}} divergence, with any measurement and success probability 2/3; whether Õ(1/ε) scaling is possible for such divergences is asked in \cite{r431}
    \item[Previous state] Ω(d/ε), implied by \cite{r433}
    \item[Our result] Θ(d\textsuperscript{1+b}/(b ε\textsuperscript{1+b})) for sandwiched order α > 1 with b = 1 − 1/α, so Θ(d\um{^{2}}/ε\um{^{2}}) for max-relative entropy and Petz χ\um{^{2}}, Θ(d\textsuperscript{1.5}/ε\textsuperscript{1.5}) for standard χ\um{^{2}}, Θ(d\textasciicircum{}α/((α−1)ε\textasciicircum{}α)) for Petz order α in (1, 2]; explicit bounds within a factor 7300, upper bound via \cite{r435}
    \item[Status] Claim; deterministic steps in Lean, steps checked by script
    \item[Score] 2.5\,/\,10: A tight result on a restricted class, or a narrow open question of one paper answered
    \item[Posted] 30 November 2026, \href{https://github.com/ssenge/LAIF/tree/main/laif/pure-state-tomography-renyi-divergences/}{\nolinkurl{laif/pure-state-tomography-renyi-divergences}}~\cite{laif}
  \end{description}

  \subsubsection{Fewer parameters suffice for over-parameterized variational eigensolvers}
  \InputIfFileExists{summaries/vqe-overparameterization-threshold.tex}{}{\noindent\fbox{\small Summary missing: \texttt{\detokenize{summaries/vqe-overparameterization-threshold.tex}}}\par}
  \begin{description}[leftmargin=7.6em,style=sameline,font=\normalfont\bfseries,itemsep=2pt]
    \item[Problem] Number of parameters for which gradient flow on the partially trainable variational eigensolver ansatz (trained rotations e\textsuperscript{−iθH} between Haar-random layers, dimension d, spectral ratio κ) reaches the ground state; tightness is asked in \cite{r436}
    \item[Previous state] O(κ\um{^{4}} d\um{^{4}} Z\textsuperscript{−3} log d) \cite{r436} with ‖H‖ = 1, that is κ\um{^{4}} ρ\um{^{3}} d\um{^{7}} log d with ρ = ‖H‖\um{^{2}}/(dZ)
    \item[Our result] O(ρ\textsuperscript{5/2} κ\um{^{2}} d\um{^{2}} (d + log κ) log d) (ρ about 1 for flat H), error ε at time ln(d/(cε))/g; p ≥ 2d − 2 necessary for exact convergence with periodic H \cite{r437}
    \item[Status] Claim; scalar steps in Lean, flow identities checked by script
    \item[Score] 3\,/\,10: A new bound or a faster algorithm for a stated open problem in a niche
    \item[Posted] 30 November 2026, \href{https://github.com/ssenge/LAIF/tree/main/laif/vqe-overparameterization-threshold/}{\nolinkurl{laif/vqe-overparameterization-threshold}}~\cite{laif}
  \end{description}

\subsection{Quantum optimization}

This subsection holds the 11 results in this field posted in November 2026.

  \subsubsection{No quantum speedup for finite-sum convex optimization in high dimension}
  \InputIfFileExists{summaries/quantum-finite-sum-lower-bound.tex}{}{\noindent\fbox{\small Summary missing: \texttt{\detokenize{summaries/quantum-finite-sum-lower-bound.tex}}}\par}
  \begin{description}[leftmargin=7.6em,style=sameline,font=\normalfont\bfseries,itemsep=2pt]
    \item[Problem] Gradient queries for finite-sum convex optimization with a quantum finite-sum oracle, n convex components, high dimension d, in the four cases of \cite{r25}: ℓ-smooth components or components of slope at most L, regularizer μ-strongly convex or not
    \item[Previous state] Quantum lower bounds Ω(n + n\textsuperscript{3/4}κ\textsuperscript{1/4} log\textsuperscript{1/2}(Δμ/(εℓ))) for κ = ℓ/μ ≥ 100n, and \um{\tilde{Ω}}(n + n\textsuperscript{3/4}(ℓR\um{^{2}}/ε)\textsuperscript{1/4}), \um{\tilde{Ω}}(n + n\textsuperscript{3/4}L\textsuperscript{1/2}(εμ)\textsuperscript{−1/4}), \um{\tilde{Ω}}(n + n\textsuperscript{3/4}(LR/ε)\textsuperscript{1/2}) \cite{r25}; the classical lower bounds of \cite{r26} are Ω(n + √(nκ) log(1/ε)), Ω(n + R√(nℓ/ε)), Ω(n + L√(n/(με))), Ω(n + LR√n/ε)
    \item[Our result] The classical bounds hold for quantum algorithms too, for d polynomial and queries in a ball: Ω(n + √(nκ) log(Δμ/(εℓ))) for κ ≥ 100n and ε ≤ μΔ/(9ℓ), and Ω(n + R√(nℓ/ε)), Ω(n + L√(n/(με))), Ω(n + LR√n/ε) for n ≥ 600. So in high dimension there is no quantum speedup for smooth components, and quantum subgradient queries do no better than classical prox queries for components of bounded slope
    \item[Status] Claim, with simulation
    \item[Score] 3.5\,/\,10: A new bound or a faster algorithm for a stated open problem in a niche
    \item[Posted] 5 November 2026, \href{https://github.com/ssenge/LAIF/tree/main/laif/quantum-finite-sum-lower-bound/}{\nolinkurl{laif/quantum-finite-sum-lower-bound}}~\cite{laif}
  \end{description}

  \subsubsection{A precision-dependent quantum lower bound for zero-sum games}
  \InputIfFileExists{summaries/zero-sum-games-precision-lower-bound.tex}{}{\noindent\fbox{\small Summary missing: \texttt{\detokenize{summaries/zero-sum-games-precision-lower-bound.tex}}}\par}
  \begin{description}[leftmargin=7.6em,style=sameline,font=\normalfont\bfseries,itemsep=2pt]
    \item[Problem] ε-approximate Nash equilibrium, or the value up to ±ε, of an m × n zero-sum game with entries in [−1, 1], entry queries
    \item[Previous state] Ω(√(m + n)) for constant ε \cite{r28}; upper bound Õ(√(m + n) ε\textsuperscript{−2.5}) \cite{r375}
    \item[Our result] Ω(√(max(m, n) · min(m, n, 1/ε))), so Ω(√((m + n)/ε)) when min(m, n) ≥ 1/ε
    \item[Status] Lean for the combinatorial part, assuming the relational adversary bound
    \item[Score] 3\,/\,10: A new bound or a faster algorithm for a stated open problem in a niche
    \item[Posted] 5 November 2026, \href{https://github.com/ssenge/LAIF/tree/main/laif/zero-sum-games-precision-lower-bound/}{\nolinkurl{laif/zero-sum-games-precision-lower-bound}}~\cite{laif}
  \end{description}

  \subsubsection{Optimal quantum mean estimation for heavy-tailed random vectors}
  \InputIfFileExists{summaries/heavy-tailed-quantum-mean-estimation.tex}{}{\noindent\fbox{\small Summary missing: \texttt{\detokenize{summaries/heavy-tailed-quantum-mean-estimation.tex}}}\par}
  \begin{description}[leftmargin=7.6em,style=sameline,font=\normalfont\bfseries,itemsep=2pt]
    \item[Problem] Quantum queries to estimate the mean of a random vector in R\textsuperscript{d} with E‖X − μ‖\textsuperscript{p} ≤ σ\textsuperscript{p}, p ∈ (1, 2], to ℓ\um{_{2}} error ε
    \item[Previous state] Õ(√d (σ/ε)\textsuperscript{p/(2(p−1))}) \cite{r53}; lower bounds Ω((σ/ε)\textsuperscript{p/(2(p−1))}) for p ≤ 4/3, and Ω(d\textsuperscript{(3p−4)/(4(p−1))}(σ/ε)\textsuperscript{p/(2(p−1))}) or Ω((σ/ε)\um{^{2}}) for p > 4/3 \cite{r53}, which leaves the joint dependence on d, σ, ε open; classical \um{\tilde{Θ}}((σ/ε)\textsuperscript{p/(p−1)})
    \item[Our result] Õ((σ/ε)\textsuperscript{p/(2(p−1))} max\{1, min\{d\textsuperscript{(3p−4)/(4(p−1))}, (σ/ε)\textsuperscript{2 − p/(2(p−1))}\}\}), matching the lower bounds of \cite{r53} in every regime up to logarithmic factors: free of d for p ≤ 4/3, and (σ/ε)\um{^{2}} for d ≥ (σ/ε)\um{^{2}}. The estimator splits X − μ into dyadic shells and treats rare large shells by amplitude amplification followed by classical averaging, and the frequent small ones by the bounded-variance estimator of \cite{r54}. Used in normalized gradient descent, it beats the classical lower bound for heavy-tailed nonconvex optimization for p < 2 in the high dimensions where that bound is proved
    \item[Status] Claim, with emulation
    \item[Score] 3.5\,/\,10: A new bound or a faster algorithm for a stated open problem in a niche
    \item[Posted] 6 November 2026, \href{https://github.com/ssenge/LAIF/tree/main/laif/heavy-tailed-quantum-mean-estimation/}{\nolinkurl{laif/heavy-tailed-quantum-mean-estimation}}~\cite{laif}
  \end{description}

  \subsubsection{QAOA plus one classical round for Max-3-Cut and Max-4-Cut}
  \InputIfFileExists{summaries/max-k-cut-local-algorithms-3.tex}{}{\noindent\fbox{\small Summary missing: \texttt{\detokenize{summaries/max-k-cut-local-algorithms-3.tex}}}\par}
  \begin{description}[leftmargin=7.6em,style=sameline,font=\normalfont\bfseries,itemsep=2pt]
    \item[Problem] Max-3-Cut and Max-4-Cut on d-regular graphs of large girth, quantum local algorithms, d ∈ \{4, 6, 8\}
    \item[Previous state] QAOA with the Grover mixer at depth p, girth 2p + 2 \cite{r30}
    \item[Our result] QAOA at depth p − 1, measured, plus one classical round is higher at every girth computed (6 to 14), by 0.003 to 0.015
    \item[Status] Numerical, exact tree contraction
    \item[Score] 1.5\,/\,10: A corollary of known results, a certified known optimum, or a classical baseline that matches or beats a published claim
    \item[Posted] 6 November 2026, \href{https://github.com/ssenge/LAIF/tree/main/laif/max-k-cut-local-algorithms/}{\nolinkurl{laif/max-k-cut-local-algorithms}}~\cite{laif}
  \end{description}

  \subsubsection{The QAOA fixed-angle conjecture on complete bipartite graphs at depth 2}
  \InputIfFileExists{summaries/qaoa-fixed-angle-complete-bipartite.tex}{}{\noindent\fbox{\small Summary missing: \texttt{\detokenize{summaries/qaoa-fixed-angle-complete-bipartite.tex}}}\par}
  \begin{description}[leftmargin=7.6em,style=sameline,font=\normalfont\bfseries,itemsep=2pt]
    \item[Problem] QAOA fixed-angle conjecture for MaxCut at depth 2 on K\textsubscript{d,d}; \cite{r78} refutes it with K\textsubscript{9,9} and leaves open whether K\textsubscript{d,d} fails for every d > 9
    \item[Previous state] counterexample K\textsubscript{9,9} to the fixed-angle conjecture at depth 2 \cite{r78}; d > 9 open
    \item[Our result] Numerically (exact evaluation of the tree and of K\textsubscript{d,d}): K\textsubscript{d,d} at the tree-optimal angles is a counterexample for every 9 ≤ d ≤ 351, but not for d in \cite{r352,r384}, [586, 643], [884, 966], and the two cases keep alternating up to d = 4000; √d times the advantage over 1/2 oscillates in √d with frequency g\um{_{2}} sin(2β\um{_{1}}); with other angles K\textsubscript{d,d} beats the tree optimum for every 9 ≤ d ≤ 1060, so it is no counterexample to the large-loop conjecture there
    \item[Status] Numerical; exact evaluation of the tree and of K\textsubscript{d,d}
    \item[Score] 2\,/\,10: A tight result on a restricted class, or a narrow open question of one paper answered
    \item[Posted] 10 November 2026, \href{https://github.com/ssenge/LAIF/tree/main/laif/qaoa-fixed-angle-complete-bipartite/}{\nolinkurl{laif/qaoa-fixed-angle-complete-bipartite}}~\cite{laif}
  \end{description}

  \subsubsection{A dependent third objective in multi-objective Max-Cut benchmarks}
  \InputIfFileExists{summaries/multi-objective-max-cut-dependent-objective.tex}{}{\noindent\fbox{\small Summary missing: \texttt{\detokenize{summaries/multi-objective-max-cut-dependent-objective.tex}}}\par}
  \begin{description}[leftmargin=7.6em,style=sameline,font=\normalfont\bfseries,itemsep=2pt]
    \item[Problem] Generated three-objective Max-Cut benchmark instances of \cite{r165} (n = 20 to 200, all objectives maximized) with w3 = −0.5 w1 − 5 w2 on every edge, compared by \%HV
    \item[Previous state] \%HV comparisons on generated instances with w3 = −0.5 w1 − 5 w2 \cite{r165}
    \item[Our result] no cut dominates another, so every distinct value vector is Pareto-optimal and the Pareto front is the set of all value vectors of cuts (about half of all cuts at n = 20); \%HV on these instances measures coverage of the outcome set; Lean, with brute-force checks at n ≤ 20
    \item[Status] Lean (no domination, standard axioms); brute-force check by script
    \item[Score] 1\,/\,10: A corollary of known results, a certified known optimum, or a classical baseline that matches or beats a published claim
    \item[Posted] 18 November 2026, \href{https://github.com/ssenge/LAIF/tree/main/laif/multi-objective-max-cut-dependent-objective/}{\nolinkurl{laif/multi-objective-max-cut-dependent-objective}}~\cite{laif}
  \end{description}

  \subsubsection{Exact Pareto sets of multi-objective weighted Max-Cut on heavy-hex graphs}
  \InputIfFileExists{summaries/multi-objective-max-cut-exact-fronts.tex}{}{\noindent\fbox{\small Summary missing: \texttt{\detokenize{summaries/multi-objective-max-cut-exact-fronts.tex}}}\par}
  \begin{description}[leftmargin=7.6em,style=sameline,font=\normalfont\bfseries,itemsep=2pt]
    \item[Problem] Multi-objective weighted Max-Cut, 42-node heavy-hex benchmark of \cite{r161} with m = 3 and 4 objectives and N(0, 1) weights; best-found fronts by QAOA, MIP-based methods on rounded weights and annealing, the 30 419-point front of \cite{r162} believed optimal
    \item[Previous state] HV\textsubscript{m}ax by DPA-a on rounded weights, 3.6 min and about 20 000 s \cite{r161}; 30 419-point annealing front believed optimal \cite{r162}
    \item[Our result] complete Pareto sets for the real weights in 0.1 s and 2.3 s on one core: 2 067 and 30 419 points, HV 43 471.7037 and 1 266 143.3494, so the front of \cite{r162} is complete; exact sets on 156-qubit heavy-hex patches for m ≤ 3 (up to 1.9 · 10\um{^{5}} points, ≤ 4 min), to 96 qubits for m = 4 and 56 for m = 5; exact mean-variance and mean-CVaR fronts for a regenerated 100-asset portfolio instance of \cite{r163} in about 1 s; Pareto pruning proved in Lean, the encodings checked against brute force; dynamic programming over tree decompositions for Pareto sets from \cite{r164}
    \item[Status] Numerical; pruning theorem of the dynamic program in Lean
    \item[Score] 1.5\,/\,10: A corollary of known results, a certified known optimum, or a classical baseline that matches or beats a published claim
    \item[Posted] 18 November 2026, \href{https://github.com/ssenge/LAIF/tree/main/laif/multi-objective-max-cut-exact-fronts/}{\nolinkurl{laif/multi-objective-max-cut-exact-fronts}}~\cite{laif}
  \end{description}

  \subsubsection{A classical seed for memetic tabu search on LABS}
  \InputIfFileExists{summaries/labs-seeded-memetic-tabu.tex}{}{\noindent\fbox{\small Summary missing: \texttt{\detokenize{summaries/labs-seeded-memetic-tabu.tex}}}\par}
  \begin{description}[leftmargin=7.6em,style=sameline,font=\normalfont\bfseries,itemsep=2pt]
    \item[Problem] Low-autocorrelation binary sequences (LABS), N = 27 to 37: memetic tabu search seeded with the lowest of 10\um{^{5}} quantum samples, median time to solution fitted as 1.24\um{^{N}} against 1.37\um{^{N}} for a random population \cite{r178}
    \item[Previous state] quantum-seeded MTS 1.24\um{^{N}} against 1.37\um{^{N}} for MTS from a random population \cite{r178}
    \item[Our result] memetic tabu search from a random population reproduces 1.375\um{^{N}}; seeded with the lowest of 10\um{^{5}} uniformly random sequences, with no quantum input, the fitted base drops to 1.274\um{^{N}} (95\% CI [1.251, 1.290]), while the seeded runs stay slower at every N from 27 to 37; a possible gap in reading the lower base as a quantum contribution; numerical, 50 × 50 runs per N against 100 × 100 in \cite{r178}, children as the counting unit, R\um{^{2}} 0.73 to 0.83, fit lines crossing at N ≈ 37.5
    \item[Status] Numerical; two-stage bootstrap as in \cite{r178}
    \item[Score] 1\,/\,10: A corollary of known results, a certified known optimum, or a classical baseline that matches or beats a published claim
    \item[Posted] 21 November 2026, \href{https://github.com/ssenge/LAIF/tree/main/laif/labs-seeded-memetic-tabu/}{\nolinkurl{laif/labs-seeded-memetic-tabu}}~\cite{laif}
  \end{description}

  \subsubsection{Exact ground states of lattice protein-folding instances on 46 to 61 qubits}
  \InputIfFileExists{summaries/lattice-protein-folding-exact.tex}{}{\noindent\fbox{\small Summary missing: \texttt{\detokenize{summaries/lattice-protein-folding-exact.tex}}}\par}
  \begin{description}[leftmargin=7.6em,style=sameline,font=\normalfont\bfseries,itemsep=2pt]
    \item[Problem] Lattice protein folding on the tetrahedral lattice, six peptides with 14 to 16 residues on 46 to 61 qubits, run with bias-field counterdiabatic optimization on a 64-qubit trapped-ion system \cite{r179}; reference energies from a classical genetic algorithm, reached by the quantum-seeded pipeline on 4 of 6 sequences
    \item[Previous state] reference energies from a genetic algorithm, reached by the quantum-seeded pipeline on 4 of 6 sequences \cite{r179}; optima reached after post-processing \cite{r180}
    \item[Our result] exact ground states of the same Hamiltonian by enumeration of all backbones with the best contacts filled in: they equal the reference energies of \cite{r179} on all six sequences, so these are the optima, certified in at most 14 s on one core, including both 61-qubit instances; a possible gap in reading the hit rate as a sign of hardness; numerical, Hamiltonian rebuilt from the qiskit-nature implementation, same ground states for penalty constants 5 to 100; on the three 22- to 33-qubit instances of \cite{r180}, whose optima are reached there only after a zero-temperature descent, the same descent from 20 000 uniform random samples reaches them in 62\% to 96\% of repetitions
    \item[Status] Numerical; exhaustive enumeration, Hamiltonian rebuilt from qiskit-nature
    \item[Score] 1\,/\,10: A corollary of known results, a certified known optimum, or a classical baseline that matches or beats a published claim
    \item[Posted] 21 November 2026, \href{https://github.com/ssenge/LAIF/tree/main/laif/lattice-protein-folding-exact/}{\nolinkurl{laif/lattice-protein-folding-exact}}~\cite{laif}
  \end{description}

  \subsubsection{Exact maximum independent sets of portfolio market graphs}
  \InputIfFileExists{summaries/portfolio-mis-exact.tex}{}{\noindent\fbox{\small Summary missing: \texttt{\detokenize{summaries/portfolio-mis-exact.tex}}}\par}
  \begin{description}[leftmargin=7.6em,style=sameline,font=\normalfont\bfseries,itemsep=2pt]
    \item[Problem] Portfolio diversification as maximum independent set on asset correlation graphs of four market indices with 85 to 225 assets, solved by a hybrid reduce-and-QAOA algorithm on a 98-qubit trapped-ion system \cite{r183}, optimal time to solution 35.6 to 468.7 quantum shots
    \item[Previous state] hybrid reduce-and-QAOA on a 98-qubit trapped-ion system, optTTS 35.6 to 468.7 quantum shots \cite{r183}
    \item[Our result] exact maximum independent sets (31, 30, 30 and 102) by corner reduction and a colouring branch and bound in at most 15 ms on one core with no quantum call, and at most 1.6 s over all thresholds 0.05 to 0.95 of the five index files; a possible gap in reading these graphs as hard instances; numerical, the kernel of \cite{r183} reproduced for DAX 100
    \item[Status] Numerical; exact branch and bound, checked against networkx
    \item[Score] 1\,/\,10: A corollary of known results, a certified known optimum, or a classical baseline that matches or beats a published claim
    \item[Posted] 21 November 2026, \href{https://github.com/ssenge/LAIF/tree/main/laif/portfolio-mis-exact/}{\nolinkurl{laif/portfolio-mis-exact}}~\cite{laif}
  \end{description}

  \subsubsection{Layer saturation fails for the transverse-field spin chain ansatz}
  \InputIfFileExists{summaries/transverse-field-chain-layer-saturation.tex}{}{\noindent\fbox{\small Summary missing: \texttt{\detokenize{summaries/transverse-field-chain-layer-saturation.tex}}}\par}
  \begin{description}[leftmargin=7.6em,style=sameline,font=\normalfont\bfseries,itemsep=2pt]
    \item[Problem] Strong form of the layer-saturation conjecture of \cite{r316} for the variational transverse-field spin chain ansatz on a ring of L qubits: every preparable state is preparable at depth L/2
    \item[Previous state] Fails at L = 4: an explicit state needs depth 3 \cite{r317}
    \item[Our result] Fails for every even L ≥ 4: the state with only the pseudospin of momentum (L−1)π/L flipped is preparable (by the algebra of \cite{r318}), but at depth ≤ L/2 flipping that pseudospin forces all angles to π and flips every pseudospin; minimal depth L/2 + 1 for L ≤ 10 (numerical)
    \item[Status] Lean for the depth bound and rigidity in the pseudospin model; free-fermion reduction assumed, checked against state vectors; numerical checks with asserts
    \item[Score] 2\,/\,10: A tight result on a restricted class, or a narrow open question of one paper answered
    \item[Posted] 25 November 2026, \href{https://github.com/ssenge/LAIF/tree/main/laif/transverse-field-chain-layer-saturation/}{\nolinkurl{laif/transverse-field-chain-layer-saturation}}~\cite{laif}
  \end{description}

\subsection{Quantum optimization, warm-started QAOA}

This subsection holds the 2 results in this field posted in November 2026.

  \subsubsection{A classical radius-6 rule against warm-started QAOA for Max-Cut}
  \InputIfFileExists{summaries/rws-qaoa-classical-local.tex}{}{\noindent\fbox{\small Summary missing: \texttt{\detokenize{summaries/rws-qaoa-classical-local.tex}}}\par}
  \begin{description}[leftmargin=7.6em,style=sameline,font=\normalfont\bfseries,itemsep=2pt]
    \item[Problem] Max-Cut on random 3-regular graphs with N = 2000 and N = 10 000, against regularized warm-started QAOA of depth 6 under matched restrictions (same warm start, no local search beyond the circuit)
    \item[Previous state] expected cut fraction 0.917 (N = 2000) and 0.9167 (N = 10 000) by tensor-network contraction, above restricted classical heuristics \cite{r172}
    \item[Our result] a classical rule of radius 6 on the same warm start (rounding, then three rounds of parallel improving flips) reaches 0.9193 and 0.9175 on average, at or above these values on every graph; polarized warm-start qubits are never changed by the circuit, so on these warm starts warm-started QAOA of any depth exceeds the rule by at most 10\um{^{-4}} (exact ceiling); the exact solve of the free spins attains this ceiling and lies at or above the values of [172, Fig. 3A] at every N from 1000 to 10 000 on average; given the warm start, the rule reaches the target of \cite{r172} in 0.2 ms (N = 3000) and 0.6 ms (N = 10 000), against a projected 0.2 s and 0.6 s per shot of the fault-tolerant circuit; without restrictions, annealing on one core reaches 0.9167 at N = 100 000 in 8 to 16 s
    \item[Status] Numerical; leakage bound for Adam warm starts a Claim; fresh graphs, warm start solved to a fixed point, its product-state cut matching \cite{r172} to 0.0015; the frozen-qubit lemma in Lean and checked by statevector simulation
    \item[Score] 1.5\,/\,10: A corollary of known results, a certified known optimum, or a classical baseline that matches or beats a published claim
    \item[Posted] 19 November 2026, \href{https://github.com/ssenge/LAIF/tree/main/laif/rws-qaoa-classical-local/}{\nolinkurl{laif/rws-qaoa-classical-local}}~\cite{laif}
  \end{description}

  \subsubsection{Warm start and local search on the RWS-QAOA hardware benchmark}
  \InputIfFileExists{summaries/rws-qaoa-classical-local-2.tex}{}{\noindent\fbox{\small Summary missing: \texttt{\detokenize{summaries/rws-qaoa-classical-local-2.tex}}}\par}
  \begin{description}[leftmargin=7.6em,style=sameline,font=\normalfont\bfseries,itemsep=2pt]
    \item[Problem] Max-Cut on random 3-regular graphs with N = 96, the hardware comparison of regularized warm-started QAOA against the two semidefinite-programming algorithms with proven ratios (hyperplane rounding; the cubic-graph relaxation), with one step of local search
    \item[Previous state] RWS-QAOA with local search on a trapped-ion processor: approximation ratio about 0.999, p(success) about 0.86, above both SDP algorithms [172, Fig. 2]
    \item[Our result] the classical warm start of \cite{r172}, rounded and followed by the same local search, reaches the optimum on all 20 graphs (approximation ratio 1.000, p(success) 1.000), with no circuit; both SDP algorithms reproduce the values of \cite{r172}; a possible gap in the conclusion that the advantage comes from the circuit
    \item[Status] Numerical; exact optima; 20 fresh graphs against the five unpublished graphs of \cite{r172}; values of \cite{r172} read from Fig. 2
    \item[Score] 1\,/\,10: A corollary of known results, a certified known optimum, or a classical baseline that matches or beats a published claim
    \item[Posted] 21 November 2026, \href{https://github.com/ssenge/LAIF/tree/main/laif/rws-qaoa-classical-local/\#the-hardware-comparison-of-1-at-n--96}{\nolinkurl{laif/rws-qaoa-classical-local}}~\cite{laif}
  \end{description}

\subsection{Quantum query complexity}

This subsection holds the 45 results in this field posted in November 2026.

  \subsubsection{A tight quantum bound for minimum degree with cut queries}
  \InputIfFileExists{summaries/minimum-degree-cut-queries.tex}{}{\noindent\fbox{\small Summary missing: \texttt{\detokenize{summaries/minimum-degree-cut-queries.tex}}}\par}
  \begin{description}[leftmargin=7.6em,style=sameline,font=\normalfont\bfseries,itemsep=2pt]
    \item[Problem] Exact minimum degree with cut queries
    \item[Previous state] O(√n) quantum \cite{r1} and O(n) classical upper bounds, without matching lower bounds
    \item[Our result] Θ(√n) quantum against Θ(n) classical, for integer weights of O(n\um{^{2}} log n) bits. Simple graphs stay open
    \item[Status] Lower bounds: Lean, the quantum one assuming the approximate degree of AND. O(√n): cited
    \item[Score] 2.5\,/\,10: A tight result on a restricted class, or a narrow open question of one paper answered
    \item[Posted] 3 November 2026, \href{https://github.com/ssenge/LAIF/tree/main/laif/minimum-degree-cut-queries/}{\nolinkurl{laif/minimum-degree-cut-queries}}~\cite{laif}
  \end{description}

  \subsubsection{Quantum queries for the maximum of a totally monotone matrix}
  \InputIfFileExists{summaries/totally-monotone-maximum-queries.tex}{}{\noindent\fbox{\small Summary missing: \texttt{\detokenize{summaries/totally-monotone-maximum-queries.tex}}}\par}
  \begin{description}[leftmargin=7.6em,style=sameline,font=\normalfont\bfseries,itemsep=2pt]
    \item[Problem] Is the maximum of a totally monotone or inverse Monge matrix at least θ?
    \item[Previous state] Θ(n) classically by SMAWK; √(rc) by plain quantum search; no quantum result known to us
    \item[Our result] O(√n log n), Ω(√n), queries only
    \item[Status] Lean, assuming Q = Θ(Adv±) \cite{r227}
    \item[Score] 2.5\,/\,10: A tight result on a restricted class, or a narrow open question of one paper answered
    \item[Posted] 4 November 2026, \href{https://github.com/ssenge/LAIF/tree/main/laif/totally-monotone-maximum-queries/}{\nolinkurl{laif/totally-monotone-maximum-queries}}~\cite{laif}
  \end{description}

  \subsubsection{Recognizing threshold graphs and chain graphs with quantum queries}
  \InputIfFileExists{summaries/threshold-graph-recognition-queries.tex}{}{\noindent\fbox{\small Summary missing: \texttt{\detokenize{summaries/threshold-graph-recognition-queries.tex}}}\par}
  \begin{description}[leftmargin=7.6em,style=sameline,font=\normalfont\bfseries,itemsep=2pt]
    \item[Problem] Recognizing threshold graphs and chain graphs from the adjacency matrix
    \item[Previous state] Θ(n\um{^{2}}) classically; about n\textsuperscript{3/2} suggested by the 4-vertex certificate; no quantum result known to us
    \item[Our result] \um{\tilde{Θ}}(n) against Θ(n\um{^{2}}), queries only
    \item[Status] Part Lean, assuming BBHT and the OR bound; part Claim
    \item[Score] 2.5\,/\,10: A tight result on a restricted class, or a narrow open question of one paper answered
    \item[Posted] 4 November 2026, \href{https://github.com/ssenge/LAIF/tree/main/laif/threshold-graph-recognition-queries/}{\nolinkurl{laif/threshold-graph-recognition-queries}}~\cite{laif}
  \end{description}

  \subsubsection{Maximum matching with quantum queries on graphs of large odd girth}
  \InputIfFileExists{summaries/quantum-matching-queries.tex}{}{\noindent\fbox{\small Summary missing: \texttt{\detokenize{summaries/quantum-matching-queries.tex}}}\par}
  \begin{description}[leftmargin=7.6em,style=sameline,font=\normalfont\bfseries,itemsep=2pt]
    \item[Problem] Maximum matching on general graphs with adjacency-matrix quantum queries
    \item[Previous state] O(n\textsuperscript{7/4}) \cite{r189}, lower bound Ω(n\textsuperscript{3/2})
    \item[Our result] Õ(n\textsuperscript{3/2}√(1 + n/g)) queries at odd girth g
    \item[Status] Claim
    \item[Score] 2\,/\,10: A tight result on a restricted class, or a narrow open question of one paper answered
    \item[Posted] 4 November 2026, \href{https://github.com/ssenge/LAIF/tree/main/laif/quantum-matching-queries/}{\nolinkurl{laif/quantum-matching-queries}}~\cite{laif}
  \end{description}

  \subsubsection{Quantum query algorithms for covers of a string}
  \InputIfFileExists{summaries/string-cover-queries.tex}{}{\noindent\fbox{\small Summary missing: \texttt{\detokenize{summaries/string-cover-queries.tex}}}\par}
  \begin{description}[leftmargin=7.6em,style=sameline,font=\normalfont\bfseries,itemsep=2pt]
    \item[Problem] Shortest cover and all covers of a string with quantum queries
    \item[Previous state] Θ(n) classically; no quantum result on covers known to us
    \item[Our result] O(√n log\um{^{4}} n) and O(√n log\um{^{5}} n), Ω(√n)
    \item[Status] Lean for the combinatorics and cost arithmetic; the composition is a Claim
    \item[Score] 2\,/\,10: A tight result on a restricted class, or a narrow open question of one paper answered
    \item[Posted] 4 November 2026, \href{https://github.com/ssenge/LAIF/tree/main/laif/string-cover-queries/}{\nolinkurl{laif/string-cover-queries}}~\cite{laif}
  \end{description}

  \subsubsection{Quantum query complexity of dominator trees and strong bridges}
  \InputIfFileExists{summaries/dominator-tree-queries.tex}{}{\noindent\fbox{\small Summary missing: \texttt{\detokenize{summaries/dominator-tree-queries.tex}}}\par}
  \begin{description}[leftmargin=7.6em,style=sameline,font=\normalfont\bfseries,itemsep=2pt]
    \item[Problem] Dominator tree, bridges of a flow graph, strong bridges and strong articulation points with quantum queries
    \item[Previous state] Θ(n\um{^{2}}) classically in the matrix model; depth-first search and strongly connected components O(n\textsuperscript{3/2}) quantum \cite{r177}
    \item[Our result] Θ(n\textsuperscript{3/2}) in the matrix model, O(√(nm) log n) in the array model
    \item[Status] Lean for correctness and reductions; lower bounds assuming [177, Theorem 23]; the query count is a Claim
    \item[Score] 2\,/\,10: A tight result on a restricted class, or a narrow open question of one paper answered
    \item[Posted] 4 November 2026, \href{https://github.com/ssenge/LAIF/tree/main/laif/dominator-tree-queries/}{\nolinkurl{laif/dominator-tree-queries}}~\cite{laif}
  \end{description}

  \subsubsection{Quantum query algorithms for LP-type problems}
  \InputIfFileExists{summaries/lp-type-queries.tex}{}{\noindent\fbox{\small Summary missing: \texttt{\detokenize{summaries/lp-type-queries.tex}}}\par}
  \begin{description}[leftmargin=7.6em,style=sameline,font=\normalfont\bfseries,itemsep=2pt]
    \item[Problem] LP-type problems with n constraints and combinatorial dimension δ with quantum queries
    \item[Previous state] n classically; fixed-dimension LP and smallest enclosing ball in Õ(√n), dimension dependence not polynomial \cite{r205}; exact LP in Õ(√n d\um{^{3}}) row queries \cite{r206}
    \item[Our result] O(δ\um{^{2}}√n log n + δ√n log\textsuperscript{3/2} n)
    \item[Status] Lean for the failure probability and expected cost, assuming quantum search and the sample sizes; the rest Claim
    \item[Score] 1.5\,/\,10: A corollary of known results, a certified known optimum, or a classical baseline that matches or beats a published claim
    \item[Posted] 4 November 2026, \href{https://github.com/ssenge/LAIF/tree/main/laif/lp-type-queries/}{\nolinkurl{laif/lp-type-queries}}~\cite{laif}
  \end{description}

  \subsubsection{Minimum-cost arborescence with quantum queries}
  \InputIfFileExists{summaries/minimum-arborescence-queries.tex}{}{\noindent\fbox{\small Summary missing: \texttt{\detokenize{summaries/minimum-arborescence-queries.tex}}}\par}
  \begin{description}[leftmargin=7.6em,style=sameline,font=\normalfont\bfseries,itemsep=2pt]
    \item[Problem] Minimum-cost arborescence with quantum queries
    \item[Previous state] Θ(m) classically; close to a corollary of \cite{r207} with \cite{r177}
    \item[Our result] O(√(nm) log\um{^{3}} n), Ω(√(nm))
    \item[Status] Lean for correctness, certificate and reductions; query sum assuming [177, Theorem 6]; error bound Claim
    \item[Score] 2\,/\,10: A tight result on a restricted class, or a narrow open question of one paper answered
    \item[Posted] 4 November 2026, \href{https://github.com/ssenge/LAIF/tree/main/laif/minimum-arborescence-queries/}{\nolinkurl{laif/minimum-arborescence-queries}}~\cite{laif}
  \end{description}

  \subsubsection{Quantum query complexity of matrix product verification}
  \InputIfFileExists{summaries/matrix-product-verification-queries.tex}{}{\noindent\fbox{\small Summary missing: \texttt{\detokenize{summaries/matrix-product-verification-queries.tex}}}\par}
  \begin{description}[leftmargin=7.6em,style=sameline,font=\normalfont\bfseries,itemsep=2pt]
    \item[Problem] Matrix product verification AB = C with quantum queries
    \item[Previous state] O(n\textsuperscript{5/3}) \cite{r190}, with a matching lower bound known before
    \item[Our result] Ω(n\textsuperscript{5/3}), so Θ(n\textsuperscript{5/3}). Previous proof by \cite{r429}. Our contribution: a Lean proof over F\um{_{2}} and a short written proof
    \item[Status] Lean for the F\um{_{2}} case
    \item[Score] 1\,/\,10: A corollary of known results, a certified known optimum, or a classical baseline that matches or beats a published claim
    \item[Posted] 4 November 2026, \href{https://github.com/ssenge/LAIF/tree/main/laif/matrix-product-verification-queries/}{\nolinkurl{laif/matrix-product-verification-queries}}~\cite{laif}
  \end{description}

  \subsubsection{A quantum lower bound for minimum cut with adjacency arrays}
  \InputIfFileExists{summaries/minimum-cut-array-queries.tex}{}{\noindent\fbox{\small Summary missing: \texttt{\detokenize{summaries/minimum-cut-array-queries.tex}}}\par}
  \begin{description}[leftmargin=7.6em,style=sameline,font=\normalfont\bfseries,itemsep=2pt]
    \item[Problem] Minimum cut and edge connectivity in the adjacency array model, n vertices, m edges, weights in [1, τ]
    \item[Previous state] Õ(√(mnτ)) \cite{r10}; on dense graphs Ω(n) for τ = 1, Ω(n\textsuperscript{3/2}) for τ > 1, Ω(τn)
    \item[Our result] Ω(n\textsuperscript{3/2}√τ) for 1 ≤ τ ≤ n/4, so \um{\tilde{Θ}}(n\textsuperscript{3/2}√τ) on dense graphs, and \um{\tilde{Θ}}(n\textsuperscript{3/2}) for edge connectivity of dense simple graphs, also shown independently in \cite{r173} (posted 13 Nov 2026). Below dense graphs a factor n/√m stays open
    \item[Status] Lower bound: Lean, assuming the degree bound for exact counting. Upper bound: cited
    \item[Score] 3.5\,/\,10: A new bound or a faster algorithm for a stated open problem in a niche
    \item[Posted] 5 November 2026, \href{https://github.com/ssenge/LAIF/tree/main/laif/minimum-cut-array-queries/}{\nolinkurl{laif/minimum-cut-array-queries}}~\cite{laif}
  \end{description}

  \subsubsection{Quantum queries for s-t minimum cut on simple graphs}
  \InputIfFileExists{summaries/st-minimum-cut-queries.tex}{}{\noindent\fbox{\small Summary missing: \texttt{\detokenize{summaries/st-minimum-cut-queries.tex}}}\par}
  \begin{description}[leftmargin=7.6em,style=sameline,font=\normalfont\bfseries,itemsep=2pt]
    \item[Problem] Exact s-t minimum cut on simple graphs, adjacency list, n vertices, m edges, f = λ\textsubscript{s}t
    \item[Previous state] Õ(√m n\textsuperscript{5/6}), so Õ(n\textsuperscript{11/6}) \cite{r11}; on dense graphs Ω(n)
    \item[Our result] Õ(√(mn) + n(mf)\textsuperscript{1/4}), so Õ(n\textsuperscript{7/4}) in the worst case; Õ(n\textsuperscript{3/2}) at minimum degree Ω(n), tight; Ω(n\textsuperscript{3/2}) on dense graphs, also shown independently in \cite{r173} (posted 13 Nov 2026). The upper bound is improved to Õ(n + min\{m, n\textsuperscript{3/2}\}) in \cite{r173}; the bound here stays smaller for n\textsuperscript{4/3} f\textsuperscript{1/3} < m < n\um{^{2}}/f
    \item[Status] Claim; deterministic core in Lean, with successive shortest paths, the sparsifier and strengths as hypotheses
    \item[Score] 3\,/\,10: A new bound or a faster algorithm for a stated open problem in a niche
    \item[Posted] 5 November 2026, \href{https://github.com/ssenge/LAIF/tree/main/laif/st-minimum-cut-queries/}{\nolinkurl{laif/st-minimum-cut-queries}}~\cite{laif}
  \end{description}

  \subsubsection{Queries versus success probability for k-distinctness}
  \InputIfFileExists{summaries/k-distinctness-success-probability.tex}{}{\noindent\fbox{\small Summary missing: \texttt{\detokenize{summaries/k-distinctness-success-probability.tex}}}\par}
  \begin{description}[leftmargin=7.6em,style=sameline,font=\normalfont\bfseries,itemsep=2pt]
    \item[Problem] Success probability of k-distinctness with T queries, on the hard inputs of \cite{r21}
    \item[Previous state] at most O(1/n + T\textsuperscript{7/2}/n\textsuperscript{5/2}) for k = 3 \cite{r21}; known to be attained at the bounded-error point T = n\textsuperscript{5/7} \cite{r22}
    \item[Our result] attained up to polylog factors for all n\textsuperscript{3/7} ≤ T ≤ n\textsuperscript{5/7}; for every k ≥ 3, the general bound of \cite{r21} is attained for n\textasciicircum{}\{1 − 2\textsuperscript{k−1}/(2\textsuperscript{k} − 1)\} ≤ T ≤ √n
    \item[Status] Claim; exponents in Lean
    \item[Score] 2.5\,/\,10: A tight result on a restricted class, or a narrow open question of one paper answered
    \item[Posted] 5 November 2026, \href{https://github.com/ssenge/LAIF/tree/main/laif/k-distinctness-success-probability/}{\nolinkurl{laif/k-distinctness-success-probability}}~\cite{laif}
  \end{description}

  \subsubsection{Quantum query lower bounds for finding small cliques}
  \InputIfFileExists{summaries/clique-quantum-query-lower-bounds.tex}{}{\noindent\fbox{\small Summary missing: \texttt{\detokenize{summaries/clique-quantum-query-lower-bounds.tex}}}\par}
  \begin{description}[leftmargin=7.6em,style=sameline,font=\normalfont\bfseries,itemsep=2pt]
    \item[Problem] Detecting or finding a K4, K5 or K6 in an N-vertex graph, adjacency matrix
    \item[Previous state] K4: Ω(N\textsuperscript{13/12}) from the triangle bound \cite{r39}; K5: Ω(N\textsuperscript{13/12}); K6: N\textsuperscript{11/10−o(1)} \cite{r40}
    \item[Our result] Ω(N\textsuperscript{11/10}) for K4, Ω(N\textsuperscript{10/9}) for K5, Ω(N\textsuperscript{47/42}) for K6; the same for connected graphs of chromatic number 4, 5, and at least 6
    \item[Status] Claim; counting steps checked by script; paper in \href{https://github.com/ssenge/LAIF/tree/main/laif/two-connected-subgraph-quantum-lower-bounds/paper/}{two-connected-subgraph-quantum-lower-bounds}
    \item[Score] 3.5\,/\,10: A new bound or a faster algorithm for a stated open problem in a niche
    \item[Posted] 7 November 2026, \href{https://github.com/ssenge/LAIF/tree/main/laif/clique-quantum-query-lower-bounds/}{\nolinkurl{laif/clique-quantum-query-lower-bounds}}~\cite{laif}
  \end{description}

  \subsubsection{Superlinear quantum lower bounds for every 2-connected subgraph}
  \InputIfFileExists{summaries/two-connected-subgraph-quantum-lower-bounds.tex}{}{\noindent\fbox{\small Summary missing: \texttt{\detokenize{summaries/two-connected-subgraph-quantum-lower-bounds.tex}}}\par}
  \begin{description}[leftmargin=7.6em,style=sameline,font=\normalfont\bfseries,itemsep=2pt]
    \item[Problem] Detecting or finding a fixed 2-connected graph H on v vertices, such as the four-cycle, in an N-vertex graph, adjacency matrix
    \item[Previous state] Ω(N) for bipartite H, open for the four-cycle \cite{r40}; N\textsuperscript{β\textsubscript{r}−o(1)} for K\textsubscript{r,r}, r ≥ 10 \cite{r40}; Ω(N\textsuperscript{13/12}) for non-bipartite H \cite{r39}
    \item[Our result] Ω(N\textsuperscript{1+1/(6(v−1))}) for every 2-connected H: Ω(N\textsuperscript{19/18}) for the four-cycle, to our knowledge the first superlinear bounds for even cycles, K\textsubscript{r,r} with r ≤ 9 and unbalanced K\textsubscript{a,b}; via a block reduction also for many graphs with cut vertices, such as two or more four-cycles sharing a vertex or two windmills of four-cycles joined by a path, and for disconnected H through their largest component with a cycle
    \item[Status] Claim; graph facts and counting checked by script; paper in the folder
    \item[Score] 3.5\,/\,10: A new bound or a faster algorithm for a stated open problem in a niche
    \item[Posted] 7 November 2026, \href{https://github.com/ssenge/LAIF/tree/main/laif/two-connected-subgraph-quantum-lower-bounds/}{\nolinkurl{laif/two-connected-subgraph-quantum-lower-bounds}}~\cite{laif}
  \end{description}

  \subsubsection{Sharper quantum lower bounds for complete bipartite subgraphs}
  \InputIfFileExists{summaries/complete-bipartite-quantum-lower-bounds.tex}{}{\noindent\fbox{\small Summary missing: \texttt{\detokenize{summaries/complete-bipartite-quantum-lower-bounds.tex}}}\par}
  \begin{description}[leftmargin=7.6em,style=sameline,font=\normalfont\bfseries,itemsep=2pt]
    \item[Problem] Detecting or finding a complete bipartite graph K\textsubscript{a,b} in an N-vertex graph, adjacency matrix
    \item[Previous state] Ω(N\textsuperscript{1+1/(6(a+b−1))}) (\href{https://github.com/ssenge/LAIF/tree/main/laif/two-connected-subgraph-quantum-lower-bounds/}{two-connected-subgraph-quantum-lower-bounds}); N\textsuperscript{β\textsubscript{r}−o(1)} for K\textsubscript{r,r}, larger for r ≥ 11 \cite{r40}
    \item[Our result] Ω(N\textsuperscript{7/6−θ/6}) with θ = (3a+3b−8)/(3(a−1)b+1) for 3 ≤ a ≤ b: Ω(N\textsuperscript{41/38}) for K\textsubscript{3,3} and Ω(N\textsuperscript{615/542}) for K\textsubscript{10,10}, to our knowledge the best bounds for K\textsubscript{r,r} with 3 ≤ r ≤ 18; Ω(N\textsuperscript{15/14}) for K\textsubscript{2,b}, b ≥ 4; by the same criterion Ω(N\textsuperscript{11/10}) for the octahedron, above the N\textsuperscript{13/12} of \cite{r39}
    \item[Status] Claim; closed forms and comparisons checked by script; paper in \href{https://github.com/ssenge/LAIF/tree/main/laif/two-connected-subgraph-quantum-lower-bounds/paper/}{two-connected-subgraph-quantum-lower-bounds}
    \item[Score] 3\,/\,10: A new bound or a faster algorithm for a stated open problem in a niche
    \item[Posted] 7 November 2026, \href{https://github.com/ssenge/LAIF/tree/main/laif/complete-bipartite-quantum-lower-bounds/}{\nolinkurl{laif/complete-bipartite-quantum-lower-bounds}}~\cite{laif}
  \end{description}

  \subsubsection{Linear quantum query detection of trees with three branching vertices}
  \InputIfFileExists{summaries/tree-subgraph-detection.tex}{}{\noindent\fbox{\small Summary missing: \texttt{\detokenize{summaries/tree-subgraph-detection.tex}}}\par}
  \begin{description}[leftmargin=7.6em,style=sameline,font=\normalfont\bfseries,itemsep=2pt]
    \item[Problem] Detecting a tree T in an n-vertex graph, adjacency matrix, where T is a path with leaves attached at three consecutive path vertices
    \item[Previous state] O(n) for paths, subdivided claws and stars with two subdivided legs \cite{r99}; Õ(n\textsuperscript{3/2−1/(vc(H′)+1)}) with H′ = T minus its leaves \cite{r100}, for example n\textsuperscript{7/6} for a path on six vertices with one extra leaf at each middle vertex
    \item[Our result] Θ(n) for every fixed T in the class
    \item[Status] Part Lean (window lemma and copy construction); span program witness sizes are a claim
    \item[Score] 2\,/\,10: A tight result on a restricted class, or a narrow open question of one paper answered
    \item[Posted] 11 November 2026, \href{https://github.com/ssenge/LAIF/tree/main/laif/tree-subgraph-detection/}{\nolinkurl{laif/tree-subgraph-detection}}~\cite{laif}
  \end{description}

  \subsubsection{Recognizing cluster graphs with a linear number of quantum queries}
  \InputIfFileExists{summaries/cluster-graph-recognition.tex}{}{\noindent\fbox{\small Summary missing: \texttt{\detokenize{summaries/cluster-graph-recognition.tex}}}\par}
  \begin{description}[leftmargin=7.6em,style=sameline,font=\normalfont\bfseries,itemsep=2pt]
    \item[Problem] Is an n-vertex graph a cluster graph (a disjoint union of cliques)? Adjacency matrix
    \item[Previous state] Ω(n); Õ(n\textsuperscript{4/3}) and about n\textsuperscript{9/7} suggested by the general algorithms for patterns on three vertices \cite{r103,r104}, not stated for induced patterns; Θ(n\um{^{2}}) classically
    \item[Our result] Θ(n) with one-sided error; the same for complete multipartite graphs
    \item[Status] Combinatorics, query-count arithmetic and lower bound in Lean; the quantum search primitives are a claim
    \item[Score] 2\,/\,10: A tight result on a restricted class, or a narrow open question of one paper answered
    \item[Posted] 11 November 2026, \href{https://github.com/ssenge/LAIF/tree/main/laif/cluster-graph-recognition/}{\nolinkurl{laif/cluster-graph-recognition}}~\cite{laif}
  \end{description}

  \subsubsection{Largest empty squares and rectangles with quantum queries}
  \InputIfFileExists{summaries/largest-empty-rectangle-queries.tex}{}{\noindent\fbox{\small Summary missing: \texttt{\detokenize{summaries/largest-empty-rectangle-queries.tex}}}\par}
  \begin{description}[leftmargin=7.6em,style=sameline,font=\normalfont\bfseries,itemsep=2pt]
    \item[Problem] Largest empty square, largest empty rectangle with a fixed number of rows, and largest empty rectangle by area, in an n × n 0/1 map, one query per cell
    \item[Previous state] O(n\textsuperscript{1.5} log n log log n) for the square and O(n √d log n log log n) for d rows, against Ω(n) and Ω(√(nd)); Ω(n) and no quantum speedup known for the largest area \cite{r105}; Ω(n\um{^{2}}) classically for the square and the area
    \item[Our result] \um{\tilde{Θ}}(n) for all three: O(n log n) for the square, O(n (1 + log d)) for d rows, O(n log\um{^{2}} n) for the largest area, and Ω(n) for every d; in one dimension, O(√n), so Θ(√n), for the longest empty segment, the longest run of identical characters and the longest increasing substring, against O(√(n log n))
    \item[Status] Claim; checked by script; lemmas in Lean
    \item[Score] 2.5\,/\,10: A tight result on a restricted class, or a narrow open question of one paper answered
    \item[Posted] 11 November 2026, \href{https://github.com/ssenge/LAIF/tree/main/laif/largest-empty-rectangle-queries/}{\nolinkurl{laif/largest-empty-rectangle-queries}}~\cite{laif}
  \end{description}

  \subsubsection{Tight quantum query bound for subtraction games}
  \InputIfFileExists{summaries/subtraction-games-queries.tex}{}{\noindent\fbox{\small Summary missing: \texttt{\detokenize{summaries/subtraction-games-queries.tex}}}\par}
  \begin{description}[leftmargin=7.6em,style=sameline,font=\normalfont\bfseries,itemsep=2pt]
    \item[Problem] Winner of a subtraction game with n stones (any triangular move matrix), and whether the last vertex is in the lexicographically first maximal independent set
    \item[Previous state] O(n\textsuperscript{3/2} log n) quantum \cite{r124}, classically Θ(n\um{^{2}}); no quantum lower bound beyond Ω(n) known to us
    \item[Our result] Θ(n\textsuperscript{3/2}) queries: Ω(n\textsuperscript{3/2}), and O(n\textsuperscript{3/2}) without the log factor
    \item[Status] Lean for the embedding and the adversary counts, assuming the adversary bound of \cite{r228}; Claim for the upper bound
    \item[Score] 2.5\,/\,10: A tight result on a restricted class, or a narrow open question of one paper answered
    \item[Posted] 12 November 2026, \href{https://github.com/ssenge/LAIF/tree/main/laif/subtraction-games-queries/}{\nolinkurl{laif/subtraction-games-queries}}~\cite{laif}
  \end{description}

  \subsubsection{Largest rectangle in a histogram with quantum queries}
  \InputIfFileExists{summaries/histogram-rectangle-queries.tex}{}{\noindent\fbox{\small Summary missing: \texttt{\detokenize{summaries/histogram-rectangle-queries.tex}}}\par}
  \begin{description}[leftmargin=7.6em,style=sameline,font=\normalfont\bfseries,itemsep=2pt]
    \item[Problem] Largest rectangle in a histogram of n bars with H distinct heights
    \item[Previous state] O(n) queries
    \item[Our result] O(√(nH) log n) queries exactly, without knowing H, and O(√(nH)) for known heights; O(√(nV) log n + √n log\um{^{2}} n) for V valleys, so \um{\tilde{Θ}}(√n) for sorted heights; within a factor 1 + ε with O(√(n log n / ε)); Ω(√n)
    \item[Status] Claim; Lean for the record and threshold lemmas
    \item[Score] 2.5\,/\,10: A tight result on a restricted class, or a narrow open question of one paper answered
    \item[Posted] 12 November 2026, \href{https://github.com/ssenge/LAIF/tree/main/laif/histogram-rectangle-queries/}{\nolinkurl{laif/histogram-rectangle-queries}}~\cite{laif}
  \end{description}

  \subsubsection{Optimal quantum matching of a known pattern}
  \InputIfFileExists{summaries/known-pattern-matching-queries.tex}{}{\noindent\fbox{\small Summary missing: \texttt{\detokenize{summaries/known-pattern-matching-queries.tex}}}\par}
  \begin{description}[leftmargin=7.6em,style=sameline,font=\normalfont\bfseries,itemsep=2pt]
    \item[Problem] Does a known pattern of length m occur in a text of length n? Queries to the text
    \item[Previous state] O(√(n log m)), and O(√(n log p)) for period p, over a constant-size alphabet \cite{r133}; O(√(n log m) + √(m log\um{^{3}} m log log m)) \cite{r134}
    \item[Our result] O(√n) for every pattern over every finite alphabet, and Ω(√n) for every m ≤ n in the worst case over patterns, so Θ(√n)
    \item[Status] Claim; checked by script; period lemmas in Lean
    \item[Score] 2.5\,/\,10: A tight result on a restricted class, or a narrow open question of one paper answered
    \item[Posted] 12 November 2026, \href{https://github.com/ssenge/LAIF/tree/main/laif/known-pattern-matching-queries/}{\nolinkurl{laif/known-pattern-matching-queries}}~\cite{laif}
  \end{description}

  \subsubsection{Quantum dictionary matching with a known dictionary}
  \InputIfFileExists{summaries/known-dictionary-matching-queries.tex}{}{\noindent\fbox{\small Summary missing: \texttt{\detokenize{summaries/known-dictionary-matching-queries.tex}}}\par}
  \begin{description}[leftmargin=7.6em,style=sameline,font=\normalfont\bfseries,itemsep=2pt]
    \item[Problem] Does a pattern of a known dictionary of d patterns of length m occur in a text of length n? Queries to the text
    \item[Previous state] O(min(√(dn), √(nm))), by search over the patterns or over blocks
    \item[Our result] O(√(n (1 + log d))) over a constant-size alphabet; Ω(√(nk)) for a dictionary of C(m − 1, k) patterns, so optimal for constant d and for d = 2\textsuperscript{Ω(m)}
    \item[Status] Claim; checked by script
    \item[Score] 2\,/\,10: A tight result on a restricted class, or a narrow open question of one paper answered
    \item[Posted] 12 November 2026, \href{https://github.com/ssenge/LAIF/tree/main/laif/known-dictionary-matching-queries/}{\nolinkurl{laif/known-dictionary-matching-queries}}~\cite{laif}
  \end{description}

  \subsubsection{Finding the minimal string rotation with quantum queries}
  \InputIfFileExists{summaries/minimal-string-rotation-queries.tex}{}{\noindent\fbox{\small Summary missing: \texttt{\detokenize{summaries/minimal-string-rotation-queries.tex}}}\par}
  \begin{description}[leftmargin=7.6em,style=sameline,font=\normalfont\bfseries,itemsep=2pt]
    \item[Problem] Find the minimal rotation of a string of length n, or the least start of its minimal substring of length ℓ (also minimal and maximal suffix). Queries to the string
    \item[Previous state] √n · 2\textsuperscript{O(√log n)} \cite{r144}, from n\textsuperscript{1/2+o(1)} \cite{r142}; Õ(√n) only for the decision version "does the minimal rotation start at i?" \cite{r143}
    \item[Our result] Õ(√n) for the search version, so \um{\tilde{Θ}}(√n), by doubling the length of the known minimal substring with an exclusion rule that leaves two candidates per block
    \item[Status] Claim; checked by script; exclusion rule in Lean
    \item[Score] 2.5\,/\,10: A tight result on a restricted class, or a narrow open question of one paper answered
    \item[Posted] 12 November 2026, \href{https://github.com/ssenge/LAIF/tree/main/laif/minimal-string-rotation-queries/}{\nolinkurl{laif/minimal-string-rotation-queries}}~\cite{laif}
  \end{description}

  \subsubsection{Longest Lyndon substring with quantum queries}
  \InputIfFileExists{summaries/minimal-string-rotation-queries-2.tex}{}{\noindent\fbox{\small Summary missing: \texttt{\detokenize{summaries/minimal-string-rotation-queries-2.tex}}}\par}
  \begin{description}[leftmargin=7.6em,style=sameline,font=\normalfont\bfseries,itemsep=2pt]
    \item[Problem] Find a longest Lyndon substring of a string of length n. Queries to the string
    \item[Previous state] n\textsuperscript{1/2+o(1)} \cite{r142}
    \item[Our result] Õ(√n), so \um{\tilde{Θ}}(√n), with the minimal-suffix algorithm of the row above and a next-smaller-suffix search for the length; a possible gap in one step of \cite{r142} is discussed in the folder
    \item[Status] Claim; checked by script; the example for the gap in Lean
    \item[Score] 2\,/\,10: A tight result on a restricted class, or a narrow open question of one paper answered
    \item[Posted] 12 November 2026, \href{https://github.com/ssenge/LAIF/tree/main/laif/minimal-string-rotation-queries/}{\nolinkurl{laif/minimal-string-rotation-queries}}~\cite{laif}
  \end{description}

  \subsubsection{Quantum property testing of two palindromes and cyclic shifts}
  \InputIfFileExists{summaries/two-palindromes-property-testing.tex}{}{\noindent\fbox{\small Summary missing: \texttt{\detokenize{summaries/two-palindromes-property-testing.tex}}}\par}
  \begin{description}[leftmargin=7.6em,style=sameline,font=\normalfont\bfseries,itemsep=2pt]
    \item[Problem] Quantum property testing of concatenations of two even palindromes (u u\textsuperscript{r} v v\textsuperscript{r}), and of cyclic shifts of strings over any alphabet
    \item[Previous state] O(n\textsuperscript{1/3} log n / ε) quantum queries \cite{r188}; classically O(√n log n / ε)
    \item[Our result] O(log n / ε) queries, against O(n\textsuperscript{1/3} log n / ε) for the palindromes
    \item[Status] Claim; checked by script; lemmas in Lean
    \item[Score] 1.5\,/\,10: A corollary of known results, a certified known optimum, or a classical baseline that matches or beats a published claim
    \item[Posted] 12 November 2026, \href{https://github.com/ssenge/LAIF/tree/main/laif/two-palindromes-property-testing/}{\nolinkurl{laif/two-palindromes-property-testing}}~\cite{laif}
  \end{description}

  \subsubsection{Two-dimensional pattern matching with quantum queries}
  \InputIfFileExists{summaries/two-dimensional-pattern-matching-queries.tex}{}{\noindent\fbox{\small Summary missing: \texttt{\detokenize{summaries/two-dimensional-pattern-matching-queries.tex}}}\par}
  \begin{description}[leftmargin=7.6em,style=sameline,font=\normalfont\bfseries,itemsep=2pt]
    \item[Problem] Two-dimensional pattern matching with quantum queries, n × n text, m × m pattern
    \item[Previous state] O(nm) by nested search; Õ(n√m) implied by the one-dimensional Õ(√n + √m) algorithm with rows as letters
    \item[Our result] O(n √m log\um{^{4}} n), against O(nm) by nested search; O(n √m) for every known pattern, without the polylogarithmic factors that rows as letters give in the one-dimensional Õ(√n + √m) algorithm; O(m\um{^{2}} + n), and O(n) for a known pattern, for patterns without periods shorter than m/8 in their central square; O(m\um{^{2}} + n log\um{^{2}} m) for patterns periodic along a lattice that covers side ⌊m/2⌋; Ω(n) for every m. Õ(n) for every pattern, with a witness table computed in advance, is given in \cite{r174} (posted 12 Nov 2026)
    \item[Status] Claim; checked by script; block lemmas in Lean
    \item[Score] 2\,/\,10: A tight result on a restricted class, or a narrow open question of one paper answered
    \item[Posted] 12 November 2026, \href{https://github.com/ssenge/LAIF/tree/main/laif/two-dimensional-pattern-matching-queries/}{\nolinkurl{laif/two-dimensional-pattern-matching-queries}}~\cite{laif}
  \end{description}

  \subsubsection{Quantum matching of a known pattern with wildcards}
  \InputIfFileExists{summaries/known-pattern-wildcards-queries.tex}{}{\noindent\fbox{\small Summary missing: \texttt{\detokenize{summaries/known-pattern-wildcards-queries.tex}}}\par}
  \begin{description}[leftmargin=7.6em,style=sameline,font=\normalfont\bfseries,itemsep=2pt]
    \item[Problem] Matching a known pattern of length m with k wildcards in a text of length n, with queries to the text; Õ(√(nk)) implied by deciding matching with k mismatches \cite{r145}
    \item[Previous state] Õ(√(nk)) implied by \cite{r145}; O(√((n − m + 1) f)) by nested search
    \item[Our result] O(√((k + 1) m (1 + (n − m)/ℓ))) for the longest run ℓ of fixed letters, with no logarithmic factors: Θ(√n) for every constant k, and O(√(n (k + 1))) when a run of fixed letters has length Ω(m)
    \item[Status] Claim
    \item[Score] 1.5\,/\,10: A corollary of known results, a certified known optimum, or a classical baseline that matches or beats a published claim
    \item[Posted] 12 November 2026, \href{https://github.com/ssenge/LAIF/tree/main/laif/known-pattern-wildcards-queries/}{\nolinkurl{laif/known-pattern-wildcards-queries}}~\cite{laif}
  \end{description}

  \subsubsection{Quantum testing of monotone distributions}
  \InputIfFileExists{summaries/quantum-monotonicity-testing.tex}{}{\noindent\fbox{\small Summary missing: \texttt{\detokenize{summaries/quantum-monotonicity-testing.tex}}}\par}
  \begin{description}[leftmargin=7.6em,style=sameline,font=\normalfont\bfseries,itemsep=2pt]
    \item[Problem] Testing whether a distribution p on [n] is monotone or ε-far in total variation, with quantum access to the code that samples p; classically Θ(√n/ε\um{^{2}}) samples for ε > n\textsuperscript{−1/4}(log n)\textsuperscript{1/2} \cite{r150}
    \item[Previous state] classically Θ(√n/ε\um{^{2}}) \cite{r150}
    \item[Our result] Õ(n\textsuperscript{1/3}/ε\textsuperscript{4/3} + log(n)/ε\um{^{4}}) uses of the code, at most the classical bound in every regime up to polylogarithmic factors, from a hypothesis that dominates every monotone p and the uniformity tester of \cite{r151}; Ω(n\textsuperscript{1/3}) for constant ε, so the dependence on n is tight
    \item[Status] Claim, checked by script
    \item[Score] 3\,/\,10: A new bound or a faster algorithm for a stated open problem in a niche
    \item[Posted] 12 November 2026, \href{https://github.com/ssenge/LAIF/tree/main/laif/quantum-monotonicity-testing/}{\nolinkurl{laif/quantum-monotonicity-testing}}~\cite{laif}
  \end{description}

  \subsubsection{Small cuts and maximum flows from forest certificates with quantum queries}
  \InputIfFileExists{summaries/small-cuts-array-queries.tex}{}{\noindent\fbox{\small Summary missing: \texttt{\detokenize{summaries/small-cuts-array-queries.tex}}}\par}
  \begin{description}[leftmargin=7.6em,style=sameline,font=\normalfont\bfseries,itemsep=2pt]
    \item[Problem] Edge connectivity λ, s-t minimum cut and maximum s-t flow on simple graphs, adjacency array, n vertices, m edges, f = λ\textsubscript{s}t
    \item[Previous state] λ: Õ(√(mn)) \cite{r10}; λ\textsubscript{s}t: Õ(n + min\{m, n\textsuperscript{3/2}\}) \cite{r173}; λ\textsubscript{s}t and maximum flow: min\{m, Õ((f+1)√(mn))\}, implied by \cite{r177}
    \item[Our result] O(n(λ+1)\textsuperscript{3/2} log n) for λ and a minimum cut, so \um{\tilde{Θ}}(n) for bounded λ, with Ω(n) from connectivity \cite{r177}; O(n(f+1)\textsuperscript{3/2} log n) and Õ(√(mn(f+1))) for λ\textsubscript{s}t, a minimum s-t cut and a maximum s-t flow, so a maximum flow with o(m) queries when f = o(m/n) up to logarithmic factors, against f = o(√(m/n)) for augmenting paths; from forest certificates built with the connectivity method of \cite{r177} or a capped scan-first search
    \item[Status] Claim; certificate and the arithmetic of the counting lemmas in Lean
    \item[Score] 3.5\,/\,10: A new bound or a faster algorithm for a stated open problem in a niche
    \item[Posted] 21 November 2026, \href{https://github.com/ssenge/LAIF/tree/main/laif/small-cuts-array-queries/}{\nolinkurl{laif/small-cuts-array-queries}}~\cite{laif}
  \end{description}

  \subsubsection{Quantum query complexity of stock trading with t transactions}
  \InputIfFileExists{summaries/stock-transactions-queries.tex}{}{\noindent\fbox{\small Summary missing: \texttt{\detokenize{summaries/stock-transactions-queries.tex}}}\par}
  \begin{description}[leftmargin=7.6em,style=sameline,font=\normalfont\bfseries,itemsep=2pt]
    \item[Problem] Largest profit from at most t stock transactions on n integer prices in [0, W], price queries
    \item[Previous state] O(√(n log\textsuperscript{2t−1} n)) for constant t \cite{r217}; √n · exp(O(log\um{^{2}} t + log t · log log n)) \cite{r218}; both independent of W
    \item[Our result] O(√(nt) · log(W+2) · polylog n), and Ω(√(nt)) for t ≤ n/4 implied by \cite{r220}, so \um{\tilde{Θ}}(√(nt)) for prices of polynomial size. Lagrangian fee search of \cite{r219} with a threshold zigzag found phase by phase
    \item[Status] Claim; Lemmas 1 and 4 and the run cost in Lean; checked by script
    \item[Score] 3\,/\,10: A new bound or a faster algorithm for a stated open problem in a niche
    \item[Posted] 21 November 2026, \href{https://github.com/ssenge/LAIF/tree/main/laif/stock-transactions-queries/}{\nolinkurl{laif/stock-transactions-queries}}~\cite{laif}
  \end{description}

  \subsubsection{All kings in a tournament is as hard as Orthogonal Vectors}
  \InputIfFileExists{summaries/tournament-kings-queries.tex}{}{\noindent\fbox{\small Summary missing: \texttt{\detokenize{summaries/tournament-kings-queries.tex}}}\par}
  \begin{description}[leftmargin=7.6em,style=sameline,font=\normalfont\bfseries,itemsep=2pt]
    \item[Problem] Deciding whether every vertex of an N-vertex tournament is a king (diameter at most two), pair-orientation queries; Orthogonal Vectors on n vectors in \{0, 1\}\um{^{n}} with entry queries as in \cite{r209}
    \item[Previous state] O(N\textsuperscript{3/2}) by nested search; the full uncovered set (all kings) takes Ω(N\textsuperscript{3/2}) and O(N\um{^{2}}) \cite{r210}, a different problem with N output bits
    \item[Our result] equivalent to Orthogonal Vectors up to constant factors in the instance size (3m + 4 vertices for m vectors, 2N + 2 vectors for N vertices, one query per query), hence Ω(N\textsuperscript{5/4}) and Õ(N\textsuperscript{17/12}), implied by \cite{r209}
    \item[Status] Lean for both encodings; checked by script
    \item[Score] 2\,/\,10: A tight result on a restricted class, or a narrow open question of one paper answered
    \item[Posted] 21 November 2026, \href{https://github.com/ssenge/LAIF/tree/main/laif/tournament-kings-queries/}{\nolinkurl{laif/tournament-kings-queries}}~\cite{laif}
  \end{description}

  \subsubsection{Quantum lower bounds for zigzag persistence of temporal graphs}
  \InputIfFileExists{summaries/zigzag-persistence-lower-bound.tex}{}{\noindent\fbox{\small Summary missing: \texttt{\detokenize{summaries/zigzag-persistence-lower-bound.tex}}}\par}
  \begin{description}[leftmargin=7.6em,style=sameline,font=\normalfont\bfseries,itemsep=2pt]
    \item[Problem] Estimating the degree-r total persistence S\textsubscript{r} of the intersection zigzag of m graphs on n vertices to additive error εn under the promise S\textsubscript{r} ≤ K, snapshot-edge queries, fixed r ≥ 2; whether fixed power weights are easier on sparse instances is asked in \cite{r230}
    \item[Previous state] Ω(K√m/(εn)), implied by \cite{r230}; Ω(√(mK)/ε) only when the central split leakage is at most εn/(64 B\textsubscript{n}), so for r ≥ log\textsubscript{3/2}(128 B\textsubscript{n}/(εn)) \cite{r230}; upper bound Õ(√(m(K + n))/ε) \cite{r230}
    \item[Our result] Ω((√(mK)/ε) · (K/n\um{^{2}})\textsuperscript{1/(2(r−1))}) for every fixed r ≥ 2 (m ≥ 10(2B\textsubscript{n}/K)\textsuperscript{1/(r−1)}): the same order as the implied bound for r = 2, larger by (n\um{^{2}}/K)\textsuperscript{(r−2)/(2(r−1))} for r ≥ 3, and within (n\um{^{2}}/K)\textsuperscript{1/(2(r−1))} of the upper bound. Decoy rows with one missing snapshot per block in the adversary bound for real-valued outputs of \cite{r230}, with \cite{r228}
    \item[Status] Claim; checked by script
    \item[Score] 1.5\,/\,10: A corollary of known results, a certified known optimum, or a classical baseline that matches or beats a published claim
    \item[Posted] 21 November 2026, \href{https://github.com/ssenge/LAIF/tree/main/laif/zigzag-persistence-lower-bound/}{\nolinkurl{laif/zigzag-persistence-lower-bound}}~\cite{laif}
  \end{description}

  \subsubsection{Quantum query bounds for frequency moments and Rényi entropy}
  \InputIfFileExists{summaries/frequency-moments-lower-bound.tex}{}{\noindent\fbox{\small Summary missing: \texttt{\detokenize{summaries/frequency-moments-lower-bound.tex}}}\par}
  \begin{description}[leftmargin=7.6em,style=sameline,font=\normalfont\bfseries,itemsep=2pt]
    \item[Problem] Estimating the k-th frequency moment F\textsubscript{k} = Σ\textsubscript{j} n\textsubscript{j}\textsuperscript{k} of a string of length N (fixed k ≥ 3) within a constant relative error, symbol queries; equivalently the Rényi entropy H\textsubscript{k} of a distribution on [n] with purified query access, within a constant additive error
    \item[Previous state] Ω(N\textsuperscript{1/3}) and Ω(N\textsuperscript{1/2−1/(2k)}) \cite{r235}; Ω(n\textsuperscript{1/2−1/(2k)}) for H\textsubscript{k} \cite{r237}; upper bound Õ(N\textsuperscript{4/9}) for k = 3 and Õ(N\textsuperscript{1/2}) for k = 4, implied by \cite{r236}
    \item[Our result] Ω(N\textasciicircum{}\{(2\textsuperscript{k−1}−1)/(2\textsuperscript{k}−1)\}) for F\textsubscript{k} and Ω(n\textasciicircum{}\{(2\textsuperscript{k−1}−1)/(2\textsuperscript{k}−1)\}) for H\textsubscript{k}, so Ω(N\textsuperscript{3/7}) for k = 3 and Ω(N\textsuperscript{7/15}) for k = 4; implied by Theorem 2.6 of \cite{r234} with the k-distinctness instances of \cite{r238} and a moment gap. When every symbol occurs at most a constant number of times, O(N\textasciicircum{}\{(2\textsuperscript{k−1}−1)/(2\textsuperscript{k}−1)\}) by a counting version of multicollision finding, so Θ(N\textasciicircum{}\{(2\textsuperscript{k−1}−1)/(2\textsuperscript{k}−1)\}) there
    \item[Status] Claim; Lemma 1 and the threshold step in Lean; checked by script and simulation
    \item[Score] 2\,/\,10: A tight result on a restricted class, or a narrow open question of one paper answered
    \item[Posted] 21 November 2026, \href{https://github.com/ssenge/LAIF/tree/main/laif/frequency-moments-lower-bound/}{\nolinkurl{laif/frequency-moments-lower-bound}}~\cite{laif}
  \end{description}

  \subsubsection{Parameterized vertex cover with quantum adjacency matrix queries}
  \InputIfFileExists{summaries/vertex-cover-lp-kernel-queries.tex}{}{\noindent\fbox{\small Summary missing: \texttt{\detokenize{summaries/vertex-cover-lp-kernel-queries.tex}}}\par}
  \begin{description}[leftmargin=7.6em,style=sameline,font=\normalfont\bfseries,itemsep=2pt]
    \item[Problem] Finding a vertex cover of size at most k in an n-vertex graph or deciding that none exists, adjacency matrix queries; equivalently a clique of size at least n − k in the complement
    \item[Previous state] O(√k n + k\textsuperscript{3/2} √n) \cite{r242}; lower bound Ω(√k n) for k ≤ (1 − ε)n \cite{r242}
    \item[Our result] O(√k n + k\um{^{2}}), so Θ(√k n) for k = O(n\textsuperscript{2/3}) with the lower bound of \cite{r242}, and smaller than the previous bound by min(k/√n, √(n/k)) for √n ≤ k ≤ n, for example O(n\textsuperscript{3/2}) against O(n\textsuperscript{13/8}) at k = n\textsuperscript{3/4}. The half-integral LP kernel, computed from a maximum matching of the bipartite double cover with the matching algorithms of \cite{r242}
    \item[Status] Claim; LP feasibility, output and search cost in Lean; checked by script
    \item[Score] 2\,/\,10: A tight result on a restricted class, or a narrow open question of one paper answered
    \item[Posted] 22 November 2026, \href{https://github.com/ssenge/LAIF/tree/main/laif/vertex-cover-lp-kernel-queries/}{\nolinkurl{laif/vertex-cover-lp-kernel-queries}}~\cite{laif}
  \end{description}

  \subsubsection{Volume of origin-centred ellipsoids from quantum membership queries}
  \InputIfFileExists{summaries/ellipsoid-volume-queries.tex}{}{\noindent\fbox{\small Summary missing: \texttt{\detokenize{summaries/ellipsoid-volume-queries.tex}}}\par}
  \begin{description}[leftmargin=7.6em,style=sameline,font=\normalfont\bfseries,itemsep=2pt]
    \item[Problem] Estimating the volume of an origin-centred ellipsoid K = \{x : x\um{^{T}}Ax ≤ 1\} in ℝ\textsuperscript{d} with B(0, r) ⊆ K ⊆ B(0, R) within relative error ε, exact quantum membership queries; the class of the linear lower bound of \cite{r243}
    \item[Previous state] Õ(d), implied by the separation oracles from membership queries of \cite{r245,r246} with one call per column of A; Õ(d\textsuperscript{5/2} + d\textsuperscript{3/2}/ε) for all convex bodies \cite{r243}; lower bound Ω(d) for ε = 1/4 on this class \cite{r243}
    \item[Our result] O(d log d · log(dR/(rε))) with explicit constants and logarithmic dependence on ε, so Θ(d) up to log\um{^{2}} d for constant ε ≤ 1/4. Bisection along rays and the quantum gradient algorithm of \cite{r244}, as in \cite{r245,r246}, on an exactly linear difference of the squared gauge
    \item[Status] Claim; checked by script
    \item[Score] 1\,/\,10: A corollary of known results, a certified known optimum, or a classical baseline that matches or beats a published claim
    \item[Posted] 22 November 2026, \href{https://github.com/ssenge/LAIF/tree/main/laif/ellipsoid-volume-queries/}{\nolinkurl{laif/ellipsoid-volume-queries}}~\cite{laif}
  \end{description}

  \subsubsection{A tight quantum bound for learning permuted half graphs}
  \InputIfFileExists{summaries/half-graph-learning-lower-bound.tex}{}{\noindent\fbox{\small Summary missing: \texttt{\detokenize{summaries/half-graph-learning-lower-bound.tex}}}\par}
  \begin{description}[leftmargin=7.6em,style=sameline,font=\normalfont\bfseries,itemsep=2pt]
    \item[Problem] Learning a column-permuted half graph (n × n bipartite adjacency matrix M[i, j] = [i ≥ π(j)] for an unknown permutation π), quantum edge queries
    \item[Previous state] Ω(n) quantum lower bound, O(n log n) by binary search in every column; Θ(n log n) conjectured \cite{r247}
    \item[Our result] Ω(n log n), so Θ(n log n): a spectral adversary on exchanges of two columns weighted by 1/|π(j) − π(j′)|, with the inequality Σ\textsubscript{s,t} x\textsubscript{s} y\textsubscript{t}/(s + t − 1) ≤ π‖x‖‖y‖ bounding every query's part by π, as for ordered search in \cite{r248}
    \item[Status] Claim; row sum, block bijection and triangle step in Lean; checked by script for n ≤ 7
    \item[Score] 2\,/\,10: A tight result on a restricted class, or a narrow open question of one paper answered
    \item[Posted] 22 November 2026, \href{https://github.com/ssenge/LAIF/tree/main/laif/half-graph-learning-lower-bound/}{\nolinkurl{laif/half-graph-learning-lower-bound}}~\cite{laif}
  \end{description}

  \subsubsection{Quantum \texorpdfstring{$(\Delta+1)$}{(Delta+1)}-colouring with \texorpdfstring{$\tilde O(n^{5/4})$}{O(n^{5/4})} queries}
  \InputIfFileExists{summaries/quantum-delta-plus-one-colouring.tex}{}{\noindent\fbox{\small Summary missing: \texttt{\detokenize{summaries/quantum-delta-plus-one-colouring.tex}}}\par}
  \begin{description}[leftmargin=7.6em,style=sameline,font=\normalfont\bfseries,itemsep=2pt]
    \item[Problem] (Δ + 1)-colouring of an n-vertex graph of maximum degree Δ with quantum degree, neighbourhood and adjacency queries
    \item[Previous state] Õ(n\textsuperscript{4/3}) \cite{r253}; \um{\tilde{Θ}}(n\textsuperscript{3/2}) classically \cite{r254,r253}
    \item[Our result] O(min\{n√Δ log n, n\textsuperscript{3/2}Δ\textsuperscript{−1/2} log\um{^{2}} n\}) = Õ(n\textsuperscript{5/4}), the bound named as the target in \cite{r253}; also Õ(n\textsuperscript{5/4}) for (1 + ε)Δ-colouring with εΔ ≥ 1, without the factor 1/ε of \cite{r253}. Palette sparsification \cite{r254} with quantum search for all conflict edges \cite{r65}
    \item[Status] Claim; correctness, pair bound and cost arithmetic in Lean; checked by script
    \item[Score] 2\,/\,10: A tight result on a restricted class, or a narrow open question of one paper answered
    \item[Posted] 22 November 2026, \href{https://github.com/ssenge/LAIF/tree/main/laif/quantum-delta-plus-one-colouring/}{\nolinkurl{laif/quantum-delta-plus-one-colouring}}~\cite{laif}
  \end{description}

  \subsubsection{Quantum lower bounds for local search via vertex congestion}
  \InputIfFileExists{summaries/quantum-local-search-congestion.tex}{}{\noindent\fbox{\small Summary missing: \texttt{\detokenize{summaries/quantum-local-search-congestion.tex}}}\par}
  \begin{description}[leftmargin=7.6em,style=sameline,font=\normalfont\bfseries,itemsep=2pt]
    \item[Problem] Local search (find a local minimum of an oracle f : V → ℝ) on a connected graph with n vertices and vertex congestion g ≤ n\textsuperscript{2−δ} of an all-pairs path system
    \item[Previous state] Ω(n\textsuperscript{3/4}/√g) \cite{r326}; on constant-degree expanders Ω(n\textsuperscript{1/4}/√(log n)) \cite{r326} against the upper bound O(n\textsuperscript{1/3}) \cite{r328}
    \item[Our result] Ω(n\textsuperscript{2/3}/g\textsuperscript{1/3}), at least the previous bound for every graph since g ≥ n; on constant-degree expanders Ω((n/log n)\textsuperscript{1/3}), which matches O(n\textsuperscript{1/3}) up to the factor (log n)\textsuperscript{1/3}. Weighted adversary on the staircases of \cite{r327}, with weights that depend on the milestone two inputs share
    \item[Status] Claim; checked exactly on small regular graphs
    \item[Score] 3\,/\,10: A new bound or a faster algorithm for a stated open problem in a niche
    \item[Posted] 25 November 2026, \href{https://github.com/ssenge/LAIF/tree/main/laif/quantum-local-search-congestion/}{\nolinkurl{laif/quantum-local-search-congestion}}~\cite{laif}
  \end{description}

  \subsubsection{Classical simulation of quantum query algorithms on most inputs}
  \InputIfFileExists{summaries/classical-simulation-most-inputs.tex}{}{\noindent\fbox{\small Summary missing: \texttt{\detokenize{summaries/classical-simulation-most-inputs.tex}}}\par}
  \begin{description}[leftmargin=7.6em,style=sameline,font=\normalfont\bfseries,itemsep=2pt]
    \item[Problem] Deterministic classical queries that approximate the acceptance probability of a T-query quantum algorithm within ε on a 1 − δ fraction of the inputs
    \item[Previous state] (4T)\um{^{8}} ε\um{^{-14}} δ\um{^{-8}} \cite{r87}
    \item[Our result] 569 101 · T\um{^{7}} ε\um{^{-5}} δ\textsuperscript{−7/2} + 1, implied by \cite{r87} and \cite{r321}: greedy queries of a variable of maximal influence, with the explicit influence bound of \cite{r87} and a potential argument on the total influence; smaller than the previous bound whenever T > 8.69 · ε\um{^{9}} δ\textsuperscript{9/2}
    \item[Status] Lean, assuming the influence bound of \cite{r87} and the total influence bound of \cite{r321}
    \item[Score] 1.5\,/\,10: A corollary of known results, a certified known optimum, or a classical baseline that matches or beats a published claim
    \item[Posted] 25 November 2026, \href{https://github.com/ssenge/LAIF/tree/main/laif/classical-simulation-most-inputs/}{\nolinkurl{laif/classical-simulation-most-inputs}}~\cite{laif}
  \end{description}

  \subsubsection{Tight quantum bounds for local search on random regular graphs}
  \InputIfFileExists{summaries/quantum-local-search-congestion-2.tex}{}{\noindent\fbox{\small Summary missing: \texttt{\detokenize{summaries/quantum-local-search-congestion-2.tex}}}\par}
  \begin{description}[leftmargin=7.6em,style=sameline,font=\normalfont\bfseries,itemsep=2pt]
    \item[Problem] Local search on uniformly random d-regular graphs (d ≥ 3 fixed), and on connected d-regular Ramanujan graphs of girth g ≥ (2/3 + ε) log\textsubscript{d−1} n with a constant ε > 0, among them the bipartite graphs X\textsuperscript{p,q} of \cite{r363}
    \item[Previous state] Ω(n\textsuperscript{1/4}/√(log n)) \cite{r326}; upper bound O(n\textsuperscript{1/3} d\textsuperscript{1/6}) \cite{r328}
    \item[Our result] Θ(n\textsuperscript{1/3}) with probability 1 − o(1) on random d-regular graphs, and Ω(n\textsuperscript{1/3}), so Θ(n\textsuperscript{1/3}), on the Ramanujan graphs; more generally the same on every d-regular graph whose nontrivial eigenvalues are at most λ < d in absolute value and whose girth is at least (1/3 + ε) log\textsubscript{1/θ} n, with θ = θ(d, λ) < 1 defined in the folder (this asks for girth near the Moore bound and a spectral bound near the Ramanujan one, and excludes random regular graphs, which have short cycles). Weighted adversary on non-backtracking staircases with unit steps; walk counts from the Chebyshev form of the non-backtracking matrices \cite{r363}
    \item[Status] Claim; the eigenvalue bound of \cite{r372} (for the uniform model as in [374, Theorem 1]) and the configuration model of \cite{r373} assumed; walk-count identities and their bound checked by script, two graphs of \cite{r363} built and checked
    \item[Score] 3.5\,/\,10: A new bound or a faster algorithm for a stated open problem in a niche
    \item[Posted] 26 November 2026, \href{https://github.com/ssenge/LAIF/tree/main/laif/quantum-local-search-congestion/\#theorem-6-and-cor-7-random-regular-graphs}{\nolinkurl{laif/quantum-local-search-congestion}}~\cite{laif}
  \end{description}

  \subsubsection{Quantum query complexity of Gomory-Hu trees}
  \InputIfFileExists{summaries/quantum-gomory-hu.tex}{}{\noindent\fbox{\small Summary missing: \texttt{\detokenize{summaries/quantum-gomory-hu.tex}}}\par}
  \begin{description}[leftmargin=7.6em,style=sameline,font=\normalfont\bfseries,itemsep=2pt]
    \item[Problem] Gomory-Hu tree (all-pairs minimum cut) of a simple graph, n vertices, m edges, minimum degree δ, maximum degree Δ
    \item[Previous state] O(m) array or O(n\um{^{2}}) matrix queries by reading the graph; no quantum algorithm known to us; Ω(n\textsuperscript{3/2}) on dense graphs from global minimum cut \cite{r173}; Õ(n\textsuperscript{7/4}) classical cut queries \cite{r376}
    \item[Our result] adjacency array: Õ(min(m√Δ/δ, √(mn)Δ\textsuperscript{1/4})) queries, so Õ(n\textsuperscript{7/4}) on every graph, using the sparsifier of \cite{r377}, so \um{\tilde{Θ}}(n\textsuperscript{3/2}) on dense near-regular graphs, as for one global minimum cut; adjacency matrix: Θ(n\um{^{2}}) even when every value equals min(deg u, deg v)
    \item[Status] Claim, checked by script
    \item[Score] 3.5\,/\,10: A new bound or a faster algorithm for a stated open problem in a niche
    \item[Posted] 26 November 2026, \href{https://github.com/ssenge/LAIF/tree/main/laif/quantum-gomory-hu/}{\nolinkurl{laif/quantum-gomory-hu}}~\cite{laif}
  \end{description}

  \subsubsection{Quantum query complexity of vertex connectivity}
  \InputIfFileExists{summaries/vertex-connectivity-matrix-queries.tex}{}{\noindent\fbox{\small Summary missing: \texttt{\detokenize{summaries/vertex-connectivity-matrix-queries.tex}}}\par}
  \begin{description}[leftmargin=7.6em,style=sameline,font=\normalfont\bfseries,itemsep=2pt]
    \item[Problem] Vertex connectivity κ of a simple graph with n vertices, adjacency matrix model
    \item[Previous state] O(n\um{^{2}}) queries by reading the matrix, no o(n\um{^{2}}) quantum algorithm known to us; Ω(n\textsuperscript{3/2}) from connectivity
    \item[Our result] Õ(n\textsuperscript{7/4}) queries, from a one-sink reduction, bipartite matching for large sides and neighbourhood-difference clusters for small sides
    \item[Status] Claim, checked by script; Lean for the neighbourhood lemmas
    \item[Score] 3\,/\,10: A new bound or a faster algorithm for a stated open problem in a niche
    \item[Posted] 26 November 2026, \href{https://github.com/ssenge/LAIF/tree/main/laif/vertex-connectivity-matrix-queries/}{\nolinkurl{laif/vertex-connectivity-matrix-queries}}~\cite{laif}
  \end{description}

  \subsubsection{Quantum maximum flow with adjacency matrix queries}
  \InputIfFileExists{summaries/quantum-max-flow-matrix.tex}{}{\noindent\fbox{\small Summary missing: \texttt{\detokenize{summaries/quantum-max-flow-matrix.tex}}}\par}
  \begin{description}[leftmargin=7.6em,style=sameline,font=\normalfont\bfseries,itemsep=2pt]
    \item[Problem] Maximum s-t flow on simple directed or undirected graphs with unit capacities, adjacency matrix model, n vertices, flow value f
    \item[Previous state] O(n\um{^{2}}) by reading the matrix; Õ((f+1) n\textsuperscript{3/2}) by augmenting path searches, implied by \cite{r177}; for undirected graphs the value and a minimum cut, not the flow, in Õ(n\textsuperscript{11/6}) \cite{r11} and with Õ(n\textsuperscript{3/2}) adjacency array queries \cite{r173}; Ω(n\textsuperscript{3/2}) \cite{r177}
    \item[Our result] Õ(n\textsuperscript{3/2} √(min\{f, n\textsuperscript{2/3}\} + 1)) queries, so Õ(n\textsuperscript{11/6}) for the flow itself, by blocking flows with OR-queries; directed edge connectivity λ with Õ(n\um{^{2}} √(min\{λ+1, n\textsuperscript{2/3}\}/δ)) queries, δ ≥ 1 the least degree
    \item[Status] Claim, checked by script; Lean for the counting lemmas
    \item[Score] 3\,/\,10: A new bound or a faster algorithm for a stated open problem in a niche
    \item[Posted] 26 November 2026, \href{https://github.com/ssenge/LAIF/tree/main/laif/quantum-max-flow-matrix/}{\nolinkurl{laif/quantum-max-flow-matrix}}~\cite{laif}
  \end{description}

  \subsubsection{Quantum minimum-weight arborescence with tight query bounds}
  \InputIfFileExists{summaries/quantum-arborescence-matrix.tex}{}{\noindent\fbox{\small Summary missing: \texttt{\detokenize{summaries/quantum-arborescence-matrix.tex}}}\par}
  \begin{description}[leftmargin=7.6em,style=sameline,font=\normalfont\bfseries,itemsep=2pt]
    \item[Problem] Minimum-weight spanning arborescence (directed minimum spanning tree), weighted adjacency matrix model, n vertices; also adjacency arrays of in-arcs, m arcs
    \item[Previous state] O(n\um{^{2}}) by reading the matrix; Ω(n\textsuperscript{3/2}), implied by \cite{r177} (undirected minimum spanning tree Θ(n\textsuperscript{3/2}) \cite{r177}); with arrays O(m) and Ω(√(nm)), implied by \cite{r177}
    \item[Our result] Õ(n\textsuperscript{3/2}), tight up to log factors, by contraction with column groups of fixed row order and doubling batches; Õ(√(nm)) with arrays, also tight
    \item[Status] Claim, checked by script; Lean for the counting lemmas
    \item[Score] 3\,/\,10: A new bound or a faster algorithm for a stated open problem in a niche
    \item[Posted] 26 November 2026, \href{https://github.com/ssenge/LAIF/tree/main/laif/quantum-arborescence-matrix/}{\nolinkurl{laif/quantum-arborescence-matrix}}~\cite{laif}
  \end{description}

  \subsubsection{Quantum assignment below quadratic queries in the cost matrix model}
  \InputIfFileExists{summaries/quantum-assignment-queries.tex}{}{\noindent\fbox{\small Summary missing: \texttt{\detokenize{summaries/quantum-assignment-queries.tex}}}\par}
  \begin{description}[leftmargin=7.6em,style=sameline,font=\normalfont\bfseries,itemsep=2pt]
    \item[Problem] Assignment (minimum-cost perfect bipartite matching), integer costs in \{0, ..., W\}, cost matrix model, n × n
    \item[Previous state] O(n\um{^{2}}) by reading the matrix; Õ(C n\textsuperscript{3/2}) for costs in \{0, ..., C\}, implied by \cite{r428,r426}; Ω(n\textsuperscript{3/2}), implied by \cite{r427}
    \item[Our result] O(n\textsuperscript{11/6} log n log(n log W) log W) queries, by a dual cutting plane method with integral permanent lower bounds, bit scaling and completion with quantum shortest paths \cite{r177}; O(n\textsuperscript{3/2} √(C log(nC)) log n) for costs in \{0, ..., C\}
    \item[Status] Claim, checked by script; Lean for the integer lemmas
    \item[Score] 4\,/\,10: A clear improvement over the best known bound or algorithm in an active area
    \item[Posted] 30 November 2026, \href{https://github.com/ssenge/LAIF/tree/main/laif/quantum-assignment-queries/}{\nolinkurl{laif/quantum-assignment-queries}}~\cite{laif}
  \end{description}

\subsection{Quantum query complexity, sublinear graph algorithms}

This subsection holds the one result in this field posted in November 2026.

  \subsubsection{Quantum queries for estimating maximum matching size}
  \InputIfFileExists{summaries/quantum-matching-size-estimation.tex}{}{\noindent\fbox{\small Summary missing: \texttt{\detokenize{summaries/quantum-matching-size-estimation.tex}}}\par}
  \begin{description}[leftmargin=7.6em,style=sameline,font=\normalfont\bfseries,itemsep=2pt]
    \item[Problem] Queries for a (2, εn)-approximation of the maximum matching size μ and the minimum vertex cover size ν of an n-vertex graph of average degree \um{\bar{d}}: μ/2 − εn ≤ \um{\tilde{μ}} ≤ μ and ν ≤ \um{\tilde{ν}} ≤ 2ν + εn
    \item[Previous state] classical Õ((\um{\bar{d}} + 1)/ε\um{^{2}}) adjacency-list and Õ(n/ε\um{^{3}}) adjacency-matrix queries, optimal in \um{\bar{d}} and n for classical algorithms \cite{r420}
    \item[Our result] matrix model: expected O((√(n \um{\bar{d}})/ε\textsuperscript{3/2} + √n/ε) log\um{^{5}}(n/ε) log log(n/ε)) quantum queries without knowing \um{\bar{d}}, so Õ(√n) for sparse graphs and Õ(√n/ε) for \um{\bar{d}} = O(ε), and Ω(√(n/(αε))) for any (α, εn)-approximation even at maximum degree 1; list model: O((D + 1) ε\textsuperscript{−3/2} log\um{^{2}} n log\um{^{2}}(n/ε)) given D ≥ \um{\bar{d}}, Ω(√(D/(αε))), and Ω(√n) for multiplicative estimates; first-mistake simulation \cite{r421} of the local greedy-matching estimator of \cite{r420}; as a classical by-product, an expected O(n log\um{^{3}}(n/ε)/ε\um{^{2}}) matrix queries
    \item[Status] Claim, query bounds only, checked numerically
    \item[Score] 3\,/\,10: A new bound or a faster algorithm for a stated open problem in a niche
    \item[Posted] 30 November 2026, \href{https://github.com/ssenge/LAIF/tree/main/laif/quantum-matching-size-estimation/}{\nolinkurl{laif/quantum-matching-size-estimation}}~\cite{laif}
  \end{description}

\subsection{Quantum sampling, Boltzmann}

This subsection holds the 2 results in this field posted in November 2026.

  \subsubsection{A square-root quantum lower bound for partition functions from thermal reflections}
  \InputIfFileExists{summaries/partition-function-lower-bound.tex}{}{\noindent\fbox{\small Summary missing: \texttt{\detokenize{summaries/partition-function-lower-bound.tex}}}\par}
  \begin{description}[leftmargin=7.6em,style=sameline,font=\normalfont\bfseries,itemsep=2pt]
    \item[Problem] Partition function Z(∞) of an energy function H: χ → \{0, …, n\} to relative error ε from reflections about thermal qsamples, q = log(|χ|/Z(∞)); a lower bound growing with |χ| asked for in \cite{r140}
    \item[Previous state] Ω(1/ε) for a different class \cite{r140}
    \item[Our result] Ω(√q/ε) reflections and qsamples for algorithms built from reflections, qsamples and energy-controlled unitaries (k + 2T ≥ n/(35ε) with q ≈ n\um{^{2}}/2); Ω(1/ε) is known for a different class of algorithms \cite{r140}; the square root of the classical Ω(q/ε\um{^{2}}) implied by \cite{r141}, by the hybrid argument on the instances of \cite{r141}
    \item[Status] Claim, checked by script
    \item[Score] 2\,/\,10: A tight result on a restricted class, or a narrow open question of one paper answered
    \item[Posted] 12 November 2026, \href{https://github.com/ssenge/LAIF/tree/main/laif/partition-function-lower-bound/}{\nolinkurl{laif/partition-function-lower-bound}}~\cite{laif}
  \end{description}

  \subsubsection{Exact Boltzmann sampling of a 156-qubit higher-order spin glass}
  \InputIfFileExists{summaries/heavy-hex-hubo-exact-sampling.tex}{}{\noindent\fbox{\small Summary missing: \texttt{\detokenize{summaries/heavy-hex-hubo-exact-sampling.tex}}}\par}
  \begin{description}[leftmargin=7.6em,style=sameline,font=\normalfont\bfseries,itemsep=2pt]
    \item[Problem] Low-temperature Boltzmann sampling of the 156-qubit heavy-hex spin glass with all nearest-neighbour one-, two- and three-body terms (156, 176, 244) and Sidon-set couplings; figure of merit ln \um{\tilde{Z}} over the distinct sampled states, at equal sample count
    \item[Previous state] counterdiabatic sampling on an IBM Heron processor, 50 000 samples in 5 s, with parallel tempering reported to need 1000 to 1500 times as many samples at T = 0.02 \cite{r168}; the same instance solved by a quantum annealer followed by the processor \cite{r169}
    \item[Our result] exact classical methods by variable elimination of width 16: ln Z in milliseconds, ground states in 11 to 32 ms, exact samples at 15 to 40 µs each; since ln \um{\tilde{Z}} ≤ ln Z, no sampler exceeds 50 000 exact samples by more than 0.037 at T = 0.125 and 10\um{^{-4}} at T = 0.02 (five fresh draws); a plain fixed-ladder parallel tempering reaches ln Z within 10\um{^{-4}} at T = 0.02 with 3 to 30 times the samples
    \item[Status] Numerical; fresh couplings on the exact term structure, as the coefficients of \cite{r168,r169} are not published; sampler checked against enumeration; exactness of sequential sampling in Lean
    \item[Score] 1\,/\,10: A corollary of known results, a certified known optimum, or a classical baseline that matches or beats a published claim
    \item[Posted] 18 November 2026, \href{https://github.com/ssenge/LAIF/tree/main/laif/heavy-hex-hubo-exact-sampling/}{\nolinkurl{laif/heavy-hex-hubo-exact-sampling}}~\cite{laif}
  \end{description}

\subsection{Quantum sampling, Markov chain Monte Carlo}

This subsection holds the 3 results in this field posted in November 2026.

  \subsubsection{Quantum spectral gap estimation of random walks at every relative error}
  \InputIfFileExists{summaries/spectral-gap-estimation.tex}{}{\noindent\fbox{\small Summary missing: \texttt{\detokenize{summaries/spectral-gap-estimation.tex}}}\par}
  \begin{description}[leftmargin=7.6em,style=sameline,font=\normalfont\bfseries,itemsep=2pt]
    \item[Problem] Spectral gap γ of a reversible random walk or doubly stochastic walk on N states, from a block-encoding, to relative error ε
    \item[Previous state] O(√N log N/(εL)) for ε ≤ min\{L, 1 − L\} \cite{r138}
    \item[Our result] \um{\tilde{Θ}}(√N/(ε√γ)) uses for every ε: O(√N log N log(1/δ)/(ε√L)) for thresholding at 1 − L by an even filter of degree O(log(1/α)/(ε√L)), answering the question of \cite{r138} for a filter with the 1/√L scaling at every relative error, against O(√N log N/(εL)) for ε ≤ min\{L, 1 − L\} and O(√(N/L) log N) above a critical relative error \cite{r138}; lower bound √N/(12√2 ε√L), already for symmetric doubly stochastic walks
    \item[Status] Claim, checked by script
    \item[Score] 2.5\,/\,10: A tight result on a restricted class, or a narrow open question of one paper answered
    \item[Posted] 12 November 2026, \href{https://github.com/ssenge/LAIF/tree/main/laif/spectral-gap-estimation/}{\nolinkurl{laif/spectral-gap-estimation}}~\cite{laif}
  \end{description}

  \subsubsection{Exact block heat bath for fixed-weight Boltzmann sampling}
  \InputIfFileExists{summaries/qemcmc-block-heat-bath.tex}{}{\noindent\fbox{\small Summary missing: \texttt{\detokenize{summaries/qemcmc-block-heat-bath.tex}}}\par}
  \begin{description}[leftmargin=7.6em,style=sameline,font=\normalfont\bfseries,itemsep=2pt]
    \item[Problem] Fixed-weight Boltzmann sampling with Gaussian couplings on heavy-hex graphs, N = 144 and 1064, β = 0.5, block proposals on 49-vertex blocks; decay rate τ of the replica-pair Hamming-distance autocorrelation per step
    \item[Previous state] proposals learned from QAOA samples on an IBM Heron r2 processor: τ about 5.2 and 12.3 times that of global and local Kawasaki dynamics at N = 1064, 4.71 and 9.95 at N = 144 \cite{r167}
    \item[Our result] exact classical heat bath on the same blocks: 14.9 and 33.8 times at N = 1064, 18.2 and 40.7 at N = 144 (mean of five coupling draws); about 130 µs per step, so per second global Kawasaki decorrelates faster
    \item[Status] Numerical; instances regenerated from the stated construction with fresh couplings; block sampler checked against enumeration
    \item[Score] 1\,/\,10: A corollary of known results, a certified known optimum, or a classical baseline that matches or beats a published claim
    \item[Posted] 18 November 2026, \href{https://github.com/ssenge/LAIF/tree/main/laif/qemcmc-block-heat-bath/}{\nolinkurl{laif/qemcmc-block-heat-bath}}~\cite{laif}
  \end{description}

  \subsubsection{Classical baseline for quantum-enhanced replica-exchange MCMC on independent sets}
  \InputIfFileExists{summaries/mis-replica-exchange-baseline.tex}{}{\noindent\fbox{\small Summary missing: \texttt{\detokenize{summaries/mis-replica-exchange-baseline.tex}}}\par}
  \begin{description}[leftmargin=7.6em,style=sameline,font=\normalfont\bfseries,itemsep=2pt]
    \item[Problem] Maximum independent set on the animal interaction graphs of \cite{r166} (17 to 117 nodes), solved on IBM hardware by quantum-enhanced replica-exchange MCMC in 1.14 to 1.51 million cost evaluations at 117 nodes
    \item[Previous state] quantum-enhanced replica exchange, 1.14 to 1.51 million cost evaluations at 117 nodes \cite{r166}
    \item[Our result] classical replica exchange with the same ladder and a structure-aware MIS move reaches the optimum in a median of 2,145 cost evaluations at 117 nodes (60 to 635 on the smaller instances), 1,000 of 1,000 runs; numerical
    \item[Status] Numerical; exact optima
    \item[Score] 1\,/\,10: A corollary of known results, a certified known optimum, or a classical baseline that matches or beats a published claim
    \item[Posted] 18 November 2026, \href{https://github.com/ssenge/LAIF/tree/main/laif/mis-replica-exchange-baseline/}{\nolinkurl{laif/mis-replica-exchange-baseline}}~\cite{laif}
  \end{description}

\subsection{Self-supervised learning, theory}

This subsection holds the 9 results in this field posted in November 2026.

  \subsubsection{How strongly SIGReg penalizes anisotropic embeddings in high dimension}
  \InputIfFileExists{summaries/sigreg-dimension-stiffness.tex}{}{\noindent\fbox{\small Summary missing: \texttt{\detokenize{summaries/sigreg-dimension-stiffness.tex}}}\par}
  \begin{description}[leftmargin=7.6em,style=sameline,font=\normalfont\bfseries,itemsep=2pt]
    \item[Problem] How strongly the SIGReg regularizer of LeJEPA \cite{r156} penalizes a non-isotropic normal embedding in dimension K, and the rank of the minimizers of a linear model
    \item[Previous state] The isotropic normal law is the unique zero \cite{r156}; a kernel form whose bandwidth grows with K \cite{r157}; no quantitative dependence on K known to us
    \item[Our result] The scale (mean eigenvalue m) costs D(m), independent of K, while the shape costs O(v/K): between ℓv/(K+2) and Lv/(K+2) for v the variance of the spectrum and ℓ ≤ D'' ≤ L, and Θ(v/K) for spectra in [0, 2.4]. At every minimizer of the reduced linear objective the spectrum is ordered against the invariance costs, with cost gaps at most 2Lμ/(K(K+2)) times the eigenvalue gaps (sharp for the SIGReg slice function), so O(1) active directions with the invariance summed over coordinates and O(√K) with it averaged
    \item[Status] Lean for the stiffness bounds, ordering, gaps, rank bound and existence of minimizers, for direction laws with the moments of the sphere; the reduction of linear LeJEPA and the asymptotic rank: Claim
    \item[Score] 2.5\,/\,10: A tight result on a restricted class, or a narrow open question of one paper answered
    \item[Posted] 17 November 2026, \href{https://github.com/ssenge/LAIF/tree/main/laif/sigreg-dimension-stiffness/}{\nolinkurl{laif/sigreg-dimension-stiffness}}~\cite{laif}
  \end{description}

  \subsubsection{SIGReg and the uniformity loss on clustered embeddings on the sphere}
  \InputIfFileExists{summaries/sigreg-dimension-stiffness-2.tex}{}{\noindent\fbox{\small Summary missing: \texttt{\detokenize{summaries/sigreg-dimension-stiffness-2.tex}}}\par}
  \begin{description}[leftmargin=7.6em,style=sameline,font=\normalfont\bfseries,itemsep=2pt]
    \item[Problem] SIGReg \cite{r156} and the uniformity loss \cite{r159} on embedding laws on the sphere that are concentrated on few points
    \item[Previous state] Smooth kernel discrepancies on the sphere observed to favour clustered latent spaces \cite{r158}
    \item[Our result] SIGReg on the sphere is a kernel energy in the normalized inner product; every isotropic law, however clustered, lies within √(2π)(1 − β\um{_{0}} − β\um{_{1}} − β\um{_{2}})/K ≈ 0.34/K of the minimum over isotropic laws (the cross-polytope costs about 0.125/K). The uniformity loss at inverse temperature t is blind to isotropic clusters up to (e\textsuperscript{2t} − 1 − 2t − 2t\um{^{2}})/K, and separates every law with m atoms from the uniform law by at least 2t − 2t\um{^{2}}/K − log m
    \item[Status] Lean for laws with finitely many atoms (energy bounds, the bound 1/m, a cross-polytope witness); the kernel form of SIGReg, general isotropic laws and the bound for the uniform law: Claim
    \item[Score] 2\,/\,10: A tight result on a restricted class, or a narrow open question of one paper answered
    \item[Posted] 18 November 2026, \href{https://github.com/ssenge/LAIF/tree/main/laif/sigreg-dimension-stiffness/}{\nolinkurl{laif/sigreg-dimension-stiffness}}~\cite{laif}
  \end{description}

  \subsubsection{Which features linear LeJEPA learns first}
  \InputIfFileExists{summaries/lejepa-linear-dynamics.tex}{}{\noindent\fbox{\small Summary missing: \texttt{\detokenize{summaries/lejepa-linear-dynamics.tex}}}\par}
  \begin{description}[leftmargin=7.6em,style=sameline,font=\normalfont\bfseries,itemsep=2pt]
    \item[Problem] Order in which the gradient flow of linear LeJEPA \cite{r156} learns features, against the order at its minimizers
    \item[Previous state] Deep linear self-distillation with stop-gradient learns features with a high regression coefficient first \cite{r160}; minimizers of linear LeJEPA are ordered by the invariance cost (folder sigreg-dimension-stiffness)
    \item[Our result] Feature i grows at the rate 4σ\um{_{i}}(κ − c\um{_{i}}) in the early phase (variance σ\um{_{i}}, invariance cost c\um{_{i}} = 2(1 − ρ\um{_{i}}), threshold κ = μ|h'(0)|/K), up to η = 3μL\um{_{2}} tr M/(K(K+2)); features with c\um{_{i}} ≥ κ never grow, from any initialization. So a noisy feature with large variance can lead early while the minimizers order by ρ alone. At every critical point, features with different costs map to orthogonal eigenvectors of the embedding covariance, with the learned variances as eigenvalues
    \item[Status] Lean for the gradient, the feature equation, the two growth bounds along every gradient flow (assuming the moments of the sphere) and the structure of the critical points; the comparison with the minimizers and the general case: Claim
    \item[Score] 2.5\,/\,10: A tight result on a restricted class, or a narrow open question of one paper answered
    \item[Posted] 18 November 2026, \href{https://github.com/ssenge/LAIF/tree/main/laif/lejepa-linear-dynamics/}{\nolinkurl{laif/lejepa-linear-dynamics}}~\cite{laif}
  \end{description}

  \subsubsection{The expected minibatch loss of LeJEPA and the role of the batch size}
  \InputIfFileExists{summaries/lejepa-linear-dynamics-2.tex}{}{\noindent\fbox{\small Summary missing: \texttt{\detokenize{summaries/lejepa-linear-dynamics-2.tex}}}\par}
  \begin{description}[leftmargin=7.6em,style=sameline,font=\normalfont\bfseries,itemsep=2pt]
    \item[Problem] Expected value of the minibatch statistic of LeJEPA \cite{r156} and the role of the batch size
    \item[Previous state] The statistic is N times the squared distance of the empirical to the normal characteristic function, N the batch size \cite{r156}
    \item[Our result] For N independent samples of N(0, v) the expected statistic is N D(v) + B(v), with the null bias B(v) = √(2π)(1 − (2v+1)\textsuperscript{−1/2}); so the expected minibatch loss is the population loss at weight μN plus a bias term, the batch size and the weight λ enter through λN/(1 − λ), and the growth bounds hold at every N ≥ 2 with the threshold μ√(2π)(N(1 − 2\textsuperscript{−3/2}) − 1)/K
    \item[Status] Lean for the expected statistic, the loss identity and the growth bounds; the movement of the minimizer: numerical
    \item[Score] 1.5\,/\,10: A corollary of known results, a certified known optimum, or a classical baseline that matches or beats a published claim
    \item[Posted] 18 November 2026, \href{https://github.com/ssenge/LAIF/tree/main/laif/lejepa-linear-dynamics/}{\nolinkurl{laif/lejepa-linear-dynamics}}~\cite{laif}
  \end{description}

  \subsubsection{Where linear self-predictive representation learning converges}
  \InputIfFileExists{summaries/self-predictive-rl-convergence.tex}{}{\noindent\fbox{\small Summary missing: \texttt{\detokenize{summaries/self-predictive-rl-convergence.tex}}}\par}
  \begin{description}[leftmargin=7.6em,style=sameline,font=\normalfont\bfseries,itemsep=2pt]
    \item[Problem] Limit of the learning dynamics of linear self-predictive representation learning in reinforcement learning (the ordinary differential equation of \cite{r212}, symmetric transition matrix T, k features): which critical point the dynamics reaches, stated open in \cite{r212,r213}
    \item[Previous state] the trace objective never decreases and is maximized by the top-k eigenvectors by absolute eigenvalue \cite{r212}; for real diagonalizable T with positive eigenvalues, invariant subspaces other than the top-k are unstable under linearization \cite{r214}
    \item[Our result] the signs of the eigenvalues of the latent predictor Q = Φ\um{^{T}}TΦ are conserved and each ordered |eigenvalue| of Q is non-decreasing, for every start; from a nonsingular Q(0) with p positive eigenvalues the dynamics converges to a T-invariant subspace with p positive and k − p negative eigenvalues, never to a non-invariant critical point; if rank T ≥ k, for almost every start the limit is spanned by eigenvectors for the p largest positive and k − p smallest negative eigenvalues (a set of starts of measure zero can end at other invariant subspaces), so the global maximum is reached exactly when p matches the top-k by absolute value (when this number is well defined); the global version of the local classification of \cite{r214}
    \item[Status] Theorem 1, the invariant-limit part of Theorem 2 and Theorem 3 (ii): Lean (assuming global linear ODE existence and the congruence eigenvalue inequality; convergence to a critical point as a named hypothesis). Theorem 3 (i), (iii) and Corollary 4: Claim, checked numerically
    \item[Score] 2.5\,/\,10: A tight result on a restricted class, or a narrow open question of one paper answered
    \item[Posted] 21 November 2026, \href{https://github.com/ssenge/LAIF/tree/main/laif/self-predictive-rl-convergence/}{\nolinkurl{laif/self-predictive-rl-convergence}}~\cite{laif}
  \end{description}

  \subsubsection{Overcomplete embeddings in LeJEPA and the cost of exact normality}
  \InputIfFileExists{summaries/lejepa-overcomplete-embedding.tex}{}{\noindent\fbox{\small Summary missing: \texttt{\detokenize{summaries/lejepa-overcomplete-embedding.tex}}}\par}
  \begin{description}[leftmargin=7.6em,style=sameline,font=\normalfont\bfseries,itemsep=2pt]
    \item[Problem] LeJEPA with an encoder output dimension M larger than the latent dimension N (normal world of \cite{r231}, exact SIGReg h(z) ∼ N(0, I\textsubscript{M}), views with correlation ρ): whether the identifiability of \cite{r231} extends to M > N, stated open in \cite{r232}
    \item[Previous state] for M = N, every exact-SIGReg encoder with the smallest alignment loss 2N(1 − ρ) recovers the latents up to an orthogonal map \cite{r231}
    \item[Our result] every exact-SIGReg encoder has alignment loss at least M(1 − ρ\um{^{2}})\textsuperscript{N/M}, and M e\textsuperscript{−2I/M} for any pair of views with mutual information I; for M > N this is of order (1 − ρ)\textsuperscript{N/M}, far above the matched optimum as ρ → 1, and no locally slope-bounded encoder is exactly normal; an explicit space-filling encoder for N = 1, M = 2 (and M = 2N) reaches it numerically, within a factor of about 5
    \item[Status] Proposition 3: Lean. Theorems 1 and 4: Lean for the inequalities (assuming data processing, the rate distortion function of the normal law and the maximum entropy bound); checked numerically
    \item[Score] 2.5\,/\,10: A tight result on a restricted class, or a narrow open question of one paper answered
    \item[Posted] 21 November 2026, \href{https://github.com/ssenge/LAIF/tree/main/laif/lejepa-overcomplete-embedding/}{\nolinkurl{laif/lejepa-overcomplete-embedding}}~\cite{laif}
  \end{description}

  \subsubsection{Noise of the SIGReg statistic and its gradient in minibatch training}
  \InputIfFileExists{summaries/sigreg-minibatch-variance.tex}{}{\noindent\fbox{\small Summary missing: \texttt{\detokenize{summaries/sigreg-minibatch-variance.tex}}}\par}
  \begin{description}[leftmargin=7.6em,style=sameline,font=\normalfont\bfseries,itemsep=2pt]
    \item[Problem] Variance of the minibatch statistic of SIGReg \cite{r156} and of its gradient, for M random directions, batch size N and embedding dimension K
    \item[Previous state] The expected minibatch statistic is N D + B (row above); the slice average with the directions integrated out has closed forms \cite{r157}, and random directions add noise to the gradient \cite{r158}
    \item[Our result] Under the null the statistic of one slice has variance 2(1 − 1/N)·0.461 + 0.508/N for every N, and the slice average ≈ 0.923/M + 0.465/K: a floor of order 1/K, set by the batch, stays when the directions are integrated out. The expected statistic prefers the scale 1 − 2/N, with batch-to-batch deviation ≈ 1.6/√N. The shape gradient has noise ≈ 3.39/(MK) + 1.86(K\um{^{2}} + N)/K\um{^{4}}, so the directions dominate unless M ≳ 1.8K\um{^{3}}/(K\um{^{2}} + N)
    \item[Status] Claim, checked numerically; the shape gradient to leading order in 1/K, numerical
    \item[Score] 2\,/\,10: A tight result on a restricted class, or a narrow open question of one paper answered
    \item[Posted] 22 November 2026, \href{https://github.com/ssenge/LAIF/tree/main/laif/sigreg-minibatch-variance/}{\nolinkurl{laif/sigreg-minibatch-variance}}~\cite{laif}
  \end{description}

  \subsubsection{Exact theory of linear JEPA world models with a small latent}
  \InputIfFileExists{summaries/jepa-world-model-linear-theory.tex}{}{\noindent\fbox{\small Summary missing: \texttt{\detokenize{summaries/jepa-world-model-linear-theory.tex}}}\par}
  \begin{description}[leftmargin=7.6em,style=sameline,font=\normalfont\bfseries,itemsep=2pt]
    \item[Problem] Which directions of the state a JEPA world model of the LeWM type \cite{r293} keeps (latent prediction from latent and action, latents regularized to the standard normal law), for a latent dimension K below the state dimension, and what an inverse-dynamics term adds
    \item[Previous state] Linear results with the controllability matrix for an inverse-dynamics term \cite{r294}; identification of state and transition at full latent dimension \cite{r295}
    \item[Our result] In a linear world with normal noise the prediction loss of a whitened latent is exactly its share of fresh noise plus the leakage from discarded directions, K − ‖U\um{^{T}}ÃU‖\um{^{2}} − ‖U\um{^{T}}\um{\tilde{B}}‖\um{^{2}}, so the K least noisy directions are kept and static content is ideal. With actuator noise Q ⪰ σ\um{^{2}}BB\um{^{T}} the action response of every encoder is at most loss/σ\um{^{2}}, and all minimizers ignore the action when K noise-free directions exist. An inverse-dynamics term is met by an action component of arbitrarily small scale; it keeps a mode at full scale only for weight above 2(1 + α)q/b\um{^{2}}. The summed squared covariance between future latents and past actions equals tr(U\um{^{T}}\um{\tilde{W}}\textsubscript{H} U) for the whitened H-step controllability matrix, is maximal on its top eigenspace, and keeps a mode for weight above q/w ≤ q/b\um{^{2}}
    \item[Status] Claim, checked numerically
    \item[Score] 3\,/\,10: A new bound or a faster algorithm for a stated open problem in a niche
    \item[Posted] 24 November 2026, \href{https://github.com/ssenge/LAIF/tree/main/laif/jepa-world-model-linear-theory/}{\nolinkurl{laif/jepa-world-model-linear-theory}}~\cite{laif}
  \end{description}

  \subsubsection{Latent prediction against masked reconstruction under view-specific nuisance}
  \InputIfFileExists{summaries/jepa-masked-reconstruction-threshold.tex}{}{\noindent\fbox{\small Summary missing: \texttt{\detokenize{summaries/jepa-masked-reconstruction-threshold.tex}}}\par}
  \begin{description}[leftmargin=7.6em,style=sameline,font=\normalfont\bfseries,itemsep=2pt]
    \item[Problem] Finite-sample comparison of linear latent prediction (JEPA with whitened embeddings, which is canonical correlation analysis) and linear masked reconstruction (reduced-rank regression) in a two-view spiked model with view-specific low-rank nuisance of variance ν, named open in \cite{r406,r407}
    \item[Previous state] Both recover the shared signal at the population level \cite{r407}; contrastive learning against autoencoders without masking \cite{r408}; minimax rate of canonical correlation analysis \cite{r409}
    \item[Our result] Both encoders have downstream excess risk c/n to first order, with the same c. Masked reconstruction has in addition a second-order term κν\um{^{2}}/n\um{^{2}} with κ = q(d − r)Σ\um{_{i}}(a\um{_{i}}\um{^{2}} + σ\um{^{2}})/a\um{_{i}}\um{^{6}}, so it reaches the parametric rate only for n large against κν\um{^{2}}/c, while the excess risk of the whitened latent-prediction encoder has the same law for every ν (an exact invariance). Uniformly in ν, the mean excess of masked reconstruction is c/n + Ψ(ν/n) + O(ν/n\um{^{2}} + n\um{^{-2}}), with Ψ(τ) ≈ κτ\um{^{2}} for small τ and Ψ(∞) = (1 − r/d)Σ\um{_{i}} a\um{_{i}}\um{^{2}}/(a\um{_{i}}\um{^{2}} + σ\um{^{2}}) for q ≥ r, so it is inconsistent when ν grows in proportion to n. With two-layer MLP encoders and whitened inputs (n = 4000), masked reconstruction goes from 0.036 to 1.31 between ν = 0 and ν = 0.1n, while a whitened reconstruction target or latent prediction with SIGReg stays below 0.05; for any network with a linear first layer trained by gradient descent on whitened inputs, from a normal initialization, with a loss of the embeddings or a whitened reconstruction target, the law of the excess does not depend on ν (exactly); a ridge in the whitening lowers the first-order constant of latent prediction for every ν at once when q/(d − r) < a\um{^{2}}/(a\um{^{2}} + σ\um{^{2}})
    \item[Status] Claim, with written proofs, checked numerically; MLP encoders: numerical only
    \item[Score] 2.5\,/\,10: A tight result on a restricted class, or a narrow open question of one paper answered
    \item[Posted] 29 November 2026, \href{https://github.com/ssenge/LAIF/tree/main/laif/jepa-masked-reconstruction-threshold/}{\nolinkurl{laif/jepa-masked-reconstruction-threshold}}~\cite{laif}
  \end{description}

\subsection{Self-supervised learning, world models}

This subsection holds the one result in this field posted in November 2026.

  \subsubsection{An action-covariance term for JEPA world models under static distractors}
  \InputIfFileExists{summaries/jepa-world-model-linear-theory-2.tex}{}{\noindent\fbox{\small Summary missing: \texttt{\detokenize{summaries/jepa-world-model-linear-theory-2.tex}}}\par}
  \begin{description}[leftmargin=7.6em,style=sameline,font=\normalfont\bfseries,itemsep=2pt]
    \item[Problem] Planning with a JEPA world model (LeWM \cite{r293}) when every frame of an episode carries a static distractor: TwoRoom task and code of \cite{r293}, a smooth colour pattern drawn per episode, 64 × 64 pixels, 4000 steps
    \item[Previous state] LeWM \cite{r293}: 31 \% planning success (three seeds, 26 to 34 \%), against 100 \% without the distractor; with an inverse-dynamics term 40 \% (one seed); under a static wood-texture distractor on TwoRoom, an inverse-dynamics model reaches 100 \% and a difference-image regularizer 99.6 \% \cite{r340}
    \item[Our result] An inverse-dynamics term together with the whitened covariance between future latents and past actions (weight 0.1, ridge whitening) gives 73 \% (three seeds, 70 to 74 \%) on the same 50 evaluation episodes; without the distractor 70 \%, against 100 \% for LeWM; with the weight 0.03, or 0.1 falling to 0 over training, 86 \% and 84 \% with the distractor and 98 \% without it (one seed)
    \item[Status] Numerical only, three training seeds; the weight of T for one seed
    \item[Score] 2\,/\,10: A tight result on a restricted class, or a narrow open question of one paper answered
    \item[Posted] 25 November 2026, \href{https://github.com/ssenge/LAIF/tree/main/laif/jepa-world-model-linear-theory/\#test-with-the-code-of-1}{\nolinkurl{laif/jepa-world-model-linear-theory}}~\cite{laif}
  \end{description}

\subsection{Spiking neural networks}

This subsection holds the 8 results in this field posted in November 2026.

  \subsubsection{The 12AX working-memory task with 25 untrained spiking neurons}
  \InputIfFileExists{summaries/spiking-weight-programming-3.tex}{}{\noindent\fbox{\small Summary missing: \texttt{\detokenize{summaries/spiking-weight-programming-3.tex}}}\par}
  \begin{description}[leftmargin=7.6em,style=sameline,font=\normalfont\bfseries,itemsep=2pt]
    \item[Problem] 12AX working-memory task in the protocol of \cite{r300}: episodes of 90 symbols, random input spikes, recurrent leaky integrate-and-fire neurons, an episode counts when all 90 outputs are right
    \item[Previous state] 97.79 \% with 200 trained neurons, 100 of them with spike-frequency adaptation, after 10,000 training iterations; 0.39 \% with 200 trained neurons without adaptation \cite{r300}
    \item[Our result] A circuit of 25 neurons without adaptation whose weights are written directly, in the sense of weight-space programming \cite{r301}, with no training: 10,000 of 10,000 test episodes solved. The weights are set by hand for this task
    \item[Status] Numerical: 10,000 random episodes. Lean: the state machine behind the circuit equals the target function on every sequence
    \item[Score] 2\,/\,10: A tight result on a restricted class, or a narrow open question of one paper answered
    \item[Posted] 24 November 2026, \href{https://github.com/ssenge/LAIF/tree/main/laif/spiking-weight-programming/}{\nolinkurl{laif/spiking-weight-programming}}~\cite{laif}
  \end{description}

  \subsubsection{STORE-RECALL working memory with five untrained spiking neurons}
  \InputIfFileExists{summaries/spiking-weight-programming-4.tex}{}{\noindent\fbox{\small Summary missing: \texttt{\detokenize{summaries/spiking-weight-programming-4.tex}}}\par}
  \begin{description}[leftmargin=7.6em,style=sameline,font=\normalfont\bfseries,itemsep=2pt]
    \item[Problem] STORE-RECALL working-memory tasks in the protocol of \cite{r300}, one-dimensional with nominal delays up to 16 s and 20-dimensional
    \item[Previous state] One-dimensional at 16 s: 97.1 \% with 60 trained neurons with adaptation, 51 \% without adaptation; 20-dimensional: 99.09 \% of words with 500 trained neurons with adaptation, 0 \% without \cite{r300}
    \item[Our result] Written circuits of neurons without adaptation, with no training: 5 neurons, no wrong recall in 11,903 at 16 s and 4 wrong in 12,315 at 200 ms; 81 neurons, 6,817 of 6,817 words right in the 20-dimensional task. The weights are set by hand for each task
    \item[Status] Numerical: 2,048 random sequences per seed and setting
    \item[Score] 1.5\,/\,10: A corollary of known results, a certified known optimum, or a classical baseline that matches or beats a published claim
    \item[Posted] 24 November 2026, \href{https://github.com/ssenge/LAIF/tree/main/laif/spiking-weight-programming/}{\nolinkurl{laif/spiking-weight-programming}}~\cite{laif}
  \end{description}

  \subsubsection{A hand-written spiking network for robot localization}
  \InputIfFileExists{summaries/spiking-weight-programming.tex}{}{\noindent\fbox{\small Summary missing: \texttt{\detokenize{summaries/spiking-weight-programming.tex}}}\par}
  \begin{description}[leftmargin=7.6em,style=sameline,font=\normalfont\bfseries,itemsep=2pt]
    \item[Problem] AL task (autonomous localization) of the Neuromorphic Sequential Arena \cite{r311}: from 400 action commands, decide whether a robot ends on the right half-plane; spiking networks trained on 50,000 examples
    \item[Previous state] 87.42 \% for the best model (PMSN neurons); 54.40 \% and 56.50 \% for feedforward and recurrent LIF networks \cite{r311}
    \item[Our result] A hand-programmed recurrent LIF network of the benchmark's shape 3-128-176-176-2, written from the known rule of the task with no training, classifies 25,000 of 25,000 test sequences, and 5,000 of 5,000 from the benchmark's generator. It uses 194 neurons: a heading tracker, a thermometer counter for the position, and two neurons whose spike difference over time gives the label under the time-averaged readout. Membrane decay 0.3
    \item[Status] Numerical: 30,000 random sequences. Lean: the counter step and the summed readout give the label for every action sequence, with an unbounded counter; a leaky neuron with hard reset acts as a threshold gate under margins that hold for the drive ranges of the network at decay 0.3, each with a tolerance of 0.01
    \item[Score] 2\,/\,10: A tight result on a restricted class, or a narrow open question of one paper answered
    \item[Posted] 25 November 2026, \href{https://github.com/ssenge/LAIF/tree/main/laif/spiking-weight-programming/}{\nolinkurl{laif/spiking-weight-programming}}~\cite{laif}
  \end{description}

  \subsubsection{Binary adding on spiking networks at every sequence length}
  \InputIfFileExists{summaries/spiking-weight-programming-2.tex}{}{\noindent\fbox{\small Summary missing: \texttt{\detokenize{summaries/spiking-weight-programming-2.tex}}}\par}
  \begin{description}[leftmargin=7.6em,style=sameline,font=\normalfont\bfseries,itemsep=2pt]
    \item[Problem] Binary adding at sequence length 100 in the neuron comparison of \cite{r329}: a random bit and a mask with nine ones, the number of masked ones is the label; spiking networks of shape 2-128-128-10 trained on 50,000 examples
    \item[Previous state] 100 \% for three neuron models with slower or richer dynamics; 53.35 \% and 29.60 \% for recurrent and feedforward LIF networks \cite{r329}
    \item[Our result] A hand-programmed recurrent LIF network of the same shape, at the membrane decay 0.5 and threshold 0.5 of the benchmark's recurrent LIF run, written from the rule of the task with no training, classifies 10,000 of 10,000 test sequences and 2,000 of 2,000 from the benchmark's generator. It uses 40 gates that fire unless all their conditions hold and one neuron that always fires, so no membrane potential is carried between steps and the result does not depend on the decay. Unchanged, it also classifies 2,000 of 2,000 sequences at each length from 200 to 2400 of the length comparison of \cite{r329}, where the best trained spiking neuron model is at about 80 \% at length 2400 (read from its Fig. 8)
    \item[Status] Numerical: 12,000 random sequences at length 100 and 2,000 at each of seven longer lengths. Lean: the network with real potentials and hard reset gives the label for every real decay and every sequence length
    \item[Score] 2\,/\,10: A tight result on a restricted class, or a narrow open question of one paper answered
    \item[Posted] 25 November 2026, \href{https://github.com/ssenge/LAIF/tree/main/laif/spiking-weight-programming/}{\nolinkurl{laif/spiking-weight-programming}}~\cite{laif}
  \end{description}

  \subsubsection{Evidence accumulation with 23 untrained spiking neurons}
  \InputIfFileExists{summaries/spiking-weight-programming-5.tex}{}{\noindent\fbox{\small Summary missing: \texttt{\detokenize{summaries/spiking-weight-programming-5.tex}}}\par}
  \begin{description}[leftmargin=7.6em,style=sameline,font=\normalfont\bfseries,itemsep=2pt]
    \item[Problem] Evidence accumulation task of \cite{r313}: seven cues on the left or right as random spikes, report the side with more cues after a delay of about one second, recurrent leaky integrate-and-fire neurons
    \item[Previous state] Learned to the error criterion of 8 \% by a trained network of 50 LIF and 50 adaptive neurons; stated as not solved by a trained network of 100 LIF neurons without adaptation \cite{r313}
    \item[Our result] A circuit of 23 LIF neurons without adaptation, with weights written directly and no training, answers 10,000 of 10,000 test trials: it counts the cues of one side up to four with latches and a delay of about 130 ms between counts. The weights are set by hand from the task rule
    \item[Status] Numerical: 10,000 random trials
    \item[Score] 2\,/\,10: A tight result on a restricted class, or a narrow open question of one paper answered
    \item[Posted] 25 November 2026, \href{https://github.com/ssenge/LAIF/tree/main/laif/spiking-weight-programming/}{\nolinkurl{laif/spiking-weight-programming}}~\cite{laif}
  \end{description}

  \subsubsection{Finite automata on leaky spiking neurons at every membrane decay}
  \InputIfFileExists{summaries/spiking-weight-programming-6.tex}{}{\noindent\fbox{\small Summary missing: \texttt{\detokenize{summaries/spiking-weight-programming-6.tex}}}\par}
  \begin{description}[leftmargin=7.6em,style=sameline,font=\normalfont\bfseries,itemsep=2pt]
    \item[Problem] Finite automata on recurrent networks of leaky integrate-and-fire neurons with hard reset, the neuron model of the benchmarks \cite{r311}, \cite{r329}
    \item[Previous state] Recurrent networks of threshold units without leak realize every finite automaton (classical); automata of continuous-time spiking neurons in synfire graphs \cite{r332} and of cell assemblies \cite{r331}
    \item[Our result] For every finite automaton with n states and k input symbols, one recurrent layer of nk + 1 leaky neurons with hard reset, with weights that are multiples of 0.75, tracks the state for one-hot input symbols, and a readout that is linear in the spikes gives it after every step, for every real value of the membrane decay. At decay 0 this is the classical statement; to our knowledge the explicit form for the discrete-time leaky model with hard reset at every decay has not been stated
    \item[Status] Lean (Mathlib): readout equals the state for every automaton, decay and input word. Numerical: 300 random automata, 360,000 steps in 32-bit floating point
    \item[Score] 1\,/\,10: A corollary of known results, a certified known optimum, or a classical baseline that matches or beats a published claim
    \item[Posted] 25 November 2026, \href{https://github.com/ssenge/LAIF/tree/main/laif/spiking-weight-programming/}{\nolinkurl{laif/spiking-weight-programming}}~\cite{laif}
  \end{description}

  \subsubsection{How fast can spiking networks select a winner?}
  \InputIfFileExists{summaries/spiking-winner-take-all.tex}{}{\noindent\fbox{\small Summary missing: \texttt{\detokenize{summaries/spiking-winner-take-all.tex}}}\par}
  \begin{description}[leftmargin=7.6em,style=sameline,font=\normalfont\bfseries,itemsep=2pt]
    \item[Problem] Winner-take-all on n inputs in the stochastic spiking network model of \cite{r402}: convergence time of symmetric networks with two auxiliary neurons, as a function of the stability time ts
    \item[Previous state] Lower bound Ω(log n / log log n), upper bound O(log n); closing the gap is stated as open \cite{r402}
    \item[Our result] Long stability: lower bound Ω(log n), hence Θ(log n). Short stability: a network with O(√(ts log n)) steps and a lower bound √(ln n)/(30 (ln ln n)\textsuperscript{3/2}) for every ts, hence Θ(√log n) at ts = 1 up to log log factors; this hints that the conjecture of \cite{r402} for constant stability time needs a growing stability time. Also, for every simple network (outputs may differ, any wiring of the auxiliary neurons): Ω((log n / log log n)\textsuperscript{1/3}) with two auxiliary neurons, Ω(log n / log log n) with one, and Ω((log n / log log n)\textsuperscript{1/(2\textsuperscript{A} − 1)}) with A. To our knowledge new
    \item[Status] Claim (written proofs, uses two lemmas of \cite{r402}; simulations); two auxiliary neurons, symmetric networks, the class of the earlier bound
    \item[Score] 3.5\,/\,10: A new bound or a faster algorithm for a stated open problem in a niche
    \item[Posted] 29 November 2026, \href{https://github.com/ssenge/LAIF/tree/main/laif/spiking-winner-take-all/}{\nolinkurl{laif/spiking-winner-take-all}}~\cite{laif}
  \end{description}

  \subsubsection{Winner-take-all in constant time without a history period}
  \InputIfFileExists{summaries/spiking-winner-take-all-2.tex}{}{\noindent\fbox{\small Summary missing: \texttt{\detokenize{summaries/spiking-winner-take-all-2.tex}}}\par}
  \begin{description}[leftmargin=7.6em,style=sameline,font=\normalfont\bfseries,itemsep=2pt]
    \item[Problem] Winner-take-all on n inputs in the stochastic spiking network model of \cite{r402}: number of auxiliary neurons for convergence time O(1) at constant failure probability, without a history period
    \item[Previous state] n − 1 (deterministic priority network); ⌈log\um{_{2}} n⌉ + 1 inhibitors with a history period of two steps; whether O(1) time needs history is asked in \cite{r402}
    \item[Our result] ⌈log\um{_{2}} n⌉ + 2 inhibitors that read the inputs, or 4⌈log\um{_{2}} n⌉ + 3 auxiliary neurons that read only the outputs and each other; no history period. To our knowledge new
    \item[Status] Claim (written proofs, simulations). Lean: the transition systems of both networks and the bound on the success probability of an attempt; not formalized: the coupling with the ideal chain
    \item[Score] 2.5\,/\,10: A tight result on a restricted class, or a narrow open question of one paper answered
    \item[Posted] 30 November 2026, \href{https://github.com/ssenge/LAIF/tree/main/laif/spiking-winner-take-all/CONSTANT_TIME.md}{\nolinkurl{laif/spiking-winner-take-all}}~\cite{laif}
  \end{description}

\subsection{Traffic flow, dynamical systems}

This subsection holds the one result in this field posted in November 2026.

  \subsubsection{First-in first-out traffic networks need not return to free flow}
  \InputIfFileExists{summaries/fifo-network-stability.tex}{}{\noindent\fbox{\small Summary missing: \texttt{\detokenize{summaries/fifo-network-stability.tex}}}\par}
  \begin{description}[leftmargin=7.6em,style=sameline,font=\normalfont\bfseries,itemsep=2pt]
    \item[Problem] Global stability of the free-flow equilibrium of first-in first-out traffic networks (cell transmission link model with fixed splits) on acyclic graphs, demand strictly below every capacity
    \item[Previous state] Every trajectory converges to free flow on polytrees \cite{r418}; with a directed cycle it need not \cite{r419}
    \item[Our result] Not on every acyclic network, not even with a single diverge junction: on a 5-link network with one diverge, and on an 8-link network with two crossed diverges, a compact set of states that no trajectory leaves stays away from free flow (numerically up to 14\% of the demand is turned away for ever); convergence on every network with a Lyapunov certificate found by linear programming, which includes every polytree and networks with parallel paths, also with converging splits, and on every diamond whose parallel links have proportional demand curves
    \item[Status] Counterexample: Claim, computer-assisted with interval arithmetic. Lyapunov certificate: Claim, Lean for its pointwise inequality
    \item[Score] 3\,/\,10: A new bound or a faster algorithm for a stated open problem in a niche
    \item[Posted] 30 November 2026, \href{https://github.com/ssenge/LAIF/tree/main/laif/fifo-network-stability/}{\nolinkurl{laif/fifo-network-stability}}~\cite{laif}
  \end{description}

\subsection{Traffic routing, distributed}

This subsection holds the 2 results in this field posted in November 2026.

  \subsubsection{Distributed price routing of road traffic against the dynamic optimum}
  \InputIfFileExists{summaries/routing.tex}{}{\noindent\fbox{\small Summary missing: \texttt{\detokenize{summaries/routing.tex}}}\par}
  \begin{description}[leftmargin=7.6em,style=sameline,font=\normalfont\bfseries,itemsep=2pt]
    \item[Problem] Routing road traffic by the intersections alone (no central plan, no demand forecast), mean trip against the dynamic system optimum, Sioux Falls at 0.4, 0.5 and 0.6 of the TNTP demand
    \item[Previous state] DUE, central with perfect foresight: 1.43, 2.35 and 3.24 times the optimum; a static capacity-feasible plan: 1.005 and 1.012 on its own day, worst case 1.68 and 2.21 over days with an incident, ±20\% demand or noisy demand
    \item[Our result] Price-based distance-vector routing (virtual-queue link prices, day-to-day learning, origin holding): 1.035, 1.074 and 1.250; worst case 1.13 and 1.27 over the same days; on Anaheim and Chicago Sketch above capacity 1.07 to 1.94 times free flow, ahead of DUE except on Anaheim at 0.8 of the demand (1.243 against 1.223)
    \item[Status] Loop freedom, pruning and the triggered-update bound of the routing rule: Lean. Numerical: cell transmission model with a non-FIFO node model on three networks; with a strict FIFO node model on Sioux Falls 1.095, 1.562 and 2.279, completing every trip where static routings leave 37 to 47\% unfinished at 0.6; per-vehicle check on Sioux Falls
    \item[Score] 1.5\,/\,10: A corollary of known results, a certified known optimum, or a classical baseline that matches or beats a published claim
    \item[Posted] 12 November 2026, \href{https://github.com/ssenge/LAIF/tree/main/laif/routing/}{\nolinkurl{laif/routing}}~\cite{laif}
  \end{description}

  \subsubsection{A proven bound for price-based distance-vector routing}
  \InputIfFileExists{summaries/routing-2.tex}{}{\noindent\fbox{\small Summary missing: \texttt{\detokenize{summaries/routing-2.tex}}}\par}
  \begin{description}[leftmargin=7.6em,style=sameline,font=\normalfont\bfseries,itemsep=2pt]
    \item[Problem] Price-based distance-vector routing with constant demand against the dynamic system optimum: point-queue links, routing on a fixed acyclic set of links, soft-min distances with logit splits, link prices from planned flows
    \item[Previous state] Dual (price) methods for static logit assignment with link capacity constraints converge; to our knowledge no bound against the dynamic optimum
    \item[Our result] Prices converge for step at most 1/(θ D l\um{^{2}}); all queues empty from some time on; long-run travel time at most OPT\_ρC(A) + (1/θ) Σ\textsubscript{o} d\textsubscript{o} log |P\textsubscript{o}|, against the lower bound OPT\textsubscript{C}(G) of every routing, central and clairvoyant included; 1.001 to 1.013 times OPT\textsubscript{C}(G) on random networks at 0.9 of the feasible demand
    \item[Status] Claim; Lean for the queues emptying and the entropy bound
    \item[Score] 2\,/\,10: A tight result on a restricted class, or a narrow open question of one paper answered
    \item[Posted] 29 November 2026, \href{https://github.com/ssenge/LAIF/tree/main/laif/routing/}{\nolinkurl{laif/routing}}~\cite{laif}
  \end{description}

\subsection{Traffic routing, dynamic equilibria}

This subsection holds the one result in this field posted in November 2026.

  \subsubsection{Reactive routing keeps queues bounded below the minimum cut}
  \InputIfFileExists{summaries/ide-bounded-queues.tex}{}{\noindent\fbox{\small Summary missing: \texttt{\detokenize{summaries/ide-bounded-queues.tex}}}\par}
  \begin{description}[leftmargin=7.6em,style=sameline,font=\normalfont\bfseries,itemsep=2pt]
    \item[Problem] Boundedness of queues of instantaneous dynamic equilibria (reactive routing on current shortest paths) in the Vickrey queueing model, single sink, constant inflow
    \item[Previous state] Steady state not always reached; boundedness stated as open \cite{r430}
    \item[Our result] Bounded whenever the inflow is strictly below the minimum cut capacity, on every single-sink network (cycles and several sources allowed), with one bound for all equilibria; at the minimum cut capacity the volume grows sublinearly, and stays bounded on networks of parallel paths (including the cycling instance of \cite{r430}) and on chains of them in series
    \item[Status] Claim
    \item[Score] 3\,/\,10: A new bound or a faster algorithm for a stated open problem in a niche
    \item[Posted] 30 November 2026, \href{https://github.com/ssenge/LAIF/tree/main/laif/ide-bounded-queues/}{\nolinkurl{laif/ide-bounded-queues}}~\cite{laif}
  \end{description}

\section{Results posted in October 2026}

This section lists the 5 results that were first posted in October 2026, in 3 fields. Within each field the entries follow the date of posting.

\subsection{Distributed algorithms, CONGEST}

This subsection holds the 2 results in this field posted in October 2026.

  \subsubsection{Exact shortest paths in planar networks in \texorpdfstring{$\tilde O(D)$}{O(D)} rounds}
  \InputIfFileExists{summaries/exact-shortest-paths-and-flows-on-planar-graphs.tex}{}{\noindent\fbox{\small Summary missing: \texttt{\detokenize{summaries/exact-shortest-paths-and-flows-on-planar-graphs.tex}}}\par}
  \begin{description}[leftmargin=7.6em,style=sameline,font=\normalfont\bfseries,itemsep=2pt]
    \item[Problem] Exact single-source shortest paths on directed planar networks, nonnegative weights
    \item[Previous state] Õ(D\um{^{2}}) \cite{r3}
    \item[Our result] Õ(D), with the rotation lists as input
    \item[Status] Lean, assuming three cited results named in the folder: realization, distance labels, face identifiers; paper arXiv:2611.02256
    \item[Score] 4\,/\,10: A clear improvement over the best known bound or algorithm in an active area
    \item[Posted] 28 October 2026, \href{https://github.com/ssenge/LAIF/tree/main/laif/exact-shortest-paths-and-flows-on-planar-graphs/}{\nolinkurl{laif/exact-shortest-paths-and-flows-on-planar-graphs}}~\cite{laif}
  \end{description}

  \subsubsection{Exact maximum st-flow in directed planar networks in \texorpdfstring{$\tilde O(D)$}{O(D)} rounds}
  \InputIfFileExists{summaries/exact-shortest-paths-and-flows-on-planar-graphs-2.tex}{}{\noindent\fbox{\small Summary missing: \texttt{\detokenize{summaries/exact-shortest-paths-and-flows-on-planar-graphs-2.tex}}}\par}
  \begin{description}[leftmargin=7.6em,style=sameline,font=\normalfont\bfseries,itemsep=2pt]
    \item[Problem] Exact maximum st-flow on directed planar networks
    \item[Previous state] Õ(D\um{^{2}}) \cite{r4}
    \item[Our result] min\{Õ(D\um{^{2}}), D·n\textsuperscript{o(1)}\}; Õ(D) with high probability; Õ(D) deterministically (2026-11-21); with the rotation lists as input
    \item[Status] Claim; in Lean the bound of Õ(D) rounds with high probability, assuming the same three cited results and a low-diameter decomposition
    \item[Score] 4\,/\,10: A clear improvement over the best known bound or algorithm in an active area
    \item[Posted] 28 October 2026, \href{https://github.com/ssenge/LAIF/tree/main/laif/exact-shortest-paths-and-flows-on-planar-graphs/}{\nolinkurl{laif/exact-shortest-paths-and-flows-on-planar-graphs}}~\cite{laif}
  \end{description}

\subsection{Distributed algorithms, LOCAL}

This subsection holds the 2 results in this field posted in October 2026.

  \subsubsection{A smaller round exponent for constant-round planar domination}
  \InputIfFileExists{summaries/minimum-dominating-set-on-planar-graphs.tex}{}{\noindent\fbox{\small Summary missing: \texttt{\detokenize{summaries/minimum-dominating-set-on-planar-graphs.tex}}}\par}
  \begin{description}[leftmargin=7.6em,style=sameline,font=\normalfont\bfseries,itemsep=2pt]
    \item[Problem] Round exponent κ of the (7 + ε)-approximation of minimum dominating set on planar graphs, (c/ε)\textasciicircum{}κ rounds
    \item[Previous state] κ ≈ 25.81 \cite{r5}
    \item[Our result] κ < 5.89 for the algorithm of \cite{r5}, same ratio. Other algorithms reach O(ε\um{^{-4}} log\um{^{2}}(1/ε)) rounds \cite{r8}, and ratio 7 in constant rounds \cite{r9}
    \item[Status] Proved on paper; core inequalities in Lean; paper in the folder
    \item[Score] 2\,/\,10: A tight result on a restricted class, or a narrow open question of one paper answered
    \item[Posted] 26 October 2026, \href{https://github.com/ssenge/LAIF/tree/main/laif/minimum-dominating-set-on-planar-graphs/}{\nolinkurl{laif/minimum-dominating-set-on-planar-graphs}}~\cite{laif}
  \end{description}

  \subsubsection{How many rounds a (1+ε)-approximate planar dominating set needs}
  \InputIfFileExists{summaries/minimum-dominating-set-on-planar-graphs-2.tex}{}{\noindent\fbox{\small Summary missing: \texttt{\detokenize{summaries/minimum-dominating-set-on-planar-graphs-2.tex}}}\par}
  \begin{description}[leftmargin=7.6em,style=sameline,font=\normalfont\bfseries,itemsep=2pt]
    \item[Problem] Rounds of the (1 + ε)-approximations of \cite{r5} as a function of ε
    \item[Previous state] (c/ε)\textsuperscript{25.81}; dependence on ε open
    \item[Our result] At least 1/ε − 4 rounds on every minor-closed class that contains all paths; Θ(1/ε) on forests and on outerplanar graphs
    \item[Status] Lower bound in Lean
    \item[Score] 2.5\,/\,10: A tight result on a restricted class, or a narrow open question of one paper answered
    \item[Posted] 26 October 2026, \href{https://github.com/ssenge/LAIF/tree/main/laif/minimum-dominating-set-on-planar-graphs/}{\nolinkurl{laif/minimum-dominating-set-on-planar-graphs}}~\cite{laif}
  \end{description}

\subsection{Fine-grained complexity}

This subsection holds the one result in this field posted in October 2026.

  \subsubsection{Consequences of claimed subexponential algorithms for 3-SAT}
  \InputIfFileExists{summaries/eth-corollaries.tex}{}{\noindent\fbox{\small Summary missing: \texttt{\detokenize{summaries/eth-corollaries.tex}}}\par}
  \begin{description}[leftmargin=7.6em,style=sameline,font=\normalfont\bfseries,itemsep=2pt]
    \item[Problem] Algorithmic consequences of the October 2026 claims \cite{r6,r7} that the Exponential Time Hypothesis is false
    \item[Previous state] Time 2\textsuperscript{o(n)} for these problems would contradict ETH
    \item[Our result] One Turing machine in time 2\textsuperscript{εn} for several counting and parity problems, conditional on the unrefereed claims \cite{r6,r7}; some results have since turned out to be known or superseded, see the folder
    \item[Status] Lean, as theorems about Turing machines on top of the formalized algorithm of \cite{r7}
    \item[Score] 1\,/\,10: A corollary of known results, a certified known optimum, or a classical baseline that matches or beats a published claim
    \item[Posted] 27 October 2026, \href{https://github.com/ssenge/LAIF/tree/main/laif/eth-corollaries/}{\nolinkurl{laif/eth-corollaries}}~\cite{laif}
  \end{description}

%% file: summaries/weber-class-number-512.tex
Weber's class number problem asks whether the real cyclotomic fields $\mathbb{Q}(\zeta_{2^k}+\zeta_{2^k}^{-1})$ all
have class number $1$. For conductor $512$, a field of degree $128$, this was known only under the generalized Riemann
hypothesis, through an explicit formula for the Dedekind zeta function of the field's Hilbert class field. That
Hilbert class field, taken in the wide sense, is totally real, and a recent Lean development proves the extended
Riemann hypothesis for the Dedekind zeta function of every totally real field, relative to three published theorems on
the averaged Colmez conjecture and the Brumer--Stark conjecture. Combining the two, the class number of
$\mathbb{Q}(\zeta_{512}+\zeta_{512}^{-1})$ is $1$ and the class number of $\mathbb{Q}(\zeta_{512})$ is the explicit
value computed earlier under the hypothesis, with no form of the Riemann hypothesis assumed. A consequence for lattice
cryptography: the unit group of the ring $\mathbb{Z}[x]/(x^{256}+1)$ is generated by $x$ and the cyclotomic units.
The result is a corollary of the cited works, checked against their statements.

%% file: summaries/fifo-packet-routing-two-layers.tex
In a packet routing game every packet chooses its own route through a network, and each link forwards one
packet per time step in first-in first-out order. The price of anarchy measures how much worse the makespan,
the time until the last packet arrives, can be at an equilibrium than in the best schedule. This entry treats
linear multigraphs with two layers, where all packets travel from a source over two consecutive groups of
parallel links, and equilibria in which every packet takes a route that is uniformly fastest. The known bound on
all linear multigraphs was 2. Here the price of anarchy on two layers is exactly $7/5$: every instance and every
such equilibrium satisfy $3C \le 4\,\mathrm{OPT} + 1$, where $C$ is the makespan of the equilibrium, and an
instance with 11 packets attains the ratio. The proof is checked in Lean.

%% file: summaries/shapley-network-design-three-players.tex
In network design games with equal cost sharing each player buys a path between its two terminals in an
undirected graph and every edge cost is split equally among the players that use it. The price of stability
compares the cheapest pure Nash equilibrium with the optimum network. For three players it was known to lie
between $1769/1126 \approx 1.5710$ and $286/175 \approx 1.6343$. Reweighting the edges of the known lower-bound
topology gives $1451/922 \approx 1.5738$ as a new lower bound. An explicit instance with integer costs and a
unique pure equilibrium of ratio $7253141/4610000 \approx 1.5733$ certifies the gain; that instance is checked
in Lean. The limit value $1451/922$ is a computer-assisted Claim, by exact enumeration in rational arithmetic.

%% file: summaries/ring-multicast-sequential-pos.tex
In the multicast network design game players arrive one by one, each picks a cheapest path to a common root
given the paths of the players before it, and the cost of every edge is shared equally among its users. The
myopic sequential price of stability asks how close to the optimum network the best arrival order can bring this
process. On a ring the known upper bound was $26/19 \approx 1.3684$, with a lower bound of $4/3$ and the
conjecture that $4/3$ is the right value. The result confirms the conjecture: for every ring instance, one of two
fixed arrival orders ends within $4/3$ of the optimum, whatever ties the players break, so the value is exactly
$4/3$. The upper bound is proved with exact rational certificates and checked in Lean; the lower bound is the
known one.

%% file: summaries/paving-matroid-congestion-poa.tex
In a matroid congestion game every player chooses a basis of a matroid on a set of resources, and the cost of a
resource grows with the number of players using it. Paving matroids are a large class in which every set below
the rank is independent. For symmetric paving matroid congestion games with affine delays and pure Nash
equilibria, the price of anarchy, the worst ratio of an equilibrium to the optimum, was known to lie between
$13/9 \approx 1.4444$ and $17/7 \approx 2.4286$. A rank-2 paving matroid with 5 resources and 3 players raises
the lower bound to $16/11 \approx 1.4545$, with an exact certificate checked in Lean. For rank 2 and 3 players
the price of anarchy is exactly $16/11$, a Claim based on exact rational certificates for all cases.

%% file: summaries/max-k-cut-local-algorithms.tex
Max-$k$-Cut asks for a colouring of the vertices with $k$ colours that cuts as many edges as possible. On
$d$-regular graphs of large girth, a local algorithm of radius $R$ has the same expected cut fraction on every
graph of girth at least $2R+2$, its value on the tree. The best values
at each girth came from QAOA up to depth 10 (14 for Max-Cut) and a classical
Local Vector algorithm. The Local Vector algorithm followed by one round of local recolouring is higher at
every girth computed for $d=6,8$ and $k=3,4$, and at several girths for $d=4$ and $d=20$, for instance 0.9677
against 0.961 for $k=3$, $d=4$, girth 14. For Max-Cut it is higher at every girth from 12 (16 for $d=4$) to 30
for $d=4,6,8,10,40$. For $k=3$, a trained classical dynamics of unit vectors that mimics the QAOA layers is
above QAOA at every girth from 6 to 22 for $d=4$, with 0.9848 against the previous best 0.980 at girth 22. All
values are numerical lower bounds from sampling at confidence $1-10^{-4}$.

%% file: summaries/binary-paint-shop.tex
In the binary paint shop problem, a sequence of $2n$ cars contains each of $n$ car models twice, the two cars
of a model must get different colours, and the goal is to minimize the number of colour changes along the
sequence. It comes from automotive painting and is a standard benchmark for the quantum approximate
optimization algorithm (QAOA). The figure of merit is the expected number of colour changes per car model on a
uniformly random sequence as $n\to\infty$, the paint swap ratio. The best certified value before was 0.334,
reached by QAOA at depth 17. This result gives a classical local algorithm with running time $O(n)$ and a
ratio of at most 0.3120. The colour changes are the unsatisfied edges of a signed graph on the car models with
maximum degree 4, whose neighbourhoods look like the 4-regular tree. The algorithm rounds a Gaussian field
built from non-backtracking walks and then runs three rounds of simultaneous colour swaps. The value is
numerical, a Monte Carlo bound with confidence $1-10^{-4}$.

%% file: summaries/binary-paint-shop-2.tex
Max-Cut asks for a partition of the vertices of a graph into two parts that cuts as many edges as possible. A
local algorithm decides the side of each vertex from its neighbourhood of bounded radius, so on graphs of
large girth its value is set by the regular tree. Such algorithms are the classical baseline against which the
quantum approximate optimization algorithm (QAOA) is measured on regular graphs. For 4-regular graphs of large
girth, a local algorithm was proved to cut a fraction above $5/6$ of the edges, by an unquantified margin.
This result gives a local algorithm of radius 163, for girth at least 328, with expected cut fraction at least
0.8440. It rounds a Gaussian field built from non-backtracking walks and then applies three rounds in which
every vertex with at least 3 of its 4 edges uncut switches sides, all at once. The value is numerical, a Monte
Carlo bound with confidence $1-10^{-4}$.

%% file: summaries/max-k-cut-local-algorithms-2.tex
On $d$-regular graphs of large girth, the cut fraction of a local algorithm of radius $p$ for Max-Cut, Max-3-Cut
or Max-4-Cut behaves for large $d$ like a constant plus $C/\sqrt{d}$, and the coefficient $C$ compares local
algorithms in the limit of infinite degree. For the Quantum Approximate Optimization Algorithm (QAOA) at depth
$p$, valid at girth $2p+2$, the coefficient was known up to depth 20, 19 and 15 for $k=2,3,4$, with largest
values 0.688, 0.814 and 0.814, above the classical Local Vector algorithm from depth 9 ($k=2,3$) or 8 ($k=4$).
A classical $k$-colour dynamics of unit vectors that mimics the QAOA layers has, in the limit, a larger
coefficient than QAOA at every depth for which QAOA values are known, by at least 0.010, 0.016 and 0.023 for
$k=2,3,4$. For $k=3$ it reaches 0.8313 at depth 12, against 0.768 for QAOA at depth 12 and 0.814 at depth 19.
The values are numerical: they rest on a single-site description of the limit that is not proved here, and
they are means of repeated sampled solves.

%% file: summaries/max-xorsat-local-algorithms.tex
Max-$q$-XORSAT asks for spins $z_i=\pm1$ that satisfy as many parity constraints $z_{i_1}\cdots z_{i_q}=J_e$ as
possible, and is a standard benchmark for the Quantum Approximate Optimization Algorithm (QAOA). On
$(D+1)$-regular $q$-uniform hypergraphs of large girth, a local algorithm of radius $p$ satisfies a fraction
$1/2+\nu\sqrt{q/(2D)}$ as $D\to\infty$. QAOA at depth $p$ had been optimized for $p\le14$, with
$\nu=0.6422$, $0.6128$ and $0.5846$ at $p=14$ for $q=3,4,5$. A classical local message-passing algorithm of
the same radius has a larger $\nu$ at every depth from 1 to 14 for $q=3$, by at least 0.013, and for $q=4$, by
at least 0.0025 at $p=1$ and 0.012 for $p\ge2$, reaching 0.6937 and 0.6361 at $p=14$. For $q=5$ it is above
QAOA at every $p$ from 2 to 14, and for $q=6$ at every $p$ from 8 to 12. The value at $p=1$ is exact. For
$p\ge2$ the values are numerical, rest on a single-site description of the limit that is not proved here, and
are means of repeated sampled solves. A sign-independence lemma is proved in Lean.

%% file: summaries/local-max-cut-local-algorithms.tex
In LocalMaxCut a vertex is satisfied by a cut when at least half of its neighbours lie on the other side, and
the goal is to satisfy as many vertices as possible; a cut that satisfies every vertex is a local optimum of
Max-Cut. On $d$-regular graphs of large girth, the value of a local algorithm equals its value on the tree,
which allows exact comparisons of quantum and classical algorithms with few rounds. At $d=3$ the Quantum
Approximate Optimization Algorithm (QAOA) at depth 1 satisfies a fraction 0.819292 of the vertices. A classical
rule of radius 1 satisfies more vertices than QAOA at depth 1 at every degree from 3 to 101: 0.82137 at $d=3$,
0.92011 against 0.89135 at $d=4$, 0.87675 against 0.82895 at $d=8$ and 0.7478 against 0.6356 at $d=101$, with
limit 0.74687 as $d\to\infty$. At $d=3$ a two-round rule of output radius 3 satisfies 0.94414 against 0.895826
for QAOA at depth 2. The values are numerical, from exact contraction on the tree, and the QAOA values for
$d\ge4$ are computed exactly on the tree.

%% file: summaries/frequency-sampling-quantum-lower-bound.tex
Fourier sampling of a Boolean function $f : \{0,1\}^m \to \{\pm 1\}$ outputs a character with probability equal to its squared Fourier coefficient, a basic step in quantum learning and property testing. A recent variant restricts to a set $S$ of $K$ characters: with $M = 2^m$, the task is to sample, up to total variation error $\varepsilon$, from the distribution that weights each $s \in S$ by its squared coefficient, plus an extra outcome. A quantum algorithm with $O(\sqrt{M/K})$ queries was known, against a classical lower bound of $\Omega(M/\log K)$, and it was asked whether $\Omega(\sqrt{M/K})$ quantum queries are needed for every $S$. This result proves this lower bound for every nonempty $S$ and every error up to $1/5$, so the quantum query complexity is $\Theta(\sqrt{M/K})$. The proof reduces from quantum counting: a hidden counting instance sits on one fixed character of $S$, a random relabelling of the inputs keeps the other coefficients typical, and one run of the sampler outputs that character mostly when the count is large. The status is a claim, checked by script.

%% file: summaries/fractional-row-constant.tex
In Boolean function analysis and quantum query complexity, the degree of a function on the hypercube bounds its sensitivity measures. For $f : \{-1,1\}^n \to [-1,1]$ of degree $d$, a \emph{row} at a point $x$ is a fractional certificate: nonnegative weights $a_i$ such that flipping any set $S$ of coordinates changes $f$ by at most $\sum_{i \in S} a_i$. The row constant $c^*$ is the least $c$ such that a row of cost $c\,d^2$ exists at every point. It enters a recent proof of the influence conjecture for bounded low-degree functions, where its value was posed as an open question, and it is the constant in $\mathrm{fbs}(f) \le C \deg(f)^2$ for fractional block sensitivity. It was known that $2 \le c^* \le \pi^2/2 \approx 4.935$, via a Chebyshev polynomial composition. This result gives $c^* \le 3.4454$, so $\mathrm{fbs}(f) \le 1.7227 \deg(f)^2$, and the constant in the influence bound becomes about $1.30 \cdot 10^{-3}$. The composed polynomial needs to be bounded only at the integers, not on an interval. The proof is computer-assisted, with a certificate in 50-digit decimal arithmetic.

%% file: summaries/tolerant-fourier-dimensionality-testing.tex
A Boolean function $f:\mathbb{F}_2^n \to \{-1,1\}$ has Fourier dimension at most $k$ when the frequencies of its nonzero Fourier coefficients span a subspace of dimension at most $k$. A tolerant tester, given $f$ by a quantum query oracle, must accept when $f$ is within distance $\alpha\varepsilon$ of such a function and reject when it is at distance at least $\varepsilon$ from all of them, for $0 \le \alpha < 1/2$; write $x = 1-2\alpha$. The previous tolerant bound was $O(k/(\varepsilon x^2)\cdot\log(1/(\varepsilon x)))$ queries, while standard testing ($\alpha = 0$) takes $O(k/\sqrt{\varepsilon})$. This result gives $O(k(1+\alpha k)/(x^2\sqrt{\varepsilon})\cdot\log(e(1+\alpha k)/x) + k\log(k+1)/\sqrt{\varepsilon})$ queries. So the square-root saving in $\varepsilon$ holds for $\alpha \le 1/k$, and the bound beats the previous one when $1+\alpha k$ is below about $1/\sqrt{\varepsilon}$, up to logarithmic factors; a bound of order $k/\sqrt{\varepsilon}$ for constant $\alpha$ remains open. The tester draws Fourier samples outside the current span with amplitude amplification. The result is a Claim; the tester arithmetic is machine-checked in Lean, and the tester logic is checked by classical simulation for $n = 5$, $k \le 2$.

%% file: summaries/cyclic-forrelation-linear-estimators.tex
Forrelation problems measure how strongly Boolean functions are correlated through Hadamard transforms; they give some of the largest separations between quantum and classical query complexity. Cyclic Forrelation $T_k$ is the normalized trace of an alternating product of $k$ diagonal sign matrices $D_{f_i}$ and Hadamard matrices on $n$ qubits, with $N = 2^n$; one clean qubit estimates it with $k$ queries. For nonadaptive classical algorithms and odd $k \geq 5$, a product sampler gives $O(N^{1-2/k})$, and the conjectured exponent for all algorithms is the smaller $1 - 1/\lfloor k/2 \rfloor$. This result shows that every estimator linear in the products of one answer per function, unbiased and with mean squared error $\varepsilon^2$, needs at least $k\, N^{1-2/k} (\varepsilon^2 + N^{-2})^{-1/k}$ queries. So $\Theta(N^{1-2/k})$ is the complexity of this class for constant $\varepsilon$, and the conjectured exponent needs a nonlinear estimator. An identity also shows that a character at one position collapses $T_k$ to $T_{k-2}$. The result is a Claim; the second-moment inequality, its constants and the arithmetic of the bound are in Lean, and the identity is checked by script.

%% file: summaries/damped-oscillator-networks-2.tex
Coupled classical oscillators, masses joined by springs, are a model in which quantum algorithms give an exponential speedup when the network has $2^n$ nodes and no damping. This result asks what classical algorithms can do once the damping is uniform, $M\ddot x + 2\gamma M \dot x + Kx = 0$, and the network is sparse. After many damping times the motion follows a heat equation, the diffusion phenomenon of damped wave equations, which was known with unspecified constants; known classical methods applied on local graphs when every mode decays fast. Here the heat-flow limit gets an explicit constant, and a continuous-time random walk with killing on the network estimates spring extensions and mass-weighted velocities to additive error $7.5\sqrt{2E_0}/(\gamma t)$ plus a sampling error, for initial energy $E_0$ and time $t$. When $\gamma^2$ exceeds every ratio $K_{jj}/m_j$, a random walk with a Poisson number of steps gives the displacements exactly in expectation, in the spirit of the telegraph process. Status: Claim. The series identities and the walk matrix are checked in Lean, and the estimates were tested in simulation.

%% file: summaries/pequalnp-units.tex
The open P vs NP effort at pequalnp.com splits its programme into units, each an exact statement in the Lean 4
proof assistant that counts once a machine-checked proof is merged. In one family, an $n \times n$ table of
zeros and ones must be output by a circuit with $n$ row and $n$ column inputs whenever exactly one of each is
on, and a small monotone circuit is a cheap rectangle cover of the table. Five such units for
$5 \times 5$ and $6 \times 6$ tables are proved with 18, 18, 16, 21 and 18 AND and OR gates, against allowed
bounds of 21, 19, 17, 23 and 18. A sixth unit asks for the least size of a circuit of AND, OR and NOT gates
of fan-in two for a 7-input function from a graph question on 7 vertices. That size is exactly 11. For the
lower bound, fixing two inputs in turn removes two gates each time, and an exhaustive search over frontiers
of live wires closes the four remaining cases; the Lean kernel checks its 292 failing states one by one.

%% file: summaries/exact-planar-bipartite-matching.tex
A matching is a set of edges of a graph in which no two edges share a vertex, and a maximum matching is a
largest one. In distributed computing the graph is also the network: every vertex is a processor that knows
only its neighbours, and in the CONGEST model neighbours exchange messages of $O(\log n)$ bits in
synchronous rounds. At the end every vertex must know its partner. On planar networks the number of rounds
can depend on the hop diameter $D$ instead of the number of vertices $n$, since planar graphs have small
separators. For bipartite planar networks the classical separator method, with one exact shortest-path run
per insertion of a vertex, implies $\tilde O(D^3)$ rounds. This result claims an exact maximum matching in
$\tilde O(D^2)$ rounds. By
K\H{o}nig's theorem the same bound holds for minimum vertex cover and maximum independent set on bipartite
planar networks. The claim is supported by simulations, and its combinatorial core, including the dual
certificate of each insertion, is machine-checked in Lean.

%% file: summaries/exact-planar-bipartite-matching-2.tex
A maximum matching of a graph is a largest set of edges with no shared endpoint. Without bipartiteness it is
much harder to find, since augmenting paths can run through odd cycles. In the distributed CONGEST model,
where every vertex is a processor that exchanges $O(\log n)$-bit messages with its neighbours in synchronous
rounds, the best previous exact algorithm for general networks needs $\tilde O(s^*)$ rounds, where $s^*$ is
the size of a maximum matching and can be close to $n$. This result claims a randomized algorithm for planar
networks with $\tilde O(D^2)$ rounds, where $D$ is the hop diameter. It is algebraic: Gaussian elimination on
a random Tutte matrix runs along a tree of separator bags, keeping $\tilde O(D^2)$ words per bag, and the
mates are then found top down. The output also contains the Gallai-Edmonds decomposition, which certifies
maximality, so the answer has no error once the planar decomposition is given. The claim is supported by
simulations, and the matrix steps of the elimination are machine-checked in Lean.

%% file: summaries/exact-girth-quantum-congest.tex
The girth of a graph is the length of its shortest cycle, a standard test problem for quantum gains in networks. In the CONGEST model of distributed computing, the nodes of a
network with $n$ nodes and diameter $D$ exchange messages of $O(\log n)$ bits with their neighbours in
synchronous rounds; in the Quantum CONGEST model the messages consist of $O(\log n)$ qubits. Exact girth takes
$O(n)$ rounds classically, and the best quantum bound was $\tilde O(g + (gn)^{1/2-1/\Theta(g)})$, of order
$\sqrt{gn}$ for girth $g \ge \log n$. This result gives a Quantum CONGEST algorithm that computes the girth
exactly in $\tilde O(\sqrt n + D)$ rounds, with every node learning it, and a version that finds the girth in
$\tilde O(k + \sqrt n)$ rounds when it is at most a given bound $k$. The algorithm runs distributed quantum
minimum finding over the sources of breadth-first searches inside the clusters of a network decomposition. For small girth the previous bounds stay smaller. The result is a Claim; the counting
steps are checked in Lean.

%% file: summaries/weighted-planar-diameter-quantum-congest.tex
The weighted diameter of a network is the largest shortest-path distance between two nodes, and the radius is
the smallest eccentricity. In the Quantum CONGEST model nodes exchange messages of $O(\log n)$ qubits per
edge and round. For planar networks with $n$
nodes, hop-diameter $D$ and integer edge weights bounded by a polynomial in $n$, both quantities were known
only in $\tilde O(n)$ rounds, as classically, and classical algorithms
need $\Omega(n/\log n)$ rounds for the diameter. This result gives a Quantum CONGEST algorithm for the exact
weighted diameter and radius in $\tilde O(D^2 + \sqrt n\, D)$ rounds, from exact distance labels of planar
graphs and distributed quantum maximum finding over all sources. A lower bound of $\Omega(\sqrt n/\log n)$
rounds holds for every $D$ from 3 (diameter) or 5 (radius) up to $n/2$, so the quantum complexity is
$\tilde\Theta(\sqrt n)$ for polylogarithmic $D$, against $\tilde\Theta(n)$ classically. A classical lower bound
$\Omega(n/\log n)$ for the radius is also proved. The result is a Claim with a paper; the path weights of the
lower-bound networks are checked in Lean.

%% file: summaries/risk-aware-disjoint-routing-2.tex
Risk-aware routing chooses a working path and a backup path, internally vertex-disjoint, from a source to two terminals. The objective adds their latencies to a weighted sum of joint failure probabilities of link pairs, one link on each path; the problem is NP-hard. Earlier work solved a QUBO encoding with the quantum approximate optimization algorithm (QAOA) as a heuristic, with no guarantee of optimality. Classically, an exact branch-and-bound search over prefixes of the first path explores the $T$ nodes of its search tree whose bound does not exceed the optimum. This result accelerates that search with quantum branch-and-bound. With integer latencies and integer risk weights it finds an optimal pair with bounded error, using $\tilde O(\sqrt{T}\, n^{3/2} \log c_{\max})$ calls of the branching and bounding procedures, for $n$ vertices and a cost bound $c_{\max}$. It needs polynomial space and no quantum random access memory. This is a worst-case quadratic speedup over that classical search, not a separation from every classical algorithm. The analysis is formalized in Lean, assuming the general quantum branch-and-bound guarantee.

%% file: summaries/quantum-equal-subset-sum.tex
Equal Subset Sum asks, for $n$ integers $x_1, \dots, x_n$, for a nonzero $D \in \{-1,0,1\}^n$ with
$\langle D, x \rangle = 0$; for positive entries, two disjoint nonempty subsets with equal sums. It is NP-hard,
and its exact exponential complexity is studied next to Subset Sum, with meet in the middle and representation
techniques as the main tools. Classically the best worst-case bounds are about $2^{0.737n}$. For quantum
algorithms, the best earlier bounds known to us were $2^{0.5044n}$ and $3^{2n/7} \leq 2^{0.4529n}$, the latter
implied by a quantum algorithm for $k$-SUM. This result gives a bounded-error quantum algorithm in worst-case
time $O^*(2^{0.4384n})$ with quantum random access to quantum memory (QRAQM). It filters by a random prime,
labels list elements so that every matched pair is valid, and searches over residues with quantum claw finding
on capped bins. The bound is a Claim: the combinatorial lemmas and the composition of the costs are formalized
in Lean, with the quantum primitives as named hypotheses, and the exponent is certified by interval arithmetic.

%% file: summaries/quantum-subset-balancing.tex
Subset Balancing extends Equal Subset Sum: given $n$ integers $x_1, \dots, x_n$ and a constant $d$, find a
nonzero $D \in \{-d, \dots, d\}^n$ with $\langle D, x \rangle = 0$. The case $d = 1$ is Equal Subset Sum.
Classically, meet in the middle takes time $(2d+1)^{n/2}$, with gains from representation techniques. For
quantum algorithms, a $k$-SUM algorithm on seven blocks implies $5^{2n/7} \leq 2^{0.6634n}$ for $d = 2$ and
$7^{2n/7} \leq 2^{0.8021n}$ for $d = 3$, and to our knowledge no quantum bound had been stated for the problem
itself. This result gives bounded-error quantum algorithms in worst-case time $O^*(2^{0.6125n})$ for $d = 2$
and $O^*(2^{0.7215n})$ for $d = 3$, with quantum random access to quantum memory. They use interval labels on
the coefficients, a pinned coordinate, filtering by a random prime and quantum claw finding on capped bins.
Both bounds are a Claim. The combinatorial lemmas, a concavity certificate and the composition of the costs
are formalized in Lean, with the quantum primitives as named hypotheses, and the exponents are certified by
interval arithmetic.

%% file: summaries/quantum-vertex-cover-2.tex
Maximum Independent Set asks for a largest set of pairwise non-adjacent vertices in a graph on $n$ vertices.
It is NP-hard, and a test bed for branching and measure and conquer analysis; the best classical bound is $1.19951^n$. An earlier quantum algorithm runs in time
$2^{n/5} = 1.1488^n$, and quantum backtracking, a quantum walk on the search tree, gives about $1.1337^n$ on a
plain branching tree. The fastest classical algorithms recurse on parts of the graph and branch on
the answers, so quantum backtracking does not apply to them directly. A general theorem of this work gives a
quadratic speedup for recursive decision procedures that satisfy stated conditions on a measure. For Maximum
Independent Set it yields a bounded-error quantum algorithm in time $O^*(1.0953^n)$, the square root of the
classical bound, with polynomial space and no quantum random access memory. The status is a Claim: the
counting lemmas and the cost recursion are formalized in Lean with the quantum primitives as named hypotheses,
and the conditions on the classical algorithm are argued from its analysis.

%% file: summaries/quantum-algebraic-sieves.tex
Algebraic sieves decide whether a graph has a Hamiltonian cycle by testing whether a sum of exponentially many
terms over a field of characteristic two is nonzero, after a random choice that keeps a fixed solution with some
probability $P$. Classically the run is repeated about $1/P$ times. The fastest such exact exponential
algorithms take time $O^*(1.6569^n)$ for undirected Hamiltonicity on $n$ vertices, $O^*(1.6569^k)$ for finding
a path of length $k$, and $O^*(3.3432^p)$ for packing $p$ disjoint sets of size 3. This result replaces the
repetition by amplitude amplification, which needs only about $1/\sqrt{P}$ runs, and optimizes the parameters
again for the new trade-off. It gives bounded-error quantum algorithms with polynomially many qubits and no QRAM
in time $O^*(1.6330^n)$ for Hamiltonicity, $O^*(1.6330^k)$ for $k$-path, $O^*(2.804^p)$ for 3-set packing,
and $O^*(w\,1.6330^n)$ for the travelling salesman problem with positive integer weights of total $w$. The last
bound is below the known quantum bound $1.728^n$ for arbitrary weights, which uses QRAM, when $w < 1.0578^n$.
The result is a Claim; the exponents are
checked in Lean.

%% file: summaries/quantum-dominating-set.tex
A dominating set of a graph is a set of vertices such that every vertex is in it or has a neighbour in it. With independent dominating sets, edge dominating sets and minimum maximal matchings, it is a standard NP-hard problem of exact exponential algorithms. The setting here is quantum, with bounded error, polynomial space and no quantum random access memory. The best quantum bound stated before for Dominating Set on $n$ vertices was $O(2^{n/2})$, against $O^*(1.4864^n)$ classically; Independent Dominating Set had $O(1.2010^n)$ quantum, implied by a walk on the enumeration of maximal independent sets, and Edge Dominating Set had $O^*(1.3160^n)$ classically. This result gives $O(1.2235^n)$ for Dominating Set, $O(1.1583^n)$ for Independent Dominating Set, and $O(1.1501^n)$ for Edge Dominating Set and Minimum Maximal Matching and their weighted versions. Each bound is the square root of the running time of a classical branching algorithm, obtained by a quantum walk on its search tree, known as quantum backtracking. The results are Claims; the decision trees are checked by script against brute force, and the arithmetic of the bases is in Lean.

%% file: summaries/quantum-monotone-local-search.tex
Monotone local search turns an algorithm that extends a partial solution into an exact exponential algorithm for subset problems: if the extension problem is solved in time $c^k$ for solution size $k$, a solution on a universe of $n$ elements is found in time $(2-1/c)^n$. Quantum search over all subsets gives $2^{n/2}\approx 1.4142^n$, and quantum walks on single branching algorithms give bounds such as $O(1.3748^n)$ for Feedback Vertex Set. This result runs monotone local search with amplitude amplification over the random samples and a quantum walk on the extension algorithm. If the extension problem has a backtracking tree with $c^k$ nodes, the subset problem is solved in quantum time $(2-1/c)^{n/2}$, with bounded error, polynomial space and no quantum random access memory. Corollaries include Feedback Vertex Set in $O(1.3081^n)$, Subset and Group Feedback Vertex Set in $O(1.3229^n)$, Cluster Vertex Deletion in $O(1.2033^n)$, 3-Hitting Set in $O(1.2289^n)$, Proper Interval Vertex Deletion in $O(1.3541^n)$, Multicut on Trees in $O(1.1647^n)$ and Min-Ones $d$-SAT in $(2-1/d)^{n/2}$. The results are Claims; the averaging lemma of amplitude amplification and the bases are in Lean.

%% file: summaries/quantum-approximate-monotone-local-search.tex
When an NP-hard minimization problem has no good polynomial-time approximation, an exponential-time algorithm can still find a solution within a factor $\beta$ of the optimum much faster than an exact algorithm. Approximate monotone local search is a classical scheme for this, which combines random sampling with extension algorithms of a given ratio and running time. To our knowledge, no quantum algorithm for exponential-time approximation had been stated. This result runs the scheme with amplitude amplification over the samples, with randomized branching, polynomial-time approximations and exact backtracking trees as extension algorithms, and reaches the square root of the classical running time, with polynomial space and no quantum random access memory. For $\beta=1.1$ it gives Vertex Cover in $O(1.0555^n)$, 3-Hitting Set in $O(1.1607^n)$, Feedback Vertex Set in $O(1.2161^n)$, Cluster Vertex Deletion in $O(1.1318^n)$ and Multicut on Trees in $O(1.1034^n)$, all below the quantum exact bounds. Weighted versions with one extension algorithm per run follow too, such as Weighted Vertex Cover in $O(1.0788^n)$. The results are Claims; the averaging lemma is in Lean and the bounds are computed by script.

%% file: summaries/quantum-graph-colouring.tex
Graph $k$-colouring asks whether the vertices of a graph on $n$ vertices can be coloured with $k$ colours so
that no edge joins two vertices of the same colour. It is NP-hard for every $k \geq 3$. With bounded error,
polynomial space and no quantum random access memory, the best earlier quantum bounds ranged from $1.3231^n$
for $k = 4$ to $1.9366^n$ for $k = 18$. They come from quantum search on top of classical 3-colouring
algorithms, with reductions from $k$ colours to fewer. This result gives a quantum form of a recent
polynomial-space branching algorithm for 4-colouring, which alone gives $1.3100^n$, and combines it with
polynomial-space algorithms for the terminal instances of the branching, giving $1.3032^n$ for $k = 4$.
Through the same reductions it improves the bounds for $k \in \{4, 5, 7, \dots, 11\}$ and
$13 \leq k \leq 18$, up to $1.9233^n$ for $k = 18$. The bounds are a Claim. The arithmetic of the rows
$k \leq 5$ is formalized in Lean, and the rows for larger $k$ come from an upper-bound computation.

%% file: summaries/quantum-exact-satisfiability.tex
Exact Satisfiability (XSAT) asks for an assignment to a CNF formula that makes exactly one literal of every clause true; X3SAT restricts clauses to at most three literals. Both are NP-complete and serve as standard benchmarks for exact exponential algorithms. Classically XSAT is solved in time $1.1674^n$ for $n$ variables and X3SAT in $1.1003^n$, while the quantum bound stated before is $O(2^{(n-M')/2})$ for $M'$ independent clauses. This result applies a quantum walk on backtracking trees, with bounded error, polynomial space and no quantum random access memory, to classical branching algorithms and obtains the square roots of their running times. It gives $O(1.0805^n)$ for XSAT, from a DPLL algorithm with base $1.1674$ in a recent preprint, $O(1.0490^n)$ for X3SAT from a branch-and-reduce algorithm with base $1.1003$, and $O(1.0764^m)$ for X3SAT with $m$ clauses from a branching algorithm with base $1.1586$. Each algorithm finds a satisfying assignment if one exists. The results are Claims; the branching numbers are checked by script, and the certificate for X3SAT in terms of $m$ is in Lean.

%% file: summaries/quantum-satisfiability-by-clauses.tex
Exact algorithms for Satisfiability are usually measured in the number of variables $n$, but for formulas with long clauses the number of clauses $m$ and the formula length $L$, the number of literal occurrences, are natural measures as well. Classically SAT is solved in time $1.2226^m$ and $1.0638^L$, and MaxSAT in $1.2886^m$; to our knowledge no quantum bound in $m$ or $L$ had been stated. This result runs a quantum walk on the search trees of these branching algorithms, with bounded error, polynomial space and no quantum random access memory. It obtains SAT in $1.1058^m\cdot\mathrm{poly}(L)$ and in $O(1.0315^L)$, SAT with at most three occurrences per variable in $O(1.0583^n)$ from a $1.1199^n$ algorithm, and MaxSAT with an optimal assignment in $1.1352^m\cdot\mathrm{poly}(L)$. For the bound in $L$, the last 3-SAT step of the classical algorithm is done by a branching 3-SAT algorithm, so that the whole procedure is a search tree. The results are Claims; the amortized node count, a counting lemma and the self-reduction that recovers an optimal assignment are in Lean.

%% file: summaries/quantum-max-2-csp.tex
Max 2-CSP asks for an assignment of $n$ variables that maximizes the total score of $m$ constraints, each on
two variables; weighted Max-Cut, Max 2-SAT and, with a cardinality constraint, Max Bisection are special cases.
Exact algorithms with running time measured in $m$ are a standard topic of exponential-time algorithms. For
two-valued variables the best classical bound in polynomial space is $2^{(9/50+o(1))m} = 1.1329^m$, and
$1.1064^m$ with exponential space. Quantum backtracking on a plain branching tree gives about $1.0681^m$, and
$1.0906^n$ on cubic graphs. The fastest classical algorithm, however, splits the instance and calls itself on
parts of at most half the size. This result proves a halving form of a quantum speedup for such recursive
procedures, with an overhead of $n^{O(\log n)}$. It gives bounded-error quantum algorithms in polynomial space
with time $1.0644^m$ for Max-Cut, Max Bisection and Max 2-CSP over two values, and $1.0718^n$ on cubic graphs;
these bases are square roots of the classical ones. The results are a Claim; the time recursion of the halving
theorem and the constants are formalized in Lean.

%% file: summaries/quantum-hitting-set.tex
In $d$-Hitting Set, a hypergraph with hyperedges of at most $d$ vertices and an integer $k$ are given, and the question is whether some $k$ vertices meet every hyperedge; for $d=2$ this is Vertex Cover. It is a standard problem of parameterized complexity, where running times have the form $c^k\cdot\mathrm{poly}(n)$. Classically 3-Hitting Set is solved in time $2.0409^k$. A quantum walk on a plain search tree gives $1.4725^k$, and $1.7799^k$, $2.0416^k$ and $2.2734^k$ for $d=4,5,6$. This result gives quantum algorithms with bounded error, polynomial space and no quantum random access memory in time $O(1.4287^k)$ for 3-Hitting Set, and $O(1.7439^k)$, $O(2.0102^k)$ and $O(2.2452^k)$ for $d=4,5,6$ by iterative compression. The tool is a value-call theorem for quantum backtracking, which also handles recursive procedures that call themselves on smaller instances, not only plain branching trees, at square-root cost. It is applied to the 2025 classical branching algorithm for 3-Hitting Set. The results are Claims, with the time recursion of the value-call theorem in Lean and the constants and the split step checked by script.

%% file: summaries/quantum-steiner-tree.tex
The Steiner tree problem asks for a minimum-weight tree in a graph that connects $k$ given terminals, possibly through other vertices. It is NP-hard, and exact algorithms are exponential in $k$. In polynomial space the best classical bound is $4^{(1+\varepsilon)k}$ times a polynomial in $n$ and $\log W$, where $W$ is the largest weight; with quantum random access memory a quantum algorithm runs in $1.812^k$. This result gives a quantum algorithm with bounded error, polynomial space and no quantum random access memory that runs in time $O(2^{(1+\delta)k}\, n^{f(\delta)} (\log W)^2)$ for every $\delta > 0$, a square root of the classical bound. It runs each level of a constant-depth polynomial-space divide-and-conquer algorithm as a nested quantum minimum search. An earlier quantum bound of $O^*(2^k)$ uses a superposition over index states, which already has $k!$ choices of terminal splits, more than the count used in its proof; this hints at a possible counting gap there. The result is a Claim, assuming a published recurrence; the exponent is checked by script and the counting of index states is in Lean.

%% file: summaries/quantum-bandwidth.tex
The Bandwidth problem asks for an ordering of the $n$ vertices of a graph on a line that minimizes the largest distance between the positions of adjacent vertices. Its relative, Distortion, asks for an embedding of the graph metric into the line that stretches distances as little as possible. Both are NP-hard and appear in sparse matrix computations and graph layout. The best classical algorithms in polynomial space run in $O(9.363^n)$ time, with exponential space in $O^*(4.383^n)$, and a quantum algorithm with quantum random access memory solves Bandwidth in $O^*(2.945^n)$. This result gives quantum algorithms for both problems in time $O(3.1623^n)$, that is $\sqrt{10}^{\,n}$, with bounded error, polynomial space and no quantum random access memory. It applies nested quantum search to a known bucket-assignment method for Bandwidth and to a known state graph for Distortion, using a halving recursion of constant depth with classical computation at the leaves. The result is a Claim, assuming these two published methods; the reductions are checked against brute force and the exponent is checked exactly by script.

%% file: summaries/quantum-graph-edit-distance.tex
The graph edit distance of two graphs is the least number of vertex and edge insertions, deletions and substitutions that turns one into the other. It measures similarity in pattern recognition and chemistry and generalizes graph isomorphism and the Quadratic Assignment Problem. This result treats graphs on $n$ vertices where the first has sublinear balanced separators in every induced subgraph, as planar, $K_h$-minor-free and bounded-treewidth graphs do, and the second is arbitrary. In polynomial space the best classical algorithm for this case runs in $(4+\varepsilon)^n$ time; quantum search over all $n!$ vertex maps is slower, and with exponential space a dynamic program over a path decomposition takes $2^{n+o(n)}$. The result gives a bounded-error quantum algorithm in $(2+\varepsilon)^n$ time for every $\varepsilon > 0$, in polynomial space and without quantum random access memory, by nested quantum minimum finding on the separator recursion of the classical algorithm. The same holds for Quadratic Assignment with a separable flow network. It is a Claim, assuming that recursion; the decomposition and dynamic program are checked against brute force, the exponents by script.

%% file: summaries/quantum-approximate-counting-independent-sets.tex
Counting the independent sets of a graph is \#P-complete, and for general graphs it cannot even be approximated in polynomial time unless NP $=$ RP. Exact exponential algorithms therefore aim at the smallest base $c$ in a running time $c^n$ for a $(1 \pm \varepsilon)$-approximation on $n$ vertices. The best classical algorithm runs in $1.1869^n$, branching on vertices of high degree and passing low-degree residual graphs to an approximation scheme; combining quantum counting with that scheme implies a quantum bound of $1.1205^n$. This result gives a quantum algorithm that runs in $O(1.0895^n)$ times factors polynomial in $n$ and $1/\varepsilon$, with poly$(n)$ qubits and no quantum random access memory. An exact identity reduces the classical decomposition to the size of one search tree and one bucketed count of low-degree residual graphs; quantum tree size estimation handles the first and quantum counting the second, and the two costs balance at $1.0895^n$. The result is a Claim, assuming tree size estimation, quantum counting and the approximation scheme for maximum degree 5; the identity, the bounds and the exponents are checked by script.

%% file: summaries/cross-polytope-signaling-dimension.tex
In generalized probabilistic theories, the signaling dimension of a state space is the least number of classical symbols that, with shared randomness, simulate every input-output correlation of preparing a state and measuring it. It measures how much classical communication a system is worth. For the $d$-dimensional cross-polytope $\{x \in \mathbb{R}^d : \|x\|_1 \le 1\}$ the values $2, 2, 3, 3, 3$ were known for $d = 1$ to $5$, and the general case was posed as an open question. Known bounds give at least $\lceil \log_2(d+2) \rceil$ and at most $\min(\lfloor (d+3)/2 \rfloor, \max\{4, \lceil \log_2 d \rceil\} + 2)$, leaving $3$ or $4$ for $d = 6$ and $4$ or $5$ for $d = 7$. This result shows that the value is $3$ for $d = 6$ and $4$ for $d = 7$, so the logarithmic lower bound is exact for every $d \le 7$. The proof is computer-assisted: every primitive measurement up to cube symmetry (55 orbits for $d = 6$, 2168 for $d = 7$) passes a known simulation criterion, with certificates in exact rational arithmetic.

%% file: summaries/quantum-apsp-small-weights.tex
All-pairs shortest paths (APSP) asks for the distance between every ordered pair of vertices. For directed
graphs on $n$ vertices with integer edge weights in $\{-M, \dots, M\}$, $M$ constant, and no negative cycles,
the best classical algorithm runs in time $n^{2.5275}$, using bridging sets and fast rectangular matrix
multiplication. Quantum minimum finding gives $n^{2.5}$ for arbitrary weights, and an earlier quantum algorithm
for small weights implies $n^{2.4571}$. This result works in the quantum time model with classical memory
readable in superposition. It keeps the bridging sets of the classical algorithm and, at each distance scale,
takes the cheaper of rectangular matrix multiplication and quantum minimum finding, with a balance between the
two over the scales. With the published bounds on the exponents $\omega(1,k,1)$ of rectangular matrix
multiplication, the time is $n^{2.41346}$, with high probability. If $\omega \leq 9/4$ and
$\omega(1,1/2,1) = 2$, as recent claims assert, the time is at most $n^{19/8}$. The result is a Claim; the
exponent arithmetic is checked in Lean.

%% file: summaries/quantum-max-min-product.tex
The $(\max,\min)$-product of two $n \times n$ matrices has entries $C[i,j] = \max_k \min(A[i,k], B[k,j])$. It
computes all-pairs bottleneck paths, the paths whose smallest edge weight is as large as possible, in directed
graphs with real edge weights. Classically the best time is $n^{(3+\omega)/2} \approx n^{2.6856}$, with
$\omega$ the exponent of matrix multiplication. The first quantum algorithm below $n^{5/2}$ runs in time
$n^{2.473}$, or $n^{2.46932}$ with current rectangular matrix multiplication bounds. Known reductions send this
and related products to the all-edges monochromatic equality triangle problem: decide for every edge of a graph
with coloured, valued edges whether it lies in a monochromatic triangle with two edges of equal value. This
result carries the quantum enumeration of the earlier algorithm to that triangle problem, in the time model
with classical memory readable in superposition, and solves it in $\tilde O(n^{(5+\omega)/3})$. With the
current $\omega$ this is $n^{2.45706}$ for the product and for all-pairs bottleneck paths, and $n^{29/12}$ if
$\omega \leq 9/4$. The result is a Claim; the exponent arithmetic is checked in Lean.

%% file: summaries/quantum-minimum-k-cut.tex
In the minimum $k$-cut problem, edges of least total weight are deleted from an undirected graph on $n$
vertices so that at least $k$ components remain. For fixed $k$ the best classical algorithms take
about $n^{k-1}$ time on dense graphs, and a reduction from max-weight $(k-1)$-clique ties it to a problem
believed to need about that much. This result gives a quantum algorithm with no quantum random access memory,
for integer weights given by an oracle. It runs recursive contraction, with fixed-point amplitude amplification at every level and level sizes chosen so that every level
costs the same. The time is $n^{k/2}(\log n)^{O_k(1)}$ for $k \geq 5$ and $n^{2+o(1)}$ for $k = 4$. For
$k = 4$ this is optimal up to $n^{o(1)}$ for weights up to $n$, since $\Omega(n^2)$ queries are needed. For
$k \geq 5$ it is within $n^{1/2}$ of optimal, unconditionally for $k = 5$ and for $k \geq 6$ under a stated
hypothesis on quantum max-weight clique. The result is a Claim; the level costs and a padding identity are
checked in Lean.

%% file: summaries/quantum-st-minimum-cut-time.tex
The minimum $s$-$t$ cut problem asks for the lightest edge set separating two vertices $s$ and $t$ of a weighted undirected graph; its value $\lambda_{st}$ equals that of a maximum $s$-$t$ flow. Classical almost-linear maximum flow solves it in time $m^{1+o(1)}$ for $n$ vertices and $m$ edges. In quantum query complexity, $\tilde O(n^{11/6})$ and $\tilde O(n^{3/2})$ queries were known on simple graphs, but only as query bounds, with time left open. This result gives a quantum algorithm for integer weights in $[1,W]$, with $W$ polynomial in $n$, in time $\tilde O(\sqrt{m}\,n^{5/6}W^{1/3}) + (n^{5/3}W^{2/3})^{1+o(1)}$, so $\tilde O(n^{11/6})$ on dense simple graphs. The step that blocked a time bound, a strong partition of an auxiliary graph, is replaced by its classes of $k$-edge-connectivity, read off a Gomory-Hu tree in almost-linear time. A second algorithm returns a maximum $s$-$t$ flow on simple graphs in time $\tilde O(n+\sqrt{mn(f+1)}) + (n(f+1))^{1+o(1)}$ with $f=\lambda_{st}$, below $n^2$ on dense graphs when $f \le n^{1-\delta}$. Memory is classical and readable in superposition. Status: Claim, with the boundary bound of the classes checked in Lean.

%% file: summaries/quantum-gomory-hu-time.tex
A Gomory-Hu tree of an undirected graph is a weighted tree on the same vertices that stores a minimum cut for every pair: the lightest edge on the tree path from $u$ to $v$ has weight $\lambda(u,v)$, and removing it splits the vertices into a minimum $u$-$v$ cut. Classically it takes time $m^{1+o(1)}$ on a graph with $n$ vertices and $m$ edges, so $n^{2+o(1)}$ on dense graphs. A quantum algorithm with $\tilde O(n^{7/4})$ queries in the adjacency-array model was known, with its offline computation left unbounded. This result shows that on a simple graph with minimum degree $\delta$ and maximum degree $\Delta$, a quantum algorithm computes a Gomory-Hu tree in time $\min(m\sqrt{\Delta}/\delta,\ \sqrt{mn}\,\Delta^{1/4}) \cdot n^{o(1)}$. That is $n^{7/4+o(1)}$ on every graph, below $m$ when $m \ge n^{7/4+\varepsilon}$ for a constant $\varepsilon>0$, and $n^{3/2+o(1)}$ on dense near-regular graphs. The offline steps use a deterministic weighted expander decomposition with vertex demands and an almost-linear classical Gomory-Hu tree algorithm. Memory is classical and readable in superposition. Status: Claim; the merge step to the terminal tree is checked in Lean.

%% file: summaries/quantum-tuple-sieving.tex
Sieving algorithms are the fastest known heuristic methods for the Shortest Vector Problem (SVP) on lattices,
and their cost guides the parameters of lattice-based post-quantum cryptography. A $k$-tuple sieve in dimension
$d$ keeps $2^{md}$ lattice vectors and combines $k$ at a time into shorter ones, so a larger $k$ trades time
$2^{td}$ for memory. With classical memory readable in superposition, the best earlier quantum 4-tuple sieve
at its minimal memory $m = 0.1724$ had $t = 0.3178$, and for memory between $0.1395$ and $0.1887$ the best
time was $t = 0.2989$. A recent 3-tuple algorithm reached $t = 0.2846$ at $m = 0.1887$ with nested amplitude
amplification and random product codes. This result carries that method to $k - 1$ nested levels, one product
code per level. It gives $t = 0.3045$ for 4-tuple sieving at $m = 0.1724$, and for $m$ from $0.1625$ to
$0.1875$, with $k \in \{4, 5, 6\}$, times from $t = 0.2982$ down to $0.2873$. It is a heuristic Claim, resting
on the standard sieving heuristics, with the cost formula evaluated and optimized by script.

%% file: summaries/e8-row-mix-quantization.tex
Large language models are compressed for cheap inference by quantizing their weights to a few bits each.
Post-training quantization does this without retraining, and at about 2 bits per weight the quality of the
model, measured by its perplexity on a text corpus, usually drops sharply. This result chooses a code for each
output row of every weight matrix separately: either a vector code built on the $E_8$ lattice or a GPTQ code
with 2 to 4 bits, picked by one rate-distortion trade-off that weights errors by Fisher information. On the
decoder of Qwen2.5-0.5B, WikiText-2 perplexity is 20.31 at 2.17 bits per weight and 18.16 at 2.36, against
27.04 for GPTQ and 24.94 for AutoRound at 2.50 bits, all run with the same protocol and counting every bit of
the decoder layers. On Qwen2.5-1.5B the method reaches 11.93 at 2.46 bits against 16.41 and 15.45. The result is
numerical, for these two models and this benchmark.

%% file: summaries/bounded-harvesting-threshold.tex
How should a hunted or fished population be harvested when its growth fluctuates randomly? A standard model in
mathematical biology and stochastic control is the stochastic logistic equation
$dX = X(\mu - \kappa X - h)\,dt + \sigma X\,dB$, with a harvesting rate $h$ capped at $M$. It was known that an
optimal strategy for the largest long-run yield harvests at the full rate $M$ above some population threshold,
and uniqueness of that threshold was conjectured. The result proves that the long-run yield has exactly one
critical point as a function of the threshold, for all $\mu > \sigma^2/2$, $\kappa > 0$ and $M > 0$, so the
optimal threshold is unique, also in the range $\mu - M \le \sigma^2/2$ where earlier existence results do not
apply. The yield is given in closed form with incomplete gamma functions, and the optimal threshold is found by
bisection on an explicit sign function. It depends only on $2\mu/\sigma^2$ and $2M/\sigma^2$, up to the scale
factor $\sigma^2/(2\kappa)$. The uniqueness and optimality over all thresholds are machine-checked in Lean.

%% file: summaries/seasonal-escapement.tex
Game and fish populations are often managed with annual seasons: after the harvest an escapement $S_t$ remains,
and next year's population is $Y_{t+1} = F(S_t, \xi_{t+1})$ with random recruitment. Without limits on the
harvest, leaving a constant escapement maximizes the discounted revenue, a classical result of fisheries
economics and stochastic dynamic programming. Real hunting plans, however, cap the annual cull at a quota $Q$.
The result shows that with such a cap the threshold rule, which harvests $\min(Q, (y - w)^+)$ from a population
$y$, is optimal for every horizon and discount factor. This holds for concave nondecreasing recruitment, and for
hump-shaped recruitment such as the Ricker model as long as populations stay below the hump plus $Q$. The same
form is optimal for the long-run average yield, and tables give the target escapement $w^*$ and the yield for
Beverton-Holt and Ricker recruitment. The Bellman step, where the threshold rule is optimal and concavity and
monotonicity carry over, is checked in Lean. The induction over horizons and the long-run limit are written
proofs.

%% file: summaries/stage-cascade.tex
Deer browse young trees, so culling deer is expected to help forest regeneration. With stage structure (calves,
yearlings, adults) this can fail: fewer adults free summer forage, more calves are born, and the extra young
animals may browse more. It was known qualitatively that extra mortality can raise the biomass of one life stage
when stages are limited by different resources (overcompensation). The
result gives an exact sign criterion for a stage-structured consumer with reproduction regulated by depletable
resources. A small cull on a stage $j$ that every life path passes through lowers the browsed saplings if and
only if $U^\beta_j - \sum_\ell w_\ell U^{\alpha_\ell}_j > 1/E$: the share of browsing done before stage $j$,
minus the weighted share of resource depletion before $j$, must exceed the inverse regulation strength.
Culling newborns never lowers the saplings. The same holds in food webs of several herbivore species, where the
response is the unstructured press perturbation plus two stage terms. The linear algebra and the stability step are checked in Lean; the reduction to the
linearized equations is a written proof.

%% file: summaries/browsing-trap.tex
Deer and other browsers eat the young trees of a forest, and when there are too many of them a tree species
stops regenerating: saplings are eaten before they grow out of reach. This browse trap is a tipping point of a
population model in mathematical ecology, with trees in $k$ height classes and browsers that become satiated
when saplings are plentiful. The result gives the equilibrium curve in closed form, with explicit browser
densities of collapse and of recovery, so the model has a hysteresis. For several tree species it gives
invasion lines, the regimes of exclusion, coexistence and alternative stable compositions, and the switch
densities. On any sapling stage graph with several browser groups, the invasion number involves a Laplace
transform of the browse exposure of the saplings that escape, the full Jacobian gives an exact necessary
condition for stable coexistence, and an exact criterion says which cull class of a stage-structured herbivore
shifts the forest composition towards which tree species.

%% file: summaries/dispersal-induced-growth.tex
A population spread over habitat patches can grow even when every patch alone is a sink, if patch quality
changes with the seasons and individuals migrate. This dispersal-induced growth is studied with periodic linear
systems $x' = (R_k + m L_k)x$, with growth rates $R_k$ and a migration generator $L_k$ in season $k$; the growth
rate $\Lambda(m,T)$ is the top Floquet exponent. For reducible migration graphs, three-patch systems came with
conjectures on $\Lambda$ and its limits. The result bounds $\Lambda(m,T)$ for all $m$ and $T$ by a max-plus
(tropical) cycle mean of season reachability matrices, which proves the conjectured bound $(a+b)/2$. For a long
period, $\Lambda$ tends to a max-plus cycle mean of class eigenvalues for any migration graph, and the critical
dispersal rate is $e^{-(\kappa^*+o(1))T}$, with $\kappa^*$ the largest growth per migration step over closed
itineraries. Near a threshold dispersal rate $m^*$ the critical period grows like $C/|m-m^*|$ with an explicit $C$. One conjectured limit holds only for
part of the parameter range, and the growth region in the plane of dispersal rate and frequency need not be
convex.

%% file: summaries/risk-aware-disjoint-routing.tex
Resilient network routing often sends traffic on a working path and keeps a backup path that shares no inner vertex with it. In one model of risk-aware routing, the two paths, from a source to two terminals, should have small total latency and a small risk that a single correlated event, given by joint failure probabilities of pairs of links, takes down both. A related combinatorial problem asks for two internally vertex-disjoint $s$-$t$ paths that minimize the product $(|P_1|+C)(|P_2|+C)$ for a constant $C \ge 0$. The complexity of this min-prod problem was posed as open. This result proves it NP-hard for every rational $C \ge 0$, also in the version with two terminals. As a corollary, risk-aware routing is NP-hard even with unit latencies and a uniform joint failure probability. The reductions are formalized in Lean. They take one classical result as a hypothesis: the NP-hardness of the min-min problem for edge-disjoint paths, where the shorter of two disjoint paths is to be made as short as possible.

%% file: summaries/risk-aware-disjoint-routing-3.tex
Resilient networks pair a working path with a vertex-disjoint backup path that should not fail with it. In risk-aware routing, links have latencies, link pairs have joint failure probabilities, and the cost adds the two latencies to a weighted sum of these probabilities over link pairs on the two paths. The problem has been solved as a QUBO with QAOA as a heuristic, with no exact algorithm or proved penalty weight. This result gives an exact classical algorithm that enumerates first paths in the order of a lower bound and completes each by a shortest path; it evaluates at most $N$ candidates, the first paths whose bound does not exceed the optimum. It proves a penalty weight under which every QUBO minimizer is a feasible optimum, for every weight and every symmetric failure model, shows that no penalty local to an inner vertex of degree at least 3 replaces its slack variables, and detects infeasible instances. It carries over to a reduced 7-qubit encoding, against 24 qubits. Penalty arguments, reductions and counts are in Lean, assuming the path enumeration order.

%% file: summaries/quantum-vertex-cover.tex
Vertex Cover asks whether a graph has at most $k$ vertices that touch every edge. In parameterized complexity
the goal is a time $c^k \cdot \mathrm{poly}(n)$ with $c$ small; the best classical bases are $1.25281$
(randomized) and $1.25284$ (deterministic). Quantum backtracking, a quantum walk on the search tree of a
branching algorithm, takes the square root of the tree size, which gives about $1.1287^k$ from the classical
$1.2738^k$ tree; an earlier quantum bound was $1.175^k$. The fastest classical algorithms are not plain search
trees: they call themselves on subproblems and use the answers. This result states conditions under which such
recursive procedures run in quantum time $\sqrt{B} \cdot \mathrm{poly}(n)$ for a measure $B$, with bounded
error, polynomial space and no quantum random access memory. For Vertex Cover this gives $O^*(1.1193^k)$, or
$1.1194^k$ from the deterministic analysis alone. The status is a Claim. The counting, the cost recursion and
the level scan are in Lean with the quantum primitives as hypotheses; that the classical algorithms meet the
conditions is argued from their analyses.

%% file: summaries/quantum-fpt-branching.tex
Many parameterized algorithms explore a search tree of size $c^k$ for a parameter $k$, such as the solution size. A quantum walk for tree search, the quantum form of backtracking, explores such a tree in about the square root of its size, with bounded error, polynomial space and no quantum random access memory. This result applies it to the best known search trees and reductions. Odd Cycle Transversal, Above Guarantee Vertex Cover and Almost 2-SAT take $O(1.5214^k)$, against $2.3146^k$ classically and the previously implied quantum $1.6181^k$. Further bounds cover deletion to graphs whose vertex cover number equals their matching number, Cluster Editing, Cluster Vertex Deletion, Edge Dominating Set, $d$-Path Vertex Cover for $d$ from 3 to 7, Mixed Dominating Set, Feedback Vertex Set in Tournaments and Edge and Node Multiway Cut. The results are a Claim: the source search trees are assumed, with a repaired leaf completion in one source lemma, while excess bounds, a bound on the LP relaxation and the branching bases are in Lean or checked by script.

%% file: summaries/cube-projection-entropy.tex
Let $U_1,\dots,U_n$ be independent and uniform on $[-1,1]$. Which unit vector $a$ maximizes the differential entropy of the one-dimensional projection $\sum_i a_iU_i$ of the cube? A conjecture asked several times in convex geometry and information theory says that the maximum is attained exactly at the directions with all $|a_i|=1/\sqrt n$. It was proved for every $n\ge150$. This result shows it for $n=2$, $n=3$ and every $7\le n\le149$, so together with the earlier work the conjecture holds for $n=2$, $n=3$ and every $n\ge7$; as far as we know, $n=4,5,6$ remain open. For $7\le n\le149$ the earlier reduction to a sign condition on the third derivative of the logarithm of the density of a sum of uniforms is shown to work from $n=5$, and the condition is checked piece by piece on the exact integer polynomials of that density. The case $n=3$ uses a cross-entropy bound that is convex in the coefficients, checked on spherical triangles in interval arithmetic, and $n=2$ is a direct computation. The result is a computer-assisted Claim, in exact integer and interval arithmetic.

%% file: summaries/random-basis-measurements.tex
A common readout in quantum sensing picks one of $K$ orthonormal bases at random, measures in it and records the label. For pure states of a $d$-level system its quality is the retained fraction $c(M)$, the worst ratio over states and tangent directions of the classical Fisher information of the measurement to the quantum Fisher information. It was known that $K\ge5$ independent Haar-random bases keep a fraction bounded below independently of $d$ in large dimensions and that at least three bases are needed, and it was asked whether three or four suffice. For $d=3$ and every $d\ge5$, every measurement that mixes three bases has $c(M)=0$: the map from states to outcome probabilities would otherwise immerse complex projective space in too few dimensions, which a classical non-immersion theorem rules out. In $d=4$, three random bases give $c(M)=0$ with positive probability, by an exact computer-assisted proof. Four random bases with any positive weights keep a positive fraction almost surely in every dimension $d\ge2$, not necessarily independent of $d$. The proofs are written out.

%% file: summaries/adaptive-simulation-cost.tex
In a one-way protocol with shared entanglement, Alice measures her part and sends a message $a\in[d]$ to Bob; the protocol is adaptive if Bob's measurement depends on $a$. Adaptive messages can beat any fixed number of non-adaptive ones, yet every adaptive protocol with $d$ messages can be simulated non-adaptively within total-variation error $\varepsilon$ with $M_\varepsilon\le1+\ln(1/\varepsilon)/\ln(d/(d-1))=O(d\log(1/\varepsilon))$ messages, and whether this scaling is tight had been asked. This result shows that it is tight up to a constant factor: for every $d\ge3$, the worst case over adaptive protocols is $\Theta(d\log(1/\varepsilon))$ as $\varepsilon\to0$, already when Bob has no input. The construction modifies a known exclusion task. Three uniformly random bases in dimension $80M$, instead of mutually unbiased bases in dimension $M^2+1$, support the exclusion measurement for a suitable choice of the bases, which makes the error of $M$ classical messages $e^{-O(M)}$. A label on Alice's input supplies the factor $d$. The result is a written proof, checked by script.

%% file: summaries/k-learnability-overlap-threshold.tex
A set of $n$ pure states is $k$-learnable if one measurement names $k$ candidates that contain the true index with certainty; for $k = n - 1$ this is antidistinguishability, a notion from quantum foundations. A simple sufficient condition is that all pairwise overlaps $|\langle \psi_i | \psi_j \rangle|$ are at most $\sqrt{(k-1)/((n-1)(n-k+1))}$, while overlaps above $(k-1)/(n-1)$ can fail. Whether the sufficient threshold is optimal was posed as an open question, and for antidistinguishability with $n \ge 5$ as well. This result gives explicit states that are not $k$-learnable with smaller maximal overlaps: for $n = 5$, $k = 4$ the threshold is at most $0.6125288$, within $1.6 \cdot 10^{-4}$ of the sufficient value $\sqrt{3/8} = 0.6123724$, and it is at most $0.4104288$, $0.3191341$, $0.4611908$ and $0.7039122$ for $(n,k) = (5,3), (6,3), (6,4), (6,5)$. Each case is certified by a Gram matrix and a witness matrix whose $k \times k$ principal submatrices are positive definite. The case $(5,4)$ and the soundness of the witness are machine-checked in Lean; the other certificates are checked in exact rational arithmetic.

%% file: summaries/similar-means-sampling-lower-bound.tex
Distribution testing asks how much access to unknown distributions is needed to decide a property. Here there are $m$ distributions on $\{0,\dots,n\}$, the property is that all means lie in one interval of length $\gamma n$, and the tester must tell such collections from those that are $\varepsilon$-far in average $\ell_1$ distance. In the quantum sampling model the tester gets a unitary that prepares a purified superposition of samples. A quantum algorithm with $\tilde O(\sqrt{m}/\varepsilon)$ uses is known, and the dependence on $m$ was named as not fully understood. The lower bound $\Omega(1/\varepsilon)$ carries over from the query model, and the proof of a stated bound $\Omega(m^{1/3}+m^{1/4}/\varepsilon)$ hints at a possible gap. This result proves $\Omega(m^{1/2-1/(2r)})$ for every fixed even $r \ge 4$, when $\gamma \le \cos(\pi/r)$, $\varepsilon < 4\gamma/r^3$ and $m$ is large enough. So for fixed $\varepsilon$ and $\gamma$ the exponent of $m$ is $1/2 - O((\varepsilon/\gamma)^{1/3})$, which tends to $1/2$ as $\varepsilon/\gamma \to 0$. The proof uses the moment-matching method on coin instances. The result is a Claim, checked by script.

%% file: summaries/phase-space-negativity-local-maximality.tex
The negativity $\|W\|_1$ of the Wigner function is a standard measure of nonclassicality of a bosonic state. A recent conjecture bounds it by the order-1/2 R\'enyi entropy of the coherent-state (Husimi) Q-function, $\|W\|_1\le(\int\sqrt Q)^2/(4\pi)$, with equality exactly for coherent states. The bound was known up to a factor 2, $(\int\sqrt Q)^2/(2\pi)$, for all states, and whether coherent states are at least local maximizers had been asked as an open question. This result shows strict inequality along every direction $\varphi$ of finite number-state support near a coherent state: with $S=\sum_n2^n|\varphi_n|^2$, the gap at distance $t$ has second-order term $t^2(S/2-1)$, and along displacements, where that term vanishes, it is of order $t^4/2$. With a known quantitative bound for the coherent-state entropy, coherent states are also strict local maximizers among pure states on every finite truncation of the number basis. The result is a written proof; the gaps are checked on a phase-space grid down to $t=0.025$, with local searches up to dimension 7.

%% file: summaries/phase-space-negativity-order-window.tex
For a state of one bosonic mode, the Wigner negativity $\ln\|W\|_1$, the logarithm of the $L^1$ norm of its Wigner function, is a standard measure of nonclassicality in continuous-variable quantum information. A recent conjecture bounds it by the excess of the order-$1/2$ entropy of the coherent-state function (the $Q$-function) over the vacuum, and asks for which orders $a$ the analogous bound $\ln\|W\|_1 \le \Delta_a$ can hold for all states. It was known to fail at explicit states for $a = 1, 2, \infty$, and failure was suggested heuristically for $a > 1/2$ and for $a$ below roughly $0.17$. This result shows that the bound fails for every $a \in (0, 0.2887)$, already at the single-photon number state $|1\rangle$, and for every $a \in (1/2, \infty]$, at superpositions of the vacuum with a weak, distant coherent state. So the bound can hold for all states only for orders in the window $[0.2887, 1/2]$. The threshold is evaluated to 40 digits, number states are checked up to $n = 3200$, and the limits are checked on grids.

%% file: summaries/linio2-block-encoding-lambda.tex
Quantum phase estimation accesses the Hamiltonian of a molecule or material through a block encoding, and its
cost grows with the normalization $\lambda$ of that encoding. The battery cathode material LiNiO$_2$ is a
benchmark for fault-tolerant quantum simulation of materials. For its Hamiltonian in Bloch orbitals (R-3m
structure, one formula unit, $\Gamma$ point, DZVP basis), a k-point double-factorized block encoding gives
$\lambda = 558.3$ and $3.42 \cdot 10^{10}$ Toffoli gates. Two changes leave the two-electron integrals as they
are: an optimized gauge of the first factor, found by minimizing $\lambda$ over unitary rotations of the
factorization vectors, and a k-point symmetry shift, which moves part of the two-body term into the one-body
term without changing the Hamiltonian at fixed electron number. Together they lower $\lambda$ to $407.7$ and
the Toffoli count to $2.47 \cdot 10^{10}$ at matched truncation error. A certified floor shows that every
block encoding of this Hamiltonian at fixed electron number has $\lambda \geq 136.9$. The results are
numerical, with a certified lower bound on $\lambda$.

%% file: summaries/be2-ccpvdz-reference.tex
Sample-based quantum diagonalization is a hybrid method in which a quantum processor samples electron
configurations and a classical computer diagonalizes the molecular Hamiltonian in the space they span. Its
accuracy is judged against classical reference energies, so the reference itself has to be converged. A
benchmark of the variable-geometry variant on IBM hardware treats the beryllium dimer $\mathrm{Be}_2$ in the
cc-pVDZ basis with all electrons correlated and quotes a density matrix renormalization group (DMRG) reference
energy of $-29.2352$ Ha at $R = 2.564$ \AA. On the same Hamiltonian, a spin-adapted DMRG converged to
$10^{-7}$ Ha in the bond dimension gives the variational upper bound $-29.2356085$ Ha, which lies 0.41 mHa
below that reference value. The reported quantum energy $-29.2356$ Ha at $R = 2.555$ \AA{} agrees with the
converged value $-29.2356098$ Ha to its printed digits. Selected configuration interaction, a second
variational method, approaches the same value from above. The results are numerical.

%% file: summaries/spectrum-amplification-sos-gap.tex
Spectrum amplification is a phase-estimation technique for electronic structure: the Hamiltonian is written as
a sum of squares of operators plus a constant $E_{\mathrm{SOS}}$, a lower bound on its energy, and the cost
then depends roughly on the square root of the gap $E_{\mathrm{gap}}$ between the ground-state energy and
$E_{\mathrm{SOS}}$ instead of the full spectral range. The bound comes from a semidefinite program over an
operator algebra. For the iron-sulfur cluster $\mathrm{Fe}_2\mathrm{S}_2$ in a 30-electron, 20-orbital active
space, the spin-free algebra gave $E_{\mathrm{gap}} = 0.976$ Ha against the DMRG energy, with a bound of
$-117.582$ Ha over all particle numbers. Electron-number terms in the certificate give the bound $-117.4458$
Ha on the 30-electron sector, where phase estimation runs, and a gap of $0.8403$ Ha, 14\% lower. The bound
over all particle numbers is recomputed as $-117.5817$ Ha. With one common factorization of both certificates,
the block-encoding quantities $\Lambda$ and $\lambda_{\mathrm{eff}}$ fall from 85.74 to 31.06 Ha and from
12.91 to 7.18 Ha. The results are numerical, each bound resting on a certified sum-of-squares identity with a
norm-bounded residual.

%% file: summaries/forward-only-distinguishing-min-duration.tex
In Hamiltonian learning and testing, an algorithm probes an unknown generator $H$ on $\mathbb{C}^d$, with $\|H\| \le 1$, by applying the time evolution $e^{-iHt}$, and pays the total evolution time. In the forward-only model no inverse evolutions are available. A basic task is to decide whether $H|0\rangle = 0$ or $H|0\rangle = \varepsilon|1\rangle$. How a prescribed minimum duration $\tau$ for every evolution affects the cost was posed as an open question. Known results imply $O(1/\varepsilon)$ total evolution time for $\tau \le c\varepsilon$, and $O(d^2/\varepsilon)$ for every $\tau \le 1$ by learning the evolution operator, with a lower bound of $\Omega(1/\varepsilon)$ for every $\tau$. This result gives an algorithm with total evolution time $O(\max\{1/\varepsilon, \tau/\varepsilon^2\})$ for every $\tau \le 1$, independent of the dimension $d$ and with one-sided error. It uses steps of length exactly $\tau$, interleaved with projections onto the span of $|0\rangle$ and $|1\rangle$ and swaps of these two states. The algebra of the resulting $2 \times 2$ cycle and the constants are machine-checked in Lean.

%% file: summaries/selected-ci-hydrogen-chain.tex
Selected configuration interaction (SCI) approximates the ground state of a molecule by diagonalizing its
Hamiltonian in a small, well-chosen set of Slater determinants. The energy is variational, so at the same
number of determinants a lower value is better. Recent proposals let measurements on a quantum computer
suggest which determinants to include. For the stretched linear H$_{12}$ chain in the STO-3G basis at bond
length $R = 1.8$ \AA{} and a fixed budget of 20,000 determinants, noiseless quantum proposals gave an energy
52.95 mHa above the exact full configuration interaction energy, against 93.45 mHa for the classical-only
selection used in the same comparison, with a smaller gain on a trapped-ion processor. A standard iterative
selection, which ranks determinants by their first-order perturbative energy contribution, reaches 49.66 mHa
at the same budget. This hints at a possible gap in that comparison, since a standard classical selection
already reaches a lower energy than the quantum proposals there. The results are numerical, with an exact
reference energy.

%% file: summaries/shell-model-qpe-costs.tex
Quantum phase estimation on a fault-tolerant quantum computer can compute the ground-state energy of an atomic
nucleus in the nuclear shell model. Its cost is driven by the 1-norm $\lambda$ of the linear combination of
unitaries (LCU) that block-encodes the Hamiltonian, since the number of quantum walk steps grows linearly in
$\lambda$. For ${}^{24}$Mg with the USDB interaction and an energy error of 0.01 MeV, the previous resource
estimate had $\lambda=1849.97$ MeV and $1.07\times10^9$ Toffoli gates at 608 logical qubits. This result
writes the Hamiltonian in Majorana operators with one QROM entry per term and subtracts symmetry shifts that
are optimal by a linear program. That gives $\lambda=706.72$ MeV and about $5.74\times10^8$ Toffoli gates, or
$2.87\times10^8$ for a split $x\ge0.717$ of the error budget. For ${}^{32}$Mg with the SDPF-MU interaction,
the new encoding has a 1-norm 2.24 times smaller than the previous encoding of the same Hamiltonian. All
numbers come from exact numerics.

%% file: summaries/local-hamiltonian-simulation-depth.tex
Hamiltonian simulation asks for a quantum circuit that implements the time evolution $e^{-iHT}$ of a Hamiltonian $H$ to operator-norm error $\varepsilon$. For a geometrically local $H$ on $n$ qubits placed on a $D$-dimensional lattice, with nearest-neighbour gates, the circuit depth is the natural cost, since it measures how long a device runs. With $m=\log(nT/\varepsilon)$, the previous best circuits have depth $O(Tm)$ and $O(nTm)$ gates, improving an earlier depth $O(Tm^D)$, and a known lower bound adds a time scale and a precision scale. This result gives depth $O_p(T\,m^{(D+1)/(p+1)}(\log m)^{1+D/(p+1)}+m\log m)$ and $n$ times as many gates for every even order $p>D$, hence $O(Tm^{\delta'}+m\log m)$ for every fixed $\delta'>0$, on lattices of side at least a constant times $m\log m$. The construction cuts the lattice into blocks of side $\Theta(m\log m)$ with a Lieb-Robinson decomposition and makes each time step as long as the control distribution of a corrected product formula, with many steps per block, allows. The result is a Claim, with the parameter arithmetic checked in Lean.

%% file: summaries/wml-sample-constants.tex
Wave matrix Lindbladization simulates open-system dynamics, a Lindbladian with one jump operator $L$ on $d$
levels, from copies of a program state that encodes $L$, one copy per short time step. Its cost is the number
of copies for time $t$ and error $\varepsilon$ in the normalized diamond distance, of order $t^2/\varepsilon$;
the known constants were at most $(2d+3)/8$ and at least $d/32$ for the worst operator. This result shows that
the method needs at most $(d/2+e^{1/d})t^2/\varepsilon$ and at least $(d-1)/4\cdot t^2/\varepsilon$ copies.
Every protocol, with any number of copies and joint processing, needs at least
$(d-1)/4\cdot(1-O(dt))\,t^2/\varepsilon$ copies for $t\le c/d$, and for $d\ge3$ at least
$0.0124(d-2)t^2/\varepsilon$ for $t\le1$ and $\varepsilon\le0.079t$. A new one-copy step needs at most
$((d+1)/4+1/d)t^2/\varepsilon+2t$ copies for $\varepsilon\le t$, so in the high-accuracy regime the optimal
constant lies between $(d-1)/4$ and $(d+1)/4+1/d$; for rank-one jump operators and $d\ge3$ it is exactly
$(d-1)/4$. One operator hints at a possible gap in a stated one-step error bound for $d\ge5$. The results are
a claim, with exact numerics and Lean for scalar steps.

%% file: summaries/dme-sample-constant.tex
In sample-based Hamiltonian simulation a protocol gets $n$ copies of an unknown quantum state $\sigma$ on $d$
levels and must apply the unitary $e^{-it\sigma}$ to a system, up to error $\varepsilon$ in the normalized
diamond distance. Density matrix exponentiation does this with one copy per small step, a partial swap of the
system with a fresh copy, and underlies quantum principal component analysis and sample-based phase
estimation. The order $t^2/\varepsilon$ is optimal, and with explicit constants density matrix exponentiation
was known to need at most $4t^2/\varepsilon$ copies and every protocol at least $0.032\,t^2/\varepsilon$ for
$\varepsilon<\min\{9t/(100\pi),1/10\}$. This result shows that $\lceil t^2/\varepsilon+3t\rceil$ copies
suffice for every $\varepsilon$, and that every protocol with a fixed number of copies and any joint
processing needs at least $(1-10t)^2t^2/\varepsilon$ for $t\le1/10$ and every $\varepsilon$, above the
previous bound for $t<0.082$. So as $t\to0$ the leading constant is exactly 1 in every dimension, also for the
controlled evolution. The results are a claim, with exact numerics and Lean for the scalar steps.

%% file: summaries/time-dependent-polygon-product-formula.tex
A product formula approximates the evolution of a Hamiltonian $H=\sum_a H_a$ by an ordered sequence of exponentials of single terms, with no ancilla qubits and no controlled operations. For an analytic time-dependent $H(t)$, the best ancilla-free formulae known for evolution time $T$ and error $\varepsilon$ were time-ordered Suzuki decompositions with $T e^{O(\sqrt{\log(T/\varepsilon)})}$ exponentials; polylogarithmic cost needed ancilla qubits. Under derivative bounds $\|\partial_t^k H_a\|\le k!\,\Lambda^k$ and for a fixed number of terms, this result gives an ancilla-free formula with $O([(1+T\Lambda)\ell^2+T\ell^{4/3}]\log^2\ell)$ exponentials, $\ell=\log((1+T(\Lambda+1))/\varepsilon)$. It is the polygon product formula with Strang stages frozen at the midpoints of the auxiliary time steps. For local Hamiltonians on $N$ sites the same circuit has depth $T\log^{2+o(1)}(NT/\varepsilon)$, independent of the lattice dimension, where earlier algorithms with this depth used ancilla qubits and ancilla-free ones reached only $T(NT/\varepsilon)^{o(1)}$. The results are Claims, with their order checked numerically.

%% file: summaries/time-dependent-polygon-product-formula-2.tex
Hamiltonian simulation of a lattice of $N$ sites asks for a quantum circuit that implements the time-ordered evolution of $H(t)=\sum_a H_a(t)$ up to time $T$ with error $\varepsilon$. Here $H$ is $k$-local, the sites have finite dimension, each $H_a(t)$ is a sum of commuting terms on disjoint supports, and $H$ is analytic within distance $\omega$ of $[0,T]$. Circuits of depth $T\,\mathrm{polylog}(NT/\varepsilon)$ were known for geometrically local lattices, but they used ancilla qubits. Product formulae, which need no ancilla qubits and no controlled operations, reached depth $T(NT/\varepsilon)^{o(1)}$. This result shows that the polygon product formula, with its Strang stages frozen at the midpoints of the auxiliary time steps, has depth $T\log^{2+o(1)}(NT/\varepsilon)$ for a fixed number $m$ of terms, fixed $k$ and fixed local bounds, with no ancilla qubits. It does not need geometric locality, and the exponent does not depend on the lattice dimension. The proof bounds nested commutators of local terms. The result is a Claim, and its error scaling is checked numerically on chains of up to 64 sites.

%% file: summaries/legendre-quadratic-reconstruction.tex
Hidden polynomial problems ask for an unknown polynomial $f$ over a finite field from the values $\chi(f(x))$ of a character, here the quadratic character, which says whether $f(x)$ is a square. For a linear $f$ this is the shifted Legendre symbol problem, solved in quantum polynomial time. For quadratic polynomials in $n \ge 2$ variables over $\mathbb F_q$, with nondegenerate quadratic part and homogenization, $O(n^2)$ quantum queries were known to suffice information-theoretically, but without an efficient algorithm; collision search on lines gives time $\tilde O(n^2\sqrt q)$ classically and $\tilde O(n^2 q^{1/3})$ quantumly. This result recovers such an $f$, up to a nonzero square factor, which the oracle cannot see, with $O(n^2+\log(1/\delta))$ superposition queries and time polynomial in $n$, $\log q$ and $\log(1/\delta)$, where $\delta$ bounds the failure probability. The key is an exact two-term formula for the quantum Fourier transform of the character values in even dimension. Status: Claim. The Gauss sums, the Fourier formula for diagonal matrices and the line lemmas are checked in Lean, with a simulation.

%% file: summaries/legendre-quadratic-reconstruction-2.tex
The Legendre symbol of an integer modulo an odd prime $p$ says whether it is a quadratic residue. In the hidden polynomial version of the shifted Legendre symbol problem, an oracle returns $\left(\frac{f(x)}{p}\right)$ for an unknown polynomial $f$ over $\mathbb F_p$, and the task is to find $f$. For quadratics, $O(1)$ quantum queries suffice information-theoretically, but no efficient algorithm was known: a quantum method with classical queries takes time about $p$, and collision search takes $\tilde O(\sqrt p)$ classically and $\tilde O(p^{1/3})$ quantumly. This result reconstructs every monic squarefree quadratic over $\mathbb F_p$ from a superposition oracle with time and queries $2^{O(\sqrt{\log p})}$, by a reduction to the dihedral hidden subgroup problem and its subexponential sieve algorithm. A by-product: when $f = h - D$ with $h$ known and only the constant term $D$ hidden, one query and polynomial time recover $D$, for any finite field and any nontrivial multiplicative character. Status: Claim. The amplitude identity, the success probability per branch, the hidden shift identity and an injectivity union bound are checked in Lean, with a simulation.

%% file: summaries/multidimensional-factoring-log-factor.tex
The multidimensional quantum factoring algorithm computes products of powers of $d = \lceil\sqrt{\log N}\rceil$
small primes modulo $N$ and calls a smaller circuit $O(\sqrt n)$ times, instead of running one large circuit
as the standard quantum factoring algorithm does; its classical post-processing needs a lattice with a short
basis. Without conjectures this was proved for random primes of $O(d \log d)$ bits, which gives
$O(n^{3/2}\log^3 n)$ gates for factoring and discrete logarithms modulo $N \le 2^n$, with $O(n\log^2 n)$
qubits. That the generalized Riemann hypothesis for character L-functions would save a logarithmic factor had
been noted. This result gives the proof: if no such L-function has a zero with real part above $1/2$, random
primes up to $e^{21d}$, of $O(d)$ bits, suffice, and the algorithm uses $O(n^{3/2}\log^2 n)$ gates and
$O(n\log^2 n)$ qubits. A Lean proof of this hypothesis is given in other work. The argument is a second-moment
bound on character sums over the random primes, and all other steps stay as they are. The result is a Claim
under this hypothesis, with its inequalities checked by script.

%% file: summaries/deterministic-small-bases.tex
Primality can be decided in deterministic polynomial time, and the best unconditional deterministic bound is
$\tilde O(\log^6 n)$ bit operations. The strong probable prime test with a base $a$ checks a short chain of
powers of $a$ modulo $n$. Under the generalized Riemann
hypothesis for character L-functions, every proper subgroup of $(\mathbb Z/n\mathbb Z)^\times$ misses some
positive integer $a \le B(n) = O(\log^2 n)$, and a Lean proof of that hypothesis is given in other work. This
result draws three consequences, implied by this known bound. The strong probable prime test with all bases
$a \le B(n)$ decides primality deterministically in $\tilde O(\log^4 n)$ bit operations. Given a multiple of
the exponent of $(\mathbb Z/N\mathbb Z)^\times$, such as $\varphi(N)$, some base $a \le B(N)$ splits an odd
$N$ that is not a prime power by one gcd. The least $r$-th power nonresidue modulo a prime $p$ is at most
$B(p)$. The algebraic reduction is machine-checked in Lean
with the bound on small non-members as a stated hypothesis; the costs are a Claim.

%% file: summaries/exponential-congruences.tex
The task is to solve $a f^x + b g^y = c$ in integers $x, y$ over a finite field $\mathbb{F}_q$, where $f$ and $g$ have multiplicative orders $s \geq t$. Exponential congruences of this kind come from number theory and serve as a test case for quantum speedups on algebraic problems. In the regime $st \geq C q^{3/2} \log q$, the best deterministic algorithm, a baby-step giant-step method, runs in $\min\{(st)^{1/2}, q^{3/4}\}(\log q)^{O(1)}$ time, and a quantum algorithm in $q^{1/2}(st)^{-1/4}(\log q)^{O(1)}$, a sixth-power gap at $s, t \approx q^{3/4}$. It has also been noted that probabilistic algorithms do not seem to help in general. This result gives a Las Vegas classical algorithm: draw $y$ at random until $a^{-1}(c - b g^y)$ lies in the group generated by $f$, then take one discrete logarithm. With a subexponential discrete logarithm algorithm such as index calculus, it runs in $(q/s)\, q^{o(1)}$ expected time, so the gap in the large-order regime shrinks to quadratic, $q^{1/4+o(1)}$ against $q^{1/8}$. The result is a Claim, checked by script on prime fields.

%% file: summaries/quantum-hsp-unitriangular.tex
The hidden subgroup problem (HSP) asks for a subgroup $H$ of a group $G$, given a function that is constant exactly on the cosets of $H$. It covers factoring for abelian groups; for nonabelian groups efficient algorithms exist only in special cases. The group $U_4(\mathbb F_p)$ of upper unitriangular $4\times 4$ matrices over $\mathbb F_p$ has order $p^6$ and nilpotency class 3. Its HSP was solved efficiently only for bounded $p$. For large $p$, a reduction to two hard cases with quantum collision finding gives time $\tilde O(p^{5/3})$ with quantum random access memory. This result solves the HSP over $U_4(\mathbb F_p)$, for primes $p \ge 5$, in time $\tilde O(\sqrt p)$ without quantum random access memory. Amplitude amplification searches over the direction of the image of $H$ in the quotient $U_4/K \cong \mathbb F_p^2$, and for each direction a diagonal automorphism leads to a known algorithm for the semidirect product $\mathbb F_p^4 \rtimes \mathbb Z_p$. Status: Claim. Two lemmas are checked in Lean, and the group-theoretic steps by brute force for $p = 5$ and $p = 7$.

%% file: summaries/amplitude-estimation-constants.tex
Amplitude estimation is the quantum subroutine behind quadratic speedups for Monte Carlo estimation. Given a
circuit that prepares a state with amplitude $\sqrt{a}$ on a good subspace, it outputs $\hat a$ with
$|\hat a-a|\le\varepsilon$ with probability at least $1-\alpha$, at a cost counted in applications of the Grover
operator. Versions without quantum phase estimation need $O(1/\varepsilon)$ applications up to logarithmic
factors and suit current hardware, so the constant in front of $1/\varepsilon$ sets their practical cost. The
proved worst-case bounds were $(85.6+55.7\ln(1/\alpha))/\varepsilon$ and
$(50/\varepsilon)\ln((2/\alpha)\log_2(\pi/(4\varepsilon)))$, for example $252/\varepsilon$ at $\alpha=0.05$,
and $77/\varepsilon$ to $88/\varepsilon$ for $\alpha=0.05$ only. A version with exact Clopper-Pearson
confidence intervals uses at most $14/\varepsilon$ to $67.4/\varepsilon$ Grover applications in the worst case,
for $\varepsilon\in\{10^{-2},10^{-3},10^{-4}\}$ and $\alpha$ from 0.1 to $10^{-6}$, which is 4.5 to 15 times
fewer; at $\varepsilon=10^{-3}$ and $\alpha=0.05$ it needs $18.4/\varepsilon$. These bounds are numerical
certificates computed in double precision with safety margins, and simulations agree with them.

%% file: summaries/monte-carlo-pricing-break-even.tex
Amplitude estimation prices a financial derivative with a number of circuit calls that grows as
$1/\varepsilon$ in the target error $\varepsilon$, against $1/\varepsilon^2$ samples for plain Monte Carlo, so
whether a fault-tolerant quantum computer pays off depends on its logical clock rate. A resource study for a
basket autocallable on three underlyings with 20 dates and a knock-in put placed the threshold at a logical
T-gate rate of about 10 MHz, against a classical run of 5 to 10 s. Randomized quasi-Monte Carlo (RQMC) is the
standard classical competitor for such pricing integrals. With the quantum T-depth of that study and RQMC
timed on one CPU core at matched accuracy, the break-even logical T rate is about 6 GHz at normalized error $2
\cdot 10^{-3}$ and about 1 GHz at $10^{-4}$. The measured RQMC error exponents on discontinuous payoffs are
0.54 to 0.64, above the exponent $1/2$ of plain Monte Carlo, so the break-even rate falls only slowly as the
target error shrinks. The results are numerical.

%% file: summaries/quantum-mean-estimation-constants.tex
Quantum mean estimation computes the mean of a random variable that is given by its code, a circuit that
prepares the distribution and can also be run backwards. If the variance is at most $\sigma^2$, quantum
algorithms built on amplitude estimation reach additive error $\varepsilon$ with confidence $1-\delta$ using
$O((\sigma/\varepsilon)\log(1/\delta))$ calls to the code, a quadratic speedup over the
$\Theta((\sigma/\varepsilon)^2\log(1/\delta))$ samples of classical Monte Carlo estimation. The constant in
front of $\sigma/\varepsilon$ was not stated, yet it decides from which accuracy on the quantum method needs
fewer calls. This result gives an algorithm and certifies its worst-case number of calls, over every
distribution with variance at most $\sigma^2$, every mean and every sequence of measurement outcomes. For
$\delta=0.05$ the count is $3053\,\sigma/\varepsilon$ at $\sigma/\varepsilon=10$ and
$7374\,\sigma/\varepsilon$ at $\sigma/\varepsilon=1000$, and a table covers $\sigma/\varepsilon$ from 10 to
1000 for $\delta=0.05$ and $\delta=0.01$. The certificate is numerical, computed in double precision with
safety margins.

%% file: summaries/cva-closed-form-baseline.tex
Credit valuation adjustment (CVA) is the price correction for the risk that a trading counterparty defaults,
and it is a standard target for quantum amplitude estimation in finance, which offers a quadratic speedup over
Monte Carlo simulation. A fault-tolerant runtime estimate for one such algorithm uses a single European call
option on geometric Brownian motion with four exposure dates and places the break-even against classical Monte
Carlo at a relative error of 0.0067\%, with a Monte Carlo reference value of $5.599 \cdot 10^{-5}$. For this
instance the expected exposures have a closed form, so the CVA is a sum of four Black-type option terms, exact
at any accuracy for the cost of a few evaluations of the normal distribution function. With flat interest-rate
and hazard-rate inputs, the closed form gives $5.536 \cdot 10^{-5}$, and a Monte Carlo check agrees with it.
Netting sets with path-dependent trades or many risk factors have no such closed form, and there sampling
remains the classical baseline. The results are numerical.

%% file: summaries/bernoulli-counting.tex
Quantum counting estimates how many items of a list are marked, quadratically faster than classical sampling.
Here each item is a coin with unknown bias, either at least $1/2+\Delta$ (positive) or at most $1/2-\Delta$
(negative), and a quantum oracle, a Bernoulli oracle, prepares a superposition of the outcomes of a chosen
coin. The task is to estimate the fraction $\rho$ of positive coins to within $\pm\varepsilon$. The known
algorithm uses $\tilde O(\sqrt\rho/(\Delta\varepsilon)+1/(\Delta\sqrt\varepsilon))\cdot\log(1/\delta)$ queries
against a lower bound of $\Omega(\sqrt\rho/(\Delta\varepsilon))$, and whether the logarithmic factor can be
removed was posed as a question. This result gives the query complexity
$\Theta(\sqrt{\rho^*}/(\Delta\varepsilon)+1/(\Delta\sqrt\varepsilon))$ at success probability $2/3$, with
$\rho^*=\min(\rho,1-\rho)$, tight for every $\rho$. The upper bound comes from a log-free composition of
bounded-error quantum algorithms and a geometric refinement of the estimate. The error bounds and the cost of
the refinement are proved in Lean; the composition and the lower bound are a claim.

%% file: summaries/damped-oscillator-networks.tex
A network of $2^n$ coupled classical masses and springs can be simulated by a quantum algorithm in time polynomial in $n$, an exponential speedup over classical algorithms, and estimating a kinetic energy in such a network is BQP-complete. This hardness was known without damping, and for damping whose rate $\gamma$ times the simulated time $t$ is at most an inverse polynomial. This result studies uniform, mass-proportional (Rayleigh) damping, $M\ddot x + 2\gamma M \dot x + Kx = 0$. Adding a wall of stiffness $\gamma^2 m_j$ at every mass turns the undamped solution exactly into the damped one, multiplied by $e^{-\gamma t}$. This reduction carries the BQP-hardness of kinetic energies over to damping with $\gamma t = \Theta(\log n)$ on gapped or walled instances. In the other direction, in every network the kinetic energy at time $t$ is at most $4E_0/(\gamma t)$, where $E_0$ is the initial energy, so strong damping removes the quantity whose estimation is hard. Status: Claim. The reduction identity and the scalar mode bounds are checked in Lean, with a numerical simulation on glued trees.

%% file: summaries/sample-based-linear-systems.tex
In a sample-based quantum algorithm the matrix is given not as a circuit or a block encoding but as copies of
an unknown density matrix $\sigma$. The quantum linear system problem then asks to prepare the solution state
$\sigma^{-1}|b\rangle$ for a known $|b\rangle$ to infidelity $\delta$, where the eigenvalues of $\sigma$ lie
in $[\lambda_{\min},\lambda_{\max}]$ and $\kappa=\lambda_{\max}/\lambda_{\min}$. To our knowledge no lower bound on
the number of copies was stated. This result shows that every protocol needs
$n\ge0.0154/(\lambda_{\min}\delta)$ copies in every dimension, for $\kappa\ge3$ and $\delta\le0.0075$, and
$n\ge0.0102\,\lambda_{\max}/(\lambda_{\min}^2\delta)$ when the class admits a block of dimension above
$\kappa$. A deterministic protocol, tomography followed by weak one-copy exchange steps, needs only
$6\lceil0.85/(\lambda_{\min}\delta)\rceil$ copies for qubits when $\delta\le6.98\cdot10^{-4}\lambda_{\min}^2$,
so the qubit copy complexity is $\Theta(1/(\lambda_{\min}\delta))$ there. In fixed dimension $d$ it reaches
$\delta\le6(d-1)/(\lambda_{\min}n)$ for $n\ge8000d^5/\lambda_{\min}^3$, and for qubits with
$\lambda_{\min}\le0.1$ every protocol needs $n\ge(0.107/\lambda_{\min}^2)\ln(1/(11.66\delta))$ copies, while a
collective protocol needs only $80/(\lambda_{\min}\delta)+145\ln(1/\delta)/\lambda_{\min}^2$; so the qubit copy
complexity is $\Theta(1/(\lambda_{\min}\delta)+\ln(1/\delta)/\lambda_{\min}^2)$ for $\delta\le0.0075$. The results are a
claim, with exact simulations and exact-fraction checks.

%% file: summaries/grover-search-constants.tex
Grover search finds one of $t$ marked items among $N$ with about $\sqrt{N/t}$ oracle queries. When $t$ is
unknown it runs in rounds of varying length, each followed by a classical check of the measured item. This
version underlies quantum minimum finding and Grover adaptive search for binary optimization, so its constant
enters every resource estimate built on it. The proved expected cost was $\tfrac94\sqrt{N/t}$ as $t/N\to0$ and
$3.07\sqrt{N/t}$ for $t<N/4$, with about $1.32\sqrt{N/t}$ known numerically, and the cost of minimum finding was
about $4.19\sqrt N$. A schedule of iteration counts with a random geometric offset needs, checks included, at
most $1.1341\sqrt{N/t}$ expected queries as $t/N\to0$ and at most $1.1676\sqrt{N/t}$ for every $t\le N/4$.
Inside quantum minimum finding it finds the minimum of $N$ distinct values with at most $2.1094\sqrt N$
expected queries as $N\to\infty$. The bounds are numerical certificates in double precision with safety
margins, valid for every $N$ and $t$, and simulations agree with them.

%% file: summaries/expectiminimax-lower-bound.tex
An expectiminimax tree models games with chance moves, such as backgammon: layers of chance nodes, which average their children, alternate with layers of maximum or minimum nodes, and the leaves carry values in $[0,1]$. Here the tree has depth $D = 2m$ and fan-in $\mathrm{deg}$, and a quantum algorithm must estimate the root value to root mean square error $\varepsilon$ with leaf queries. A known quantum algorithm uses $O(K^D \mathrm{deg}^{m/2}\varepsilon^{-1}D^{4D}\log^{4D}(\mathrm{deg}/\varepsilon))$ queries, while the known lower bounds were $\Omega(\max\{\mathrm{deg}^{m/2},1/\varepsilon\})$ and a product bound for $a \le m-1$, where $a = \lceil\log_{\mathrm{deg}}(1/(4\varepsilon))\rceil$. This result proves $\Omega(\mathrm{deg}^{m/2}/(2^a\varepsilon))$ for every $m \ge 1$ and $\mathrm{deg}^{-m}/4 \le \varepsilon \le 1/8$, so $\Omega(\mathrm{deg}^{m/2}/\varepsilon)$ for $1/(4\,\mathrm{deg}) \le \varepsilon \le 1/8$. It is new for $a = m$, larger than the earlier product bound for $\mathrm{deg} > 4$, and for constant depth tight up to polylogarithmic factors. The hard trees have Boolean leaves and an exact-weight promise at the chance nodes, and the adversary method with composition for partial functions gives the bound. The result is a Claim; Lemma 1 and the parameter arithmetic are machine-checked in Lean.

%% file: summaries/branch-and-bound-break-even.tex
Branch and bound is the main exact method for integer programming: it explores a tree of subproblems and
prunes branches by bounds. Quantum tree search based on backtracking quantum walks explores such a tree in
roughly the square root of its size, but each step runs on an error-corrected machine with slow logical gates.
Earlier estimates found that quadratic speedups need at least hours of runtime to pay off at about 170~$\mu$s
per Toffoli gate, but no break-even had been computed on solver trees measured on real instances. On 17
instances of the QOBLIB benchmark library, from market split, independent set, network design and topology
design, the branch-and-bound trees of SCIP give break-even logical clock rates from $7.1 \cdot 10^7$ to $1.6
\cdot 10^{11}$ Hz against the faster of SCIP and CP-SAT on one laptop core. Even the lowest of them lies more
than four orders of magnitude above the rate of one Toffoli factory. The results are numerical and use a
lower-bound cost model for the quantum search.

%% file: summaries/quantum-associative-retrieval-cost.tex
Associative memory retrieval returns, for an $n$-bit query, the stored pattern at the least Hamming distance among $p$ stored patterns. A quantum algorithm for this task rotates a superposition of the patterns $b$ times by distance-dependent angles and then applies amplitude amplification. It was stated to have an exponential complexity advantage over the classical brute-force cost $O(pn)$ for $p=n^k$ patterns, counting sequential steps with the pattern-dependent hardware built in advance. From the cost formulas of that analysis, this result shows that success probability $1-\eta$ needs at least $nb\sqrt{(1-\eta)p}$ sequential steps, so the gain over $O(pn)$ is at most $\sqrt{p/(1-\eta)}/b$, a polynomial factor for $p=n^k$. Under the same convention, a static classical circuit of size $O(pn)$ finds the nearest pattern with certainty in depth $O(\log n\cdot\log p)$. In the circuit model each reflection about the memory state costs $O(np)$ gates, so the total gate count exceeds $O(pn)$. This points to a possible gap in the stated exponential advantage. The result is a Claim; the cost formulas and the classical circuit are checked by script.

%% file: summaries/short-path-independent-sets.tex
For the maximum independent set problem, the generalized short-path algorithm is a quantum search method with
runtime $O^*(T^{1/2-c})$, where $T$ is the expected number of samples that classical Markov chain search at
fugacity $\lambda$ needs to hit a maximum independent set, and $c>0$ is the gain over a quadratic speedup. On
random $d$-regular graphs of high degree it was stated to give a super-quadratic speedup over all known
algorithms. This result compares it with a plain classical algorithm, listing all maximal independent sets
with polynomial delay. With high probability the listing takes time $e^{\psi(d)n}$, for example $1.0167^n$ at
$d=1000$, and the constant of the runtime theorem satisfies $c<0.049$ on every graph. Numerically, the listing
runs within the square of the short-path bound for every $d$ in $[76,449]$ and for sampled $d$ up to $10^7$,
and for every large $d$ assuming the asymptotic independence ratio. On every graph, Markov chain search at
fugacity at most 1 needs at least $i(G)/|X^*|$ samples, the number of independent sets over the number of
maximum ones; this bound is proved in Lean.

%% file: summaries/short-path-group-relaxation.tex
The group relaxation of an integer linear program drops the sign constraints on the basic variables of an optimal linear-programming basis, which leaves a linear cost on a coset of a finite abelian group $K$. A generalized short-path algorithm, a quantum algorithm that aims to beat the quadratic speedup of Markov chain search, was applied to this coset with a random walk on $K$, with runtime $O^*((|K|/|K^*|)^{1/2-\alpha})$, where $K^*$ is the set of optima and $\alpha$ is the gain. For an expander walk built from random group elements, the gain was stated to be a constant. This result bounds the gain on every instance and for every group walk: $\alpha<\frac18(1-\eta)\frac{\delta}{1-p_0}\frac{M}{\Gamma_S L}$, where $L=\ln(|K|/|K^*|)$, $\delta$ is the spectral gap of the walk, and $M$ and $\Gamma_S$ measure the cost above the optimum. For the expander walk, $\alpha\le\frac14(1+o(1))M/(\Gamma L)=O(1/n)$ when $M/\Gamma=O(1)$, which hints at a possible gap in the proof of the constant gain. The core of the general bound is proved in Lean; the rest is a Claim, with exact checks on small instances.

%% file: summaries/zero-error-search-constant.tex
Grover search finds a marked item among $N$ with about $(\pi/4)\sqrt N$ oracle queries but may fail. A
zero-error algorithm must halt with probability 1 and output a marked item with certainty, and its cost is the
expected number of oracle rounds. For $k$ marked items, $k$ known, and at most $m$ parallel queries per round,
algorithms with $(1/2+1/\pi)(\pi/4)\sqrt{N/(mk)}$ expected rounds as $N\to\infty$ were known for $m=1$ and for
$m,k$ powers of two up to 1024, while the best lower bound constant was $1/2$ for $m=k=1$. The result is a lower
bound: for one marked item, every zero-error algorithm needs at least $(\pi/4+1/2-\theta)/(2\theta_m)$ expected
rounds, where $\sin\theta=1/\sqrt N$ and $\sin\theta_m=\sqrt{m/N}$. A parity encoding of the $m$ registers
reaches $(1/2+1/\pi)(\pi/4)\sqrt{N/(mk)}$, so the optimal constant is exactly $1/2+1/\pi\approx0.818$ for every
$m$ and $k$. Exact optima for $m=k=1$ are computed up to $N=4096$. The result is a claim with a written proof;
two lemmas and the potential bound of the lower-bound argument are proved in Lean.

%% file: summaries/quantum-pigeonhole-equal-sums.tex
Given $n$ positive integers whose sum is below $2^n - 1$, the pigeonhole principle guarantees two different subsets with the same sum, since there are $2^n$ subsets but fewer possible sums. Finding such a pair is Pigeonhole Equal Subset Sum, a natural problem in the total search class PPP, where a solution always exists but may be hard to find. The best classical algorithm runs in $O^*(2^{n/3})$ time in the worst case. With quantum random access to quantum memory, a quantum algorithm runs in $O^*(2^{2n/5})$, and $O^*(2^{2n/7})$ follows from combining the classical and quantum methods. This result gives a quantum algorithm in $O^*(2^{3n/11})$, which is $O(2^{0.2728n})$, in the same memory model. It reduces the input to a smaller instance with many collisions, sorts subsets into bins by their sums modulo a random prime, applies variable-time amplitude amplification over more bins than there are frequent sums, and runs a quantum walk for collision finding inside each bin. The result is a Claim; the exponents and the counting bounds are checked by script.

%% file: summaries/zero-error-search-constant-2.tex
In zero-error quantum search the algorithm must halt with probability 1 and be certain of its output, and the
cost is the expected number of oracle queries. When all $k$ marked items among $N$ must be found, the natural
strategy finds them one after the other, and verified circuits reach about $0.82\,(\pi/4)\sqrt N\,H_k$
queries, with $H_k=\sum_{r\le k}r^{-1/2}$; the known lower bounds are of order $\sqrt{Nk}$. For $k=2$ and
$k=3$ with one query per round, the optimum over all zero-error algorithms is bounded from both sides by exact
rational certificates from semidefinite programming. In units of $(\pi/4)\sqrt N\,H_2$, the optimum for $k=2$
lies between 0.7555 and 0.7557 at $N=256$ and between 0.7580 and 0.7585 at $N=1024$. In units of
$(\pi/4)\sqrt N\,H_3$, the optimum for $k=3$ lies between 0.7284 and 0.7290 at $N=256$. These values are below
every strategy that finds the items one after the other, so searching for the items jointly saves queries.
The result is a claim backed by exact certificates.

%% file: summaries/graphic-parity-networks.tex
Quantum compilers build circuits of phase gates from CNOT gates. A \emph{parity network} makes every required parity appear on some wire. When the
parities are the edges $x_i \oplus x_j$ of a graph with $n$ vertices and $m$ edges, a network needs at least $m+n-1$
CNOT gates, and graphs that reach this minimum were conjectured to be exactly the graphs with a \emph{perfect
cancellation ordering}. This result gives a counterexample with 7 vertices and 15 edges, the complete bipartite
graph $K_{3,3}$ plus one vertex adjacent to all others, which has a parity network of 21 CNOT gates but no such
ordering; both proved in Lean. The conjecture holds for every graph with at most 6 vertices; gluing
gives counterexamples of each size $n \geq 7$. A parity lemma, proved in Lean, shows that minimum networks use only odd terms besides
edges. Then $K_{3,4}$ plus a universal vertex is a second counterexample, these two are the only ones of this
form with both sides at least 3, and a triangle-free graph reaches the minimum only if it is a tree.

%% file: summaries/so8-universal-circuit.tex
Variational algorithms and circuit compilers need parametrized circuits that reach every unitary of a group with few two-qubit gates. For real orthogonal three-qubit gates, the group SO(8), a brick wall circuit of CZ gates and Y rotations with the minimal counts, 13 CZ gates and 28 angles, was conjectured to be universal, but three of ten random targets could not be compiled with it. This result gives a universal circuit with the same counts and nearest neighbour CZ gates: the earlier bricks taken in pairs. The proof uses triality: in a half-spin representation every such circuit becomes a product of rotations in coordinate planes, and the paired circuit gives a reduced word of the longest permutation, which covers SO(8). The earlier circuit gives a word on a cycle and has an exact fold point, so a conjecture on its critical values does not hold for it; numerically it stays at positive loss on the three hard targets, which the new circuit reaches from the first start. Status: claim, with the half-spin form, the words and the fold checked by script.

%% file: summaries/cx-ring-dynamical-algebra.tex
The dynamical Lie algebra of a parametrized quantum circuit is generated by its trainable directions, and it governs expressivity, parameter counts and the variance of gradients (barren plateaus). For layers that apply $R_Y$ rotations to all $n$ qubits followed by a fixed ring of CX (CNOT) gates, the algebra had been computed as $\mathfrak{so}(2^n)$ up to $n=8$; it was expected to be $\mathfrak{so}(2^n)$ for every $n$, reached after 2 layers, or 4 when 3 divides $n$. This result proves both statements for every $n\ge2$. The algebra is $\mathfrak{so}(2^n)$, of dimension $2^{n-1}(2^n-1)$, reached after exactly 2 layers if 3 does not divide $n$ and exactly 4 if it does. For $3\mid n$ the obstruction is a group of Pauli strings made of $Y$ factors along residue classes modulo 3, and for $n\ge6$ the depth-2 and depth-3 algebras have dimensions $2(4^{n-2}-1)$ and $4^{n-1}-1$. The proof treats Pauli strings as vectors over $\mathbb F_2$ and fills commutation sectors one at a time. It is a written proof, with the algebras computed by script.

%% file: summaries/doped-chain-algebra.tex
The dynamical Lie algebra of a parametrized quantum circuit is the real Lie algebra generated by its gate generators; its dimension and ideal structure govern questions of trainability such as barren plateaus and gradient variance. For the doped chain on $n$ qubits, generated by $X_kX_{k+1}$ and $Y_kY_{k+1}$ on neighbouring qubits and $X_kY_{k+2}$ on next-nearest ones, the dimension $4^{n-1}-2^{n-1}$ had been verified numerically through $n=9$, and a variance cap was stated conditional on two numerical observations: two simple ideals of equal dimension, and no diagonal Pauli string in the algebra. This result proves all three for every $n\ge4$. Phase gates on the odd qubits turn the doped chain into $XY$ and $YX$ interactions on the square of the path, and the algebra is $\mathfrak{so}(2^{n-1})\oplus\mathfrak{so}(2^{n-1})$, one copy per parity sector. This identification also follows from the known classification of such algebras for graphs; the contribution is the reduction, a direct proof that fills the two parity sectors, and the absence of diagonal strings. The result is a written proof.

%% file: summaries/dicke-state-cnot-counts.tex
The symmetric weight-$k$ state $D(n,k)$, or Dicke state, is the uniform superposition of all $n$-qubit basis
states of Hamming weight $k$. Dicke states serve in quantum metrology and as initial states for constrained
optimization, and on current hardware CNOT gates are the main source of error, so the CNOT count of a
preparation circuit matters. The task here is exact state preparation from $|0\dots0\rangle$ with single-qubit
gates and CNOT gates between any two qubits, a problem of quantum circuit synthesis. The best counts known
before were 6 for $D(4,2)$, 16 for $D(5,2)$, 22 for $D(6,2)$ and 25 for $D(6,3)$, and 27 for $D(8,2)$, or 31
on a $2\times4$ grid of qubits where CNOT gates act only between neighbours. This result gives circuits with
5, 9, 14 and 14 CNOT gates for the first four states, each checked exactly by symbolic computation. For
$D(8,2)$ it gives a circuit with 25 CNOT gates that also fits the $2\times4$ grid, with fidelity above
$1-10^{-77}$ by a high-precision certificate.

%% file: summaries/hctr2-superposition-attacks.tex
HCTR2 is a length-preserving tweakable wide-block cipher built from AES and the POLYVAL universal hash, used for disk encryption. CHCTR cascades HCTR2 under two keys and has multi-user security of $2n/3$ bits against classical attackers, for block size $n$, beyond the birthday bound. To our knowledge no quantum attack on it was known. This result works in the Q2 model, where the attacker queries the encryption in superposition. With one fixed tweak and messages of three blocks, Simon's algorithm finds a hidden period built from the hash keys and recovers both POLYVAL keys, as an unordered pair, with about $2n+2$ quantum encryption queries, which is 258 for AES. The keys recovered are the hash keys, not the block cipher keys, but they suffice for universal forgery: the ciphertext of a target plaintext follows from one classical query on a shifted plaintext. The query bound holds in the ideal cipher model. Status: Claim. The shift identities, the key recovery, the collision cases and the sampling identity of Simon's algorithm are checked in Lean, and the identities were tested with full-size AES.

%% file: summaries/hctr2-superposition-attacks-2.tex
HCTR++ and HCTR2-TwKD are recent variants of the wide-block cipher HCTR2, built from AES and a universal hash. Both variants are designed to be secure beyond the birthday bound against classical attackers, and HCTR2-TwKD limits each tweak to $2^{n/3}$ block cipher calls, where $n$ is the block size. To our knowledge no quantum attack on either was known. In the Q2 model, where the attacker queries the cipher in quantum superposition, Simon's algorithm recovers the secret hash keys from a hidden period. For HCTR++, both $2n$-bit hash keys follow from about $4n+4$ queries, half to encryption and half to decryption, with three-block messages. For HCTR2-TwKD under one tweak, about $n+2$ encryption queries suffice, well inside its per-tweak limit. The keys then give universal forgery with one classical query. The query bound holds in the ideal cipher model. Status: Claim, with the shift identities, the key recovery, the collision cases and the sampling identity of Simon's algorithm in Lean, and a test with AES at full block size.

%% file: summaries/eth-corollaries-2.tex
A quantum error-correcting code protects information from noise, and its distance, the smallest weight of a
logical operator, measures how many errors it can correct. For the widely studied CSS codes with sparse checks
(quantum low-density parity-check, or LDPC, codes) computing the distance is NP-hard, and the known exact
algorithms take time exponential in the number $n$ of qubits. This result shows that, on top of a formalized
algorithm for 3-SAT in time $2^{o(n)}$ that was claimed in October 2026, one Turing machine counts the
logical operators of any given weight, in particular of minimum weight, in time $C \cdot 2^{\varepsilon n}$
for every $\varepsilon > 0$. The algorithm is deterministic and exact and also handles degenerate codes. The
statement is proved in Lean as a theorem about Turing machines, so it holds exactly under the claimed 3-SAT
algorithm; the distance alone also follows from a reduction to SAT.

%% file: summaries/frechet-quantum-lower-bound.tex
The discrete Fr\'echet distance measures how similar two sequences of points are, as the shortest leash that lets two walkers traverse them in order, each staying put or stepping forward. A dynamic program computes it for two sequences of $n$ points in time $O(n^2)$, and in fine-grained complexity a classical algorithm in time $O(n^{2-\varepsilon})$ would refute the Orthogonal Vectors hypothesis. For quantum algorithms, nothing faster than quadratic is known, and the conditional lower bound was only $n^{1-o(1)}$, from Orthogonal Vectors. This result raises it to quantum time $n^{1.5-o(1)}$ in dimension polylogarithmic in $n$, conditional on the depth-2 Quantum Strong Exponential Time Hypothesis (QSETH) and on compression obliviousness of grid reachability. The proof reduces from depth-2 circuits so that the free space of the instance equals the truth-table matrix, and then applies a lower bound for reachability in grids. Without any hypothesis, $n^{1.5-o(1)}$ quantum queries are needed in dimension $2n$. The encodings are checked in Lean, and the scaling of the grid construction by scripts.

%% file: summaries/quantum-online-set-disjointness.tex
In online SetDisjointness a family of sets of total size $N$ is preprocessed, and then queries ask whether two given sets intersect. The problem links 3SUM to conditional lower bounds for data structures. With preprocessing time $N^p$ and query time $N^q$, quantum algorithms were known to need $p + 2q \ge 1$ for $p \in [1/2, 1)$, conditional on the quantum 3SUM conjecture. This result proves, in the quantum query model and without any hypothesis, that $p + q \ge 1$ for $p \in [1/2, 1]$ and $q \ge 1/2$ for $p < 1/2$, using the strong direct product theorem for the OR function. When each set is stored in sorted order, an algorithm achieves $p + 3q = 2$, tight for $p \le 1/2$, where Grover search answers each query in time $\tilde O(\sqrt N)$. For unsorted lists, as in the earlier conditional bound, every algorithm needs $q \ge 2(1-p)$, and $q = 2/3$ is exactly the answer for $p \le 2/3$, matched by claw finding. Status: Claim in the query model, with the exponents checked by scripts.

%% file: summaries/qnn-generalization-lower-bounds.tex
Generalization bounds for quantum neural networks (parametrized quantum circuits) control the gap between the training error and the true error of a model learned from $N$ examples. For circuits with $T$ trainable gates acting on at most two qubits each, every gate used at most $M$ times, the known upper bounds are $O(\sqrt{T\log T/N})$ and, with reuse, $O(\sqrt{T\log(MT)/N})$. This result shows that the logarithmic factor cannot be dropped in the worst case over data and architecture. A family of circuits built from controlled phase rotations, with outputs $\cos\langle s,\theta\rangle$ on integer inputs $s$, shatters $m=\Theta(T\log((M+1)T))$ inputs at constant margin for large $T$, which is the largest possible size up to constants. For empirical risk minimization with $N\ge m$ samples and random labels, the expected generalization gap is then $\Omega(\sqrt{T\log((M+1)T)/N})$. The inputs are chosen at random, and the argument uses the Fourier expansion of a triangular bump. The shattering core is checked in Lean, assuming the frequency expansion of the bump; the rest is a written proof supported by simulation.

%% file: summaries/qnn-approximation-rates.tex
A common design of quantum neural networks feeds the input $x$ into fixed encoding gates and learns only the angles of trainable rotations. How many trainable parameters such a variational quantum circuit needs to approximate smooth functions is a basic question of expressivity. For the smoothness ball of order $\beta$ on $[0,1]^d$ and error $\varepsilon$ in sup norm, known constructions used $O(\varepsilon^{-d/\beta})$ parameters, though only outside a small set or in $L^2$, and $O(\varepsilon^{-(d+1)/k})$ for periodic $C^k$ functions, while the known lower bound of $\tilde\Omega(\varepsilon^{-d})$ gates covered only Lipschitz functions ($\beta = 1$). This result shows that the optimal number of trainable parameters is $\Theta(\varepsilon^{-d/\beta})$ up to a factor $\log(1/\varepsilon)$, for every $\beta > 0$ and every fixed encoding, depth and width, provided there are at most $(1/\varepsilon)^{O(1)}$ trainable gates. The lower bound comes from a VC dimension bound that depends only on the parameter and gate counts. Deep ReLU networks need only $\tilde O(\varepsilon^{-d/(2\beta)})$ weights for integer $\beta$. The proof is supported by simulation.

%% file: summaries/stacked-lcu-sampling.tex
Trainable quantum models built from a linear combination of unitaries (LCU) apply, in each of $l$ layers, a weighted sum of $k$ unitaries, and a quantum computer realizes the resulting non-unitary operator $A$ with postselection. In the free-fermion case each unitary is a free-fermion (matchgate) circuit on $n$ qubits, and the training loss is $m=\mathrm{tr}(A\rho_0A^\dagger O)$. Expanding $A$ into all $k^l$ products costs $O(k^{2l}n^3)$ classically, against $O(lkn^2)$ gates for the quantum circuit. This result gives a randomized classical algorithm that samples pairs of paths through the layers and evaluates each overlap by free-fermion simulation. For the observable $Z_1$ it estimates $m$ to additive error $\varepsilon$ with probability $1-\delta$ in time $O(l n^5\log(1/\delta)/\varepsilon^2)$, with no dependence on $k$ at fixed $\varepsilon$, and each gradient entry costs the same. On the random ensemble of initializations used for these models, the second moment of one sample has mean at most $E[p_s]+2^{1-n}$, where $p_s$ is the postselection probability, close to the variance of postselected shots. The proof is written out as a Claim and checked by simulation.

%% file: summaries/fixed-upload-depth.tex
Data re-uploading circuits feed a classical input $x$ into a quantum circuit several times. A tunable upload gate $e^{iwx\sigma_z}$ has a trainable frequency $w$, while a fixed upload circuit may only use the gate $e^{i(\pi/2)x\sigma_z}$, interleaved with trainable single-qubit gates that do not depend on $x$. The number of fixed upload gates needed to approximate a tunable one on $[0,1]$ to error $\varepsilon$ measures the cost of this restriction. The known upper bound was $O((\log1/\varepsilon)^\sigma)$ for every $\sigma>1$, against a lower bound $\Omega(\log(1/\varepsilon))$ for $w\notin(\pi/2)\mathbb{Z}$. This result gives a circuit of depth $D\le(2/\pi)|w|+(32/\pi)\ln(1/\varepsilon)+17$, built from a smoothed window, and shows $D\ge(2/\pi)|w|(1-O(\varepsilon))-O(1)$, so the coefficient $2/\pi$ of $|w|$ is optimal as $\varepsilon\to0$. For fixed $w$ outside $(\pi/2)\mathbb{Z}$ the depth is therefore $\Theta(\log(1/\varepsilon))$, and the same gate count carries over to whole multi-layer circuits. The result is a written proof, checked by script.

%% file: summaries/hybrid-qnn-generalization.tex
Hybrid quantum-classical models feed the output of a parametrized quantum circuit into a classical neural network. Their generalization gap is usually bounded through covering numbers, and such bounds tend to grow with the size of both parts. This result treats models whose classical head reads one quantum expectation value, after a circuit with $T$ trainable gates, each used at most $M$ times, on any fixed data encoding. A known bound for heads that read $k$ expectations through layers of norm at most $\alpha$ has the form $\tilde O((\alpha^k/\sqrt{N})(k^{3/2}\sqrt{mn} + \sqrt{T\log T}))$, with layer widths $m$ and $n$. For a head of slope at most $\Lambda$ and absolute value at most $B$, reading an observable of norm at most $\beta$, the random-sign (Rademacher) complexity is shown to be $O((B + \sqrt{\Lambda\beta B} + B\sqrt{T\log(e+MT)})/\sqrt{N})$ for $N$ samples. The bound has no factor for the width or depth of the head beyond its slope bound, and each of its terms is needed for worst-case data.

%% file: summaries/hybrid-memory-tradeoff.tex
Hybrid sequence models keep part of their memory in qubits and part in classical latent coordinates. A benchmark for their memory is the $(\ell,n,k)$-hypergraph translation task, built from stabilizer measurements and phases on all $N=\binom nk$ hyperedges with $k$ vertices. At the two ends, a quantum recurrent model on $n$ qubits samples the task exactly, while classical latent models that meet certain regularity assumptions need latent dimension $c\ge N-1$. This result covers the range in between. A hybrid model with $q$ qubits, $k\le q\le n$, and $c=N-\binom qk+2n$ classical coordinates samples the output distribution exactly, for every input. In the other direction, hybrid models that meet the regularity assumptions of the classical bound, with full-rank quantum states, need $c\ge N-4^q$. So in that class $q$ qubits save at most $4^q$ classical coordinates, while the construction saves $\binom qk$ minus the $2n$ coordinates for stored outputs. The two bounds concern different model classes, since the construction uses pure states and some discrete coordinates. The result is a Claim, checked by script.

%% file: summaries/few-copy-gradient-lower-bound.tex
Training a quantum neural network on quantum data needs the gradient in all $M$ parameters, and each estimate consumes copies of the unknown input state. One function value needs $O(1/\varepsilon^2)$ copies, and an open question asks whether gradients can be had at a cost close to that, as backpropagation gives classically, using joint measurements on several copies. No lower bound was known for protocols that measure $c$ copies jointly. This result gives a network with $M = 4^n - 1$ parameters on which every $c$-copy protocol needs $\Omega(\min\{\sqrt{M}/(c\varepsilon^2), e^{-3c\varepsilon}/(c^3\varepsilon^4)\})$ copies to estimate all gradients at $\theta = 0$ to $\pm\varepsilon \le 2/3$, with an extra factor $2^{n-k}$ in the second term when only $k$ qubits of quantum memory are kept. The gradients at this network are the expectation values of all Pauli strings, so the bound follows from known lower bounds for shadow tomography; it is tight up to a factor $\log M$ for $c = 2$. As a consequence, gradients at $\mathrm{polylog}(M)$ times the cost of one function value need joint measurements on $\tilde\Omega(\min\{\sqrt{M}, \varepsilon^{-2/3}\})$ copies. The status is a claim, checked by script.

%% file: summaries/small-angle-patch-hardness.tex
A recurring question for variational quantum algorithms is whether regions with large gradients, free of barren plateaus, can also be hard to simulate classically. This result studies the hardware-efficient ansatz with $Y$ and $Z$ rotation layers and a ring of CZ gates, with $D$ parameters and cost $\langle Z_0\rangle$, on the patch of width $D^{-r}$ around its stabilizer point. For $r\ge1$ the cost was known to be classically computable in polynomial time at every point of the patch. Here, for every rational $r<1$, evaluating the cost on the patch to within $\pm1/3$ is shown to be PromiseBQP-hard: any circuit of H, T and neighbouring CZ gates is encoded by many small rotations that add up. So $r=1$ is a sharp transition in the worst case. The patch also contains boxes of width $0.01/D$ on which, at every point, at least $(\pi/4)D^r$ partial derivatives have absolute value at least 1, while even the sign of the cost is PromiseBQP-hard. This concerns worst-case points, not random initialization. The proof is written out and checked by script.

%% file: summaries/rff-dequantization-hybrid-encoders.tex
Parametrized quantum circuits with a fixed data encoding compute trigonometric sums of their input, and random Fourier features (frequencies sampled from a distribution $p$ on those of the encoding) give a classical ridge regression that competes with every such circuit. This dequantization guarantee needs a lower bound on the operator norm of the kernel integral operator, which had been computed for inputs uniform on the torus with integer frequencies. A hybrid model puts a classical encoder, such as a neural network, in front of the circuit, so the circuit sees a non-uniform input law. This result shows that the operator norm is at least the largest frequency probability $\max_\omega p(\omega)$ for every input law, and that mixing in the zero frequency makes it at least $1/2$ at the cost of a factor $\sqrt2$ in the kernel norm. So the input law enters the guarantee only through the RKHS norm of the risk minimizer, and the guarantee covers hybrids with any fixed encoder, or a finite set of encoders chosen by validation. The result is a written proof, checked by script.

%% file: summaries/noisy-qnn-shot-cost.tex
Depolarizing noise shrinks the output of a quantum neural network towards a constant: the noisy output is $\alpha f + (1-\alpha)c_0$ for a fidelity factor $\alpha$. A known error-mitigation step for a specific network with $m$ blocks inverts this affine map and recovers the ideal output exactly in expectation. With finitely many measurement shots, the division by $\alpha$ also scales up the statistical error. This result counts the shots needed, for methods that see only the shot record. With the computational-basis readout, $\Theta(R^2/(\alpha^2\varepsilon^2))$ shots per input are necessary and sufficient for accuracy $\varepsilon$ and output range $R$, in the worst case over an explicit pair of parameter settings. Any measurement on the copies, including joint ones, still needs $\Omega((\alpha + 2/D)R^2/(\alpha^2\varepsilon^2))$ shots, with $D = 2^q$ for $q$ qubits. Under the gate-count noise model used for this network, $\alpha = e^{-\Theta(m\log m)}$, so approximating a target with $L^1[\hat f] = B$ to accuracy $\varepsilon$ along this route takes $\exp(O(B^2\log(B/\varepsilon)/\varepsilon^2))$ shots, and with $N$ shots the guaranteed error decreases only like $(\ln N)^{-1/2}$. The bounds are checked by simulation.

%% file: summaries/qbm-learning-coordinate-descent.tex
A quantum Boltzmann machine (QBM) without hidden units models data by a thermal state $\rho_\theta=e^{H_\theta}/Z(\theta)$ with $H_\theta=\sum_{i=1}^m\theta_iH_i$ and $\|H_i\|\le1$. Training asks for parameters such that all $m$ model expectations $\langle H_i\rangle$ lie within $\varepsilon$ of those of the target. The known stochastic gradient guarantee on the relative entropy grows with $m^2$, and the multiplicative weights method for learning a state from its expectations needs $O(n/\varepsilon^2)$ steps from the maximally mixed start. This result writes that method as greedy coordinate descent on the relative entropy with a fixed step. It stops after at most $18\delta_0/\varepsilon^2$ steps, with no dependence on $m$ and no strong convexity, where $\delta_0\le n\ln2$ is the initial relative entropy gap. For $k$-local Pauli string terms the total is $O(3^k(1+\delta_0/\varepsilon^2)\log(mn/(\varepsilon\lambda))/\varepsilon^2)$ thermal states, with failure probability $\lambda$. This is a factor $\Theta(m^2)$ below the stochastic gradient bound for every choice of its precisions, and the guarantee holds for the output itself. The result is a Claim, checked by script.

%% file: summaries/reuploader-capacity-tightness.tex
Data reuploading circuits, a common model in quantum machine learning, encode an input $x$ several times between trainable gates. A single-qubit reuploader with $R$ uploads $e^{-ixZ}$, trainable SU(2) blocks and an observable of norm at most $B$ outputs a trigonometric polynomial whose frequency set $K_R$ has $2R + 1$ elements. Generalization bounds for such models rest on their empirical random-sign complexity (Rademacher complexity), and a known spectral bound gives at most $B\sqrt{|K_R|/n}$ on $n$ points, stated as an upper bound only. This result shows that the bound is tight up to a factor $2$ for every $R$, as a bound over all point sets: on $R + 1$ equispaced points, each repeated $n/(R+1)$ times, the complexity is at least $B\sqrt{(R+1)/(2n)} \ge \frac12 B\sqrt{|K_R|/n}$. The key step is that these models realize every real trigonometric polynomial of degree $R$ with sup norm at most $B$, a fact known from quantum signal processing; kernel interpolation with the Fej\'er kernel then reaches every sign pattern on the points. The status is a claim, checked by script.

%% file: summaries/pqc-fold-traps.tex
Compiling a target unitary with a parametrized quantum circuit means minimizing a loss over rotation angles, and overparametrization (a derivative of full rank almost everywhere) is associated with the absence of spurious local minima. Consider circuits of stabilizer gates and $d=\dim SU(D)$ single-qubit rotations, and a fold point, where the derivative matrix loses rank by one. A known two-qubit fold gives a counterexample to a conjecture that the critical values of such circuits form a set of dimension at most $d-2$. At every such fold point, the loss for targets moved by a small $\varepsilon$ to the side that nearby parameters miss have a strict local minimum within $O(\varepsilon^3)$ of the fold, with loss $\varepsilon^2/8+O(\varepsilon^4)$; it is spurious when the fold value also has a regular preimage. The known fold, checked exactly over $\mathbb Q(\sqrt2)$, has such minima for $\varepsilon=10^{-2}$ to $10^{-4}$, so rank saturation does not exclude spurious minima. The SU(8) brick wall circuit proposed for universality also has a fold point, certified in interval arithmetic, so the conjecture does not hold for it either.

%% file: summaries/pauli-path-worst-case-threshold.tex
Pauli path methods estimate expectation values of noisy quantum circuits classically, by expanding the observable in Pauli strings and keeping only the paths of low weight, which noise damps. Under depolarizing noise of rate $p$, known worst-case circuits, one layer of three-qubit majority gates, make plain truncation fail for $p<1-\sqrt{2/3}\approx0.1835$. This result finds the exact threshold on these circuits, $p^*=1-\sqrt{(\sqrt{17}-3)/2}\approx0.2506$. With $\hat G(z)=1.5z^2+0.5z^4$ and $\rho$ defined by $\hat G((1-p)/\rho)=1$, below $p^*$ the worst error at every prescribed cutoff $\ell$ is at least $\rho^\ell/\mathrm{poly}(\ell)$ with $\rho>1$, already for one product observable and one idle qubit; above $p^*$ every error is at most $\rho^\ell$ with $\rho<1$. For majority gates on $k$ qubits with $k>2(1-p)^{-4}$, the error grows exponentially for every $p<1$, so on this family of circuits no noise rate below 1 rescues plain truncation in the worst case. The result is a written proof, checked by script.

%% file: summaries/pqc-log-parameters.tex
Training a parametrized quantum circuit means finding the global minimum of the expectation value of an observable over its parameters. With $M$ independent parameters on $N$ qubits, this is tractable for constant $M$ and NP-hard when $M$ grows linearly in $N$; the case $M = O(\log N)$ was left open. This result settles that case for algorithms that use the device only by running the circuit and measuring, as the known algorithm for constant $M$ does. A grid search decides the gap version of the optimization problem in quantum time $N^{O(M)}$. Conversely, a reduction from $k$-Clique produces instances with $M = k \le \log_2 N$ parameters and gap $1/\binom{k}{2}$, and under the exponential time hypothesis (ETH) no such algorithm runs in time $N^{o(M)}$ on them. So the complexity is $N^{\Theta(M)}$: quasi-polynomial at $M = \Theta(\log N)$, not polynomial under ETH, and not NP-hard unless NP has quasi-polynomial quantum algorithms. The hard instances are classically simulable, as in the known hardness result for $M$ of order $N$. The result is conditional on ETH.

%% file: summaries/butterfly-gradient-variance.tex
Barren plateaus, gradients that vanish quickly as the system grows, are a main obstacle to training parameterized quantum circuits. For $k$-particle fermionic circuits on $n=2^K$ modes, a structured trainable circuit called the unitary butterfly, with layers of phases and rotations on pairs of modes at doubling strides as in the fast Fourier transform, was conjectured to have gradient variance within constant factors of that of a uniformly random unitary, $\Theta(k^3/n^5)$, for all $k\le\gamma n$ and every $\gamma<1/2$. This result computes the variance exactly at quarter filling $k=n/4$, for the readout $n_0n_{n/2}$ and a phase of the first layer: it equals $9^K/(18n^6)+4\cdot9^K/(3n^7)-1/(16n^3)-3/(2n^4)=n^{2\log_23-6+o(1)}$. Its ratio to the uniform value tends to 0 like $n^{-0.83}$, so the conjecture does not hold for $\gamma\ge1/4$. The proof is an exact recursion for the fourth moment over the bits of the mode labels, which evaluates every readout in $O(\log n)$ steps when $2k$ is a power of 2, and in the other tested cases the ratios converge to values between 0.33 and 1. The result is a Claim; the recursion is checked by script.

%% file: summaries/measurement-budget-rates.tex
A quantum classifier on $d$-dimensional states with score $\mathrm{Tr}(M\rho)$, $0 \le M \le I$, is trained from $n$ labelled states measured $S$ times each, so the measurement budget is $B = nS$. A known generalization bound has a sample term $2L\sqrt{d/n}$ and a shot term $L\sqrt{\log(4n/\delta)/(2S)}$, giving the rate $(d \log B/B)^{1/4}$, and it was asked whether $\sqrt{d/n}$ is tight and whether $B^{-1/4}$ can be improved. This result answers both. The random-sign complexity of the class equals $\mathbb{E}\|\sum_i \sigma_i \rho_i\|_1/(2n) \le \sqrt{d/n}/2$, and every learner has excess risk at least $0.093\sqrt{d/n}$, so no gap bound uniform over $M$ beats the order $\sqrt{d/n}$. The rescaled hinge loss of the original experiments equals $|p - y|$, linear in $p$; its gap is $\sqrt{d/n} + O(\sqrt{\log(1/\delta)/n}) + O(\sqrt{\log(1/\delta)/B})$, best with one shot per state and $n = B$, which gives the tight rate $\sqrt{d/B}$. Every polynomial loss of degree $r$ also reaches the rate $B^{-1/2}$ with $r$ shots per state, by unbiased binomial-basis estimates, and for losses of bounded slope the shot term loses its $\log n$. The status is a claim, checked by script.

%% file: summaries/reuploading-tangent-count.tex
Data re-uploading circuits are quantum models that interleave trainable gates with repeated encodings of an input $x$; here there are $E$ rotations $e^{-ixX/2}$ on single qubits of an $N$-qubit register, with general $SU(2^N)$ blocks in between. The tangent count $\dim T$ is the dimension of the real span of the tangent-coefficient functions, which record, as functions of $x$, how each gate parameter moves the output state. It measures how many independent directions training can use. It was known exactly for the serial and the parallel circuit, while for a two-qubit circuit with one encoded qubit and an ancilla only $6(E+1)\le\dim T\le6+8E$ was proved, with $6(E+1)$ observed numerically. This result shows $\dim T\le2(2^N-1)(E+1)$ for every circuit, every layout of the encodings and every choice of gates, with equality for almost every choice when all encodings act on one qubit. So the ancilla circuit has exactly $6(E+1)$. The bound is the dimension of unit-norm vector polynomials of degree $E$ in $\mathbb C^{2^N}$ modulo a global phase. The result is a written proof, checked numerically.

%% file: summaries/vqa-local-minima-distance.tex
Variational quantum algorithms train a parameter vector $\theta\in[0,2\pi]^N$ to minimize an objective such as $\langle0|U(\theta)^\dagger HU(\theta)|0\rangle$, and one may hope that at least a point near some local minimizer is easy to find. It was known that, for every $p\ge1$, finding a point within $\ell_p$ distance $\pi/2$ of a local minimizer is strongly NP-hard, even for trigonometric polynomials of degree 2. For $p<\infty$ this radius is small compared with the diameter $2\pi N^{1/p}$ of the parameter box. This result raises the radius to $(\pi/2)N^{(1-\varepsilon)/p}$ for every $p\ge1$ and $\varepsilon>0$, for objectives of the same form on $N$ parameters; for $p=1$ this is nearly the diameter. The reduction takes $r$ disjoint copies of the known hard instance. Every local minimizer of the sum is a tuple of local minimizers, so yes instances force at least $r$ coordinates at $\pi$, and the distance to the corners $\{0,2\pi\}^N$ separates the two cases up to radius $(\pi/2)r^{1/p}$, the best this dichotomy allows. The result is a written proof, checked by script.

%% file: summaries/reuploading-amplitude-ceiling.tex
In data re-uploading circuits, an input $x$ is encoded into $m$ qubits by rotations, repeated $L$ times with arbitrary quantum channels in between, and the measured output is a trigonometric polynomial in $x$ with frequencies up to $mL$. The size of its Fourier coefficients limits what such models express. For the coefficient $c_{mL-d}$ at distance $d$ from the top frequency, with a readout of norm at most 1, the known depth-independent bound is $T(m,d) = \Pr[\mathrm{Bin}(m,1/2) \le d]$, tight at $d = 0$, and the exact ceiling was known only for $L = 1$. This result shows that for $L \ge 2$ and $d < m$ the exact ceiling is the value $\Gamma(m,d)$ of a small concave transport program over the binomial law, the same for every $L \ge 2$. For $2d < m$ it has the closed form $2^{-m}\sum_t \sqrt{\binom{m}{t}\binom{m}{d-t}}$, equal to the single-upload ceiling, so depth never raises it; at $d = 1$ it is $2\sqrt{m}/2^m$. Also, $\Gamma(m,d) \le 1/2$ always, and $\Gamma(m,d) < T(m,d)$ for $d \ge 1$, by a factor $\Theta(m^{-d/2})$ at fixed $d$. Checked by script.

%% file: summaries/log-loss-state-learning-regret.tex
In online learning of quantum states, a learner announces a $d\times d$ density matrix $\rho_t$ in each of $T$ rounds, an opponent then reveals a measurement effect $A_t$, and the learner pays the logarithmic loss $-\log\mathrm{tr}(A_t\rho_t)$. Regret is measured against the best fixed state in hindsight. Exponential weights has regret $O(d^2\log T)$, and regret $O(d^\gamma\log T)$ was known to be impossible for $\gamma<2$, but a matching $\Omega(d^2\log T)$ lower bound was open. This result shows that every learner, possibly randomized, has regret at least $((d^2-1)/2)\log T-c_d$, with $c_d$ explicit from the volume of the set of density matrices. For $2\le d\le10^5$ this is at least $((d^2-1)/2)\log(T/(2.47d^3))$, so the minimax regret is $\Theta(d^2\log T)$ once $T\ge(2.47d^3)^{1+\delta}$. The opponent draws a random state and reports outcomes of a uniform rank-one measurement on independent copies, so the regret is at least the mutual information between the state and the outcomes, which is bounded through linear inversion. The bound thus also covers the statistical version, online maximum-likelihood tomography. The result is a Claim; its constants are checked by script.

%% file: summaries/nonadaptive-learning-base.tex
A known example separates adaptive from nonadaptive quantum learning: a scalar $c$ is hidden in one of $3^L$ Pauli strings on $L$ signal qubits, and $L$ classical marker qubits with bias $u$ carry a hint about the string. The task is to estimate $c$ from copies measured one at a time. With adaptive single-copy measurements the local minimax mean squared error constant is 1, while for nonadaptive measurements, fixed in advance, it was only known to lie between $1/B_L$, exponential with base $3/(2(1+u))$, and $2^L + 1$; closing this gap would determine the exact base. This result shows that the exact base is $(3-u)/2$ per signal qubit: the nonadaptive constant lies between $((3-u)/2)^L$ and $2((3-u)/2)^L$ for every $L$. The lower bound comes from a weighted bound on the squared Pauli correlations of a pure state, and the upper bound from a measurement in a cat basis that covers all labels equally. For $L = 1$ the constant is exactly $(3+u)/(1+u)$. The bounds are checked by script.

%% file: summaries/qudit-low-regret-tomography.tex
In low-regret quantum state tomography a learner receives $T$ copies of an unknown pure state $\psi\in\mathbb C^d$ one at a time and measures each copy with a two-outcome projective measurement onto a vector $\varphi_t$, chosen adaptively from earlier outcomes. The regret $\sum_t(1-|\langle\varphi_t|\psi\rangle|^2)$ adds up the infidelities of the measured directions and also controls how much the copies are disturbed. For qubits polylogarithmic regret was known. In dimension $d$ the best algorithm had regret $O(d^3\log^2T)$, and the known lower bound was $\Omega(d\log(T/d))$, which holds even for arbitrary measurements. This result settles the dimension dependence in this model. A Bayesian information inequality gives $\Omega(d^2\log(T/d^2))$ for every learner, and an epoch algorithm that refines a base vector by measuring slightly tilted directions has expected regret at most $1420\,d^2\ln T+5000\,d^2$ for $2\le T\le2^{10^{50}}$. So the regret is $\Theta(d^2\log T)$ for $T\ge d^3$ in that range. Any estimate built from $t$ such measurements has average infidelity $\Omega(d^2/t)$. The proof is written out; the inequalities of its four lemmas are machine-checked in Lean, and simulations support the algorithm.

%% file: summaries/quantum-linear-bandit-dimension.tex
In a quantum linear bandit the learner picks an action $x$ in each round and, instead of sampling a reward, may call once a quantum oracle encoding a reward with mean $\langle x,\theta\rangle$, keeping a quantum memory between rounds. Quantum mean estimation makes the regret polylogarithmic in the horizon $T$, and the open question was how it must grow with the dimension $m$ for general action sets. The best known bounds were $O(m^{3/2}\log^{3/2}T\log(mT))$ and $\Omega(m\log(1+T/m))$. This result shows that the exponent $3/2$ is necessary: on a ball action set with a known offset coordinate, every learner has regret $\Omega(m^{3/2}\log(T/m^{3/2}))$, and a phase algorithm reaches $O(m^{3/2}\log T)$, so the regret is $\Theta(m^{3/2}\log T)$ for $m^3\lesssim T\lesssim e^{cm}$. The lower bound, for every $T$, was also found independently. Each query reveals one linear functional of $\theta$, and the quadratic quantum gain in precision cannot be spread over many directions at once. The proof assumes the entropic uncertainty relation with quantum memory and the error bound of amplitude estimation; constants are checked by script and the algorithm is simulated.

%% file: summaries/pauli-shadow-norm.tex
Classical shadows estimate many properties of an unknown $N$-qubit state from few copies: each copy is measured in a uniformly random Pauli basis, and simple estimators are built from the outcomes. The number of copies needed for an observable $O$ is governed by its shadow norm. For global observables, such as the fidelity with a target state in dimension $d = 2^N$, the first bound sublinear in $d$ was $o(d^{0.9675})\,\|O\|_2^2$ for positive semidefinite $O$, giving fidelity estimation with $o(d^{0.9675}) \log(1/\delta)/\varepsilon^2$ copies. This result shows that the shadow norm is at most $(1 + 1/\sqrt{2})^N \|O\|_2^2 = d^{0.7716}\,\|O\|_2^2$ for every observable, and that product observables attain this value exactly, so the constant is the true worst case over all observables. As a consequence, fidelity estimation with Pauli basis measurements needs $O(d^{0.7716} \log(1/\delta)/\varepsilon^2)$ copies for every target state, pure or mixed. The proof is short: the second-moment map factorizes over qubits, and its maximal output eigenvalue is multiplicative, as for entanglement-breaking channels. The bound is also checked by script.

%% file: summaries/quantum-linear-bandit-finite-actions.tex
In a quantum linear bandit, a learner picks one of $K$ actions $x \in \mathbb{R}^d$ in each round, and instead of a noisy reward it makes one query to a quantum oracle that encodes the mean reward $\langle x, \theta \rangle$, or to its inverse. Amplitude estimation then gives regret polylogarithmic in the horizon $T$. Two known elimination algorithms give regret $O(d \log T \cdot \log(KT) \cdot \log(dT) \cdot \log\log(dT))$ and $O(d^{3/2} \log T \cdot \log(dT))$, and combining a small dependence on $K$ with the factor $d$ was asked as an open question. This result gives regret $O(d \log T \cdot \log(dT) \cdot \sqrt{\min(\log(KT), d)})$. Each support action of the experimental design is estimated by an unbiased phase estimate with bounded error, so the union bound over the $K$ actions costs only $\sqrt{\log(KT)}$, as in the classical case. The same rate was obtained independently elsewhere, together with a sharper rate $O(d \log T \cdot \sqrt{\log(KT) \cdot \log(dT)})$. The status is a claim, assuming the known error law of unbiased phase estimation; the estimator and one phase are checked by script.

%% file: summaries/quantum-bandits-with-knapsacks.tex
Bandits with knapsacks extend the multi-armed bandit problem with budgets: each of $m$ arms earns a random reward and consumes $d$ resources, each with budget $B$, and play stops after $T$ rounds or when a budget runs out. Regret is measured against the value $\mathrm{OPT}_{LP}$ of a linear program. In the quantum version every arm has quantum reward and consumption oracles that prepare superpositions over outcomes, so quantum mean estimation applies, and a coherent query is charged its expected reward and expected consumption. Without gap assumptions the previous bound was $O(\sqrt{\log(dT)}\,\mathrm{OPT}_{LP}\sqrt{m/B})+O(m\log(dT)\log T)$, proved with measured consumption, while a $\log T$ bound needed a unique nondegenerate optimal solution of the program and grew with an inverse gap. This result gives regret $O((1+\mathrm{OPT}_{LP}/B)(m\sqrt d\log(dmT)\log^2T+m^2))$ on every instance, with no gap parameter. The algorithm solves an optimistic linear program from the current confidence bounds, rounds it deterministically and runs quantum mean estimation in doubling blocks. The bound is a written claim, assuming the quantum mean estimators of earlier work, and is checked by simulation.

%% file: summaries/two-copy-bandit-measurements.tex
In a quantum multi-armed bandit each arm is an unknown quantum state, and pulling it gives a measurement outcome as reward. The asymptotic regret is governed by an information exponent: how fast a measurement separates an arm from the confusing states that would make it optimal. For a qubit arm with reward effect $|0\rangle\langle0|$, the best single-copy exponent $K_{\inf}$ is reached by the spectral measurement. Whether a fixed measurement on pairs of copies can do better, measured by the value $V_2$, was open: at a reference instance a search over projective two-copy bases found nothing better, and $V_2=K_{\inf}$ was conjectured. This result shows $V_2=K_{\inf}=0.830366$ at that instance, over all two-copy measurements with any number of outcomes, so collective measurements on pairs give no gain there. The upper bound is a weak-duality certificate: a finitely supported measure on a circle of states, with two moments in closed form, and an operator fixed by tangency. Its one inequality is checked numerically, so the result is a Claim with a numerically certified step. The same holds at five further instances.

%% file: summaries/noisy-reservoir-memory.tex
In quantum reservoir computing a time series drives a fixed noisy quantum system. In a known model, each step reinitializes $k$ input qubits, applies a fixed unitary and depolarizes every qubit, keeping its state with probability $q$. The memory depth of the best reservoir is exponential in $k$, with per-qubit growth between $e^{\alpha_q}$, from a repetition-code reservoir with $\alpha_q = \frac12 \ln(1/(1-q^2))$, and $2^{\beta_q}$; closing the gap and beating $\alpha_q$ were posed as open problems. This result shows that a classical reversible reservoir already beats $\alpha_q$ at the same $k$: it keeps many more stored copies than fresh qubits and uses the fresh qubits only to compress the error pattern. As $k$ grows, its memory exponent per input qubit is at least $\gamma_q = \ln 2 \cdot q^2/(1-q^2) \ge 1.39\,\alpha_q$, and the ratio to the upper exponent drops to at most $(1+q^2)/(q(1-q))$. An exact random walk gives larger exponents at finite $k$, for example $5.5$ to $6.9$ per qubit at $q = 0.9$, where $\alpha_q = 0.83$. The status is a claim, checked by this random walk.

%% file: summaries/purest-quantum-state-identification.tex
Given copies of $K$ unknown quantum states of dimension $d$, the task is to find the state of largest purity $\operatorname{tr}\rho^2$, measuring each copy on its own (single-copy or incoherent measurements). It is a best-arm identification problem with quantum arms, with $\Delta_i$ the purity gap of state $i$. Only a fixed-budget version had been analysed, with a copy count of order $\log K\cdot\log(K/\delta)$ times $\max_i i\,d/(\sqrt c\,\Delta_{(i)})$ for gaps at least $c$, or $\max_i i(d^2/\Delta_{(i)}+1/\Delta_{(i)}^2)$ in general; the fixed-confidence version had been asked about. This result gives a successive-elimination algorithm with a collision-based purity estimator from random-basis measurements. It needs no knowledge of the gaps and outputs the purest state with probability at least $1-\delta$ using $O(\sum_i(\sqrt d/\Delta_i+1/\Delta_i^2)\log(K\log(2/\Delta_i)/\delta))$ copies. For constant gaps the cost per state drops from order $d$ to order $\sqrt d$. For $K=2$ there are lower bounds $\Omega(\sqrt{d/\Delta})$, implied by earlier work, and $\Omega(\log(1/\delta)/\Delta^2)$. The result is a written proof, checked by simulation.

%% file: summaries/robust-shadow-tomography-few-observables.tex
Shadow tomography estimates the expectation values $\mathrm{tr}(O_i \rho)$ of $M$ observables with $\|O_i\| \le 1$ from copies of an unknown $d$-dimensional state $\rho$. In the robust version each copy is measured on its own, with a measurement fixed in advance, and an adversary corrupts a $\gamma$-fraction of the outcomes. For $M < d$ the known error bounds were $\min\{O(\gamma M), O(\gamma \log(1/\gamma) \max_i \|O_i\|_{HS})\}$, against a lower bound $\tilde\Omega(\gamma\sqrt{M})$ on a family of random observables. This result measures each copy in the eigenbasis of a random linear combination of the observables and takes a truncated mean. It reaches error $O(\gamma\kappa\sqrt{M\log(1/\gamma)})$ from $O(\log(M/\delta)/\gamma^2)$ copies, where $\kappa = \sup_\psi \|(\langle\psi|O_i|\psi\rangle)_i\|_2$. For every family of traceless observables with $O_i^2 = I$ there is a lower bound $\Omega(\gamma\sqrt{M}/\kappa)$, implied by the earlier construction. The optimal error is therefore $\tilde\Theta(\gamma\sqrt{M})$ on the family behind the known lower bound and for pairwise anticommuting observables, such as fermionic mode operators, where $\kappa = 1$. The scheme is checked by simulation.

%% file: summaries/multipartite-product-testing-local.tex
Product testing asks whether an unknown pure state of $n$ qudits of dimension $d$ is fully product, $\psi=\phi_1\otimes\cdots\otimes\phi_n$, or at trace distance at least $\varepsilon$ from every such state. It is a basic task of quantum property testing and entanglement detection. Here every copy is measured on its own by a product of single-qudit measurements (single-copy local measurements). A non-adaptive test with $O(n\log n\sqrt d\,\varepsilon^{-2})$ copies was known, and whether $O(n\sqrt d\,\varepsilon^{-2})$ copies suffice was posed as an open question; for qubits, with single-copy measurements that are not local, an adaptive $O(n\varepsilon^{-2})$ test follows from known product-state learning. This result gives a test with two rounds of local measurements and $O(d(n\varepsilon^{-2}+\log d))$ copies, so $O(n\varepsilon^{-2})$ for constant $d$. The first round does local tomography of each qudit in random bases and keeps the top eigenvector of each estimate; the second measures every qudit in a basis containing that vector and counts the copies with a mismatch. The constants are explicit, and the qudits need no classical communication. The result is a Claim, checked by simulation.

%% file: summaries/clifford-testing-single-copy.tex
Property testing of quantum unitaries asks how many queries to an unknown $n$-qubit unitary $U$ are needed to decide whether $U$ is a Clifford unitary (efficiently simulable classically) or $\varepsilon$-far from every Clifford unitary. In the single-copy, auxiliary-free model, each query applies $U$ to an $n$-qubit state without ancilla and the output is measured before the next query; the tester may be adaptive. A tester with $\tilde{O}(n/\varepsilon^3)$ queries and a lower bound of $\Omega(n^{1/4})$ were known. This result raises the lower bound to $\Omega(\sqrt{n})$, more precisely at least $\sqrt{2n} - O(1)$ queries for $\varepsilon$ below $1 - \Omega(n^2/2^{2n})$, the same order as for single-copy stabilizer state testing. The proof makes the known argument uniform in the number of queries $t$: explicit bounds on the inverse Gram matrix of the commutant of the $t$-th tensor power of the Clifford group, spanned by stochastic Lagrangian subspaces, and a sharper count of the terms in the total variation bound. The status is a claim; the counting steps are machine-checked in Lean, and the bounds are checked by computation for $t \le 5$.

%% file: summaries/t-gates-informationally-complete-measurement.tex
A single-setting measurement can be informationally complete (IC), with outcome statistics that determine the state, once ancillas and non-Clifford resources are added. In the model studied here an $n$-qubit state is joined with stabilizer ancillas, a Clifford circuit with $t$ T gates (realized by magic state gadgets) acts on all qubits, and every qubit is read out in a stabilizer basis. It was known that $t\ge2n/\log_23\approx1.26n$ T gates are necessary and that $t=2n$ suffice, and $2n$ was conjectured to be necessary. This result raises the lower bound to $t\ge(3-\log_23)\,n\approx1.415n$, for any number of stabilizer ancillas. The gain comes from a sharp count: a coset of a $D$-dimensional subspace of $t$-qubit Pauli strings contains at most $3^{D-t}2^{2t-D}$ strings with no $Z$ factor when $D\ge t$. This counting lemma and the final counting step are machine-checked in Lean, and the lemma is also checked exhaustively for $t\le4$; the reduction from the measurement to the subspace is a written proof. The conjectured value $2n$ stays open for $n\ge4$.

%% file: summaries/entropy-estimation-projective-design.tex
Estimating the von Neumann entropy $S(\rho)=-\operatorname{tr}\rho\log\rho$ of an unknown $d$-dimensional quantum state is a basic task of quantum state learning. Here the state is measured $n$ times with a fixed projective 2-design measurement, such as random stabilizer states, and it lies in an operator-norm ball of radius $r\le1/(4d)$ around the maximally mixed state $I/d$. The minimax mean squared error was known to be of order $d^3r^2/n+d^4/n^2$ only for small radii, $r\lesssim\max\{(dn)^{-1/3},(d^3n)^{-1/4}\}$. This result extends the matching upper bound to the whole ball once $n\gtrsim d^3\log d$, so the minimax rate is $d^3r^2/n+d^4/n^2$ on the full range where the lower bound is known. The estimator truncates the power series of the entropy at logarithmic degree and estimates each term by products of independent batch means of classical shadows. Its variance analysis rests on a chain bound for products of centred shadows that is sharp in $d$. The result is a written proof; its scalar steps are checked in Lean and the bounds are checked numerically.

%% file: summaries/shadow-u-statistics-rank-bounds.tex
Classical shadows from random Clifford measurements give unbiased estimators of nonlinear functionals of an unknown $d$-dimensional state, such as $\mathrm{tr}(A^k)$ for the projection $A = P\rho P$ onto a subspace of rank $s$, through complete U-statistics of trace kernels. Polynomial estimators of entropy functionals have a variance is controlled by order-$j$ components $\zeta_{j,k}$. When $P\rho P \preceq \Delta P$, the known bound was $\zeta_{j,k} \le 3s(d+1)^{2(j-1)}\Delta^{2(k-j)}$ for $j \ge 3$ and for $j = 2$ with $k \ge 3$, so the entropy risk bound required $2L(d+1)^2 \le \eta N \Delta^2$ for polynomials of degree $L$ and $N$ shadows. Whether the dimension factors can be replaced by rank-sensitive constants was posed as an open question. This result proves $\zeta_{j,k} \le (3s)^j \Delta^{2(k-j)}$ for every state, free of the dimension $d$. It follows from a chain bound for products of centred shadows under any projective 3-design. As a consequence, the entropy-functional risk bound holds under the condition $6Ls \le \eta N \Delta^2$, in every dimension. The scalar steps are machine-checked in Lean, and the bounds are checked numerically.

%% file: summaries/gaussian-unitary-learning-doubling.tex
Gaussian unitaries (displacements, beam splitters, phase shifts, squeezing) are the basic operations of continuous-variable quantum optics. Learning one, $G=D_rU_S$ on $m$ modes with $\|S\|\le z$, means finding an estimate within $\varepsilon$ in the energy-constrained diamond norm at mean photon number $\bar n$, with success probability $1-\delta$ and probes of at most $\bar n_{in}$ photons. The best known algorithm, with parallel queries, needs of order $m^4z^8(\bar n+1)^2/\varepsilon^4$ queries times further factors, for $\bar n_{in}\ge(2m)^{4/3}$; matching bounds were posed as open. This result works in a different access model, with sequential, adaptive queries: chains of doubling length amplify the remaining error of the symplectic matrix, and only coherent probes, known Gaussian operations and heterodyne detection are used. For $\bar n_{in}\ge5m/4$ the leading term is $O(m^2(m+\log(L/\delta))(\bar n+1)/(\tilde n\varepsilon^2))$, with $\tilde n=\min\{\bar n_{in},O(m+\log(L/\delta))\}$ and $L$ logarithmic, plus terms of lower order in $1/\varepsilon$. As already known, phase rotations attain the square root in the continuity bound of the diamond norm, so the symplectic matrix must be learned to precision of order $\varepsilon^2$. The result is a Claim, with scalar steps in Lean and numerical checks.

%% file: summaries/gaussian-channel-learning.tex
Bosonic Gaussian channels model optical loss, amplification and thermal noise in continuous-variable systems. An $m$-mode Gaussian channel maps first moments $\mu \mapsto X\mu + d$ and covariance matrices $V \mapsto XVX^{\mathsf T} + Y$; learning it means estimating it from queries to error $\varepsilon$ in the energy-constrained diamond norm at mean photon number $E$. Query bounds were known for Gaussian unitaries, of order $1/\varepsilon^4$, while the non-unitary case was stated as open, the missing piece being a perturbation bound for this distance. This result proves such bounds: the distance grows linearly in the parameter error for channels with a noise margin, as its square root when $\Omega - X\Omega X^{\mathsf T}$ is non-degenerate (pure loss, quantum-limited amplifiers, every one-mode channel with $\det X \ne 1$), and as its fifth root in general. A learner with coherent inputs and heterodyne detection then uses a number of queries polynomial in $m$, the norms of $X$ and $Y$, $E$ and $1/\varepsilon$: of order $1/\varepsilon^2$, $1/\varepsilon^4$ and $1/\varepsilon^{10}$ in the three cases. The status is a claim, checked numerically.

%% file: summaries/pauli-fractional-colouring-product-states.tex
In shadow tomography one wants to estimate many Pauli observables of an unknown $n$-qubit state $\rho$ from few copies. Commuting Pauli strings can be measured together, so a key quantity is the fractional chromatic number $\chi_f$ of the anticommutation graph of the strings $P$ with $|\mathrm{tr}(\rho P)| \ge \varepsilon$: a bound $O(\varepsilon^{-2})$ with an efficiently sampled colouring gives a two-copy Clifford shadow protocol for any set of Pauli observables. Such a bound was conjectured for all states, then refuted in general, and it was asked for which exponent $\kappa$ a bound $O(\varepsilon^{-\kappa})$ holds. This result shows $\chi_f \le \varepsilon^{-2}$ for every product of single-qubit states, pure or mixed, and for their images under Clifford unitaries, with the constant $1$ attained. So the conjecture holds for these states, and the question has $\kappa = 2$ for them. The colouring measures in random product bases, each qubit choosing $X$, $Y$ or $Z$ with probability proportional to its squared expectation value. The status is a claim; the combinatorial core is machine-checked in Lean, with numerical checks for up to three qubits.

%% file: summaries/photonic-shadow-norm-one-body.tex
Classical shadows estimate many expectation values of an unknown state from randomized measurements, and the number of snapshots grows with the shadow norm of the observables. In photonic classical shadows a state of $n$ photons in $m$ modes passes through a Haar-random passive linear-optical network and is measured by photon counting. For one-body observables $O=\sum_{ij}h_{ij}a_i^\dagger a_j$, such as hopping terms and mode occupations, the known bound on the squared shadow norm of the traceless part $O_0$ was $(m^2-1)(m+1)\|O_0\|_\infty^2$. This result determines it up to a small factor: with $h_0$ the traceless part of $h$, it lies between $n\frac{m+1}{m+2}(\|h_0\|_2^2+2\|h_0\|^2)+n(n-1)\|h_0\|^2$ and $n^2\frac{m+1}{m+2}(\|h_0\|_2^2+2\|h_0\|^2)$, and the two bounds coincide for one photon. Hence it is at most $(m+1)\|O_0\|_\infty^2$, and at most $4\|O_0\|_\infty^2$ for hopping and occupation terms in every number of modes, so $T$ such observables need $O(n^2\log T/\varepsilon^2)$ snapshots. The lower bound shows that growth linear in $m$ can occur at fixed $n$. The proof uses third moments of random unit vectors and is checked by simulation.

%% file: summaries/agnostic-process-tomography.tex
Agnostic process tomography learns an unknown quantum channel by finding a close member of a known class $C$ of unitaries, with no promise that the channel lies in the class. An algorithm is $\alpha$-agnostic if its error is at most $\alpha\cdot\mathrm{opt}+\varepsilon$, where opt is the error of the best member of $C$. Known algorithms reached $\mathrm{opt}^{1/4}+\varepsilon$ in the average distance $d_{avg}$, for finite classes and circuits of $G$ gates, and $2^{1/4}\mathrm{opt}^{1/2}+\varepsilon$ in the normalized 2-norm distance $d_F$ of channel states (the outputs on a maximally entangled input), via agnostic state tomography; 1-agnostic guarantees were posed as open. This result shows that the same algorithms satisfy $d_{avg}\le\min\{\sqrt2\,\mathrm{opt},\mathrm{opt}^{1/4}\}+\varepsilon$ with $O(\log(|C|/\delta)/\varepsilon^4)$ queries, $\mathrm{opt}+\varepsilon$ for one qubit, and $d_F\le\mathrm{opt}+\varepsilon$, which is 1-agnostic, at the same cost. Both bounds rest on one fact: for a pure state $\phi$ and any state $\sigma$, $\|\phi-\sigma\|_2^2=1-2\langle\phi|\sigma|\phi\rangle+\mathrm{tr}\,\sigma^2$, and this lies between $d_{tr}^2$ and $2d_{tr}^2$. The result is a Claim, checked by script.

%% file: summaries/private-parameter-estimation.tex
Quantum local differential privacy (QLDP) requires each copy of a state to pass through a channel $E$ whose outcome probabilities change by at most a factor $e^\varepsilon$ between any two inputs. For a family $\rho_\lambda$ on $\mathbb C^d$ with a scalar parameter $\lambda$, the number of copies needed to estimate $\lambda$ with variance $\alpha$ is governed by the private quantum Fisher information, the largest Fisher information of $E(\rho_\lambda)$ over private channels. For qudits the known bound was $O(d/(\alpha\varepsilon^2))$ copies, and whether the factor $d$ is needed was not known. This result shows that in every dimension the private Fisher information lies between $\frac{(e^\varepsilon-1)^2}{(e^\varepsilon+1)^2}\|\partial_\lambda\rho\|_1^2$ and $\frac{(e^\varepsilon-1)^2}{2(e^\varepsilon+1)}\|\partial_\lambda\rho\|_1^2$. The lower bound is attained by measuring the projector onto the positive part of $\partial_\lambda\rho$ and applying binary randomized response to the outcome. Hence $\Theta(1/(\alpha\varepsilon^2\|\partial_\lambda\rho\|_1^2))$ copies are necessary and sufficient for $\varepsilon\le1$, with no factor $d$. For pure families both bounds are multiples of the ordinary quantum Fisher information, and they differ by at most a factor 2.62 for every $\varepsilon$. The proof is written out and checked by script.

%% file: summaries/quantum-state-identity-testing.tex
Given copies of $n$ unknown pure states of any dimension, the identity testing problem asks whether all pairs are close (fidelity at least $1 - \varepsilon$) or some pair is far (fidelity at most $\varepsilon$), with error at most $\delta$. The cost is the number of copies of each state. It was known that $O(\log(n/\delta)/(1/2 - \sqrt{\varepsilon})^2)$ copies suffice for $\varepsilon < 1/4$, while the range $\varepsilon \in [1/4, 1/2)$ and the optimal dependence on $\varepsilon$ were open. A known quantum threshold search, applied to the pairwise swap tests, gives $O(\log(n/\delta)/(1 - 2\varepsilon)^2)$ copies for every $\varepsilon < 1/2$ and every dimension. This result adds the lower bound $\log(1/(4\delta(1-\delta)))/\log(1/(4\varepsilon(1-\varepsilon)))$, which is at least $4\varepsilon(1-\varepsilon)\log(1/(4\delta(1-\delta)))/(1-2\varepsilon)^2$, from a two-state instance. So the copy complexity is $\Theta(\log(1/\delta)/(1-2\varepsilon)^2)$ for fixed $n$, $\delta \le 1/3$ and $\varepsilon \ge 1/4$. The scalar steps are machine-checked in Lean, with the threshold search result taken as an assumption.

%% file: summaries/projective-design-fisher-guarantee.tex
A projective $t$-design is a finite weighted set of pure states whose $t$-th tensor moments match the Haar average, and it defines a rank-one measurement (POVM). Its Fisher floor is the smallest fraction of the quantum Fisher information that the measurement keeps, over all pure states and directions, and the design Fisher guarantee $\eta_{des}(d,t)$ is the smallest floor over all $t$-designs. It says how well every design-based measurement supports parameter estimation in quantum metrology. The value was known for $t=2$ and every odd $t$; for even orders only bounds were known, for qubits $387/1024\le\eta_{des}(2,4)\le7/18$. This result determines $\eta_{des}(2,4)=(119+4\sqrt6-(11+5\sqrt6)\sqrt{4-\sqrt6})/261=0.38256841\ldots$, attained by an explicit 4-design. It places $\eta_{des}(2,6)$ and $\eta_{des}(2,8)$ in intervals of width about $10^{-8}$ and $\eta_{des}(3,4)$ between $0.3594473$ and $0.3594530$, with similar intervals for $d=4,5$. Lower bounds come from dual polynomial certificates, upper bounds from explicit designs. The certificates are checked in exact arithmetic, and the signs at $t=4$ by interval arithmetic.

%% file: summaries/noise-model-dephasing-test.tex
Noise in quantum devices is often summarized by averages such as the average gate fidelity, and quite different channels can share them. Dephasing in an unknown fixed basis on $\mathbb C^d$ and the matching depolarizing model $M_p$ have the same entanglement fidelity and average gate fidelity, and the model is the average of the dephasing channels over random bases. The task is to decide which of the two a device implements, using adaptive circuits that keep a quantum memory and call the device one use at a time. The known bounds were $O(d^2/p)$ calls and, for $d=2^n$, $\Omega(d^{1/16}/p)$. This result gives a strategy with $O(d/p)$ calls. The device is called in blocks of $O(1/p)$ consecutive uses, which separates the two cases, a random input state is sent through each block, and a dimension-free state certification test in the 2-norm is run on $O(d)$ stored outputs. Strategies that apply all calls in parallel need $\Omega(\sqrt d/p)$ calls. The proofs are written out; the moment, distance and constant steps are machine-checked in Lean.

%% file: summaries/cv-inner-product-energy-bound.tex
Distributed inner product estimation asks two laboratories, each holding copies of an unknown state, to estimate the overlap $\operatorname{tr}(\rho\sigma)$ to additive error $\varepsilon$ with local operations and classical communication (LOCC) only. For continuous-variable states, here $m$-mode bosonic states with mean total photon number at most $m(E-1/2)$, the best known protocol uses $O(\max\{1/\varepsilon^2,(1+4mE/\varepsilon)^{m/2}/\varepsilon\})$ copies, while the known lower bound, $\Omega(1/\varepsilon^2)$, does not grow with $m$ or $E$; the optimal copy complexity had been named as open. This result proves the lower bound $\Omega(((E-1/2)/(100\varepsilon))^{m/2}/\varepsilon)$ for every LOCC protocol and small $\varepsilon$ ($\varepsilon\le10^{-4}$ and at most a hundredth of the photon budget), by placing a known finite-dimensional hard instance on states of bounded photon number. A cutoff on the total photon number gives the upper bound $O(\max\{1/\varepsilon^2,(e+4e(E-1/2)/\varepsilon)^{m/2}/\varepsilon\})$. For fixed $m$ and $\varepsilon\le10^{-4}$, the exponents of $1/\varepsilon$ and of $E-1/2$ are therefore tight. The result is a written proof, with the counting bounds and constants checked in Lean.

%% file: summaries/antisymmetrization-copy-complexity.tex
Let $\rho$ be an unknown state on $\mathbb C^d$ of rank $r<d$ with nonzero eigenvalues $\lambda_1,\dots,\lambda_r$. Anti-symmetrization asks for one copy of the anti-symmetric state of its support, the normalized anti-symmetric projection of $\varphi_1\otimes\cdots\otimes\varphi_r$ for an orthonormal basis of the support, a fermionic Slater determinant that depends only on the support. It was known that $O(r/\lambda_{\min})$ copies suffice, the lower bound was $\Omega(1/\lambda_{\min})$, and the optimal count was posed as an open question. This result shows that for $r\ge2$ and $\delta\le1/12$ every protocol, meaning any quantum channel applied to the copies, needs and can reach $\Theta(\sum_i1/\lambda_i+\log(1/\delta)/\lambda_{\min})$ copies for success $1-\delta$. Since $\sum_i1/\lambda_i\ge r^2$, no protocol uses $O(1/\lambda_{\min})$ copies on flat spectra. The result also gives the exact optimal fidelity $E[1/\binom{d-L_n}{r-L_n}]$, where $L_n$ is the number of rows of the Young diagram returned by weak Schur sampling of $n$ copies, and the optimal success $P(L_n=r)$ for protocols built from permutations of the copies. The proof is written out; the combinatorial identity and the constants are machine-checked in Lean.

%% file: summaries/pac-quantum-states-gram.tex
In this model of PAC learning on quantum states, each example is one copy of a pure state drawn from an unknown distribution together with its classical label, and the learner may measure all examples jointly. For linearly independent states whose Gram matrix (matrix of inner products) has smallest eigenvalue $\lambda$, and a concept class of VC dimension $d$, the known upper bound is $O((d+\ln(1/\delta))/(\varepsilon\lambda))$ and the known lower bound is $\Omega(d/\varepsilon+\ln(1/\delta)/\varepsilon)$ plus a divergence term; which parameters govern the sample complexity was left open. This result gives, for every $d\ge8$ and every $\lambda\in[1/d,1]$, a domain of states $\sqrt{1-\lambda}\,u+\sqrt\lambda\,e_i$ plus one orthogonal state on which $\Omega(d/(\varepsilon\lambda))$ examples are needed. There the sample complexity is $\Theta((d+\ln(1/\delta))/(\varepsilon\lambda))$, with the $\delta$ term implied by the known lower bound, and no bound $A\,d/\varepsilon+g(\lambda,\varepsilon,\delta)$ with a constant $A$ holds in general. The proof bounds the information per example through the entropy of the average example. It is a written proof; the spectrum and some identities are checked in Lean, and the information per example is checked exactly by script for $d\le10$.

%% file: summaries/single-layer-fixed-observable-approximation.tex
Quantum models that encode data by rotations compute trigonometric polynomials, and universal approximation asks which functions they reach. For single-layer models with $z$-rotation encoding of $x\in[0,2\pi)^N$, arbitrary trainable unitaries before and after the encoding, and the usual fixed observable $Z\otimes I$, it was asked whether every square-integrable function can be approximated; approximation of all of $L^2$ was known only with observables chosen per target, of unbounded norm. This result shows that the $L^2$ closure of these models is exactly the set of $g$ with $|g|\le1$, and the uniform closure the continuous $g$ with $|g|\le1$. With at least 3 qubits per variable, every $g$ with $|g|\le1$ is reached exactly in its arithmetic mean of partial Fourier sums (Fej\'er mean), and rescaled observables $c_kZ\otimes I$ reach all of $L^2$. In one variable, trigonometric polynomials with $\sup|g|\le1-\eta$ are reached exactly, other amplitudes realize convolution with every nonnegative trigonometric kernel of mean 1, and for suitable $g$ the best $L^2$ error with $R$ qubits lies between the best errors of degrees $R$ and $R+1-c$. The result is a Claim.

%% file: summaries/transformer-layer-classical-sampling.tex
Quantum algorithms for transformers aim to speed up a layer of attention, layer normalization and a feed-forward network. A recent quantum algorithm prepares a state proportional to the output for one token in $\tilde O(\sqrt{N} d)$ block-encoding queries, for $N$ tokens of dimension $d$, after scaling the attention scores by the block-encoding normalization $\alpha_0 = \alpha_s^2\alpha_w^2$. It was stated to have at least a quadratic separation from classical sampling, with the case of polylogarithmic matrix norms left open. With this scaling a simple classical algorithm suffices: sample $m$ tokens uniformly at random and average their value rows with softmax weights. Every score then has modulus at most $1$, so all softmax weights lie within $e^{\pm 2}$ of $1/N$ and the partition function never needs to be estimated. The layer output is then within $\ell_2$ error $\varepsilon$ after $O((1 + \alpha_m^2)^2 \|S\|_F^2 \alpha_w^2/(N \varsigma^2 \varsigma'^2 \varepsilon^2))$ samples, which is $O(1/\varepsilon^2)$ under the assumptions of the quantum algorithm. A possible gap in the comparison: the matrix-vector lemma used there already carries a factor $1/N$ here. The status is a claim.

%% file: summaries/attention-subset-parity.tex
Comparisons of quantum and classical transformers often use the parities $\chi_S(x)=\prod_{j\in S}x_j$ of $|S|\le k$ tokens $x_j\in\{-1,+1\}$, which a quantum attention head realizes at depth $O(\log k)$. A separation result states that no single classical attention layer with embedding dimension $m$, $H$ heads and $p$ bits of precision, $mHp=o(N/\log\log N)$, represents these parities, but the lower bound it relies on was proved for a different task, order-$k$ matching. This result works in the standard model of softmax attention with fixed-point precision and token positions as an input coordinate. One head with $m=1$, $H=1$ and $p=O(\log N)$ computes every fixed $\chi_S$: uniform attention averages the marked tokens, and the output map reads the parity off the rounded sum. With $m=2$, one fixed layer computes $\chi_S$ for every set $S$ given by marks in the input. This hints at a possible gap in the stated separation, and at a further possible gap in a stated weight-norm lower bound for parities, which differs from known polynomial-norm constructions for symmetric sparse functions. The constructions are written proofs.

%% file: summaries/quantum-reservoir-complexity-bounds.tex
Quantum reservoir computing feeds an input sequence through a family of contracting quantum channels on $n$ qubits and trains a readout of the final state. Generalization bounds for such classes go through their random-sign (Rademacher) complexity, and the known bound for linear readouts is exponential in $n$ times $1/\sqrt k$ for $k$ input sequences. This result shows that, under the contraction condition of the existing framework, the slope bounds of the class enter only logarithmically. For the partial-trace reservoir with linear readout the complexity is $O((C_{\max}+n)n\sqrt{(n+\ln(1/(1-r))+\ln n+\ln(1+\Delta J+\Delta\gamma))/k})$, with $r<1$ the contraction constant, and it is polynomial in $n$ for every class of the framework whose readouts are bounded polynomially in $n$. The result also points to a possible gap in the stated contraction constant of the partial-trace reservoir, which lacks a square root, and shows that for $n\ge2$ uniform couplings give two fixed states, so the contraction condition fails on every parameter box considered for that reservoir. The result is a written proof.

%% file: summaries/photon-qnn-fixed-observable-threshold.tex
Multi-photon quantum neural networks send $n$ photons through $m$ optical modes, alternate trainable linear optics with $L$ phase-shift encodings of the input, and measure an observable diagonal in the photon-number basis. For a fixed observable, a known construction reaches every trigonometric polynomial of degree $\min\{n, m-2\}L$, which gives an approximation error $C_K\|f^{(K)}\|/(\min\{n,m-2\}L)^K$ for $K$-times differentiable periodic functions; above $n = m-2$ photons the bound stops improving. A dimension count shows that the degree cannot exceed $\min\{nL, (m-1)L + \lfloor (m-1)/2\rfloor\}$. This result reaches all trigonometric polynomials of degree $(m-1)L$ whenever $n \ge m-1$, so the photon threshold improves to $m-1$ and the error bound holds with $\min\{n, m-1\}L$. This is optimal up to $\lfloor(m-1)/2\rfloor$ in the degree, and for $m = 3$ the reachable degree doubles. The construction uses a polynomial of degree $m-1$ that is constant on a circle in the simplex. It is checked exactly for $m \le 6$ and $L \le 3$, and numerically for $m = 7$; the circle identity, the multipliers and the frequency split are machine-checked in Lean.

%% file: summaries/closest-determinant-state-copies.tex
Determinant states, antisymmetrized products of $n$ orbitals in $m$ modes, are the Hartree-Fock states of fermionic quantum chemistry. Given copies of an unknown $n$-fermion state, the task is to find a determinant state whose fidelity with it is within $\varepsilon$ of the best possible. A known algorithm uses $O(m^2 n^2 \log(m/\delta)/\varepsilon^2) + \tilde O(n^6/\varepsilon^4)$ copies with entangled measurements. Known classical shadows from global random circuits, measured one copy at a time, imply a bound of $O((mk \log(k/\varepsilon) + \log(1/\delta))/\varepsilon^2)$ copies with $k = \min\{n, m - n\}$, by selection over a finite set of determinant states, in running time exponential in $mk$. Fermionic matchgate measurements with polynomial-time fidelity estimates cost an extra factor of order $\sqrt{m}\log m$. In the other direction, every algorithm needs $\Omega(\log(1/\delta)/\varepsilon^2)$ copies, so the exponent of $1/\varepsilon$ is optimal; non-adaptive single-copy algorithms need $\Omega(m/\varepsilon^2)$, and any measurement needs $\Omega(m/(\varepsilon \log(2 + \varepsilon m)))$. The closest pure free-fermion state needs $O(m^2 \log(m/\varepsilon)/\varepsilon^2)$ copies. The status is a claim resting on the variance bounds of the two shadow protocols, with inequalities checked by script.

%% file: summaries/graph-state-hidden-bipartition.tex
A graph state is the stabilizer state defined by a graph, and learning an unknown graph state from copies measured with single-qubit Pauli measurements is a basic task in quantum learning theory. For connected bipartite $d$-regular graphs on $n$ vertices with a hidden bipartition ($\lceil\ln n\rceil\le d$, $d^3\ln n\le n$), nonadaptive learners need $\Theta(d^2\log n)$ copies, also on a known hard distribution built from random matchings between two halves. Adaptive learners need $\Omega(d\log n)$ copies, and the best one used $O(d\log^2n/\log\log n)$ copies over many adaptive rounds. This result gives an adaptive learner with $X$ and $Z$ settings and three adaptive rounds that uses $O(d\log n)$ copies and identifies the graph for all but a vanishing fraction of the graphs of the hard distribution. So on that distribution the adaptive cost is $\Theta(d\log n)$, a factor $d$ below every nonadaptive learner. The worst case over the whole class is not addressed. The proof is written out; its key lemma is checked on state vectors, and the learner is simulated up to $n=20000$.

%% file: summaries/xyz-measurement-certification-lower-bound.tex
Quantum state certification decides whether a lab state equals a known pure target, and fidelity estimation measures its overlap with the target to $\pm\varepsilon$. Many experiments measure each qubit only along the Pauli axes X, Y or Z. In this model, classical shadows with random axes estimate the fidelity of every $n$-qubit target with $O(d^{0.7716}/\varepsilon^2)$ copies, $d=2^n$; with other single-qubit axes and adaptivity, $O(n/\varepsilon)$ copies certify every pure state, and lower bounds $2^{\Omega(n)}$ were known only for algorithms with little adaptivity. This result takes a cat state of two orthogonal magic product states. Every adaptive strategy, even one holding all copies and measuring qubits in any order, needs $\ln(5/3)(3/2)^{n/2}/(2\varepsilon)$ copies to certify it and $\ln(3/2)(3/2)^{n/2}/(16\varepsilon^2)=\Omega(d^{0.2924}/\varepsilon^2)$ copies to estimate its fidelity ($\varepsilon<1/4$). A second bound gives $\ln(9/8)(3/2)^n/(41\varepsilon^2)=\Omega(d^{0.5849}/\varepsilon^2)$ for fidelity estimation ($\varepsilon\le1/6$), matched for this target by $13.5(3/2)^n/\varepsilon^2$ copies with random axes. The proofs are short written Claims, checked by script, and the scalar facts are machine-checked in Lean.

%% file: summaries/stabilizer-reuploading-depth.tex
Data re-uploading models encode an input $x$ several times into one qubit, here by the rotation $R_z(x)$, with fixed gates in between, and read out $\langle Z\rangle$. If the fixed gates are restricted to the 24 single-qubit Clifford (stabilizer) gates, such circuits still approximate every continuous target on $\delta\le|x|\le1$. For a target computed by a circuit with $D$ encoding calls and arbitrary gates, the known encoding depth was $O((D+1)^3\delta^{-4}\varepsilon^{-2}\,\mathrm{polylog}((D+1)/\varepsilon))$, and the optimal depth was posed as open. This result gives depth $O((D+1)\delta^{-1.371}\,\mathrm{polylog}((D+1)/\varepsilon))$. It builds a non-stabilizer rotation axis by recursions on one coordinate of the axis, first a composite word made of 100 copies, then a superattracting word. In the other direction, every stabilizer-only circuit needs depth $\Omega(D+1/\delta+\log(1/\varepsilon))$ for suitable targets, when $\varepsilon$ is at most a quarter of the output range and $\delta\le1/2$. The result is a Claim; the recursion is certified by interval arithmetic, the construction is checked end to end on unitaries, and circuits are enumerated exhaustively up to depth 6.

%% file: summaries/ground-state-hamiltonian-learning-lower-bound.tex
Hamiltonian learning asks for the interaction strengths of a quantum many-body system from measurements of its states. For a chain $H = \sum_x w_x h_x$ of $n$ qubits with local terms, the weights can be learned from Gibbs states at a fixed inverse temperature $\beta$ with $\tilde O(e^{O(\beta)} \log(n)/\varepsilon^2)$ copies, to $\ell_\infty$ error $\varepsilon$. From copies of the ground state, which fixes the weights only up to a common scale, it was known only that the correlation-matrix method recovers $H$ up to a slowly varying factor. This result shows that learning the normalized weights to $\ell_\infty$ error $\varepsilon$ from ground states needs $\Omega(n\Delta^2/(\kappa\varepsilon^2))$ copies, even with joint measurements on all copies, for chains with spectral gap $\Delta$ and exponential clustering of correlations, where $\kappa$ is a constant of the clustering bound that grows with the correlation length. For transverse-field spin chains with fields in $[2,3]$ and couplings in $[1/2,1]$, this gives $\Omega(n/\varepsilon^2)$, against a $\log n$ dependence for Gibbs states. The status is a claim, checked by exact diagonalization and free-fermion computations.

%% file: summaries/safe-quantum-linear-bandit-horizon.tex
In a linear bandit the learner picks actions $a$ from a convex set in $\mathbb R^d$ and observes noisy feedback on $\langle\theta,a\rangle$. In the quantum version the feedback is a coherent sample prepared by a unitary oracle, so quantum mean estimation allows regret polylogarithmic in the horizon $T$. In the safe version, $m$ unknown linear constraints must hold in mean at every round, starting from a known safe baseline action with slack $\Gamma$ and suboptimality gap $\Delta$. The previous best safe bound was $\tilde O(\sqrt{m+1}\,d^{3/2}\log^{3/2}T\,(1+\Delta/\Gamma))$, and sharpening $\log^{3/2}T$ to $\log T$ was posed as open. This result reaches $\tilde O(\sqrt{m+1}\,d^{3/2}\log T\,(1+\Delta/\Gamma))$ plus a warm-up term, with round-wise safety, and explicitly $O((m+1)d^{3/2}\log T\log((m+1)dT/\Gamma)(1+\Delta/\Gamma))$ in expectation with scalar mean estimators. For fixed $m$ and $\Gamma$ this is the known unconstrained rate, and the lower bound is $\Omega(d^{3/2}\log(1+T/d^{3/2}))$. The algorithm is safe phased elimination with fresh design estimates in each phase and actions mixed towards the baseline. The proof is written out, with a simulation for $d=2$ and $T\le10^7$.

%% file: summaries/nonadaptive-equivalence-testing-fidelity.tex
In quantum equivalence testing, one must decide whether two unknown $d$-dimensional states satisfy $\rho = \sigma$ or have fidelity at most $1 - \varepsilon$, with each copy measured on its own by a measurement fixed in advance. Since a fidelity gap implies a trace-distance gap, the trace-distance tester solves this with $\tilde O(d^{3/2}/\varepsilon^2)$ copies. Only $\tilde\Omega(1/\varepsilon^2)$ copies were known to be necessary, already for qubits, and $\tilde\Omega(d^{3/2}/\varepsilon^2)$ had been conjectured. This result proves $\Omega(d^{3/2}/\varepsilon^2)$ copies for $\varepsilon \le 1/3400$ and $d \ge 120 + 8\ln(1/\varepsilon)$, even when the copies of $\rho$ are measured adaptively. This matches the trace-distance tester up to logarithmic factors, so the fidelity gives no asymptotic advantage over the trace distance for non-adaptive testers. The same holds for independence and mutual-information testing of a bipartite state $\rho_{AC}$: $\Omega((d_A d_C)^{3/2}/\varepsilon^2)$ copies for $d_C \ge 2$ and $d_A \ge \max\{112, 2 + 8\ln(21 d_A d_C/\varepsilon)\}$. The proof is short, and its lemmas are checked by script.

%% file: summaries/adaptive-depolarizing-channel-certification.tex
Channel certification decides whether an unknown quantum channel from $d_{in}$ to $d_{out}$ dimensions equals a fixed channel, here the completely depolarizing channel $\rho\mapsto\mathrm{tr}(\rho)I/d_{out}$, or lies at diamond distance at least $\varepsilon$ from it. It is the channel version of mixedness testing. The tester uses the channel once per step and may choose each input and measurement from earlier outcomes (adaptive, incoherent access). A tester with $O(d_{in}^2d_{out}^{3/2}/\varepsilon^2)$ channel uses was known, with lower bounds $\Omega(d_{in}^2d_{out}/\varepsilon^2)$ for adaptive testers and $d_{in}^2d_{out}^{3/2}/\varepsilon^2$ up to two logarithmic factors for non-adaptive ones. This result shows $\Omega(d_{in}^2d_{out}^{3/2}/\varepsilon^2)$ for adaptive testers without ancilla, which is tight, and $\Omega(d_{in}^2d_{out}^{3/2}/(\varepsilon^2\log d_{out}))$ with an ancilla, for $\varepsilon\le1/100$ and $d_{out}\ge10$ (for $d_{out}<10^4$ by the earlier adaptive bound). The proof extends the adaptive bound for states with weights that depend on the input. It also gives adaptive mixedness testing with measurements on $t$ copies at once the bound $\Omega(d^{3/2}/(t^{1/4}\varepsilon^2))$ for $t\le d^2/C$ and $\varepsilon\le ct^{-3/2}d^{-3/4}$, the order of the known non-adaptive bound. The result is a written Claim; its identities are checked by script.

%% file: summaries/mixture-of-superpositions-agnostic-learning.tex
Quantum PAC learning asks whether quantum examples, superpositions over labelled data, reduce the number of examples needed to learn a concept class. Mixture-of-superpositions (MOS) examples are mixed states: a labelling is drawn from the conditional label distribution, and the example is the matching superposition. For distribution-independent agnostic learning of a class of VC dimension $d$ from MOS examples, the known lower bound was $\Omega(d/(\varepsilon^2\log d)+\log(1/\delta)/\varepsilon^2)$, against the upper bound $O((d+\log(1/\delta))/\varepsilon^2)$ from measuring in the computational basis, and whether the factor $\log d$ can be removed had been posed as an open question. This result shows that the sample complexity is $\Theta((d+\log(1/\delta))/\varepsilon^2)$. On the standard hard family, each MOS example is a fixed noise channel applied to a pure superposition example, so the known entropy bound for superposition examples applies by data processing. Here MOS examples give no advantage over classical examples, up to constant factors. For labels in $[k]$, the bounds known for quantum examples in terms of the Natarajan dimension hold for MOS examples too. The result is a written proof; the decomposition is checked by script.

%% file: summaries/quantum-multiclass-ds-dimension.tex
In multiclass PAC learning the labels may come from an arbitrary, possibly infinite set, and the classical sample complexity of realizable learning is characterized by the DS dimension, not by the older Natarajan dimension. In quantum PAC learning the learner receives quantum examples, superpositions $\sum_x \sqrt{D(x)}\,|x, h(x)\rangle$ over the data distribution. The known quantum lower bound was $\Omega((N + \log(1/\delta))/\varepsilon)$ in terms of the Natarajan dimension $N$, for finite label sets only, and $N = 1$ is possible while the DS dimension is infinite. Whether quantum and classical sample complexities agree for unbounded label sets was posed as an open problem. This result proves the lower bound $\Omega((m + \log(1/\delta))/\varepsilon)$ for quantum examples, where $m$ is the DS dimension, which is the classical lower bound. The proof restricts the class to a pseudo-cube and bounds the overlap of the quantum examples of neighbouring concepts. As a consequence, a class is learnable from quantum examples exactly when its DS dimension is finite. A class inequality in the proof is checked by script.

%% file: summaries/permutation-covariant-channel-diamond-lower-bound.tex
Quantum process tomography learns an unknown quantum channel from repeated uses of it, with the error measured in
diamond distance, the best probability of telling two channels apart with any input, even one entangled with an
ancilla. A channel on $k$ qudits of local dimension $d$ is \emph{permutation-covariant} if it commutes with every
reordering of the qudits; such channels have about $k^{d^4-1}$ parameters. It was known that
$O_d(k^{d^4-1}/\delta^2)$ queries suffice for diamond distance $\delta$, while the known lower bounds were weaker in
$\delta$ or in $k$, and the optimal dependence on $\delta$ was posed as an open question. This result proves the
matching lower bound $\Omega_d(k^{d^4-1}/\delta^2)$ for small $\delta$ and large $k$, even for adaptive learners with
ancillas. For channels covariant under any compact group $G$ the bound becomes $\Omega_\kappa(D_G/\delta^2)$, with $D_G$ the
dimension of the commutant, under the same condition $D''_G \ge \kappa D_G$ under which only $\Omega_\kappa(D_G/\delta^{\kappa/2})$ was
known; this matches the known upper bound up to an additive logarithmic term.

%% file: summaries/pure-state-chi-squared-tomography-lower-bound.tex
Quantum state tomography learns an unknown state from copies of it. Bures $\chi^2$-divergence is a very demanding error
measure: it is infinite unless the estimate has full rank, and it weighs errors in directions where the estimate is small
very heavily. It was known that $\tilde O(\sqrt r\, d^{1.5}/\varepsilon)$ copies suffice for states of rank $r$ in dimension
$d$, while the only lower bound was the $\tilde\Omega(rd/\varepsilon)$ of infidelity tomography, and the right lower
bound was posed as an open question. This result proves the matching lower bound: every measurement on $n$ copies needs
$n > \sqrt r\,(d-r)^{1.5}/(285\varepsilon) - rd$ to reach divergence $\varepsilon$ with probability $2/3$, and
$n > (d-1)^{1.5}/(11\varepsilon) - d$ for pure states. So the copy complexity is $\tilde\Theta(\sqrt r\, d^{1.5}/\varepsilon)$
for every rank with entangled measurements, and $\tilde\Theta(d^{1.5}/\varepsilon)$ for pure states also with single-copy
measurements. The proof averages over random states, reduces every measurement outcome to a mixture of Dirichlet
posteriors by averaging over phases, and shows that the small eigenvalues of any good estimate force a cost of order
$r d^3/(n^2\delta)$ against a cost $\delta$ from the mass they carry. The pure-state inequalities are machine-checked in Lean.

%% file: summaries/relative-entropy-tomography-log-factor.tex
Learning an unknown quantum state of rank $r$ in dimension $d$ so that the quantum relative entropy of the estimate is at
most $\varepsilon$ was known to need $\Omega(rd/\varepsilon)$ copies and to be possible with $O(rd/\varepsilon)\log(d/\varepsilon)$
copies, and it was asked whether the logarithm can be removed. This result shows that it cannot: every measurement on all
copies together needs $\Omega((rd/\varepsilon)\log(d/(r\varepsilon)))$ copies to succeed with probability $2/3$, for
$d \ge 11 r\log(er)$ and $\varepsilon \le 1/(64e^2 r)$, and $\Omega((d/\varepsilon)\log(d/\varepsilon))$ for pure states.
So the known algorithm is optimal up to constant factors. The proof averages over random states, uses that every
measurement outcome leaves a mixture of Dirichlet posteriors on the weights in the eigenbasis of the estimate, and shows
that the small eigenvalues of the estimate must then pay a logarithmic price on a leaked mass of order $rd/n$.

%% file: summaries/pure-state-tomography-renyi-divergences.tex
For the Bures $\chi^2$ divergence and for relative entropy, learning a pure state to loss $\varepsilon$ costs about
$1/\varepsilon$ copies up to logarithms, and it was asked whether this stays true for other generalizations of these
divergences. This result answers the question for pure states. For the sandwiched R\'enyi divergence of order
$\alpha>1$ the copy complexity is $\Theta(d^{1+b}/(b\,\varepsilon^{1+b}))$ with $b=1-1/\alpha$, for every
measurement on all copies together. So the max-relative entropy and the Petz $\chi^2$ divergence need
$\Theta(d^2/\varepsilon^2)$ copies, the standard $\chi^2$ divergence needs $\Theta(d^{1.5}/\varepsilon^{1.5})$, and the
Petz R\'enyi divergences of order $\alpha\in(1,2]$ need $\Theta(d^\alpha/((\alpha-1)\varepsilon^\alpha))$. Explicit lower
and upper bounds agree within an absolute factor. The lower bound rests on the observation that for a pure state all
these losses depend on one power sum of the eigenvalues of the estimate. The upper bound mixes the output of optimal
pure-state tomography with a little white noise.

%% file: summaries/vqe-overparameterization-threshold.tex
For a variational quantum eigensolver whose ansatz interleaves trained rotations $e^{-i\theta_l H}$ with fixed Haar-random
unitaries, gradient flow was known to reach the ground state once the number of parameters $p$ is of order
$\kappa^4 d^4 Z^{-3}\log d$, which is at least $\kappa^4 d^7 \log d$ for a normalized generator; here $d$ is the Hilbert-space
dimension and $\kappa$ the spectral ratio of the Hamiltonian. Whether this is tight was left open. This result lowers the
sufficient count to $O(\kappa^2 d^2 (d+\log\kappa)\log d)$ for generators with flat spectrum, with exponential convergence at rate equal to
the spectral gap and no dependence on the target error. The proof replaces operator-norm control of the kernel by a
restricted isometry over rank-two test matrices, and follows the frames during training block by block, so that each block
rotates almost rigidly. A dimension count shows that $2d-2$ parameters are necessary for exact convergence with periodic
generators, and simulations up to $d=16$ find convergence from about $2d$ parameters.

%% file: summaries/quantum-finite-sum-lower-bound.tex
Many objectives in machine learning are finite sums $F(x)=\frac1n\sum_i f_i(x)+\psi(x)$ of $n$ convex components plus a regularizer, and first-order methods are measured by the number of component gradient queries. In the quantum version a quantum finite-sum oracle returns $\nabla f_i(x)$ in superposition over $x$ and $i$. For the four standard cases ($\ell$-smooth components or components of slope at most $L$, with a $\mu$-strongly convex or a merely convex regularizer), the known quantum lower bounds grew like $n^{3/4}$ times a root of the condition number or of $1/\varepsilon$, below the classical lower bounds such as $\Omega(n+\sqrt{n\kappa}\log(1/\varepsilon))$ with $\kappa=\ell/\mu$. This result shows that the classical lower bounds hold for quantum algorithms too, once the dimension $d$ is a large enough polynomial and the queries lie in a ball: $\Omega(n+\sqrt{n\kappa}\log(\mu\Delta/(\varepsilon\ell)))$ for smooth components with $\kappa\ge100n$, and $\Omega(n+R\sqrt{n\ell/\varepsilon})$, $\Omega(n+L\sqrt{n/(\mu\varepsilon)})$ and $\Omega(n+LR\sqrt n/\varepsilon)$ in the other cases for $n\ge600$. So in high dimension quantum gradient queries give no speedup for smooth components, and quantum subgradient queries do no better than classical prox queries. The proof is written out, with simulations.

%% file: summaries/zero-sum-games-precision-lower-bound.tex
A two-player zero-sum game is given by an $m \times n$ payoff matrix with entries in $[-1,1]$, and solving it means finding mixed strategies that form an $\varepsilon$-approximate Nash equilibrium, or computing the value of the game up to $\pm\varepsilon$. Such games are linear programs in disguise, and quantum algorithms that read the matrix entries through a quantum oracle solve them in time $\tilde O(\sqrt{m+n})$ times a polynomial in $1/\varepsilon$, with best upper bound $\tilde O(\sqrt{m+n}\,\varepsilon^{-2.5}+\varepsilon^{-3})$. The previous quantum query lower bound was $\Omega(\sqrt{m+n})$ for constant $\varepsilon$, with no dependence on the precision. This result proves that every algorithm for either task makes $\Omega(\sqrt{\max(m,n)\cdot\min(m,n,1/\varepsilon)})$ entry queries, so $\Omega(\sqrt{(m+n)/\varepsilon})$ when $\min(m,n) \ge 1/\varepsilon$. The hard instances are 0/1 matrices in which one row may lack its single zero; any approximate equilibrium must put more than half its weight on that row, and the relational adversary method gives the bound. The combinatorial part (value gap, identification of the special row, the counts of the adversary relation) is machine-checked in Lean, assuming the relational adversary bound.

%% file: summaries/heavy-tailed-quantum-mean-estimation.tex
Quantum mean estimation uses a quantum sampling oracle and its inverse to estimate the mean $\mu$ of a random variable with fewer queries than classical sampling needs. For heavy-tailed random vectors $X\in\mathbb{R}^d$ with only a bounded $p$-th central moment, $E\|X-\mu\|^p\le\sigma^p$ with $p\in(1,2]$, the best known quantum estimator used $\tilde O(\sqrt d(\sigma/\varepsilon)^{b})$ queries for $\ell_2$ error $\varepsilon$, where $b=p/(2(p-1))$, while the known lower bounds grow more slowly in $d$, so the joint dependence on $d$, $\sigma$ and $\varepsilon$ was open. This result gives an estimator with $\tilde O((\sigma/\varepsilon)^{b}\max\{1,\min\{d^{a},(\sigma/\varepsilon)^{2-b}\}\})$ queries, $a=(3p-4)/(4(p-1))$, which matches the lower bounds in every regime up to logarithmic factors: it is free of $d$ for $p\le4/3$ and capped at $(\sigma/\varepsilon)^2$ for $d\ge(\sigma/\varepsilon)^2$. The estimator splits $X-\mu$ into dyadic shells, treating rare large shells by amplitude amplification followed by classical averaging. Inside normalized gradient descent it beats the classical lower bound for heavy-tailed nonconvex stochastic optimization when $p<2$, in the high dimensions where that bound is proved. The result is a written proof, checked by emulation.

%% file: summaries/max-k-cut-local-algorithms-3.tex
Max-$k$-Cut colours the vertices of a graph with $k$ colours so as to cut as many edges as possible. On
$d$-regular graphs of large girth, a quantum local algorithm such as the Quantum Approximate Optimization
Algorithm (QAOA) at depth $p$ has the same expected cut fraction on every graph of girth $2p+2$, and this value
can be computed exactly on the tree. For Max-3-Cut and Max-4-Cut with $d\in\{4,6,8\}$, the reference values
are those of QAOA with the Grover mixer at depth $p$. The result is a hybrid algorithm of the same radius: run
QAOA at depth $p-1$, measure, and apply one classical round in which every vertex may change its colour based
on its own colour and the colour counts of its neighbours. Its expected cut fraction is higher than that of
QAOA at depth $p$ at every girth computed, from 6 to 14, by 0.003 to 0.015. So in these cases one round of
classical recolouring gains more than the last QAOA layer. The values are numerical, from exact tensor-network
contraction on the tree.

%% file: summaries/qaoa-fixed-angle-complete-bipartite.tex
The quantum approximate optimization algorithm (QAOA) for MaxCut has angles that are usually tuned for every
input. The fixed-angle conjecture says that on every $d$-regular graph, depth-$p$ QAOA with the angles that
are optimal on the $d$-regular tree cuts at least the tree-optimal fraction of the edges. At depth $p=2$ it
was refuted with the complete bipartite graph $K_{9,9}$, and it was left open whether $K_{d,d}$ is a
counterexample for every $d>9$. By exact numerical evaluation of the tree and of $K_{d,d}$, this result finds
that $K_{d,d}$ at the tree-optimal angles is a counterexample for every $9\le d\le351$, but not for $d$ in
$[352,384]$, $[586,643]$ and $[884,966]$, and that the two cases keep alternating up to $d=4000$. The
advantage over $1/2$, scaled by $\sqrt d$, oscillates in $\sqrt d$ with frequency $g_2\sin(2\beta_1)$, where
$g_2/\sqrt d$ and $\beta_1$ are tree-optimal angles. With other angles, $K_{d,d}$ beats the tree optimum for
every $9\le d\le1060$, so it is no counterexample to the weaker large-loop conjecture there. All statements
are numerical.

%% file: summaries/multi-objective-max-cut-dependent-objective.tex
In multi-objective optimization one seeks the Pareto front, the solutions that no other solution beats in
every objective at once. Heuristics for multi-objective Max-Cut, where each objective is the weight of the cut
edges under its own edge weights, are often compared by the percentage of hypervolume (\%HV) that their fronts
cover. One family of generated benchmark instances, with three maximized objectives on $n = 20$ to $200$
vertices, sets $w_3 = -0.5\,w_1 - 5\,w_2$ on every edge. Then $f_3 = -0.5 f_1 - 5 f_2$ for every cut, so a cut
that is at least as good as another in all three objectives has the same value vector: no cut dominates
another. Every distinct value vector of a cut is therefore Pareto-optimal, and the Pareto front is the set of
all value vectors of cuts, about half of all cuts at $n = 20$. A \%HV comparison on these instances measures
how much of this outcome set a method covers. The no-domination theorem is proved in Lean with standard axioms
only, and brute-force checks cover $n \leq 20$.

%% file: summaries/multi-objective-max-cut-exact-fronts.tex
A quantum benchmark asks for the Pareto set of several weighted Max-Cut objectives on one graph, scored by
hypervolume (HV). Its main instances are 42-node heavy-hex subgraphs, with $m = 3$ and $4$ objectives and
Gaussian weights. Best-found fronts came from QAOA, MIP-based methods on rounded weights (3.6 minutes and
about 20\,000 s) and quantum annealing, whose 30\,419-point front for $m = 4$ was believed optimal. A known
tree-decomposition dynamic program gives the complete Pareto sets for the real weights in 0.1 s and 2.3 s on
one core: 2\,067 and 30\,419 points, with HV $43\,471.7037$ and $1\,266\,143.3494$, so the annealing front is
complete. It also gives exact sets on 156-qubit heavy-hex patches for $m \leq 3$ (up to $1.9 \cdot 10^5$
points in at most 4 minutes), up to 96 qubits for $m = 4$ and 56 for $m = 5$, and exact mean-variance and
mean-CVaR fronts for a regenerated 100-asset portfolio instance in about 1 s. The results are numerical; the
Pareto pruning theorem is proved in Lean and the encodings are checked against brute force.

%% file: summaries/labs-seeded-memetic-tabu.tex
The low-autocorrelation binary sequence (LABS) problem asks for a sequence of $N$ signs $\pm 1$ whose
aperiodic autocorrelations have the smallest sum of squares. It is a common benchmark for quantum
optimization. In a quantum-enhanced variant, memetic tabu search (MTS), a leading classical heuristic, starts
from the lowest of $10^5$ samples of a counterdiabatic quantum circuit, and its median time to solution over
$N = 27$ to $37$ was fitted as $1.24^N$, against $1.37^N$ from a random population. MTS from a random
population reproduces $1.375^N$. Seeded instead with the lowest of $10^5$ uniformly random sequences, with no
quantum input, the fitted base drops to $1.274^N$ (95\% confidence interval $[1.251, 1.290]$), while the
seeded runs stay slower than random starts at every $N$ from 27 to 37, and the two fit lines cross near $N
\approx 37.5$. This points to a possible gap in reading the lower base as a quantum contribution. The results
are numerical, with $50 \times 50$ runs per $N$, a two-stage bootstrap, offspring as the counting unit and
$R^2$ between 0.73 and 0.83.

%% file: summaries/lattice-protein-folding-exact.tex
Lattice protein folding seeks the lowest-energy placement of a peptide on a lattice; it is a test problem for
quantum optimization. Six peptides with 14 to 16 residues on the tetrahedral lattice, encoded on 46 to 61
qubits, were run with bias-field counterdiabatic optimization on a 64-qubit trapped-ion system, and the
quantum-seeded pipeline reached the reference energies of a classical genetic algorithm on 4 of the 6
sequences. Enumerating all backbones with the best contacts filled in shows that these energies are the exact
optima on all six sequences, certified in at most 14 s on one core, including both 61-qubit instances. This
points to a possible gap in reading the hit rate as a sign of hardness. On three smaller instances (22 to 33
qubits) solved only after a zero-temperature descent, the same descent from 20\,000 uniform random samples
reaches the optima in 62\% to 96\% of repetitions. The results are numerical; the Hamiltonian is rebuilt from
qiskit-nature, with the same ground states for penalty constants 5 to 100.

%% file: summaries/portfolio-mis-exact.tex
Portfolio diversification can be posed as a maximum independent set (MIS) problem: the assets of a market
index are the vertices, two assets are joined when their returns are strongly correlated, and a largest set of
weakly correlated assets is sought. A hybrid algorithm alternating a classical graph reduction with QAOA calls
on a 98-qubit trapped-ion system solved the correlation graphs of four market indices with 85 to 225 assets,
with optimal time to solution 35.6 to 468.7 quantum shots. The same graphs are solved exactly on one core with
no quantum call: the same corner (simplicial vertex) reduction followed by branch and bound with a
greedy-colouring bound gives maximum independent sets of sizes 31, 30, 30 and 102 in at most 15 ms. Over all
correlation thresholds from 0.05 to 0.95 and all five index files, the largest time is 1.6 s. This points to a
possible gap in reading these graphs as hard instances. The results are numerical, checked against networkx,
with the reduced kernel of the original study reproduced for the DAX 100.

%% file: summaries/transverse-field-chain-layer-saturation.tex
The variational ansatz for the transverse-field spin chain on a ring of $L$ qubits starts from $|+\cdots+\rangle$ and alternates layers $e^{-i\gamma H_{ZZ}}$ and $e^{-i\beta H_X}$, the same structure as the quantum approximate optimization algorithm (QAOA). A strong form of a layer-saturation conjecture says that, for even $L$, every state the ansatz prepares at some depth is already prepared at depth $L/2$. It was known to fail at $L=4$, where an explicit state needs depth 3. This result shows that it fails for every even $L\ge4$. By the free-fermion solution of the chain, the ansatz splits into $L/2$ independent two-level systems (pseudospins), one for each momentum. The state with only the pseudospin of momentum $(L-1)\pi/L$ flipped can be prepared at some depth, but at depth at most $L/2$, flipping that pseudospin forces all angles to $\pi$ and flips every pseudospin. Numerically, this state needs exactly depth $L/2+1$ for $L\le10$. The depth bound and this rigidity are machine-checked in Lean in the pseudospin model; the free-fermion reduction is assumed and checked against state vectors.

%% file: summaries/rws-qaoa-classical-local.tex
Warm-started QAOA runs the Quantum Approximate Optimization Algorithm from the product state of a classical
relaxation. For regularized warm-started QAOA of depth 6 on Max-Cut of random 3-regular graphs,
tensor-network contraction gave expected cut fractions of 0.917 at $N=2000$ and 0.9167 at $N=10\,000$, above
classical heuristics under matched restrictions: the same warm start and no local search beyond the circuit.
A depth-6 circuit is a local algorithm, so the matched classical competitor is a rule of radius 6 on the same
warm start. Rounding followed by three rounds of parallel improving flips reaches 0.9193 and 0.9175 on average,
at or above these values on every graph. The circuit never changes a qubit that the warm start fully
polarizes, a lemma proved in Lean, so on these warm starts QAOA of any depth exceeds the rule by at most
$10^{-4}$. Given the warm start, the rule needs 0.2 ms at $N=3000$, against a projected 0.2 s per shot of the
fault-tolerant circuit. These results are numerical; a leakage bound for Adam-optimized warm starts is a claim.

%% file: summaries/rws-qaoa-classical-local-2.tex
Max-Cut on random 3-regular graphs is a standard benchmark for quantum optimization on hardware. Regularized
warm-started QAOA (RWS-QAOA) with one step of local search was run on a trapped-ion processor for graphs with
$N=96$ vertices and compared with the two semidefinite-programming algorithms with proven approximation ratios,
hyperplane rounding and the relaxation for cubic graphs. It reached an approximation ratio of about 0.999 and a
success probability of about 0.86, above both SDP algorithms. The classical warm start from which the circuit
starts, rounded and followed by the same local search, reaches the optimum on all 20 graphs tested, with
approximation ratio 1.000 and success probability 1.000, and needs no circuit. Both SDP algorithms reproduce
the published values. This hints at a possible gap in the conclusion that the advantage comes from the
circuit. The results are numerical, with exact optima, on 20 fresh graphs, since the five original graphs are
not published, and the published values are read from a figure.

%% file: summaries/minimum-degree-cut-queries.tex
In the cut query model a graph is hidden, and a query names a set $S$ of vertices and returns the total weight
of the edges between $S$ and its complement. The minimum degree of an $n$-vertex graph takes $O(\sqrt{n})$ quantum queries, by quantum
minimum finding over the singleton cuts, and $O(n)$ classical queries, but no matching lower bounds were known,
and $\Omega(\sqrt{n})$ had been conjectured for simple graphs. This result proves that $\Omega(\sqrt{n})$
quantum queries are needed for integer edge weights of $O(n^2 \log n)$ bits, and that classical randomized
algorithms need $\Omega(n)$ queries on such graphs. So the complexity is $\Theta(\sqrt{n})$ quantum against
$\Theta(n)$ classical, a quantum-classical separation. The quantum bound uses the polynomial method on a
family of weight changes that keep all degrees fixed. Both lower bounds are machine-checked in Lean, the
quantum one assuming the approximate degree of the AND function as a hypothesis; the $O(\sqrt{n})$ upper bound
is cited. Simple graphs with integer answers stay open.

%% file: summaries/totally-monotone-maximum-queries.tex
A matrix is totally monotone if, in every $2 \times 2$ submatrix, a strict increase along the upper row forces
one along the lower row; inverse Monge matrices are the standard example. Such matrices arise in dynamic
programming, computational geometry and string algorithms. For an $r \times c$ matrix with $n = \max(r,c)$,
the SMAWK algorithm finds all row maxima with $O(n)$ entry reads, which is optimal classically. In the quantum
query model, maximum finding by Grover search over all entries costs $\sqrt{rc}$, again linear for square
matrices, and no quantum algorithm that uses total monotonicity was known to us. This result decides whether
the largest entry is at least a threshold $\theta$ with $O(\sqrt{n}\log n)$ quantum queries, and an embedding
of the OR function into inverse Monge matrices shows that $\Omega(\sqrt{n})$ queries are needed. The upper
bound comes from composing adversary bounds, so it counts queries only and gives no gate-efficient algorithm.
It is formalized in Lean, assuming the theorem that bounded-error quantum query complexity equals the general
adversary bound up to a constant factor.

%% file: summaries/threshold-graph-recognition-queries.tex
A threshold graph is built by repeatedly adding an isolated or a dominating vertex; equivalently, it has no
alternating 4-cycle, no vertices $a, b, c, d$ with edges $ab, cd$ and non-edges $ac, bd$. A chain
graph is a bipartite graph whose neighbourhoods on one side are nested. From the adjacency matrix of a graph
on $n$ vertices, a classical randomized algorithm needs $\Theta(n^2)$ queries to recognize either class. The
four-vertex pattern suggests about $n^{3/2}$ quantum queries, and no quantum result was known to us. This result recognizes both classes with $\tilde O(n)$ quantum queries,
$O(n \log^4 n)$ for threshold graphs, and $\Omega(n)$ queries are needed. The algorithm is explicit: it learns
a nested 0/1 matrix, with equal rows allowed, by Grover search and a randomized halving argument.
Correctness given correct searches, and the expected query count for threshold graphs, are formalized in Lean,
assuming the guarantee of Grover search with an unknown number of solutions and the quantum lower bound for OR. The bounded-error statement and the cost for chain graphs are a Claim.

%% file: summaries/quantum-matching-queries.tex
A maximum matching is a largest set of pairwise disjoint edges of a graph. For general $n$-vertex graphs given
by adjacency matrix queries, the best known quantum algorithm uses $O(n^{7/4})$ queries, through a guessing
tree argument, while the lower bound is $\Omega(n^{3/2})$, and closing this gap is open. This entry records a
short result for graphs without short odd cycles. It starts from a half-integral optimal solution of the
fractional matching relaxation, whose odd cycles are the only obstacle to an integral matching, and then finds
a maximum matching with $\tilde O(n^{3/2}\sqrt{1+\kappa})$ queries, where $\kappa$ is the number of odd cycles
in that solution. If the graph has odd girth $g$, the length of its shortest odd cycle, then $\kappa \le n/g$,
which gives $\tilde O(n^{3/2}\sqrt{1+n/g})$ queries with no promise on the input. This is polynomially below
$n^{7/4}$ when $g \ge n^{1/2+\Omega(1)}$. The result has a written proof and is a Claim; it is not formalized
in Lean.

%% file: summaries/string-cover-queries.tex
A string $C$ covers a string $S$ if every position of $S$ lies in an occurrence of $C$. Covers, also called quasiperiods, generalize periods and are a classical topic of stringology and combinatorics on words. In the quantum query model, where a query returns one character of $S$, the question is how many characters must be read to find the shortest cover, or all covers. Classically this takes $\Theta(n)$ queries for a string of length $n$, and to our knowledge no quantum result on covers was known. This result gives $O(\sqrt n\log^4 n)$ queries for the shortest cover and $O(\sqrt n\log^5 n)$ for all covers, returned as $O(\log n)$ arithmetic progressions of lengths, with a lower bound of $\Omega(\sqrt n)$ for both. The algorithm uses the structure of borders, which fall into few arithmetic progressions, to keep the candidates few, and tests each candidate by Grover search over local windows with quantum pattern matching. The combinatorics and the cost arithmetic are in Lean; the composition of the quantum subroutines is a Claim.

%% file: summaries/dominator-tree-queries.tex
In a directed graph with a root $r$, a vertex $d$ dominates $w$ if every path from $r$ to $w$ passes through $d$, and the dominator tree records the immediate dominator of each vertex. Dominator trees are used in compilers and program analysis. With strong bridges and strong articulation points, the edges and vertices whose removal increases the number of strongly connected components, they describe how a graph depends on single elements. In the adjacency-matrix query model these problems need $\Theta(n^2)$ queries classically, while quantum depth-first search and strongly connected components were known in $O(n^{3/2})$ queries. This result gives $\Theta(n^{3/2})$ quantum queries in the matrix model for the dominator tree, the bridges of a flow graph, strong bridges and strong articulation points, and $O(\sqrt{nm}\log n)$ queries in the array model, with $m$ edges. Correctness and the reductions are proved in Lean; the lower bounds there assume a published $\Omega(n^{3/2})$ quantum lower bound for graph connectivity, and the query count of the algorithm is a Claim.

%% file: summaries/lp-type-queries.tex
LP-type problems form an abstract framework, given by a monotone and local value function on sets of $n$ constraints, that covers linear programming in fixed dimension, the smallest enclosing ball and the distance between convex hulls. Their combinatorial dimension $\delta$, the largest size of a basis, governs the cost of randomized sampling algorithms. Classically all $n$ constraints must be read. Quantum algorithms were known for fixed-dimensional linear programming and the smallest enclosing ball with $\tilde O(\sqrt n)$ queries, with a dependence on the dimension that is not polynomial, and for exact linear programming with $\tilde O(\sqrt n\,d^3)$ row queries. This result gives $O(\delta^2\sqrt n\log n+\delta\sqrt n\log^{3/2}n)$ quantum queries for every LP-type problem, polynomial in $\delta$, plus $O(\delta\log n)$ calls to a solver on $O(\delta^2+\log n)$ constraints, which make no queries. The algorithm samples constraints and finds violated ones by Grover search. The bound counts queries only, not gates. The failure probability and the expected cost are proved in Lean, assuming Grover search and the sample sizes; the rest is a Claim.

%% file: summaries/minimum-arborescence-queries.tex
A spanning arborescence of a directed graph gives every vertex except a root one parent, so that following parents always leads to the root. Finding one of minimum total weight, the directed version of the minimum spanning tree problem, is classically solved in polynomial time by a cycle-contraction algorithm. This result studies its quantum query complexity, where the graph is read through an oracle, either as an adjacency matrix or as lists of entering edges with weights. Classical algorithms need $\Theta(m)$ queries on graphs with $n$ vertices and $m$ edges. The result gives a bounded-error quantum algorithm with $O(\sqrt{nm}\,\log^3 n)$ queries, a single-pass form of the cycle-contraction algorithm driven by a quantum minimum-finding subroutine, and a lower bound of $\Omega(\sqrt{nm})$, so the complexity is $\sqrt{nm}$ up to logarithmic factors. The upper bound is close to a corollary of known results on quantum graph algorithms. Correctness, the output certificate and the lower-bound reductions are proved in Lean, the query count in Lean assuming the subroutine bound, and the error bound is a Claim.

%% file: summaries/matrix-product-verification-queries.tex
Matrix product verification asks whether $AB = C$ for given $n \times n$ matrices $A$, $B$ and $C$. It can be cheaper than computing the product, and it is a standard problem of quantum query complexity, where each query reads one matrix entry through a quantum oracle. A quantum walk algorithm decides it with $O(n^{5/3})$ queries over any ring, and a matching lower bound $\Omega(n^{5/3})$ had been proved before, so the quantum query complexity is $\Theta(n^{5/3})$. The contribution here is a new proof of the lower bound. Over the field $\mathbb{F}_2$, the lower bound is machine-checked in Lean, for algorithms given as sequences of unitaries interleaved with phase queries to single entries. A short written proof with an explicit linear-algebra gadget, in which the averaged acceptance probability is exactly a sum of juntas, extends the bound to every ring with unit that has a nonzero element of finite additive order, such as any finite field or $\mathbb{Z}/m$, even when $C$ is fixed and known. The Lean proof covers the $\mathbb{F}_2$ case only.

%% file: summaries/minimum-cut-array-queries.tex
The minimum cut of a weighted graph is the least total weight of edges whose removal disconnects it; for unit
weights it is the edge connectivity. In the adjacency array model a quantum algorithm queries the degree of a
vertex and the name and weight of its $i$-th neighbour. For $n$ vertices, $m$ edges and weights in
$[1,\tau]$, the best known algorithm uses $\tilde O(\sqrt{mn\tau})$ queries, while on dense graphs the lower
bounds were $\Omega(n)$ for $\tau = 1$, $\Omega(n^{3/2})$ for $\tau > 1$ and $\Omega(\tau n)$. This result
proves that $\Omega(n^{3/2}\sqrt{\tau})$ queries are needed for $1 \le \tau \le n/4$, by the polynomial method
on dense graphs whose minimum cut is twice the Hamming weight of a hidden bit string. With the known
algorithm, the quantum query complexity of minimum cut on dense graphs is $\tilde\Theta(n^{3/2}\sqrt{\tau})$,
and edge connectivity of dense simple graphs is $\tilde\Theta(n^{3/2})$, also shown independently in later
work. Below dense graphs a factor $n/\sqrt{m}$ stays open. The lower bound is machine-checked in
Lean, assuming the degree bound for exact counting; the upper bound is cited.

%% file: summaries/st-minimum-cut-queries.tex
For two vertices $s$ and $t$ of a simple undirected graph, the $s$-$t$ minimum cut is the least number
$f = \lambda_{st}$ of edges whose removal separates them, equal to the maximum flow value. In the adjacency
list model a query returns a degree or the $i$-th neighbour of a vertex. For $n$ vertices and $m$ edges the
previous best algorithm used $\tilde O(\sqrt{m}\,n^{5/6})$ queries, so $\tilde O(n^{11/6})$, and the lower
bound on dense graphs was $\Omega(n)$. This result computes $\lambda_{st}$ and a minimum cut with
$\tilde O(\sqrt{mn} + n(mf)^{1/4})$ queries, at most $\tilde O(n^{7/4})$, and $\tilde O(n^{3/2})$ at minimum
degree $\Omega(n)$, which is tight by a lower bound of $\Omega(n^{3/2})$ on dense graphs, also shown
independently. It combines a quantum spectral sparsifier, offline contraction and Grover search for the
remaining crossing edges. A later bound of $\tilde O(n + \min\{m, n^{3/2}\})$ is smaller in most ranges; this
one stays smaller for $n^{4/3} f^{1/3} < m < n^2/f$. The result is a Claim; its deterministic core is in Lean,
with successive shortest paths, the sparsifier and the strengths as hypotheses.

%% file: summaries/k-distinctness-success-probability.tex
In the $k$-distinctness problem a quantum algorithm reads a string of length $n$ and must decide whether some value occurs at least $k$ times. Its bounded-error quantum query complexity is known to be $\Theta(n^{3/4-1/(4(2^k-1))})$, and the proof of the lower bound also limits the success probability of an algorithm with fewer queries: on its hard inputs, $T$ queries succeed with probability $O(1/n + T^{e}/n^{e-1})$ with $e = 4-2^{2-k}$, so $O(1/n + T^{7/2}/n^{5/2})$ for $k=3$. That bound was known to be attained only at the bounded-error point $T = n^{5/7}$ for $k=3$. This result shows that the second term is attained on a whole range of query budgets. For every $k \ge 3$, nested Grover search reaches it, up to constant factors, for $n^{1-2^{k-1}/(2^k-1)} \le T \le \sqrt{n}$. For $k=3$, a partial run of the nested-update quantum walk for 3-distinctness extends this to $\sqrt{n} \le T \le n^{5/7}$, up to polylogarithmic factors, so the success probability is $\tilde\Theta(T^{7/2}/n^{5/2})$ for all $n^{3/7} \le T \le n^{5/7}$. The result is a Claim; the exponent arithmetic is machine-checked in Lean.

%% file: summaries/clique-quantum-query-lower-bounds.tex
Subgraph finding asks whether an $N$-vertex graph, given by its adjacency matrix, contains a fixed pattern such as a clique $K_k$, where each query reads one entry of the matrix. It is a standard test case of quantum query complexity, and even for triangles the gap between lower and upper bounds is open. Before this result, the best quantum lower bounds were $\Omega(N^{13/12})$ for $K_4$ and $K_5$, implied by the triangle lower bound, and $N^{11/10-o(1)}$ for $K_6$. This result extends the triangle lower bound, which compares random inputs that contain exactly one planted copy with pattern-free random inputs, to cliques. Because planting a larger clique rarely creates a second copy, the random inputs can be denser, and the bound improves with the density. It gives $\Omega(N^{11/10})$ for $K_4$, $\Omega(N^{10/9})$ for $K_5$ and $\Omega(N^{47/42})$ for $K_6$, for detection and for finding by bounded-error quantum algorithms. The same bounds follow for every connected graph of chromatic number 4, 5 and at least 6, respectively. The result is a Claim with a written proof; its counting steps are checked by script.

%% file: summaries/two-connected-subgraph-quantum-lower-bounds.tex
Detecting a fixed graph $H$ as a subgraph of an $N$-vertex graph, with one quantum query per entry of the adjacency matrix, is a central problem of quantum query complexity. For bipartite $H$, such as the four-cycle, only the linear bound $\Omega(N)$ was known; superlinear bounds $N^{\beta_r-o(1)}$ were known for $K_{r,r}$ with $r \ge 10$, and $\Omega(N^{13/12})$ for every non-bipartite $H$. This result proves that every bounded-error quantum algorithm that detects or finds a fixed 2-connected graph $H$ on $v$ vertices makes $\Omega(N^{1+1/(6(v-1))})$ queries. For the four-cycle this is $\Omega(N^{19/18})$, and to our knowledge these are the first superlinear bounds for even cycles, for $K_{r,r}$ with $r \le 9$ and for unbalanced $K_{a,b}$. The proof runs the triangle lower bound on a blow-up of $H$. A block reduction carries the bound to many graphs with cut vertices, such as several four-cycles sharing a vertex or two windmills of four-cycles joined by a path, and to disconnected $H$ through their largest component with a cycle. The result is a Claim; graph facts and counting are checked by script.

%% file: summaries/complete-bipartite-quantum-lower-bounds.tex
In the adjacency matrix model a quantum algorithm reads an $N$-vertex graph one entry at a time and must decide whether it contains a fixed pattern, here the complete bipartite graph $K_{a,b}$. Lower bounds for such bipartite patterns are hard in quantum query complexity, because the linear bound $\Omega(N)$ is easy and the classical triangle methods do not apply directly. A general bound for 2-connected patterns gives $\Omega(N^{1+1/(6(a+b-1))})$, and bounds $N^{\beta_r-o(1)}$ for $K_{r,r}$ are known that are larger for $r \ge 11$. This result counts the extensions of larger subpatterns in random inputs, with a polynomial concentration inequality, which permits denser hard inputs. It gives $\Omega(N^{7/6-\theta/6})$ with $\theta = (3a+3b-8)/(3(a-1)b+1)$ for $3 \le a \le b$, for example $\Omega(N^{41/38})$ for $K_{3,3}$ and $\Omega(N^{615/542})$ for $K_{10,10}$; to our knowledge these are the best bounds for $K_{r,r}$ with $3 \le r \le 18$. It also gives $\Omega(N^{15/14})$ for $K_{2,b}$ with $b \ge 4$, and $\Omega(N^{11/10})$ for the octahedron, above $N^{13/12}$. The result is a Claim; closed forms and comparisons are checked by script.

%% file: summaries/tree-subgraph-detection.tex
Subgraph detection asks whether an $n$-vertex graph, given by its adjacency matrix, contains a fixed graph $T$
as a subgraph, not necessarily induced. Every $T$ with an edge needs $\Omega(n)$ quantum queries, and the
question is which patterns reach this bound. For trees, linear quantum query complexity was known for paths,
subdivided claws and stars with two subdivided legs, and up to a logarithmic factor for trees of diameter at
most 4. Other trees had only the general bound $\tilde O(n^{3/2-1/(\mathrm{vc}(H')+1)})$, where $H'$ is $T$
without its leaves, for example $n^{7/6}$ for a path on six vertices with one extra leaf at each middle
vertex. This result covers every tree formed by a path with any numbers of leaves attached to three
consecutive path vertices, and shows that detecting it takes $\Theta(n)$ queries, with $|T|^{O(|T|)}\,n$
queries for the upper bound. The algorithm combines colour coding with a reduction to $s$-$t$ connectivity in
an auxiliary graph, decided by a span program. The window lemma and the copy construction are machine-checked
in Lean; the span program witness sizes are a Claim.

%% file: summaries/cluster-graph-recognition.tex
A cluster graph is a disjoint union of cliques, or equivalently a graph with no induced path on three
vertices. Given the adjacency matrix of an $n$-vertex graph, a
classical algorithm needs $\Theta(n^2)$ queries to decide whether it is a cluster graph, since the complete
graph and the complete graph minus one edge differ in one entry. In quantum query complexity the lower bound
is $\Omega(n)$, and the general algorithms for patterns on three vertices suggest $\tilde O(n^{4/3})$ or about
$n^{9/7}$ queries, which do not cover induced patterns. This result decides the property with $\Theta(n)$ quantum
queries and one-sided error: a cluster graph is always accepted, and a rejection comes with an induced path on
three vertices. It rests on a combinatorial lemma: in a graph that is not a cluster graph, some vertex has at
least half of its neighbours with a different closed neighbourhood. The same bound holds for complete
multipartite graphs. The combinatorics, the arithmetic of the query count and the lower
bound are in Lean; the quantum search primitives are a Claim.

%% file: summaries/largest-empty-rectangle-queries.tex
The largest empty square or rectangle in a 0/1 map is a classical problem of computational geometry. Here the map is an $n \times n$ grid read by quantum queries, one cell per query. Classically the
largest empty square and the largest empty rectangle by area need $\Omega(n^2)$ queries. The previous best quantum
bounds were $O(n^{1.5}\log n\log\log n)$ for the square and $O(n\sqrt{d}\log n\log\log n)$ for the rectangle with a
fixed number $d$ of rows, against lower bounds $\Omega(n)$ and $\Omega(\sqrt{nd})$, and no quantum speedup was
known for the largest area. This result gives $O(n\log n)$ queries for the square, $O(n(1+\log d))$ for $d$ rows
and $O(n\log^2 n)$ for the largest area, with $\Omega(n)$ for every $d$, so all three are $\tilde\Theta(n)$. The
algorithms combine quantum minimum finding with the general adversary bound. In one dimension, the longest empty segment, the longest run of identical
characters and the longest increasing substring take $\Theta(\sqrt{n})$ queries, against $O(\sqrt{n\log n})$.
These are claims with written proofs, checked by script, with lemmas machine-checked in Lean.

%% file: summaries/subtraction-games-queries.tex
In a subtraction game two players take turns removing stones from a pile of $n$, the allowed moves are given by a
triangular 0/1 matrix, and a player who cannot move loses. Deciding the winner is the basic case of solving a game
on a directed acyclic graph, and a quantum algorithm reads the move matrix by queries, one entry per query.
Classically $\Theta(n^2)$ queries are needed, and a quantum algorithm with $O(n^{3/2}\log n)$ queries was known.
This result shows that the quantum query complexity is $\Theta(n^{3/2})$. The lower bound $\Omega(n^{3/2})$ embeds a
parity of ORs into a game, using that the value of a position is the NAND of the values of its moves, and applies
the adversary method. The upper bound $O(n^{3/2})$ removes the logarithmic factor. The same bound holds for deciding
whether the last vertex of a graph lies in its lexicographically first maximal independent set. The embedding and
the adversary counts are machine-checked in Lean, assuming the classical adversary bound; the upper bound is a
claim with a written proof.

%% file: summaries/histogram-rectangle-queries.tex
The largest rectangle under a histogram of $n$ bars is a standard problem of algorithm design: classically it
takes $\Theta(n)$ queries and is solved in $O(n)$ time with a stack. In quantum query complexity a query returns
one bar height, and the previous bound was the trivial $O(n)$. This result computes the largest area exactly with
$O(\sqrt{nH}\log n)$ quantum queries, where $H$ is the number of distinct heights, without knowing $H$ or the
heights in advance, and with $O(\sqrt{nH})$ queries when the set of heights is known. For a histogram with $V$
valleys, maximal runs of equal heights lower than both neighbours, it uses $O(\sqrt{nV}\log n+\sqrt{n}\log^2 n)$
queries, so sorted heights take $\tilde\Theta(\sqrt{n})$. The area within a factor $1+\varepsilon$ takes
$O(\sqrt{n\log n/\varepsilon})$ queries, and $\Omega(\sqrt{n})$ queries are needed for any factor, already for two
heights. The algorithms rest on records, the positions where the running minimum drops when moving outward from a
bar, and use Grover search and quantum minimum finding over them. These are claims with written proofs; the record
and threshold lemmas are machine-checked in Lean.

%% file: summaries/known-pattern-matching-queries.tex
String matching asks whether a pattern of length $m$ occurs in a text of length $n$, a basic problem of
stringology. Here the pattern is known in advance and the text is read by quantum queries, one character per query.
The previous best bounds in quantum query complexity were $O(\sqrt{n\log m})$, and $O(\sqrt{n\log p})$ for a
pattern of period $p$, over an alphabet of constant size, and $O(\sqrt{n\log m}+\sqrt{m\log^3 m\log\log m})$. This
result gives $O(\sqrt{n})$ quantum queries for every known pattern over every finite alphabet, and finds an
occurrence within the same bound. A lower bound of $\Omega(\sqrt{n})$ holds for every $m \le n$ in the worst case
over patterns, so the quantum query complexity is $\Theta(\sqrt{n})$. The algorithm cuts the starts into blocks of
about $m/4$, learns the text part shared by all starts of a block with oracle identification, and uses the
periodicity lemma of strings to reduce each block to one test. These are claims with written proofs, checked by
script; the period lemmas are machine-checked in Lean.

%% file: summaries/known-dictionary-matching-queries.tex
Dictionary matching asks whether any of $d$ patterns of length $m$ occurs in a text of length $n$, the multi-pattern
form of string matching. Here the dictionary is known in advance, the alphabet has constant size, and the text is
read by quantum queries, one character per query. Grover search over the patterns with an optimal single-pattern
algorithm, or over blocks of starts that are read in full, gives $O(\min(\sqrt{dn},\sqrt{nm}))$ queries. This
result gives $O(\sqrt{n(1+\log d)})$ quantum queries and finds an occurrence within the same bound, so the factor
$\sqrt{d}$ or $\sqrt{m}$ becomes $\sqrt{\log d}$. It uses the blocks and periodicity arguments of matching a single
known pattern, with breaks of the text periodicity that all patterns share. A lower bound of $\Omega(\sqrt{nk})$
holds for a dictionary of $\binom{m-1}{k}$ patterns over three letters. So the upper bound is optimal for a constant
number of patterns, optimal up to a factor $\sqrt{\log(m/k)}$ for these dictionaries, and optimal up to a constant
for some dictionaries with $2^{\Theta(m)}$ patterns. These are claims with written proofs, checked by script.

%% file: summaries/minimal-string-rotation-queries.tex
The minimal rotation of a string is its lexicographically least cyclic shift. It is a standard primitive of
stringology, together with the minimal and the maximal suffix. In quantum
query complexity, where a query returns one character of a string of length $n$, the best algorithms for the search
version used $\sqrt{n}\cdot 2^{O(\sqrt{\log n})}$ queries, while $\tilde O(\sqrt{n})$ was known only for the
decision version, which asks whether the minimal rotation starts at a given position. This result finds the minimal
rotation, the minimal suffix, the maximal suffix and the maximal rotation with $\tilde O(\sqrt{n})$ queries, so with
the known $\Omega(\sqrt{n})$ lower bound their quantum query complexity is $\tilde\Theta(\sqrt{n})$. More generally,
it finds the least start of a minimal substring of any length $\ell$. The algorithm doubles the length of the
minimal substring it knows; each step is one quantum minimum finding over blocks of starts, and an exclusion rule
leaves at most two candidates per block. These are claims with written proofs, checked by script; the exclusion
rule is machine-checked in Lean.

%% file: summaries/minimal-string-rotation-queries-2.tex
A Lyndon word is a string that is strictly smaller, in lexicographic order, than all of its proper rotations. Lyndon
words give the Lyndon factorization of strings and appear in many algorithms on periodic strings and in text
compression, and the longest Lyndon substring is a basic question of stringology. In quantum query complexity, where
a query returns one character of a string of length $n$, the previous best algorithm used $n^{1/2+o(1)}$ queries.
This result finds a longest Lyndon substring with $\tilde O(\sqrt{n})$ queries, so with the known $\Omega(\sqrt{n})$
lower bound its quantum query complexity is $\tilde\Theta(\sqrt{n})$. The algorithm takes the $\tilde O(\sqrt{n})$
minimal suffix algorithm of the minimal rotation result and finds the length with a search for the next smaller
suffix. An example about rotations of prefixes of Lyndon words hints at a possible gap in one step of the earlier
$n^{1/2+o(1)}$ algorithm. This is a claim with a written proof, checked by script; the example for the possible gap
is machine-checked in Lean.

%% file: summaries/two-palindromes-property-testing.tex
Property testing asks to tell, with few queries, whether an input has a property or is far from every input that
has it. A studied example among formal languages is the set of words $uu^rvv^r$, the concatenations of two even
palindromes, where $u^r$ is $u$ reversed. An $\varepsilon$-tester accepts every such word and rejects every word of
length $n$ that differs from all of them in at least $\varepsilon n$ positions, each with probability at least
$2/3$. Classically $\Omega(\sqrt{n})$ queries are needed, and the best quantum tester used
$O(n^{1/3}\log n/\varepsilon)$ queries. This result gives a quantum $\varepsilon$-tester with
$O(\log n/\varepsilon)$ queries, and the same bound for testing whether a string $y$ is a cyclic shift of a string
$x$, with no promise that the letters are distinct. The tester reads the two palindromes as a hidden reflection of
the cyclic word and finds its axis from coset states, as in the dihedral hidden subgroup problem. These are claims
with written proofs, checked by script, with lemmas machine-checked in Lean.

%% file: summaries/two-dimensional-pattern-matching-queries.tex
Two-dimensional pattern matching asks whether an $m\times m$ pattern occurs as a block of an $n\times n$ text, the
analogue of string matching for images. In quantum query complexity a query returns one entry. Grover
search over the positions with an inner search for a mismatch takes $O(nm)$ queries, and reading the pattern rows
as letters in the one-dimensional $\tilde O(\sqrt{n}+\sqrt{m})$ algorithm gives $\tilde O(n\sqrt{m})$. This result
gives $O(n\sqrt{m}\log^4 n)$ queries in general and $O(n\sqrt{m})$ for every pattern known in advance, with a lower
bound of $\Omega(n)$ for every pattern size. For patterns whose central square has no period shorter than $m/8$ it
gives $O(m^2+n)$, and $O(n)$ for a known pattern, which is optimal for such known patterns that leave out some
letter. Patterns periodic along a lattice that covers side $\lfloor m/2\rfloor$ take $O(m^2+n\log^2 m)$. An
algorithm with $\tilde O(n)$ queries for every pattern, with a witness table computed in advance, was posted on the
same day as the bound for known patterns. These are claims with written proofs, checked by
script; block lemmas are in Lean.

%% file: summaries/known-pattern-wildcards-queries.tex
Pattern matching with wildcards asks whether a pattern of length $m$ with $k$ wildcards occurs in a text of length
$n$, where a wildcard matches any letter. The pattern is known in advance and the text is read by quantum queries,
one character per query. A Grover search over the starts with an inner search for a mismatch costs
$O(\sqrt{(n-m+1)f})$ queries for $f$ fixed letters, and $\tilde O(\sqrt{nk})$ follows from quantum pattern matching
with $k$ mismatches. Let $\ell$ be the longest run of fixed letters in the pattern. This result gives
$O(\sqrt{(k+1)m(1+(n-m)/\ell)})$ quantum queries for every pattern over every finite alphabet, with no logarithmic
factors. So a constant number of wildcards gives quantum query complexity $\Theta(\sqrt{n})$ in the worst case over
patterns, and a run of fixed letters of length $\Omega(m)$ gives $O(\sqrt{n(k+1)})$. The algorithm works in blocks around a longest run, with
periodicity arguments as for a pattern without wildcards. This is a claim with a written proof, checked by script;
the candidate lemmas are formalized in Lean.

%% file: summaries/quantum-monotonicity-testing.tex
Distribution testing asks whether an unknown distribution $p$ on $[n]$ has a property or is $\varepsilon$-far from it in total variation distance. For monotone (non-increasing) distributions, classical testers need $\Theta(\sqrt n/\varepsilon^2)$ samples for $\varepsilon>n^{-1/4}(\log n)^{1/2}$. In the quantum model the tester gets the code that samples $p$, a unitary that prepares a purification of $p$, and its inverse, and the cost counts their uses; uniformity testing, a special case, costs $O(n^{1/3}/\varepsilon^{4/3})$ there. This result gives a computationally efficient quantum tester for monotonicity with $\tilde O(n^{1/3}/\varepsilon^{4/3}+\log(n)/\varepsilon^4)$ uses of the code for $2/\sqrt n\le\varepsilon\le1$, at most the classical bound in every regime up to polylogarithmic factors. It learns the masses of buckets of geometrically growing length, forms a hypothesis that dominates every monotone $p$, and reduces to the quantum uniformity tester. A lower bound $\Omega(n^{1/3})$ for constant $\varepsilon\le0.4$ shows that the dependence on $n$ is tight. The result is a written proof, checked by script.

%% file: summaries/small-cuts-array-queries.tex
The edge connectivity $\lambda$ of a graph is the least number of edges whose removal disconnects it, and
$f = \lambda_{st}$ is the least number that separates two given vertices $s$ and $t$, equal to the maximum
$s$-$t$ flow. Both are studied here for simple graphs with $n$ vertices and $m$ edges in the adjacency array
model of quantum query complexity, where a query returns a degree or an entry of a neighbour list. Known
bounds were $\tilde O(\sqrt{mn})$ for $\lambda$, $\tilde O(n + \min\{m, n^{3/2}\})$ for $\lambda_{st}$, and
$\min\{m, \tilde O((f+1)\sqrt{mn})\}$ for a maximum flow by augmenting paths. Using a sparse certificate of
edge-disjoint spanning forests, the result gives $O(n(\lambda+1)^{3/2}\log n)$ queries for $\lambda$ and a
minimum cut, so $\tilde\Theta(n)$ for bounded $\lambda$, and $O(n(f+1)^{3/2}\log n)$ and
$\tilde O(\sqrt{mn(f+1)})$ queries for $\lambda_{st}$, a minimum cut and a maximum flow. A maximum flow then
takes $o(m)$ queries when $f = o(m/n)$, up to logarithmic factors, against $f = o(\sqrt{m/n})$ for augmenting
paths. The results are a Claim; the certificate and the arithmetic of the counting lemmas are in Lean.

%% file: summaries/stock-transactions-queries.tex
The stock trading problem asks for the largest total profit of at most $t$ buy and sell transactions with disjoint
time intervals over $n$ daily prices, a textbook problem of dynamic programming. Here the prices are integers in
$[0,W]$ and a quantum algorithm reads them by queries, one price per query. The previous best quantum bounds were
$O(\sqrt{n\log^{2t-1}n})$ for constant $t$ and $\sqrt{n}\cdot\exp(O(\log^2 t+\log t\cdot\log\log n))$, both
independent of $W$; for $t=n^{\delta}$ the second exceeds the trivial $n$ queries. This result gives
$O(\sqrt{nt}\cdot\log(W+2)\cdot\mathrm{polylog}\,n)$ queries, and a lower bound of $\Omega(\sqrt{nt})$ for
$t\le n/4$ is implied by known results, so for prices of polynomial size the quantum query complexity is
$\tilde\Theta(\sqrt{nt})$. To our knowledge this is the first sublinear bound for a polynomial number of
transactions. The algorithm uses a classical Lagrangian fee search, solves each fee problem with a threshold zigzag,
and finds the phases of the zigzag one by one with a quantum single-transaction subroutine. These are claims with
written proofs, checked by script; two lemmas and the cost of one run are machine-checked in Lean.

%% file: summaries/tournament-kings-queries.tex
A tournament orients every pair of $N$ vertices, as in a round robin competition, and a vertex is a king if it
reaches every other vertex by a directed path of length at most two. The question here is whether every vertex is a
king, that is, whether the tournament has diameter at most two. In quantum query complexity a query returns the
orientation of one pair, and nested Grover search gives $O(N^{3/2})$ queries. This result shows that the problem is
equivalent to Orthogonal Vectors, which asks whether two of $n$ Boolean vectors of length $n$ have disjoint
supports, up to constant factors in the instance size: $3m+4$ vertices encode $m$ vectors, and $2N+2$ vectors encode
$N$ vertices, with one query per query. Known bounds for Orthogonal Vectors then give $\Omega(N^{5/4})$ and
$\tilde O(N^{17/12})$. Computing the set of all kings, the uncovered set, is a different problem with $N$ output
bits. Both encodings are machine-checked in Lean and checked by script; the transfer of query costs is a claim with
a written proof.

%% file: summaries/zigzag-persistence-lower-bound.tex
A temporal graph is a sequence of $m$ graphs on $n$ vertices, and zigzag persistence, a tool of topological data analysis, tracks how its cycles appear and disappear over time. Each cycle class is a bar with a lifetime, and the degree-$r$ total persistence $S_r$ sums the $r$-th powers of the normalized lifetimes. The task is to estimate $S_r$ to additive error $\varepsilon n$ under the promise $S_r \le K$, with quantum queries to the edges of the snapshots. A quantum algorithm with $\tilde O(\sqrt{m(K+n)}/\varepsilon)$ queries is known. The lower bounds were $\Omega(K\sqrt{m}/(\varepsilon n))$ for every $r$, and $\Omega(\sqrt{mK}/\varepsilon)$ only for $r$ of logarithmic size; whether fixed power weights are easier on sparse instances was an open question. This result proves, for every fixed $r \ge 2$ and large enough $m$, the lower bound $\Omega((\sqrt{mK}/\varepsilon)\cdot(K/n^2)^{1/(2(r-1))})$: the same order as before for $r = 2$, larger for $r \ge 3$, and within a factor $(n^2/K)^{1/(2(r-1))}$ of the upper bound. The proof places decoy rows into the adversary method for real-valued outputs. The result is a Claim, checked by script.

%% file: summaries/frequency-moments-lower-bound.tex
The $k$-th frequency moment $F_k = \sum_j n_j^k$ of a string of length $N$, where $n_j$ counts the occurrences of symbol $j$, is a statistic of data streams. A quantum algorithm with symbol queries must estimate $F_k$, for fixed $k \ge 3$, within a constant relative error; the related task estimates the Rényi entropy $H_k$ of a distribution on $[n]$ with purified query access, within a constant additive error. Known lower bounds were $\Omega(N^{1/3})$ and $\Omega(N^{1/2-1/(2k)})$, and known algorithms give $\tilde O(N^{4/9})$ for $k=3$ and $\tilde O(N^{1/2})$ for $k=4$. This result proves $\Omega(N^{a_k})$ for $F_k$ and $\Omega(n^{a_k})$ for $H_k$ with $a_k = (2^{k-1}-1)/(2^k-1)$, so $\Omega(N^{3/7})$ for $k=3$ and $\Omega(N^{7/15})$ for $k=4$. The proof combines a known lower bound theorem and the hard instances of $k$-distinctness with a moment gap. When every symbol occurs at most a constant number of times, a counting version of multicollision finding gives $O(N^{a_k})$, so the bound is tight there. The result is a Claim; the moment gap lemma and the threshold step are machine-checked in Lean, with script and simulation checks for the rest.

%% file: summaries/vertex-cover-lp-kernel-queries.tex
Parameterized vertex cover asks to find a set of at most $k$
vertices that touches every edge of a graph on $n$ vertices, or decide that none exists; equivalently, find a
clique of size at least $n-k$ in the complement. In the adjacency matrix model of quantum query complexity, an
algorithm learns the graph only by asking whether a pair of vertices is an edge. The best known algorithm used
$O(\sqrt k\, n + k^{3/2}\sqrt n)$ queries, against a lower bound $\Omega(\sqrt k\, n)$ for $k \le
(1-\varepsilon)n$, so the complexity was settled only for $k = O(\sqrt n)$. This result gives
$O(\sqrt k\, n + k^2)$ queries, so $\Theta(\sqrt k\, n)$ for $k = O(n^{2/3})$, and smaller than the previous
bound by the factor $\min(k/\sqrt n, \sqrt{n/k})$ for $\sqrt n \le k \le n$. The algorithm computes the half-integral LP kernel from a maximum matching
of the bipartite double cover, found with known quantum matching algorithms. The result is a Claim; LP
feasibility, the output step and the search cost are checked in Lean, and the bound by script.

%% file: summaries/ellipsoid-volume-queries.tex
Estimating the volume of a convex body in $\mathbb{R}^d$ from a membership oracle is a classical problem of
geometric algorithms. Its quantum query complexity is known only up to a polynomial gap: $\tilde O(d^{5/2} +
d^{3/2}/\varepsilon)$ queries for all convex bodies and relative error $\varepsilon$, against a lower bound
$\Omega(d)$ for $\varepsilon = 1/4$ that already holds for origin-centred ellipsoids. On that class, separation
oracles built from membership queries give $\tilde O(d)$. This result treats ellipsoids $K = \{x : x^{\mathsf T}
A x \le 1\}$ with $B(0,r) \subseteq K \subseteq B(0,R)$ and exact quantum membership queries. It estimates
$\mathrm{vol}(K)$ within relative error $\varepsilon$, and recovers $A$ entrywise, with $O(d \log d \cdot
\log(dR/(r\varepsilon)))$ queries, with explicit constants.
So on the class of the lower bound the query complexity is $\Theta(d)$ up to a factor $\log^2 d$ for constant
$\varepsilon \le 1/4$. The method uses bisection along rays and the quantum gradient algorithm, applied to a
difference of the squared gauge of $K$ that is exactly linear. The result is a Claim, checked by script.

%% file: summaries/half-graph-learning-lower-bound.tex
A half graph is the bipartite graph whose $n \times n$ adjacency matrix is lower triangular, with $M[i,j] = 1$ exactly when $i \ge j$. In the learning problem its columns are permuted by an unknown permutation $\pi$, so $M[i,j] = [i \ge \pi(j)]$, and a quantum algorithm must recover $\pi$ with edge queries. Equivalently, it must sort a list that is a permutation of $[n]$ using only threshold comparisons of the form ``is $X[j] \ge i$?''. Binary search in every column gives $O(n \log n)$ queries, while the known quantum lower bound was $\Omega(n)$, and the bound $\Theta(n \log n)$ was conjectured. This result proves the lower bound $\Omega(n \log n)$, so the quantum query complexity is $\Theta(n \log n)$, as conjectured. The proof is a spectral adversary bound over exchanges of two columns, weighted by $1/|\pi(j)-\pi(j')|$, with a classical inequality of Hilbert type as for ordered search. The result is a Claim; the row sum, the block bijection and the triangle step are machine-checked in Lean, and the bound is checked by script for $n \le 7$.

%% file: summaries/quantum-delta-plus-one-colouring.tex
A graph of maximum degree $\Delta$ always has a proper colouring with $\Delta+1$ colours, found greedily, but
reading the graph is expensive. With degree, neighbourhood and adjacency queries on $n$ vertices, classical
algorithms need $\tilde\Theta(n^{3/2})$ queries, and the best known quantum algorithm used $\tilde
O(n^{4/3})$, with $\tilde O(n^{5/4})$ named as a target. This result reaches that target in quantum query
complexity: a quantum algorithm finds a $(\Delta+1)$-colouring with $O(\min\{n\sqrt\Delta \log n,\
n^{3/2}\Delta^{-1/2}\log^2 n\}) = \tilde O(n^{5/4})$ queries. It also gives $\tilde O(n^{5/4})$ for
$(1+\varepsilon)\Delta$-colouring with $\varepsilon\Delta \ge 1$, without the earlier factor $1/\varepsilon$.
The algorithm uses palette sparsification, in which every vertex samples a short list of colours and only the
edges between vertices with overlapping lists matter, and Grover search finds all of these conflict edges. The
result is a Claim; the correctness step, the bound on overlapping pairs of lists and the cost arithmetic are
checked in Lean, and the bound by script.

%% file: summaries/quantum-local-search-congestion.tex
Local search asks for a local minimum of a function $f$ on the vertices of a graph, a vertex whose value is at
most that of every neighbour, where $f$ is given by an oracle. It is the model problem of the class PLS of
total search problems, and its quantum query complexity measures how much quantum computers can gain on it.
For a connected graph with $n$ vertices, a known lower bound is $\Omega(n^{3/4}/\sqrt{g})$, where $g$ is the
least vertex congestion of a system of paths between all pairs of vertices. On constant-degree expanders this
gives $\Omega(n^{1/4}/\sqrt{\log n})$, far from the upper bound $O(n^{1/3})$. This result proves
$\Omega(n^{2/3}/g^{1/3})$ for $g \le n^{2-\delta}$, which is at least the previous bound on every graph, since
$g \ge n$. On constant-degree expanders it gives $\Omega((n/\log n)^{1/3})$, which matches the upper bound up to
the factor $(\log n)^{1/3}$. The proof uses the weighted adversary method on staircase inputs, with weights that
depend on the milestone two inputs share. The result is a Claim with a written proof, checked exactly on small
regular graphs.

%% file: summaries/classical-simulation-most-inputs.tex
How much can quantum query algorithms gain over classical ones on most inputs, rather than on all inputs? The
acceptance probability of a quantum algorithm with $T$ queries is a polynomial of degree at most $2T$ with
values in $[0,1]$ on the Boolean cube. A recent proof of the long-standing conjecture that every such polynomial
has a variable of large influence implies that a deterministic classical decision tree with $(4T)^8
\varepsilon^{-14} \delta^{-8}$ queries approximates it within $\varepsilon$ on a $1-\delta$ fraction of the
inputs. This result lowers the number of queries to $569\,101 \cdot T^7 \varepsilon^{-5} \delta^{-7/2} + 1$,
which is smaller whenever $T > 8.69\,\varepsilon^9 \delta^{9/2}$, for example for every $T \ge 1$ when
$\varepsilon, \delta \le 1/2$. The tree greedily queries a variable of maximal influence, and a potential
argument on the total influence bounds its depth. The bound is implied by two known results: the explicit
influence bound and the bound of the total influence by the degree. The theorem on bounded polynomials is
machine-checked in Lean, with these two results as stated hypotheses.

%% file: summaries/quantum-local-search-congestion-2.tex
Local search asks for a vertex whose value under an oracle function $f$ is at most that of every neighbour. On $d$-regular graphs with $n$ vertices its
quantum query complexity is at most $O(n^{1/3} d^{1/6})$, while the best known lower bound on expanders was
$\Omega(n^{1/4}/\sqrt{\log n})$. This result closes the gap for constant degree $d \ge 3$ on two families. On
uniformly random $d$-regular graphs the query complexity is $\Theta(n^{1/3})$ with probability $1-o(1)$. On
connected $d$-regular Ramanujan graphs of girth at least $(2/3+\varepsilon)\log_{d-1} n$, among them the
explicit bipartite Ramanujan graphs $X^{p,q}$ built from two primes, it is $\Theta(n^{1/3})$ as well. The same
holds on every $d$-regular graph whose nontrivial adjacency eigenvalues are at most $\lambda < d$ in absolute
value and whose girth is close to the Moore bound. The proof applies the weighted adversary method to
non-backtracking walks, counted through Chebyshev polynomials. The result is a Claim; it assumes a known eigenvalue bound for random regular graphs and the
configuration model, and the walk-count bounds are checked by script.

%% file: summaries/quantum-gomory-hu.tex
A Gomory-Hu tree of an undirected graph is a weighted tree on its vertices that encodes a minimum $u$-$v$ cut
for every pair $u, v$, so it answers all-pairs minimum cut questions at once. This result studies its quantum
query complexity for simple graphs with $n$ vertices, $m$ edges, minimum degree $\delta$ and maximum degree
$\Delta$. The only quantum method known to us was to read the graph, $O(m)$ adjacency array or $O(n^2)$
adjacency matrix queries, and global minimum cut alone needs $\Omega(n^{3/2})$ quantum queries on dense graphs.
With adjacency array queries, the new algorithm uses
$\tilde O(\min(m\sqrt{\Delta}/\delta, \sqrt{mn}\,\Delta^{1/4}))$ queries: $\tilde O(n^{7/4})$ on every graph,
and $\tilde\Theta(n^{3/2})$ on dense near-regular graphs, as for one global minimum cut. It combines a quantum
spectral sparsifier, an expander decomposition and Grover search for the edges that leave cluster cores;
offline computation is not counted. In the adjacency matrix model, $\Omega(n^2)$ queries are needed, even when
every value $\lambda(u,v)$ equals $\min(\deg u, \deg v)$. Both theorems are a Claim, with the lemmas checked by
script.

%% file: summaries/vertex-connectivity-matrix-queries.tex
The vertex connectivity $\kappa$ of a graph is the least number of vertices whose removal disconnects it or
leaves a single vertex. It measures how well a network survives node failures and is a basic problem of graph
algorithms. For a simple graph on $n$ vertices given by its adjacency matrix, no quantum algorithm with
$o(n^2)$ queries for general $\kappa$ was known to us: one could read the whole matrix, or use
$\tilde O((\kappa+1)n^{3/2})$ queries with scan-first search forests, while connectivity alone gives the lower
bound $\Omega(n^{3/2})$. This result computes $\kappa$ with $\tilde O(n^{7/4})$ quantum queries; only queries
are counted, not time. It follows the structure of a known communication protocol. Global vertex connectivity
is reduced to a problem with one sink; when a minimum vertex cut has a large side, $s$-$t$ vertex
connectivity is computed as a bipartite matching with quantum queries, and when the side is small, clusters by
neighbourhood differences take over. The result is a Claim, checked by script, and the neighbourhood lemmas
are machine-checked in Lean.

%% file: summaries/quantum-max-flow-matrix.tex
The maximum $s$-$t$ flow problem asks for the largest flow from a source $s$ to a sink $t$ in a network; with
unit capacities its value $f$ is the number of arc-disjoint paths from $s$ to $t$. This result studies its
quantum query complexity on simple directed or undirected graphs with $n$ vertices, given by adjacency matrix
queries. Before, the flow itself took $O(n^2)$ queries by reading the matrix, or $\tilde O((f+1)n^{3/2})$ by
augmenting path searches. For undirected graphs the value and a minimum cut, but not the flow, were known with
$\tilde O(n^{11/6})$ queries, and $\Omega(n^{3/2})$ queries are needed. The new algorithm computes a maximum
flow with $\tilde O(n^{3/2}\sqrt{\min\{f, n^{2/3}\}+1})$ queries without knowing $f$, so
$\tilde O(n^{11/6})$ for the flow itself and $\tilde O(n^{3/2})$ for bounded $f$. It runs blocking flow phases
and finds arcs with quantum OR queries. A second theorem gives the directed edge connectivity $\lambda$ with
$\tilde O(n^2\sqrt{\min\{\lambda+1, n^{2/3}\}/\delta})$ queries, where $\delta \ge 1$ is the least in- or
out-degree. Both are a Claim, checked by script, with the counting lemmas in Lean.

%% file: summaries/quantum-arborescence-matrix.tex
A spanning arborescence of a directed graph with root $r$ is a spanning tree whose arcs all point away from
$r$. Finding one of minimum weight is the directed minimum spanning tree problem, used in network design and
dependency parsing. For undirected minimum spanning trees the quantum query complexity is known:
$\Theta(n^{3/2})$ in the adjacency matrix model and $\Theta(\sqrt{nm})$ with adjacency arrays. For
arborescences, the best known algorithms read the whole input, $O(n^2)$ matrix entries or $O(m)$ array
entries, and the undirected lower bounds carry over, since on a symmetric matrix the minimum arborescence has
the weight of a minimum spanning tree. This result gives a quantum algorithm with $\tilde O(n^{3/2})$ queries
to the weighted adjacency matrix, precisely $O(n^{3/2}\log^{5/2} n)$, and $\tilde O(\sqrt{nm})$ queries with
adjacency arrays of in-arcs, so both bounds are tight up to logarithmic factors. The algorithm follows the
classical cycle contraction, with column groups of fixed row order and doubling batches. The theorems are a
Claim, checked by script, with the counting lemmas in Lean.

%% file: summaries/quantum-assignment-queries.tex
The assignment problem asks for a minimum-cost perfect matching between two sets of $n$ items, given an
$n \times n$ matrix of integer costs in $\{0,\dots,W\}$. In quantum query complexity each query reads one
matrix entry. Reading the matrix with $n^2$ queries was the best known bound for general costs, whereas
unweighted bipartite perfect matching needs $\tilde\Theta(n^{3/2})$ queries. The new result
gives a quantum algorithm with $O(n^{11/6} \log n \log(n \log W) \log W)$ queries. Its core is a cutting plane
method on the dual linear program, driven by a log-concave measure on the dual body. A failed quantum search
on a block of entries proves a lower bound on each of their costs, and since costs are integers, each such
bound can rise at most $C$ times when the costs are capped at $C$. This gives $O(n^{3/2}\sqrt{C \log(nC)}\log n)$
queries for costs in $\{0,\dots,C\}$. Bit scaling, a cap $C \approx n^{2/3}$ and a few shortest augmenting path
steps via quantum shortest paths handle general costs. The result is a Claim, checked by script, with
its integer lemmas in Lean.

%% file: summaries/quantum-matching-size-estimation.tex
Sublinear graph algorithms read only a small part of a huge graph. A standard target is the size of a
maximum matching, or of a minimum vertex cover, up to a factor $2$ and an additive error $\varepsilon n$.
The best classical bounds were about $(\bar d+1)/\varepsilon^2$ adjacency-list queries, where $\bar d$ is
the average degree, and $n/\varepsilon^3$ adjacency-matrix queries. With matrix queries a quantum
algorithm here uses an expected $\tilde O(\sqrt{n\bar d}/\varepsilon^{3/2}+\sqrt n/\varepsilon)$ queries, so
$\tilde O(\sqrt n)$ on sparse graphs, and $\Omega(\sqrt{n/\varepsilon})$ queries are needed even at maximum
degree one. The algorithm runs the classical local simulation of randomized greedy matching, guesses
that every queried pair is a non-edge, and uses Grover search to find the first wrong guess, inside amplitude estimation. The same
query analysis lowers the classical matrix bound to $\tilde O(n/\varepsilon^2)$. With list queries and a
known bound on $\bar d$, amplitude estimation gives the dependence $\varepsilon^{-3/2}$, with lower bounds
of order $\sqrt{\bar d/\varepsilon}$ and $\sqrt n$ for purely multiplicative estimates. All results are
Claims about query complexity, with numerical checks.

%% file: summaries/partition-function-lower-bound.tex
Estimating the partition function $Z(\beta) = \sum_\omega e^{-\beta H(\omega)}$ of an energy function $H : \chi \to \{0, \dots, n\}$ is a central task in statistical physics and approximate counting; at $\beta = \infty$ it counts the ground states. Quantum annealing algorithms for it use reflections about thermal quantum samples (qsamples), and their cost is counted in reflections. With $q = \log(|\chi|/Z(\infty))$, a lower bound of $\Omega(1/\varepsilon)$ for relative error $\varepsilon$ was known for one class of algorithms, and a lower bound growing with $|\chi|$ was asked for. This result proves $\Omega(\sqrt{q}/\varepsilon)$ reflections and qsamples for a different class, energy-symmetric algorithms built from reflections, thermal qsamples and unitaries controlled by the energy, as the known product and mean estimators are. Precisely, for $n \ge 7$ and $\varepsilon \le 1/100$, $k$ qsamples and $T$ reflections must satisfy $k + 2T \ge n/(35\varepsilon)$, with $q \approx n^2/2$. On the same instances the classical energy-sampling bound is $\Omega(q/\varepsilon^2)$, implied by earlier work, and the quantum bound, from the hybrid argument, is its square root. The status is a claim, checked by script.

%% file: summaries/heavy-hex-hubo-exact-sampling.tex
Sampling the low-temperature Boltzmann distribution of a spin glass is a benchmark for quantum processors,
since classical Markov chains such as parallel tempering mix slowly there. One instance is the 156-qubit
heavy-hex spin glass with all nearest-neighbour one-, two- and three-body terms and Sidon-set couplings, a
higher-order binary optimization (HUBO) problem. Counterdiabatic quantum sampling on an IBM Heron processor
drew 50\,000 samples in 5 s, and parallel tempering was reported to need 1000 to 1500 times as many at
$T=0.02$ to match $\ln\tilde Z$, the logarithm of the Boltzmann weight of the distinct sampled states. Variable
elimination of width 16 gives $\ln Z$ exactly in milliseconds and exact samples at 15 to 40 $\mu$s each. Since
$\ln\tilde Z\le\ln Z$, no sampler beats 50\,000 exact samples by more than 0.037 at $T=0.125$ and $10^{-4}$ at
$T=0.02$, and plain parallel tempering gets within $10^{-4}$ of $\ln Z$ at $T=0.02$ with 3 to 30 times the
samples. These results are numerical, on fresh couplings with the exact term structure; exactness of
sequential sampling is proved in Lean.

%% file: summaries/spectral-gap-estimation.tex
The spectral gap $\gamma$ of a random walk controls its mixing time, and hence the cost of Markov chain Monte Carlo sampling. Quantum algorithms can estimate the gap of a reversible or doubly stochastic walk on $N$ states from a block-encoding of its transition matrix, using quantum singular value transformation with a polynomial filter. The previous best bound for deciding whether the gap lies above or below $L$, up to relative error $\varepsilon$, was $O(\sqrt{N}\log N/(\varepsilon L))$ uses of the block-encoding, valid only for $\varepsilon \le \min\{L, 1-L\}$; a filter with $1/\sqrt{L}$ scaling at every relative error was posed as an open question. This result gives an explicit even filter of degree $O(\log(1/\alpha)/(\varepsilon\sqrt{L}))$, which yields thresholding with $O(\sqrt{N}\log N\log(1/\delta)/(\varepsilon\sqrt{L}))$ uses for every $\varepsilon$. A matching lower bound of $\sqrt{N}/(12\sqrt{2}\,\varepsilon\sqrt{L})$ queries holds already for symmetric doubly stochastic walks. So thresholding and estimating the gap to relative error $\varepsilon$ cost $\tilde\Theta(\sqrt{N}/(\varepsilon\sqrt{\gamma}))$ uses, for every relative error. The bounds are checked by script.

%% file: summaries/qemcmc-block-heat-bath.tex
Markov chain Monte Carlo (MCMC) samples a Boltzmann distribution by small moves, and quantum-enhanced MCMC
proposes larger moves from quantum samples. In one such experiment, fixed-weight Boltzmann sampling with
Gaussian couplings on heavy-hex graphs with $N=144$ and $N=1064$ at $\beta=0.5$ used proposals on 49-vertex
blocks learned from QAOA samples of an IBM Heron r2 processor. Measured by the decay rate $\tau$ per step of the
replica-pair Hamming-distance autocorrelation, these proposals mixed about 5.2 and 12.3 times faster than
global and local Kawasaki dynamics at $N=1064$, and 4.71 and 9.95 times at $N=144$. On the same blocks, an exact
classical heat bath, which redraws a block from its conditional distribution at fixed block weight by a
transfer-matrix pass, reaches 14.9 and 33.8 times at $N=1064$ and 18.2 and 40.7 times at $N=144$, as means over
five coupling draws. One step takes about 130 $\mu$s, so per second global Kawasaki dynamics decorrelates
faster. The results are numerical, on instances regenerated from the stated construction with fresh
couplings, and the block sampler is checked against enumeration.

%% file: summaries/mis-replica-exchange-baseline.tex
Replica-exchange Markov chain Monte Carlo, also called parallel tempering, runs copies of a chain at several
temperatures and swaps them from time to time; it is a standard heuristic for hard combinatorial optimization.
In a quantum-enhanced version, the proposals of the chain come from QAOA-type circuits on IBM hardware, and it
found the maximum independent set (MIS) of animal interaction graphs with 17 to 117 nodes. At 117 nodes this
took 1.14 to 1.51 million cost evaluations. A classical replica exchange with the same temperature ladder and
a structure-aware MIS move, which either removes a random vertex from the set or adds it and removes its
neighbours, reaches the optimum at 117 nodes in a median of 2,145 cost evaluations, and in 60 to 635 on the
smaller instances. All 1,000 runs per instance reach the optimum, which is certified by an exact solver. The
comparison counts cost evaluations, not wall-clock time on either side. The results are numerical.

%% file: summaries/sigreg-dimension-stiffness.tex
Self-supervised learning trains an encoder without labels. Joint-embedding methods such as LeJEPA keep the
embeddings from collapsing with a regularizer called SIGReg, which compares random one-dimensional projections
(slices) of the embedding distribution with the standard normal law. The isotropic normal law is its unique zero,
but how strongly it penalizes a normal embedding with an uneven covariance spectrum in dimension $K$ was not known.
This result separates the scale of the spectrum from its shape. A change of the mean eigenvalue $m$ costs $D(m)$,
independent of $K$, while the shape costs only of order $v/K$, between $\ell v/(K+2)$ and $Lv/(K+2)$ for the
variance $v$ of the spectrum. In a reduced linear model of LeJEPA, every minimizer orders its spectrum against the
invariance costs of the features, which leaves $O(1)$ active directions when the invariance term is summed over
coordinates and $O(\sqrt{K})$ when it is averaged. The stiffness bounds, the ordering, the gap bounds and the rank
bound are proved in Lean; the reduction of linear LeJEPA and the asymptotic rank are claims.

%% file: summaries/sigreg-dimension-stiffness-2.tex
Many self-supervised methods normalize embeddings to the unit sphere and regularize their distribution, either with
SIGReg, which matches random one-dimensional projections to a normal law, or with the uniformity loss of
contrastive learning, a Gaussian kernel energy. Such kernel discrepancies were observed to favour clustered latent
spaces. On the sphere SIGReg is a kernel energy in the normalized inner product, and every isotropic law in
dimension $K$, even one concentrated on a few points, lies within about $0.34/K$ of the minimum over isotropic
laws; the $2K$ vertices of the cross-polytope cost about $0.125/K$. In high dimension SIGReg therefore hardly tells
a clustered isotropic law from a spread one. The uniformity loss at inverse temperature $t$ is just as blind to
isotropic clusters, up to $(e^{2t}-1-2t-2t^2)/K$, but it separates every law with $m$ atoms from the uniform law by
at least $2t - 2t^2/K - \log m$. The bounds for laws with finitely many atoms are proved in Lean; the kernel form
of SIGReg, general isotropic laws and the bound for the uniform law are claims.

%% file: summaries/lejepa-linear-dynamics.tex
Gradient training often learns features in an order that differs from the solution it converges to. For deep linear
self-distillation with a stop-gradient, features with a high regression coefficient are known to be learned first.
This result gives the order for linear LeJEPA, a joint-embedding objective with the SIGReg regularizer and no
stop-gradient. In the early phase of the gradient flow, feature $i$ grows at the rate $4\sigma_i(\kappa - c_i)$,
where $\sigma_i$ is its variance, $c_i = 2(1-\rho_i)$ its invariance cost under the data augmentation and $\kappa$
a threshold set by the regularizer weight and the dimension. Features with $c_i \geq \kappa$ never grow, from any
initialization. A noisy feature with a large variance can therefore lead early in training, while the minimizers
rank the features by the correlation $\rho_i$ alone. At every critical point, features with different costs map to
orthogonal eigenvectors of the embedding covariance. The feature equation, the growth bounds (assuming the moments
of the sphere) and the structure of the critical points are proved in Lean; the comparison with the minimizers is a
claim.

%% file: summaries/lejepa-linear-dynamics-2.tex
LeJEPA pushes embeddings towards a standard normal law with SIGReg, a statistic computed on each minibatch of $N$
samples: $N$ times the squared distance between the empirical and the normal characteristic function along random
directions. Because of the factor $N$ and of the sampling noise, the loss on a minibatch is not the population
loss. This result computes its expectation exactly. For $N$ independent samples of a normal law with variance $v$,
the expected statistic is $N D(v) + B(v)$, where $D$ is the population discrepancy and
$B(v) = \sqrt{2\pi}\,(1 - (2v+1)^{-1/2})$ is a bias that does not vanish for large batches. The expected minibatch
loss is therefore the population loss with the regularizer weight multiplied by $N$, plus a bias term, and the
batch size and the weight $\lambda$ enter only through $\lambda N/(1-\lambda)$. The growth bounds for the features
of linear LeJEPA hold at every $N \geq 2$, with an explicit threshold. The expected statistic, the loss identity
and the growth bounds are proved in Lean; how the minimizer moves with $N$ is numerical.

%% file: summaries/self-predictive-rl-convergence.tex
In reinforcement learning, self-predictive representation learning trains state features $\Phi$ and a latent
predictor $Q = \Phi^\top T \Phi$ that predicts the next latent, as in BYOL-type methods. For a symmetric transition
matrix $T$ and $k$ features the learning dynamics is an ordinary differential equation whose trace objective never
decreases and is maximized by the top-$k$ eigenvectors of $T$ by absolute eigenvalue; which critical point it
reaches was stated as open. This result shows that the signs of the eigenvalues of $Q$ are conserved and that each
ordered absolute eigenvalue never decreases, from every start. From a nonsingular $Q(0)$ with $p$ positive
eigenvalues the dynamics converges to a $T$-invariant subspace with $p$ positive and $k-p$ negative eigenvalues. If
$\mathrm{rank}\,T \geq k$, then for almost every start the limit is spanned by eigenvectors of the $p$ largest
positive and $k-p$ smallest negative eigenvalues, so the global maximum is reached exactly when $p$ matches the top
$k$ by absolute value. The conservation laws and the invariant limit are proved in Lean under named classical
hypotheses; the rest are claims checked numerically.

%% file: summaries/lejepa-overcomplete-embedding.tex
LeJEPA trains an encoder so that two views of the same data have close embeddings while the embeddings follow a
standard normal law (the SIGReg constraint). In a normal model with $N$ latent factors and views of correlation
$\rho$, encoders with output dimension $M = N$ and the smallest alignment loss recover the latents up to a
rotation; whether this identifiability extends to an output dimension $M > N$ was stated as open. This result shows
that the extra dimensions come at a price. Every encoder with an exactly normal $M$-dimensional output has alignment
loss at least $M(1-\rho^2)^{N/M}$, and at least $M e^{-2I/M}$ for any pair of views with mutual information $I$.
For $M > N$ this is of order $(1-\rho)^{N/M}$, far above the matched optimum as $\rho \to 1$, and no encoder with
locally bounded slope is exactly normal. An explicit space-filling encoder for $N = 1$ and $M = 2$ comes within a
factor of about 5 of the bound numerically. The inequalities are proved in Lean, assuming classical results of
information theory.

%% file: summaries/sigreg-minibatch-variance.tex
SIGReg, the regularizer of LeJEPA, compares random one-dimensional projections (slices) of a minibatch of
embeddings with the standard normal law. Its value and its gradient are random, through the batch of $N$ samples
and through the $M$ random directions, and this noise acts on training in embedding dimension $K$. This result
computes the variances. Under the normal law the statistic of one slice has variance
$2(1-1/N)\cdot 0.461 + 0.508/N$ for every $N$, and the average over slices has variance about
$0.923/M + 0.465/K$: a floor of order $1/K$, set by the batch, remains even when the directions are integrated
out. The expected statistic prefers the scale $1 - 2/N$ rather than 1, with a deviation of about $1.6/\sqrt{N}$
from batch to batch. The gradient of the shape of the covariance has noise of about
$3.39/(MK) + 1.86(K^2+N)/K^4$, so the random directions dominate unless $M$ is at least about
$1.8K^3/(K^2+N)$. These results are claims checked numerically; the gradient noise holds to leading order in
$1/K$ and is numerical.

%% file: summaries/jepa-world-model-linear-theory.tex
JEPA world models learn a latent state from observations by predicting the next latent from the current latent and
the action, with the latents regularized towards a standard normal law, and are used for planning. Reported failure
modes include latents that keep static content and ignore the action. This result solves the objective exactly in a
linear dynamical system with normal noise, for a latent of dimension $K$ below the state dimension. The prediction
loss of a whitened latent equals its share of fresh noise plus the leakage from discarded directions, so the $K$
least noisy directions are kept and static content is ideal. With actuator noise the action response of every
encoder is bounded by its loss, and all minimizers ignore the action when $K$ noise-free directions exist. An
inverse-dynamics term can be satisfied by an arbitrarily small action component. A term built from the covariance
between future latents and past actions equals a trace of the whitened controllability matrix, and is maximal on
its top eigenspace. These results are claims checked numerically.

%% file: summaries/jepa-masked-reconstruction-threshold.tex
Masked autoencoders reconstruct hidden parts of the input; joint-embedding predictive architectures (JEPA) predict
the representation of one view from another. Their finite-sample comparison was open. They are compared in a
two-view spiked model where each view has its own low-rank nuisance of variance $\nu$, by the excess risk of a
linear probe. Linear versions are canonical correlation analysis and reduced-rank regression, both with excess
$c/n$ for $n$ samples. The excess risk of latent prediction has the same law for every $\nu$. Masked
reconstruction has mean excess $c/n + \Psi(\nu/n)$ to leading order, uniformly in $\nu$, where $\Psi(\tau) \approx
\kappa\tau^2$ for small $\tau$ and $\Psi$ has a positive limit: it needs of order $\kappa\nu^2/c$ samples, and it
is inconsistent when $\nu$ grows in proportion to $n$. The invariance extends to deep encoders trained by gradient
descent on whitened inputs, for any loss of the embeddings or a whitened reconstruction target, and a ridge in the
whitening lowers $c$ for every $\nu$ at once. These are claims with written proofs, checked numerically; parts of
the algebra are proved in Lean.

%% file: summaries/jepa-world-model-linear-theory-2.tex
LeWM is a JEPA world model trained from pixels and used for planning with the cross-entropy method. When every
frame of an episode carries the same static colour pattern, its planning success on the TwoRoom navigation task
drops from 100\% to about 31\% (images of $64 \times 64$ pixels, 4000 training steps), because the static pattern is
the easiest content to predict. This result adds two terms to the released training code: an inverse-dynamics term
and the whitened covariance between future latents and past actions, which rewards latents that respond to the
action. With weight 0.1 for the second term, the planning success under the distractor rises to 73\% over three
training seeds (70\% to 74\%) on the same 50 evaluation episodes, but falls to 70\% without the distractor. With
weight 0.03, or 0.1 decreasing to 0 during training, it reaches 86\% and 84\% with the distractor and 98\% without
it, for one training seed. All results are numerical and at small scale.

%% file: summaries/spiking-weight-programming-3.tex
The 12AX task is a standard test of working memory from cognitive science: a network reads a stream of
symbols and must answer at each step according to a rule that depends on a digit seen earlier and on the
previous letter. For recurrent spiking neural networks of leaky integrate-and-fire neurons it was reported as
solvable in 97.79\,\% of episodes of 90 symbols by 200 trained neurons, half of them with spike-frequency
adaptation, and in 0.39\,\% without adaptation. This result takes the weight-space programming approach: the
weights are written directly as a readable circuit, with no training. A circuit of 25 neurons without
adaptation solves 10{,}000 of 10{,}000 random test episodes in the same protocol with random input spikes,
where an episode counts only if all 90 outputs are right. A Lean proof shows that the state machine behind the
circuit equals the target function on every symbol sequence; the spiking dynamics are tested numerically. The
weights are set by hand for this task.

%% file: summaries/spiking-weight-programming-4.tex
In the STORE-RECALL tasks a recurrent spiking neural network must store a value on a store command, keep it
over a delay of up to 16 seconds while other inputs arrive, and reproduce it on a recall command. The tasks
were introduced to show that leaky integrate-and-fire neurons need spike-frequency adaptation for working
memory: trained networks with adaptation reach 97.1\,\% in the one-dimensional task at 16 seconds and
99.09\,\% of words in the 20-dimensional task, and networks without adaptation reach 51\,\% and 0\,\%. This
result writes the weights directly, in the sense of weight-space programming, with no training and no
adaptation. A circuit of 5 neurons, built around a latch of two neurons that excite each other, makes no wrong
recall in 11{,}903 at 16 seconds and 4 wrong recalls in 12{,}315 at 200 milliseconds. A circuit of 81 neurons
recalls 6{,}817 of 6{,}817 words of 20 bits. The evidence is numerical, with 2{,}048 random sequences per seed
and setting, and the weights are set by hand for each task.

%% file: summaries/spiking-weight-programming.tex
Spiking neural networks compute with neurons that fire discrete spikes, and leaky integrate-and-fire (LIF)
neurons are their standard model. They are usually trained with surrogate gradients. In the autonomous
localization task of the Neuromorphic Sequential Arena benchmark, a network reads 400 action commands of a robot
and must decide whether the robot ends in the right half-plane; the best trained spiking model reaches 87.42\,\%
and recurrent LIF networks stay near chance at 56.50\,\%. This result uses weight-space programming instead of
training: the weights of a recurrent LIF network of the benchmark's shape are written directly from the rule of
the task. The circuit uses 194 neurons, a heading tracker, a thermometer counter for the position and two
readout neurons, and classifies 25{,}000 of 25{,}000 test sequences at membrane decay $0.3$. A Lean proof shows
that the counter and the summed readout give the label for every action sequence, and that a leaky neuron with
hard reset acts as a threshold gate under stated margins. The weights are set by hand for this one task.

%% file: summaries/spiking-weight-programming-2.tex
The binary adding task tests the memory of a recurrent network: the input is a stream of random bits and a mask
with nine ones, and the label is the number of masked ones. In a published comparison of spiking neuron models
at sequence length 100, trained networks of leaky integrate-and-fire (LIF) neurons reach 53.35\,\% and
29.60\,\%, while neuron models with richer dynamics reach 100\,\%. This result writes the weights of a recurrent
LIF network of the same shape directly from the rule of the task, with no training, at the benchmark's membrane
decay and threshold $0.5$. The circuit has 40 gates that fire unless all their conditions hold and one neuron
that always fires; it carries no membrane potential between steps, so the decay does not matter. It classifies
10{,}000 of 10{,}000 test sequences at length 100 and 2{,}000 of 2{,}000 at each length from 200 to 2400, where
the best trained spiking model is at about 80\,\%. A Lean proof shows that the network with real potentials and
hard reset gives the label for every real decay and every sequence length.

%% file: summaries/spiking-weight-programming-5.tex
In the evidence accumulation task, known from experiments with mice in a virtual maze, a network sees seven
cues, each on the left or on the right, as random spikes, and after a delay of about one second must report the
side that had more cues. The task is a benchmark for learning rules in recurrent spiking neural networks: a
trained network of 50 leaky integrate-and-fire (LIF) neurons and 50 adaptive neurons learns it to the error
criterion of 8\,\%, and it was stated as not solved by a trained network of 100 LIF neurons without adaptation.
This result writes the weights directly from the rule of the task, with no training, in the sense of weight-
space programming. A circuit of 23 LIF neurons without adaptation answers 10{,}000 of 10{,}000 random test
trials. It counts the cues of one side up to four with latches and uses a delay of about 130 milliseconds
between counts so that one cue is counted once. The evidence is numerical, and the weights are set by hand for
this task.

%% file: summaries/spiking-weight-programming-6.tex
That recurrent networks of threshold units can realize every finite automaton is a classical result of
automata theory and neural computation. Spiking neural network benchmarks use a different neuron, the
discrete-time leaky integrate-and-fire neuron with hard reset, whose membrane potential decays by a factor in
each step and is set to zero after a spike. This result gives the explicit construction for that model: for
every finite automaton with $n$ states and $k$ input symbols, one recurrent layer of $nk+1$ leaky neurons with
hard reset, with weights that are multiples of $0.75$, tracks the state for one-hot input symbols, and a
readout that is linear in the spikes gives the state after every step. The same weights work for every real
value of the membrane decay; at decay $0$ the statement is the classical one. A Lean proof with Mathlib covers
every automaton, decay and input word, and a numerical test runs 300 random automata for 360{,}000 steps in
32-bit floating point.

%% file: summaries/spiking-winner-take-all.tex
Spiking neural networks model the brain more closely than the networks of deep learning: neurons fire discrete
spikes at random, with a probability that depends on the weighted spikes they received in the previous step.
Winner-take-all is a basic computation in such networks: out of $n$ neurons that are excited by an input,
exactly one should stay active, and the output should then remain stable for a while (the stability time $t_s$).
Symmetric networks with two inhibitory auxiliary neurons were known to converge in $O(\log n)$ steps, with a
lower bound of $\Omega(\log n/\log\log n)$ for long stability times and the gap stated as open. This result
gives written proofs that the convergence time depends on the stability time. For long stability times
$\Omega(\log n)$ steps are needed, so $\Theta(\log n)$ is the answer. For short stability times a two-inhibitor
network converges in $O(\sqrt{t_s\log n})$ steps, and $\sqrt{\ln n}/(30(\ln\ln n)^{3/2})$ steps are needed for
every $t_s$. Lower bounds of $\Omega((\log n/\log\log n)^{1/3})$ for two auxiliary neurons and $\Omega(\log
n/\log\log n)$ for one hold for all simple networks.

%% file: summaries/spiking-winner-take-all-2.tex
Winner-take-all is a basic computation of spiking neural networks: among $n$ output neurons whose inputs are
active, exactly one should end up firing. In the stochastic spiking network model used for this problem,
auxiliary inhibitory neurons break the symmetry, and the question is how many of them are needed for a given
convergence time. With two inhibitors $O(\log n)$ steps are enough. Constant time was known with
$\lceil\log_2 n\rceil+1$ inhibitors, but only in a variant of the model in which neurons remember two steps
of their inputs (a history period), and whether this memory is needed was asked. This result gives two
networks that converge in $O(1)$ steps at constant failure probability without a history period: one with
$\lceil\log_2 n\rceil+2$ inhibitors that read the inputs, and one with $4\lceil\log_2 n\rceil+3$ auxiliary
neurons that read only the outputs and each other. The proofs are written; the finite transition systems of
both networks and the bound on the success probability of one attempt are checked in Lean.

%% file: summaries/fifo-network-stability.tex
In the cell transmission model of traffic, a road network is a dynamical system: each
link holds vehicles, sends at most its demand and accepts at most its supply, and at a first-in first-out
junction a full outgoing link blocks every vehicle waiting there. When the demand is strictly below every
capacity there is a unique free-flow equilibrium. It was known to attract every trajectory on polytrees and to
fail on networks with directed cycles. This entry shows that acyclicity is not enough, even with a single diverge junction: on an acyclic
network of 5 links with one diverge, and on one of 8 links with two crossed diverges, a computer-assisted proof
with interval arithmetic gives a compact set of states that no trajectory leaves, at a positive distance from
free flow; numerically the traffic oscillates for ever and turns away up to 14\% of the demand. A separable Lyapunov function, certified by linear
programming, proves global stability on every polytree and on further networks with parallel paths; a separate argument covers diamonds whose parallel links have proportional demand curves.

%% file: summaries/routing.tex
Road traffic can be routed by the intersections alone: each node keeps a distance table, as in distance-vector
routing of computer networks, and splits the traffic over its next links by travel time plus a link price. The prices come from virtual queues. This entry compares such
price-based distance-vector routing, with day-to-day learning and holding of vehicles at their origins, with the
dynamic system optimum, the plan of a central router with perfect foresight. On the Sioux Falls network at 0.4,
0.5 and 0.6 of the standard demand, the mean trip is 1.035, 1.074 and 1.250 times the optimum, against 1.43,
2.35 and 3.24 for the dynamic user equilibrium. Over days with an incident or with changed demand its worst case
is 1.13 and 1.27, where a fixed central plan reaches 1.68 and 2.21. The simulations use the cell transmission
model, with spillback; on Anaheim and Chicago Sketch the routing stays within 1.07 to 1.94 times free flow above
capacity. Loop freedom and the update bound of the routing rule are checked in Lean; the traffic results are
numerical.

%% file: summaries/routing-2.tex
For one variant of price-based distance-vector routing of road traffic there is a bound against the dynamic
system optimum, the best routing over time even for a central router with perfect foresight. Nodes advertise a
soft minimum of the downstream distances, split traffic by the logit rule, and pass planned flows to their
successors; each link raises or lowers its price by the gap between its planned flow and $\rho$ times its
capacity, which is projected dual gradient ascent. The class: constant demand, routing on a fixed acyclic set of
links, and point-queue links without spillback. For a step size of at most $1/(\theta D l^2)$ the prices
converge, every queue is empty from some time on, and the long-run travel time is at most the static optimum
within $\rho$ times the capacities plus $(1/\theta)\sum_o d_o \log |P_o|$, while no routing goes below the
static optimum with the full capacities. On random networks at 0.9 of the feasible demand the ratio is 1.001 to
1.013. The status is a Claim, with Lean proofs of the queue and entropy parts.

%% file: summaries/ide-bounded-queues.tex
In the Vickrey model of traffic over time, every road has a transit time, a capacity and a queue at its entrance.
Under an instantaneous dynamic equilibrium, drivers react to the present: at every junction they take a road on
a currently shortest path, measured with the queues they see now, like a distributed router
reacting to measured delays. Unlike equilibria with perfect foresight, such reactive flows need not settle into a steady
state, and whether their queues stay bounded under constant inflow was posed as an open question. This entry
shows that they do whenever the inflow is strictly below the capacity of a minimum cut, on every network with
one sink, cycles and several sources included: one constant bounds the volume of every such
equilibrium. At exactly the minimum cut capacity, queues grow at most sublinearly, and they stay bounded on parallel
paths and on chains of such blocks in series. The proof rescales time and volume around a record queue: in
the limit without transit times, the queued roads form a cut that drains the network.

%% file: summaries/exact-shortest-paths-and-flows-on-planar-graphs.tex
In distributed computing, a network computes a function of its own topology: every node is a processor that
knows only its neighbours, and in the CONGEST model it exchanges messages of $O(\log n)$ bits with them in
synchronous rounds. The hop diameter $D$, the largest number of links between two nodes, is a lower bound on
the number of rounds for almost any global task. Single-source shortest paths (SSSP) asks every node to learn
its exact distance from a source node. For directed planar networks with nonnegative edge weights, the best
previous distributed algorithm needed $\tilde O(D^2)$ rounds. This result gives an algorithm with
$\tilde O(D)$ rounds, optimal up to polylogarithmic factors, when each node knows the cyclic order of its
links in a planar embedding (its rotation list). The algorithm combines distance labels on separators of the
planar graph with a duality between shortest paths and cuts. The algorithm and its round bound are
machine-checked in Lean, assuming three published results on realization, distance labels and face
identifiers.

%% file: summaries/exact-shortest-paths-and-flows-on-planar-graphs-2.tex
Maximum flow asks how much can be sent from a source $s$ to a sink $t$ through a network whose links have
capacities, and by the max-flow min-cut theorem its value is the capacity of the smallest set of links that
separates $s$ from $t$. Here the network itself computes the flow in the CONGEST model: nodes know only their
neighbours, exchange $O(\log n)$-bit messages in synchronous rounds, and the hop diameter $D$ is the natural
lower bound on the number of rounds. For directed planar networks with integer capacities the best previous
distributed bound was $\tilde O(D^2)$ rounds. This result claims $\min\{\tilde O(D^2), D \cdot n^{o(1)}\}$
rounds in general, $\tilde O(D)$ rounds with high probability, and $\tilde O(D)$ rounds deterministically,
when each node knows the rotation list of its links in a planar embedding. The algorithm scales the capacities over
the faces next to one breadth-first path. The
randomized $\tilde O(D)$ bound is machine-checked in Lean, assuming three published results on realization,
distance labels and face identifiers and a low-diameter decomposition; the other bounds are claims.

%% file: summaries/minimum-dominating-set-on-planar-graphs.tex
A dominating set of a graph is a set of vertices such that every vertex is in it or has a neighbour in it,
and finding a smallest one is NP-hard even on planar graphs. In the LOCAL model of distributed computing,
every vertex is a processor that exchanges messages of any size with its neighbours in synchronous rounds,
and the question is how well a minimum dominating set can be approximated in few rounds. On planar graphs a
deterministic algorithm reaches the ratio $7 + \varepsilon$ in $(c/\varepsilon)^{\kappa}$ rounds with
$\kappa \approx 25.81$. This result shows that a different choice of the stars in its clustering step, with
random centres, lowers the exponent to $\kappa < 5.89$ for the same algorithm and the same ratio; at
$\varepsilon = 0.01$ the factor $(1/\varepsilon)^{\kappa}$ drops from about $10^{52}$ to about $10^{12}$.
Other algorithms reach the same ratio in $O(\varepsilon^{-4}\log^2(1/\varepsilon))$ rounds, and the ratio
$7$ in constant rounds. The proof is written out in full, and its core inequalities are machine-checked in
Lean.

%% file: summaries/minimum-dominating-set-on-planar-graphs-2.tex
A dominating set of a graph is a set of vertices that contains every vertex or one of its neighbours. On
planar graphs, and more generally on graphs from minor-closed classes, the LOCAL model of distributed
computing allows a $(1+\varepsilon)$-approximation of a minimum dominating set in a number of rounds that
depends only on $\varepsilon$, not on the size of the graph. The known upper bound for the fractional and
the randomized versions is $(c/\varepsilon)^{25.81}$ rounds, and how the number of rounds must grow with
$1/\varepsilon$ was open. This result gives a lower bound: on every minor-closed class that contains all
paths, such an approximation needs at least $1/\varepsilon - 4$ rounds, even when every vertex knows the
whole graph, since long paths force it. On forests and on outerplanar graphs, $O(1/\varepsilon)$ rounds
suffice even with unbounded degrees, so there the answer is $\Theta(1/\varepsilon)$. The lower bound is
machine-checked in Lean, and the upper bounds on forests and outerplanar graphs are proved on paper with their
combinatorial steps checked in Lean.

%% file: summaries/eth-corollaries.tex
The Exponential Time Hypothesis (ETH) states that 3-SAT, deciding whether a Boolean formula in conjunctive
normal form with three literals per clause can be satisfied, needs time exponential in the number $n$ of
variables. Much of fine-grained complexity rests on it: under ETH, many problems have no algorithm running in
time $2^{o(n)}$. In October 2026, two independent claims stated that ETH is false, one with an algorithm for
3-SAT in time $2^{o(n)}$ that was also formalized. This result works out what would follow if the claims hold:
for several counting and parity problems, a single Turing machine solves them in time $2^{\varepsilon n}$ for
every $\varepsilon > 0$. The statements are proved in Lean as theorems about Turing machines, building on the
formalized algorithm, so they hold exactly under the claimed result and no more. Some of the consequences have
since turned out to be known or superseded, as the folder notes.